\documentclass[twoside,11pt]{article}
\usepackage{amsmath,amssymb,amsthm}
\usepackage[preprint]{jmlr2e}
\newcommand{\sharedpath}{}
\newif\ifleanlayer
\newif\iflongproofs
\newif\iffullbattery
\newif\ifdictionarylong
\newif\ifprotocoltablefull
\newif\iflongrefs
\newif\iflongform
\providecommand{\venuefrontmatter}[1]{\gdef\venuefrontmattername{#1}}
\providecommand{\figwidthin}[1]{%
  \ifdefined\figwidth\else\newlength{\figwidth}\fi
  \setlength{\figwidth}{#1in}\gdef\figwidthinches{#1}}
\leanlayertrue
\longproofstrue
\fullbatterytrue
\dictionarylongtrue
\protocoltablefulltrue
\longrefstrue
\longformtrue
\venuefrontmatter{arxiv}
\figwidthin{5.5}
\newcommand{\rfpart}[1]{\par\ifdim\dimexpr\pagegoal-\pagetotal\relax<12\baselineskip\clearpage\fi\part{#1}}
\let\rfacksstyle\acks
\long\def\acks#1{\phantomsection\addcontentsline{toc}{section}{Acknowledgments and Disclosure of Funding}\rfacksstyle{#1}}
\newcommand{\secref}[1]{Section~\ref{#1}}
\newcommand{\runinhead}[1]{\paragraph{#1}}

\usepackage{amsmath,amssymb,amsthm,mathtools}
\usepackage{enumitem}
\usepackage{booktabs}
\usepackage{graphicx}
\usepackage{xcolor}
\usepackage{textcomp}
\usepackage[T1,OT1]{fontenc}
\DeclareTextCommand{\k}{OT1}[1]{{\fontencoding{T1}\selectfont\k{#1}}}
\makeatletter
\@ifpackageloaded{natbib}{}{\usepackage[round,authoryear]{natbib}}
\@ifpackageloaded{hyperref}{}{\usepackage{hyperref}}
\makeatother
\hypersetup{colorlinks=true,linkcolor=blue,citecolor=blue,urlcolor=blue}

\makeatletter
\newcommand{\rfEnsureIf}[1]{%
  \expandafter\ifx\csname if#1\endcsname\relax
    \expandafter\newif\csname if#1\endcsname
  \fi}
\makeatother
\rfEnsureIf{leanlayer}
\rfEnsureIf{longproofs}
\rfEnsureIf{fullbattery}
\rfEnsureIf{dictionarylong}
\rfEnsureIf{protocoltablefull}
\rfEnsureIf{longrefs}
\rfEnsureIf{longform}
\newcommand{\extracite}[1]{\iflongrefs\ \citep{#1}\fi}
\newcommand{\citepx}[2]{\iflongrefs\citep{#1,#2}\else\citep{#1}\fi}
\newcommand{\citetx}[2]{\iflongrefs\citetand{#1,#2}\else\citetand{#1}\fi}
\newcommand{\citealpx}[2]{\iflongrefs\citealp{#1,#2}\else\citealp{#1}\fi}
\providecommand{\venuefrontmatter}[1]{\gdef\venuefrontmattername{#1}}
\providecommand{\venuefrontmattername}{none}
\providecommand{\figwidthin}[1]{%
  \ifdefined\figwidth\else\newlength{\figwidth}\fi
  \setlength{\figwidth}{#1in}\gdef\figwidthinches{#1}}
\ifdefined\figwidth\else\figwidthin{5.5}\fi
\providecommand{\sharedpath}{../../shared/}

\newcommand{\leanurlbase}{https://github.com/AkramjitS/HN_Filtration_of_Learning_Dynamics/blob/v1.0.0/lean/}
\newcommand{\repourlbase}{https://github.com/AkramjitS/HN_Filtration_of_Learning_Dynamics/blob/v1.0.0/}
\newcommand{\repourl}{https://github.com/AkramjitS/HN_Filtration_of_Learning_Dynamics}
\newcommand{\availabilitystatement}{The code, the seeds, the record of every run and the Lean library are in a
  public repository\ifx\repourl\empty, whose address is given with the published version\else, \url{\repourl}\fi.}

\makeatletter
\newcommand{\rfResetTheorem}[1]{%
  \expandafter\let\csname #1\endcsname\relax
  \expandafter\let\csname end#1\endcsname\relax
  \expandafter\let\csname c@#1\endcsname\relax
  \expandafter\let\csname the#1\endcsname\relax
  \expandafter\let\csname #1@\endcsname\relax}
\makeatother
\rfResetTheorem{theorem}
\rfResetTheorem{proposition}
\rfResetTheorem{lemma}
\rfResetTheorem{corollary}
\rfResetTheorem{definition}
\rfResetTheorem{assumption}
\rfResetTheorem{example}
\rfResetTheorem{remark}
\rfResetTheorem{conjecture}
\rfResetTheorem{axiom}
\theoremstyle{plain}
\newtheorem{theorem}{Theorem}[section]
\newtheorem{proposition}[theorem]{Proposition}
\newtheorem{lemma}[theorem]{Lemma}
\newtheorem{corollary}[theorem]{Corollary}
\newtheoremstyle{definitionbreak}{\topsep}{\topsep}{\upshape}{}{\bfseries}{.}{\newline}{}
\theoremstyle{definitionbreak}
\newtheorem{definition}[theorem]{Definition}
\newcommand{\definitionlist}{\leavevmode\vspace{-\baselineskip}}
\theoremstyle{definition}
\newcommand{\defterm}[1]{\emph{#1}}

\newtheorem{prediction}[theorem]{Prediction}
\renewenvironment{proof}[1][Proof]{\par\noindent{\bf #1\ }}{\hfill\BlackBox\\[2mm]}
\newcommand{\proofinappendix}{\par\noindent{\bf Proof\ }The proof is in Appendix~\ref{app:proofs}.\hfill\BlackBox\par}
\theoremstyle{plain}
\newtheorem*{theorem*}{Theorem}
\theoremstyle{remark}
\newtheorem{remark}[theorem]{Remark}
\theoremstyle{plain}
\newtheorem*{remark*}{Remark}
\makeatletter
\providecommand{\rftrunkname}[2]{\expandafter\gdef\csname rf@trunkname@#1\endcsname{#2}}
\newcommand{\rf@trunknameof}[1]{\@ifundefined{rf@trunkname@#1}{\texttt{#1}}{\csname rf@trunkname@#1\endcsname}}
\newtheorem{rf@trunk}[theorem]{Theorem}
\NewDocumentEnvironment{trunktheorem}{m}
  {\begin{rf@trunk}[\rf@trunknameof{#1}]}
  {\end{rf@trunk}}
\DeclareRobustCommand{\trunkref}[1]{\rf@trunknameof{#1} (Theorem~\ref{#1})}
\makeatother

\usepackage{etoolbox}
\usepackage{longtable}
\usepackage{array}
\makeatletter
\newif\ifrf@ltcaption
\newcounter{rf@ltanchor}
\AtBeginEnvironment{longtable}{\global\rf@ltcaptionfalse\stepcounter{rf@ltanchor}}
\AfterEndEnvironment{longtable}{\ifrf@ltcaption\else\addtocounter{table}{-1}\fi\stepcounter{rf@ltanchor}}
\AtBeginDocument{%
  \pretocmd{\LT@caption}{\noalign{\global\rf@ltcaptiontrue}}{}{\PackageError{rate-filtration}{the longtable caption hook failed}{}}%
  }
\makeatother
\ExplSyntaxOn
\clist_new:N \l__rf_citet_clist
\clist_new:N \l__rf_citet_out_clist
\cs_new_protected:Npn \rf_citetand:n #1
  {
    \clist_set:Nn \l__rf_citet_clist {#1}
    \clist_clear:N \l__rf_citet_out_clist
    \clist_map_inline:Nn \l__rf_citet_clist
      { \clist_put_right:Nn \l__rf_citet_out_clist { \citet{##1} } }
    \clist_use:Nnnn \l__rf_citet_out_clist { ~and~ } { ,~ } { ~and~ }
  }
\NewDocumentCommand \citetand { m } { \rf_citetand:n {#1} }
\tl_new:N \l__lean_name_tl
\NewDocumentCommand \leanfmtplain { m }
  {
    \tl_set:Nx \l__lean_name_tl { \tl_to_str:n {#1} }
    \regex_replace_all:nnN { ([._,/]) } { \1 \c{allowbreak} } \l__lean_name_tl
    \regex_replace_all:nnN { ([a-z0-9])([A-Z]) } { \1 \c{allowbreak} \2 } \l__lean_name_tl
    \texttt { \l__lean_name_tl }
  }
\clist_new:N \l__rf_evidence_clist
\clist_new:N \l__rf_evidence_out_clist
\cs_new_protected:Npn \rf_explist:n #1
  {
    \clist_set:Nn \l__rf_evidence_clist {#1}
    \clist_clear:N \l__rf_evidence_out_clist
    \clist_map_inline:Nn \l__rf_evidence_clist
      { \clist_put_right:Nn \l__rf_evidence_out_clist { \expref{##1} } }
    \clist_use:Nnnn \l__rf_evidence_out_clist {,~} {,~} {,~}
  }
\NewDocumentCommand \rfexplist { m } { \exp_args:No \rf_explist:n {#1} }
\ExplSyntaxOff
\makeatletter
\newcommand{\leanlocation}[3]{%
  \expandafter\def\csname lean@file@\detokenize{#1}\endcsname{#2}%
  \expandafter\def\csname lean@line@\detokenize{#1}\endcsname{#3}}
\newcommand{\lean@render}[1]{%
  \@ifundefined{lean@file@\detokenize{#1}}%
    {\leanfmtplain{#1}}%
    {\edef\lean@f{\csname lean@file@\detokenize{#1}\endcsname}%
     \edef\lean@l{\csname lean@line@\detokenize{#1}\endcsname}%
     \ifx\leanurlbase\empty\leanfmtplain{#1}\else
       \leavevmode\edef\lean@url{\leanurlbase\lean@f\string##L\lean@l}%
       \expandafter\href\expandafter{\lean@url}{\leanfmtplain{#1}}%
     \fi}}
\DeclareRobustCommand{\leanfmt}[1]{\lean@render{#1}}

\def\rf@loclabel{}\def\rf@locevidence{}
\newcommand{\leantag}[1]{\gdef\rf@loclabel{#1}}
\newcommand{\evidence}[1]{\gdef\rf@locevidence{#1}}
\newcommand{\rf@leanref}[1]{%
  \@ifundefined{r@lean:#1}{L\,\ref*{#1}}{\hyperref[lean:#1]{L\,\ref*{#1}}}}
\DeclareRobustCommand{\leanid}[1]{\texorpdfstring{\rf@leanref{#1}}{L \ref{#1}}}
\newif\ifrf@leanpart
\newcommand{\rf@setleanpart}{\rf@leanpartfalse
  \ifleanlayer\ifx\rf@loclabel\empty\else\rf@leanparttrue\fi\fi}
\newcommand{\rf@printloc}{\par\nopagebreak{\normalfont\footnotesize
  \ifrf@leanpart
      Lean:~\rf@leanref{\rf@loclabel}\ifx\rf@locevidence\empty.\else;\ \fi
  \fi
  \ifx\rf@locevidence\empty\else Experiments:~\rfexplist{\rf@locevidence}.\fi}\par}
\newcommand{\rf@locationline}{%
  \rf@setleanpart
  \iflongform
    \ifrf@leanpart\rf@printloc\else
      \ifx\rf@locevidence\empty\else\rf@printloc\fi
    \fi
  \fi
  \gdef\rf@loclabel{}\gdef\rf@locevidence{}}
\newcommand{\rf@hookloc}[1]{\AtEndEnvironment{#1}{\rf@locationline}}
\rf@hookloc{theorem}\rf@hookloc{proposition}\rf@hookloc{lemma}\rf@hookloc{corollary}
\rf@hookloc{definition}\rf@hookloc{remark}\rf@hookloc{prediction}\rf@hookloc{rf@trunk}
\newcommand{\leanlink}[3]{%
  \ifx\leanurlbase\empty\texttt{#3}\else
    \leavevmode\edef\lean@url{\leanurlbase#1\string##L#2}%
    \expandafter\href\expandafter{\lean@url}{\texttt{#3}}\fi}
\makeatother

\ExplSyntaxOn
\tl_new:N \l__rf_exp_parent_tl
\NewDocumentCommand \rfexpsetparent { m }
  {
    \tl_set:Nn \l__rf_exp_parent_tl {#1}
    \regex_replace_once:nnN { [a-z]\Z } { } \l__rf_exp_parent_tl
    \tl_set_eq:NN \rfexpparentname \l__rf_exp_parent_tl
  }
\ExplSyntaxOff
\makeatletter
\newcommand{\exppath}[2]{\expandafter\def\csname exp@path@#1\endcsname{#2}}
\DeclareRobustCommand{\exppart}[1]{%
  \rfexpsetparent{#1}%
  \ifx\repourlbase\empty
    \@ifundefined{r@exp:\rfexpparentname}{\textsf{#1}}{%
      \edef\exp@anchor{exp:\rfexpparentname}%
      \expandafter\hyperref\expandafter[\exp@anchor]{\textsf{#1}}}%
  \else
    \@ifundefined{exp@path@\rfexpparentname}{\textsf{#1}}{%
      \leavevmode\edef\exp@url{\repourlbase\csname exp@path@\rfexpparentname\endcsname}%
      \expandafter\href\expandafter{\exp@url}{\textsf{#1}}}%
  \fi}
\DeclareRobustCommand{\expref}[1]{%
  \ifx\repourlbase\empty
    \@ifundefined{r@exp:#1}{\exppart{#1}}{\hyperref[exp:#1]{\textsf{#1}}}%
  \else
    \@ifundefined{exp@path@#1}{\exppart{#1}}{%
      \leavevmode\edef\exp@url{\repourlbase\csname exp@path@#1\endcsname}%
      \expandafter\href\expandafter{\exp@url}{\textsf{#1}}}%
  \fi}
\makeatother

\newcommand{\incomplete}[1]{{\color{red}\sffamily\bfseries[INCOMPLETE: #1]}}

\newcommand{\sharedfigure}[1]{\includegraphics[width=\figwidth]{\sharedpath figures/#1}}
\newcommand{\rfigure}[3]{\IfFileExists{\sharedpath figures/#1_\venuefrontmattername.pdf}{%
\begin{figure}[tb]\centering\sharedfigure{#1_\venuefrontmattername.pdf}\caption{#3}\label{fig:#2}\end{figure}}{%
\noindent\incomplete{figure #1 (#3)}\par}}
\makeatletter
\newcommand{\rfigurefoot}[1]{\renewcommand{\bottomfraction}{#1}\@floatplacement\suppressfloats[t]}
\makeatother

\newcommand{\R}{\mathbb{R}}
\newcommand{\E}{\mathbb{E}}

\usepackage{orcidlink}

\providecommand{\leanurlbase}{}
\providecommand{\leanlocation}[3]{}
\leanlocation{RateFiltration.CauchyInterlacing}{RateFiltration/Foundations/Classical/Interlacing.lean}{51}
\leanlocation{RateFiltration.CauchyInterlacing.order_changes_card_le}{RateFiltration/Foundations/Classical/Interlacing.lean}{378}
\leanlocation{RateFiltration.CauchyInterlacing.separated}{RateFiltration/Foundations/Classical/Interlacing.lean}{364}
\leanlocation{RateFiltration.CauchyInterlacing.symm}{RateFiltration/Foundations/Classical/Interlacing.lean}{354}
\leanlocation{RateFiltration.CouplingData}{RateFiltration/RiskGeometry/Decomposition.lean}{1114}
\leanlocation{RateFiltration.CyclicallyMonotone}{RateFiltration/Foundations/Classical/Rockafellar.lean}{39}
\leanlocation{RateFiltration.Examples.allDegenerateData_bMax}{RateFiltration/Examples/Toy.lean}{279}
\leanlocation{RateFiltration.Examples.allDegenerateData_bMin}{RateFiltration/Examples/Toy.lean}{270}
\leanlocation{RateFiltration.Examples.allDegenerateData_epsilon0}{RateFiltration/Examples/Toy.lean}{312}
\leanlocation{RateFiltration.Examples.allDegenerate_jordanHolder_length}{RateFiltration/Examples/Toy.lean}{247}
\leanlocation{RateFiltration.Examples.antitone_pair}{RateFiltration/Examples/WeylExamples.lean}{170}
\leanlocation{RateFiltration.Examples.antitone_triple}{RateFiltration/Examples/WeylExamples.lean}{186}
\leanlocation{RateFiltration.Examples.bMax_fin_three}{RateFiltration/Examples/WeylExamples.lean}{216}
\leanlocation{RateFiltration.Examples.bMin_fin_three}{RateFiltration/Examples/WeylExamples.lean}{204}
\leanlocation{RateFiltration.Examples.degenerateToyData_rateValues}{RateFiltration/Examples/Toy.lean}{142}
\leanlocation{RateFiltration.Examples.degenerateToy_chain}{RateFiltration/Examples/Toy.lean}{212}
\leanlocation{RateFiltration.Examples.degenerateToy_slice_semistable}{RateFiltration/Examples/Toy.lean}{158}
\leanlocation{RateFiltration.Examples.identification_toy_run}{RateFiltration/Examples/Toy.lean}{608}
\leanlocation{RateFiltration.Examples.identification_toy_run_learned}{RateFiltration/Examples/Toy.lean}{652}
\leanlocation{RateFiltration.Examples.inblock_rotation_changes_threshold}{RateFiltration/Examples/Toy.lean}{332}
\leanlocation{RateFiltration.Examples.inblock_rotation_toy}{RateFiltration/Examples/Toy.lean}{351}
\leanlocation{RateFiltration.Examples.norm_weylDiag_le}{RateFiltration/Examples/WeylExamples.lean}{86}
\leanlocation{RateFiltration.Examples.norm_weylExchange2}{RateFiltration/Examples/WeylExamples.lean}{129}
\leanlocation{RateFiltration.Examples.norm_weylExchange3}{RateFiltration/Examples/WeylExamples.lean}{159}
\leanlocation{RateFiltration.Examples.rotatedDegenerateData}{RateFiltration/Examples/Toy.lean}{262}
\leanlocation{RateFiltration.Examples.rotatedDegenerateData_bMax}{RateFiltration/Examples/Toy.lean}{300}
\leanlocation{RateFiltration.Examples.rotatedDegenerateData_bMin}{RateFiltration/Examples/Toy.lean}{288}
\leanlocation{RateFiltration.Examples.rotatedDegenerateData_epsilon0}{RateFiltration/Examples/Toy.lean}{320}
\leanlocation{RateFiltration.Examples.sorted_eigenvalues_weylDiag}{RateFiltration/Examples/WeylExamples.lean}{99}
\leanlocation{RateFiltration.Examples.strictAnti_pair}{RateFiltration/Examples/WeylExamples.lean}{178}
\leanlocation{RateFiltration.Examples.strictAnti_triple}{RateFiltration/Examples/WeylExamples.lean}{195}
\leanlocation{RateFiltration.Examples.toyData_b_eq_sq_norm}{RateFiltration/Examples/Toy.lean}{594}
\leanlocation{RateFiltration.Examples.toyGen}{RateFiltration/Examples/Toy.lean}{512}
\leanlocation{RateFiltration.Examples.toyGen_apply}{RateFiltration/Examples/Toy.lean}{517}
\leanlocation{RateFiltration.Examples.toyGen_toyRun}{RateFiltration/Examples/Toy.lean}{552}
\leanlocation{RateFiltration.Examples.toyProj}{RateFiltration/Examples/Toy.lean}{493}
\leanlocation{RateFiltration.Examples.toyProj_apply}{RateFiltration/Examples/Toy.lean}{499}
\leanlocation{RateFiltration.Examples.toyProj_comp_toyGen}{RateFiltration/Examples/Toy.lean}{533}
\leanlocation{RateFiltration.Examples.toyProj_norm_le}{RateFiltration/Examples/Toy.lean}{504}
\leanlocation{RateFiltration.Examples.toyProj_toyGen}{RateFiltration/Examples/Toy.lean}{523}
\leanlocation{RateFiltration.Examples.toyRun}{RateFiltration/Examples/Toy.lean}{538}
\leanlocation{RateFiltration.Examples.toyRun_hasDerivAt}{RateFiltration/Examples/Toy.lean}{559}
\leanlocation{RateFiltration.Examples.toyRun_norm_le}{RateFiltration/Examples/Toy.lean}{580}
\leanlocation{RateFiltration.Examples.toyVec}{RateFiltration/Examples/Toy.lean}{478}
\leanlocation{RateFiltration.Examples.toyVec_inner}{RateFiltration/Examples/Toy.lean}{483}
\leanlocation{RateFiltration.Examples.toyVec_inner_toyRun}{RateFiltration/Examples/Toy.lean}{543}
\leanlocation{RateFiltration.Examples.toyVec_norm}{RateFiltration/Examples/Toy.lean}{488}
\leanlocation{RateFiltration.Examples.toy_chain}{RateFiltration/Examples/Toy.lean}{106}
\leanlocation{RateFiltration.Examples.toy_couplingData}{RateFiltration/Examples/Toy.lean}{436}
\leanlocation{RateFiltration.Examples.weylDiag}{RateFiltration/Examples/WeylExamples.lean}{46}
\leanlocation{RateFiltration.Examples.weylDiag_add_smul}{RateFiltration/Examples/WeylExamples.lean}{77}
\leanlocation{RateFiltration.Examples.weylDiag_apply}{RateFiltration/Examples/WeylExamples.lean}{57}
\leanlocation{RateFiltration.Examples.weylDiag_basisFun}{RateFiltration/Examples/WeylExamples.lean}{64}
\leanlocation{RateFiltration.Examples.weylDiag_isSymmetric}{RateFiltration/Examples/WeylExamples.lean}{52}
\leanlocation{RateFiltration.Examples.weylExchange2}{RateFiltration/Examples/WeylExamples.lean}{109}
\leanlocation{RateFiltration.Examples.weylExchange2_apply}{RateFiltration/Examples/WeylExamples.lean}{114}
\leanlocation{RateFiltration.Examples.weylExchange2_isSymmetric}{RateFiltration/Examples/WeylExamples.lean}{122}
\leanlocation{RateFiltration.Examples.weylExchange3}{RateFiltration/Examples/WeylExamples.lean}{139}
\leanlocation{RateFiltration.Examples.weylExchange3_apply}{RateFiltration/Examples/WeylExamples.lean}{144}
\leanlocation{RateFiltration.Examples.weylExchange3_isSymmetric}{RateFiltration/Examples/WeylExamples.lean}{152}
\leanlocation{RateFiltration.Examples.weylNegative_eigenvalues}{RateFiltration/Examples/WeylExamples.lean}{254}
\leanlocation{RateFiltration.Examples.weylNegative_eigenvector}{RateFiltration/Examples/WeylExamples.lean}{271}
\leanlocation{RateFiltration.Examples.weylNegative_hypotheses}{RateFiltration/Examples/WeylExamples.lean}{234}
\leanlocation{RateFiltration.Examples.weylNegative_positivity_fails}{RateFiltration/Examples/WeylExamples.lean}{291}
\leanlocation{RateFiltration.Examples.weylSplit_core}{RateFiltration/Examples/WeylExamples.lean}{389}
\leanlocation{RateFiltration.Examples.weylSplit_eigenvalues}{RateFiltration/Examples/WeylExamples.lean}{444}
\leanlocation{RateFiltration.Examples.weylSplit_eigenvalues_zero}{RateFiltration/Examples/WeylExamples.lean}{459}
\leanlocation{RateFiltration.Examples.weylSplit_eigenvectors}{RateFiltration/Examples/WeylExamples.lean}{332}
\leanlocation{RateFiltration.Examples.weylSplit_epsilon0_of_equal}{RateFiltration/Examples/WeylExamples.lean}{687}
\leanlocation{RateFiltration.Examples.weylSplit_extremes}{RateFiltration/Examples/WeylExamples.lean}{629}
\leanlocation{RateFiltration.Examples.weylSplit_hypotheses}{RateFiltration/Examples/WeylExamples.lean}{310}
\leanlocation{RateFiltration.Examples.weylSplit_perturbedRatio}{RateFiltration/Examples/WeylExamples.lean}{542}
\leanlocation{RateFiltration.Examples.weylSplit_perturbed_pos}{RateFiltration/Examples/WeylExamples.lean}{604}
\leanlocation{RateFiltration.Examples.weylSplit_steps}{RateFiltration/Examples/WeylExamples.lean}{507}
\leanlocation{RateFiltration.Examples.weylSplit_tendsto_epsilon0}{RateFiltration/Examples/WeylExamples.lean}{655}
\leanlocation{RateFiltration.Examples.weylSplit_tendsto_perturbedRatio}{RateFiltration/Examples/WeylExamples.lean}{577}
\leanlocation{RateFiltration.Examples.weylSplit_unit_eigenvectors}{RateFiltration/Examples/WeylExamples.lean}{345}
\leanlocation{RateFiltration.Examples.weylSplit_weights}{RateFiltration/Examples/WeylExamples.lean}{472}
\leanlocation{RateFiltration.Examples.weylVanishing_core}{RateFiltration/Examples/WeylExamples.lean}{734}
\leanlocation{RateFiltration.Examples.weylVanishing_eigenvalues}{RateFiltration/Examples/WeylExamples.lean}{788}
\leanlocation{RateFiltration.Examples.weylVanishing_frozen_weights}{RateFiltration/Examples/WeylExamples.lean}{821}
\leanlocation{RateFiltration.Examples.weylVanishing_hypotheses}{RateFiltration/Examples/WeylExamples.lean}{709}
\leanlocation{RateFiltration.Examples.weylVanishing_tendsto_epsilon0}{RateFiltration/Examples/WeylExamples.lean}{891}
\leanlocation{RateFiltration.Examples.weylVanishing_tendsto_weight_div_sq}{RateFiltration/Examples/WeylExamples.lean}{864}
\leanlocation{RateFiltration.Examples.weylVanishing_weight}{RateFiltration/Examples/WeylExamples.lean}{799}
\leanlocation{RateFiltration.Examples.weylVanishing_weight_bounds}{RateFiltration/Examples/WeylExamples.lean}{832}
\leanlocation{RateFiltration.GradedLearningProblem}{RateFiltration/Setting/GradedProblem.lean}{50}
\leanlocation{RateFiltration.GradedLearningProblem.finite_setOf_lt_weight}{RateFiltration/Setting/GradedProblem.lean}{161}
\leanlocation{RateFiltration.GradedLearningProblem.hasSum_weight}{RateFiltration/Setting/GradedProblem.lean}{156}
\leanlocation{RateFiltration.GradedLearningProblem.isGrading}{RateFiltration/DefectBudget/Decomposition.lean}{658}
\leanlocation{RateFiltration.GradedLearningProblem.learnedSet}{RateFiltration/Setting/GradedProblem.lean}{118}
\leanlocation{RateFiltration.GradedLearningProblem.learnedSet_mono}{RateFiltration/Setting/GradedProblem.lean}{129}
\leanlocation{RateFiltration.GradedLearningProblem.learningTime}{RateFiltration/Setting/GradedProblem.lean}{139}
\leanlocation{RateFiltration.GradedLearningProblem.mem_residualLearnedSet_iff}{RateFiltration/LearnedFiltration/ReachedFlag.lean}{463}
\leanlocation{RateFiltration.GradedLearningProblem.ofIsGrading}{RateFiltration/DefectBudget/Decomposition.lean}{639}
\leanlocation{RateFiltration.GradedLearningProblem.residualEnergy}{RateFiltration/Setting/GradedProblem.lean}{106}
\leanlocation{RateFiltration.GradedLearningProblem.residualEnergy_zero}{RateFiltration/Setting/GradedProblem.lean}{111}
\leanlocation{RateFiltration.GradedLearningProblem.residualEnergy_zero_le_of_weight_le}{RateFiltration/Setting/GradedProblem.lean}{167}
\leanlocation{RateFiltration.GradedLearningProblem.residualLearningTime_eq}{RateFiltration/LearnedFiltration/ReachedFlag.lean}{473}
\leanlocation{RateFiltration.GradedLearningProblem.spectralData}{RateFiltration/Setting/GradedProblem.lean}{97}
\leanlocation{RateFiltration.GradedLearningProblem.support}{RateFiltration/Setting/GradedProblem.lean}{89}
\leanlocation{RateFiltration.GradedLearningProblem.weight}{RateFiltration/Setting/GradedProblem.lean}{85}
\leanlocation{RateFiltration.HasCleanBV.const_mul}{RateFiltration/RiskGeometry/Boundary.lean}{198}
\leanlocation{RateFiltration.HasFactorFiltration}{RateFiltration/RiskGeometry/Decomposition.lean}{704}
\leanlocation{RateFiltration.Interlacing.abs_eigenvalues_add_smul_sub_le}{RateFiltration/Foundations/Classical/Interlacing.lean}{302}
\leanlocation{RateFiltration.Interlacing.abs_eigenvalues_sub_le}{RateFiltration/Foundations/Classical/Interlacing.lean}{281}
\leanlocation{RateFiltration.Interlacing.cauchyInterlacing_holds}{RateFiltration/Foundations/Classical/Interlacing.lean}{261}
\leanlocation{RateFiltration.Interlacing.continuous_eigenvalues_add_smul}{RateFiltration/Foundations/Classical/Interlacing.lean}{321}
\leanlocation{RateFiltration.Interlacing.eigenvalues_le_of_inner_eq_on}{RateFiltration/Foundations/Classical/Interlacing.lean}{198}
\leanlocation{RateFiltration.Interlacing.surgery_interlacing}{RateFiltration/Foundations/Classical/Interlacing.lean}{424}
\leanlocation{RateFiltration.Interlacing.surgery_order_changes}{RateFiltration/Foundations/Classical/Interlacing.lean}{441}
\leanlocation{RateFiltration.IsDualAveragingRun}{RateFiltration/DefectBudget/RunIdentification.lean}{469}
\leanlocation{RateFiltration.IsDualAveragingRun.law}{RateFiltration/DefectBudget/RunIdentification.lean}{542}
\leanlocation{RateFiltration.IsFlag.edge_weight_degree}{RateFiltration/LearnedFiltration/Polygon.lean}{772}
\leanlocation{RateFiltration.IsGrading.norm_proj_le}{RateFiltration/DefectBudget/Decomposition.lean}{833}
\leanlocation{RateFiltration.IsHNFiltrationOf}{RateFiltration/LearnedFiltration/Filtration.lean}{642}
\leanlocation{RateFiltration.IsKatoFrame}{RateFiltration/DefectBudget/MovingGrading.lean}{51}
\leanlocation{RateFiltration.IsKatoFrame.apply_inv}{RateFiltration/DefectBudget/MovingGrading.lean}{96}
\leanlocation{RateFiltration.IsKatoFrame.apply_proj_zero}{RateFiltration/DefectBudget/MovingGrading.lean}{153}
\leanlocation{RateFiltration.IsKatoFrame.block_diagonal}{RateFiltration/DefectBudget/MovingGrading.lean}{194}
\leanlocation{RateFiltration.IsKatoFrame.conj_mul_proj_zero}{RateFiltration/DefectBudget/MovingGrading.lean}{139}
\leanlocation{RateFiltration.IsKatoFrame.frame_law}{RateFiltration/DefectBudget/MovingGrading.lean}{162}
\leanlocation{RateFiltration.IsKatoFrame.inblock_le}{RateFiltration/DefectBudget/MovingGrading.lean}{178}
\leanlocation{RateFiltration.IsKatoFrame.inner_block}{RateFiltration/DefectBudget/MovingGrading.lean}{208}
\leanlocation{RateFiltration.IsKatoFrame.inner_conj}{RateFiltration/DefectBudget/MovingGrading.lean}{108}
\leanlocation{RateFiltration.IsKatoFrame.mul_proj_zero}{RateFiltration/DefectBudget/MovingGrading.lean}{127}
\leanlocation{RateFiltration.IsKatoFrame.norm_conj_le}{RateFiltration/DefectBudget/MovingGrading.lean}{115}
\leanlocation{RateFiltration.IsKatoFrame.norm_inv}{RateFiltration/DefectBudget/MovingGrading.lean}{102}
\leanlocation{RateFiltration.IsKatoFrame.norm_proj}{RateFiltration/DefectBudget/MovingGrading.lean}{145}
\leanlocation{RateFiltration.IsKatoFrame.norm_proj_zero}{RateFiltration/DefectBudget/MovingGrading.lean}{222}
\leanlocation{RateFiltration.IsKatoFrame.proj_zero_mul_conj}{RateFiltration/DefectBudget/MovingGrading.lean}{133}
\leanlocation{RateFiltration.IsKatoFrame.proj_zero_mul_inv}{RateFiltration/DefectBudget/MovingGrading.lean}{121}
\leanlocation{RateFiltration.IsMirrorFlowRun}{RateFiltration/DefectBudget/RunIdentification.lean}{511}
\leanlocation{RateFiltration.IsMirrorFlowRun.law}{RateFiltration/DefectBudget/RunIdentification.lean}{561}
\leanlocation{RateFiltration.IsOnlineMirrorDescentRun}{RateFiltration/DefectBudget/RunIdentification.lean}{436}
\leanlocation{RateFiltration.IsOnlineMirrorDescentRun.law}{RateFiltration/DefectBudget/RunIdentification.lean}{525}
\leanlocation{RateFiltration.IsPerModeMirrorFlow}{RateFiltration/LearnedFiltration/Mirror.lean}{556}
\leanlocation{RateFiltration.IsPerModeMirrorFlow.hasDerivAt}{RateFiltration/LearnedFiltration/Mirror.lean}{562}
\leanlocation{RateFiltration.IsPerModePotential}{RateFiltration/LearnedFiltration/Mirror.lean}{535}
\leanlocation{RateFiltration.IsPerModePotential.flow}{RateFiltration/LearnedFiltration/Mirror.lean}{664}
\leanlocation{RateFiltration.IsPosInvSqrt}{RateFiltration/DefectBudget/SquareRoot.lean}{562}
\leanlocation{RateFiltration.IsPosInvSqrt.inner_sqrt_ge}{RateFiltration/DefectBudget/SquareRoot.lean}{605}
\leanlocation{RateFiltration.IsPosInvSqrt.inv_mul}{RateFiltration/DefectBudget/SquareRoot.lean}{580}
\leanlocation{RateFiltration.IsPosInvSqrt.mul_inv}{RateFiltration/DefectBudget/SquareRoot.lean}{585}
\leanlocation{RateFiltration.IsPosInvSqrt.sqrt_mul_self}{RateFiltration/DefectBudget/SquareRoot.lean}{591}
\leanlocation{RateFiltration.IsPosInvSqrt.sqrt_symm}{RateFiltration/DefectBudget/SquareRoot.lean}{596}
\leanlocation{RateFiltration.IsPosInvSqrt.unique}{RateFiltration/DefectBudget/SquareRoot.lean}{626}
\leanlocation{RateFiltration.IsStabilityFunction}{RateFiltration/Setting/PhaseForm.lean}{320}
\leanlocation{RateFiltration.ObliqueSpace}{RateFiltration/Phenomena/Instances.lean}{1461}
\leanlocation{RateFiltration.ObliqueSpace.condition_le}{RateFiltration/Phenomena/Instances.lean}{1580}
\leanlocation{RateFiltration.ObliqueSpace.inner_def}{RateFiltration/Phenomena/Instances.lean}{1516}
\leanlocation{RateFiltration.ObliqueSpace.isProjection_proj}{RateFiltration/Phenomena/Instances.lean}{1529}
\leanlocation{RateFiltration.ObliqueSpace.norm_equiv}{RateFiltration/Phenomena/Instances.lean}{1570}
\leanlocation{RateFiltration.Paper.abelian_converse}{RateFiltration/Paper.lean}{2996}
\leanlocation{RateFiltration.Paper.abelian_converse_damping}{RateFiltration/Paper.lean}{2974}
\leanlocation{RateFiltration.Paper.adaptive_preconditioner_condition_number}{RateFiltration/Paper.lean}{3708}
\leanlocation{RateFiltration.Paper.adaptive_preconditioner_drift_defect}{RateFiltration/Paper.lean}{3689}
\leanlocation{RateFiltration.Paper.adaptive_preconditioner_edge_of_stability}{RateFiltration/Paper.lean}{3790}
\leanlocation{RateFiltration.Paper.adaptive_preconditioner_regimes}{RateFiltration/Paper.lean}{3742}
\leanlocation{RateFiltration.Paper.adaptive_preconditioner_square_loss}{RateFiltration/Paper.lean}{3804}
\leanlocation{RateFiltration.Paper.adaptive_preconditioner_time_varying}{RateFiltration/Paper.lean}{3633}
\leanlocation{RateFiltration.Paper.adaptive_preconditioner_time_varying_dual_averaging}{RateFiltration/Paper.lean}{3658}
\leanlocation{RateFiltration.Paper.angle}{RateFiltration/Paper.lean}{8475}
\leanlocation{RateFiltration.Paper.bregman_pythagoras}{RateFiltration/Paper.lean}{7284}
\leanlocation{RateFiltration.Paper.bregman_pythagoras_projection}{RateFiltration/Paper.lean}{7302}
\leanlocation{RateFiltration.Paper.cells_separable}{RateFiltration/Paper.lean}{7322}
\leanlocation{RateFiltration.Paper.clean_decomposition_boundary}{RateFiltration/Paper.lean}{7505}
\leanlocation{RateFiltration.Paper.clean_decomposition_boundary_easy_direction}{RateFiltration/Paper.lean}{7536}
\leanlocation{RateFiltration.Paper.clean_decomposition_boundary_ensembles}{RateFiltration/Paper.lean}{7553}
\leanlocation{RateFiltration.Paper.clean_decomposition_boundary_square_loss}{RateFiltration/Paper.lean}{7524}
\leanlocation{RateFiltration.Paper.clean_decomposition_boundary_telescoping}{RateFiltration/Paper.lean}{7569}
\leanlocation{RateFiltration.Paper.commuting}{RateFiltration/Paper.lean}{1356}
\leanlocation{RateFiltration.Paper.commuting_blockwise_radial}{RateFiltration/Paper.lean}{1479}
\leanlocation{RateFiltration.Paper.commuting_envelopes}{RateFiltration/Paper.lean}{1408}
\leanlocation{RateFiltration.Paper.commuting_radial}{RateFiltration/Paper.lean}{1436}
\leanlocation{RateFiltration.Paper.commuting_sharp}{RateFiltration/Paper.lean}{1534}
\leanlocation{RateFiltration.Paper.commuting_sharp_instance}{RateFiltration/Paper.lean}{1594}
\leanlocation{RateFiltration.Paper.compressed_law}{RateFiltration/Paper.lean}{3385}
\leanlocation{RateFiltration.Paper.concatenation_interlacing}{RateFiltration/Paper.lean}{6624}
\leanlocation{RateFiltration.Paper.concatenation_learnedSet}{RateFiltration/Paper.lean}{6611}
\leanlocation{RateFiltration.Paper.concatenation_mismatch}{RateFiltration/Paper.lean}{6600}
\leanlocation{RateFiltration.Paper.concatenation_order_changes}{RateFiltration/Paper.lean}{6647}
\leanlocation{RateFiltration.Paper.countable_support}{RateFiltration/Paper.lean}{962}
\leanlocation{RateFiltration.Paper.countable_support_truncation}{RateFiltration/Paper.lean}{972}
\leanlocation{RateFiltration.Paper.coupling_data}{RateFiltration/Paper.lean}{7343}
\leanlocation{RateFiltration.Paper.coupling_noise_response}{RateFiltration/Paper.lean}{7356}
\leanlocation{RateFiltration.Paper.coupling_population_frame}{RateFiltration/Paper.lean}{7368}
\leanlocation{RateFiltration.Paper.coupling_toy}{RateFiltration/Paper.lean}{7381}
\leanlocation{RateFiltration.Paper.cross_entropy_constants}{RateFiltration/Paper.lean}{3602}
\leanlocation{RateFiltration.Paper.cross_entropy_constants_smoothing_floor}{RateFiltration/Paper.lean}{3587}
\leanlocation{RateFiltration.Paper.cross_entropy_constants_smoothness}{RateFiltration/Paper.lean}{3560}
\leanlocation{RateFiltration.Paper.curriculum_control_free_versus_controlled}{RateFiltration/Paper.lean}{8131}
\leanlocation{RateFiltration.Paper.curriculum_control_makespan}{RateFiltration/Paper.lean}{8032}
\leanlocation{RateFiltration.Paper.curriculum_control_makespan_reached}{RateFiltration/Paper.lean}{8054}
\leanlocation{RateFiltration.Paper.curriculum_control_water_filling}{RateFiltration/Paper.lean}{8092}
\leanlocation{RateFiltration.Paper.defect_budget}{RateFiltration/Paper.lean}{4267}
\leanlocation{RateFiltration.Paper.defect_budget_grading_on_run}{RateFiltration/Paper.lean}{4461}
\leanlocation{RateFiltration.Paper.defect_budget_integral}{RateFiltration/Paper.lean}{4358}
\leanlocation{RateFiltration.Paper.defect_budget_of_run}{RateFiltration/Paper.lean}{4405}
\leanlocation{RateFiltration.Paper.defect_budget_profile}{RateFiltration/Paper.lean}{4315}
\leanlocation{RateFiltration.Paper.defect_decomposition}{RateFiltration/Paper.lean}{4151}
\leanlocation{RateFiltration.Paper.defect_decomposition_contractions}{RateFiltration/Paper.lean}{4237}
\leanlocation{RateFiltration.Paper.defect_decomposition_orthogonal}{RateFiltration/Paper.lean}{4221}
\leanlocation{RateFiltration.Paper.defect_decomposition_orthogonal_summands}{RateFiltration/Paper.lean}{4190}
\leanlocation{RateFiltration.Paper.defect_decomposition_unique}{RateFiltration/Paper.lean}{4170}
\leanlocation{RateFiltration.Paper.degenerate_rates_conserved_ratio}{RateFiltration/Paper.lean}{2510}
\leanlocation{RateFiltration.Paper.degenerate_rates_near_degenerate_limit}{RateFiltration/Paper.lean}{2486}
\leanlocation{RateFiltration.Paper.degenerate_rates_rotation_toy}{RateFiltration/Paper.lean}{2545}
\leanlocation{RateFiltration.Paper.degenerate_rates_semistable}{RateFiltration/Paper.lean}{2498}
\leanlocation{RateFiltration.Paper.degenerate_rates_slice_weight}{RateFiltration/Paper.lean}{2532}
\leanlocation{RateFiltration.Paper.degenerate_rates_threshold_toy}{RateFiltration/Paper.lean}{2559}
\leanlocation{RateFiltration.Paper.degenerate_rates_toy}{RateFiltration/Paper.lean}{2523}
\leanlocation{RateFiltration.Paper.discrete_time_hn_transport}{RateFiltration/Paper.lean}{8368}
\leanlocation{RateFiltration.Paper.discrete_time_order_preserved}{RateFiltration/Paper.lean}{8345}
\leanlocation{RateFiltration.Paper.discrete_time_order_reversed}{RateFiltration/Paper.lean}{8356}
\leanlocation{RateFiltration.Paper.discrete_time_plateau_step}{RateFiltration/Paper.lean}{8405}
\leanlocation{RateFiltration.Paper.discrete_time_reaches_hnStep}{RateFiltration/Paper.lean}{8389}
\leanlocation{RateFiltration.Paper.discrete_time_renormalization}{RateFiltration/Paper.lean}{8323}
\leanlocation{RateFiltration.Paper.double_descent_mode_risk}{RateFiltration/Paper.lean}{7780}
\leanlocation{RateFiltration.Paper.double_descent_mode_risk_expectation}{RateFiltration/Paper.lean}{7908}
\leanlocation{RateFiltration.Paper.double_descent_optimal_stop}{RateFiltration/Paper.lean}{7830}
\leanlocation{RateFiltration.Paper.double_descent_prefix_localization}{RateFiltration/Paper.lean}{7808}
\leanlocation{RateFiltration.Paper.double_descent_shape}{RateFiltration/Paper.lean}{7884}
\leanlocation{RateFiltration.Paper.double_descent_stop}{RateFiltration/Paper.lean}{7795}
\leanlocation{RateFiltration.Paper.double_descent_window}{RateFiltration/Paper.lean}{7857}
\leanlocation{RateFiltration.Paper.duhamel_block_tracking}{RateFiltration/Paper.lean}{3205}
\leanlocation{RateFiltration.Paper.duhamel_contraction_and_deviation}{RateFiltration/Paper.lean}{3185}
\leanlocation{RateFiltration.Paper.duhamel_formula}{RateFiltration/Paper.lean}{3229}
\leanlocation{RateFiltration.Paper.duhamel_propagator_comparison}{RateFiltration/Paper.lean}{3248}
\leanlocation{RateFiltration.Paper.eigenvector_bound}{RateFiltration/Paper.lean}{2453}
\leanlocation{RateFiltration.Paper.energy_bridgeland_mass}{RateFiltration/Paper.lean}{2751}
\leanlocation{RateFiltration.Paper.energy_identity}{RateFiltration/Paper.lean}{3269}
\leanlocation{RateFiltration.Paper.energy_identity_dissipation_and_plateau}{RateFiltration/Paper.lean}{3295}
\leanlocation{RateFiltration.Paper.energy_maximizer}{RateFiltration/Paper.lean}{2731}
\leanlocation{RateFiltration.Paper.energy_oseledets}{RateFiltration/Paper.lean}{2763}
\leanlocation{RateFiltration.Paper.example_level_order}{RateFiltration/Paper.lean}{7922}
\leanlocation{RateFiltration.Paper.excess_risk_decomposition}{RateFiltration/Paper.lean}{7070}
\leanlocation{RateFiltration.Paper.excess_risk_decomposition_exists}{RateFiltration/Paper.lean}{7091}
\leanlocation{RateFiltration.Paper.excess_risk_decomposition_flag}{RateFiltration/Paper.lean}{7115}
\leanlocation{RateFiltration.Paper.excess_risk_decomposition_is_divergence}{RateFiltration/Paper.lean}{7133}
\leanlocation{RateFiltration.Paper.excess_risk_decomposition_kernel_defect_identity}{RateFiltration/Paper.lean}{7191}
\leanlocation{RateFiltration.Paper.excess_risk_decomposition_kernel_invariance}{RateFiltration/Paper.lean}{7211}
\leanlocation{RateFiltration.Paper.excess_risk_decomposition_kernel_necessity}{RateFiltration/Paper.lean}{7236}
\leanlocation{RateFiltration.Paper.excess_risk_decomposition_kernel_square_loss}{RateFiltration/Paper.lean}{7270}
\leanlocation{RateFiltration.Paper.excess_risk_decomposition_orientation}{RateFiltration/Paper.lean}{7147}
\leanlocation{RateFiltration.Paper.excess_risk_decomposition_stationary_curve}{RateFiltration/Paper.lean}{7255}
\leanlocation{RateFiltration.Paper.excess_risk_decomposition_within_kappa}{RateFiltration/Paper.lean}{7166}
\leanlocation{RateFiltration.Paper.fenchel_young_loss}{RateFiltration/Paper.lean}{152}
\leanlocation{RateFiltration.Paper.fenchel_young_loss_bregman}{RateFiltration/Paper.lean}{167}
\leanlocation{RateFiltration.Paper.fenchel_young_loss_hessian}{RateFiltration/Paper.lean}{221}
\leanlocation{RateFiltration.Paper.fenchel_young_loss_mean_map}{RateFiltration/Paper.lean}{182}
\leanlocation{RateFiltration.Paper.fenchel_young_loss_residual}{RateFiltration/Paper.lean}{208}
\leanlocation{RateFiltration.Paper.fenchel_young_loss_zero_iff}{RateFiltration/Paper.lean}{197}
\leanlocation{RateFiltration.Paper.finite_window_abelian_bound}{RateFiltration/Paper.lean}{2931}
\leanlocation{RateFiltration.Paper.finite_window_abelian_bound_log}{RateFiltration/Paper.lean}{2951}
\leanlocation{RateFiltration.Paper.functoriality}{RateFiltration/Paper.lean}{1968}
\leanlocation{RateFiltration.Paper.hn}{RateFiltration/Paper.lean}{355}
\leanlocation{RateFiltration.Paper.hn_exists_unique}{RateFiltration/Paper.lean}{392}
\leanlocation{RateFiltration.Paper.hn_flag_i}{RateFiltration/Paper.lean}{698}
\leanlocation{RateFiltration.Paper.hn_flag_i_flag}{RateFiltration/Paper.lean}{708}
\leanlocation{RateFiltration.Paper.hn_flag_i_unique}{RateFiltration/Paper.lean}{720}
\leanlocation{RateFiltration.Paper.hn_flag_ii}{RateFiltration/Paper.lean}{731}
\leanlocation{RateFiltration.Paper.hn_general}{RateFiltration/Paper.lean}{412}
\leanlocation{RateFiltration.Paper.hn_mode_lattice}{RateFiltration/Paper.lean}{402}
\leanlocation{RateFiltration.Paper.hn_slice}{RateFiltration/Paper.lean}{367}
\leanlocation{RateFiltration.Paper.hn_vendored_construction}{RateFiltration/Paper.lean}{422}
\leanlocation{RateFiltration.Paper.hn_vendored_filtrations}{RateFiltration/Paper.lean}{432}
\leanlocation{RateFiltration.Paper.hn_wall}{RateFiltration/Paper.lean}{377}
\leanlocation{RateFiltration.Paper.identification}{RateFiltration/Paper.lean}{5469}
\leanlocation{RateFiltration.Paper.identification_of_deviation_bound}{RateFiltration/Paper.lean}{5545}
\leanlocation{RateFiltration.Paper.identification_prefix_case}{RateFiltration/Paper.lean}{5688}
\leanlocation{RateFiltration.Paper.identification_prefix_symmetrized_law}{RateFiltration/Paper.lean}{5777}
\leanlocation{RateFiltration.Paper.identification_reaches_hn_flag}{RateFiltration/Paper.lean}{5842}
\leanlocation{RateFiltration.Paper.identification_symmetrized_law}{RateFiltration/Paper.lean}{5614}
\leanlocation{RateFiltration.Paper.identification_toy_degenerate}{RateFiltration/Paper.lean}{5880}
\leanlocation{RateFiltration.Paper.identification_toy_run}{RateFiltration/Paper.lean}{5898}
\leanlocation{RateFiltration.Paper.identification_toy_run_learned}{RateFiltration/Paper.lean}{5855}
\leanlocation{RateFiltration.Paper.identification_toy_two_modes}{RateFiltration/Paper.lean}{5869}
\leanlocation{RateFiltration.Paper.interference}{RateFiltration/Paper.lean}{7948}
\leanlocation{RateFiltration.Paper.invariant_splitting}{RateFiltration/Paper.lean}{6998}
\leanlocation{RateFiltration.Paper.invariant_splitting_algebra}{RateFiltration/Paper.lean}{7024}
\leanlocation{RateFiltration.Paper.jordan_holder_covers}{RateFiltration/Paper.lean}{2616}
\leanlocation{RateFiltration.Paper.jordan_holder_factors}{RateFiltration/Paper.lean}{2632}
\leanlocation{RateFiltration.Paper.jordan_holder_gradient_flow_split}{RateFiltration/Paper.lean}{2698}
\leanlocation{RateFiltration.Paper.jordan_holder_length}{RateFiltration/Paper.lean}{2593}
\leanlocation{RateFiltration.Paper.jordan_holder_optimizer}{RateFiltration/Paper.lean}{2650}
\leanlocation{RateFiltration.Paper.jordan_holder_refinement}{RateFiltration/Paper.lean}{2576}
\leanlocation{RateFiltration.Paper.jordan_holder_sign_descent}{RateFiltration/Paper.lean}{2670}
\leanlocation{RateFiltration.Paper.jordan_holder_toy}{RateFiltration/Paper.lean}{2605}
\leanlocation{RateFiltration.Paper.kato}{RateFiltration/Paper.lean}{3960}
\leanlocation{RateFiltration.Paper.kato_frame_conjugation}{RateFiltration/Paper.lean}{4014}
\leanlocation{RateFiltration.Paper.kato_frame_law}{RateFiltration/Paper.lean}{4001}
\leanlocation{RateFiltration.Paper.kato_grading_extension}{RateFiltration/Paper.lean}{4072}
\leanlocation{RateFiltration.Paper.kato_on_run}{RateFiltration/Paper.lean}{4096}
\leanlocation{RateFiltration.Paper.kato_two_branch_formula}{RateFiltration/Paper.lean}{4025}
\leanlocation{RateFiltration.Paper.kato_two_branch_generator}{RateFiltration/Paper.lean}{4035}
\leanlocation{RateFiltration.Paper.ladder_affine_generator}{RateFiltration/Paper.lean}{8510}
\leanlocation{RateFiltration.Paper.ladder_mean_map}{RateFiltration/Paper.lean}{8492}
\leanlocation{RateFiltration.Paper.ladder_monotone_class}{RateFiltration/Paper.lean}{8556}
\leanlocation{RateFiltration.Paper.ladder_monotone_split}{RateFiltration/Paper.lean}{8542}
\leanlocation{RateFiltration.Paper.ladder_monotonicity_term}{RateFiltration/Paper.lean}{8578}
\leanlocation{RateFiltration.Paper.ladder_rockafellar}{RateFiltration/Paper.lean}{8528}
\leanlocation{RateFiltration.Paper.ladder_transient_expansion}{RateFiltration/Paper.lean}{8603}
\leanlocation{RateFiltration.Paper.learned_filtration_finite_support}{RateFiltration/Paper.lean}{468}
\leanlocation{RateFiltration.Paper.learned_filtration_graded}{RateFiltration/Paper.lean}{450}
\leanlocation{RateFiltration.Paper.learned_filtration_spectral}{RateFiltration/Paper.lean}{493}
\leanlocation{RateFiltration.Paper.learned_filtration_spectral_bounded}{RateFiltration/Paper.lean}{569}
\leanlocation{RateFiltration.Paper.learned_filtration_spectral_finite_dimensional}{RateFiltration/Paper.lean}{532}
\leanlocation{RateFiltration.Paper.learned_filtration_spectral_multiplication}{RateFiltration/Paper.lean}{549}
\leanlocation{RateFiltration.Paper.learned_filtration_spectral_projections}{RateFiltration/Paper.lean}{509}
\leanlocation{RateFiltration.Paper.learned_filtration_spectral_total_weight}{RateFiltration/Paper.lean}{593}
\leanlocation{RateFiltration.Paper.learned_weight}{RateFiltration/Paper.lean}{7651}
\leanlocation{RateFiltration.Paper.learned_weight_readouts}{RateFiltration/Paper.lean}{7676}
\leanlocation{RateFiltration.Paper.matching_cube_witness}{RateFiltration/Paper.lean}{7605}
\leanlocation{RateFiltration.Paper.matching_g_bregman}{RateFiltration/Paper.lean}{7581}
\leanlocation{RateFiltration.Paper.matching_loss_post_link}{RateFiltration/Paper.lean}{7595}
\leanlocation{RateFiltration.Paper.matching_mean_map}{RateFiltration/Paper.lean}{7614}
\leanlocation{RateFiltration.Paper.metric_drift_bound}{RateFiltration/Paper.lean}{3918}
\leanlocation{RateFiltration.Paper.metric_drift_sqrt_derivative}{RateFiltration/Paper.lean}{3933}
\leanlocation{RateFiltration.Paper.mirror_flow_dual_averaging}{RateFiltration/Paper.lean}{260}
\leanlocation{RateFiltration.Paper.mirror_flow_online_mirror_descent}{RateFiltration/Paper.lean}{246}
\leanlocation{RateFiltration.Paper.mirror_flow_preconditioner}{RateFiltration/Paper.lean}{235}
\leanlocation{RateFiltration.Paper.modulated_selection_averaged_time}{RateFiltration/Paper.lean}{6273}
\leanlocation{RateFiltration.Paper.modulated_selection_filtration}{RateFiltration/Paper.lean}{6287}
\leanlocation{RateFiltration.Paper.modulated_selection_order}{RateFiltration/Paper.lean}{6231}
\leanlocation{RateFiltration.Paper.modulated_selection_pointwise_ratio}{RateFiltration/Paper.lean}{6246}
\leanlocation{RateFiltration.Paper.modulated_selection_reaches}{RateFiltration/Paper.lean}{6305}
\leanlocation{RateFiltration.Paper.modulated_selection_root}{RateFiltration/Paper.lean}{6214}
\leanlocation{RateFiltration.Paper.modulated_selection_transient_inversion}{RateFiltration/Paper.lean}{6258}
\leanlocation{RateFiltration.Paper.modulation}{RateFiltration/Paper.lean}{6114}
\leanlocation{RateFiltration.Paper.modulation_decoupling}{RateFiltration/Paper.lean}{6199}
\leanlocation{RateFiltration.Paper.modulation_energy}{RateFiltration/Paper.lean}{6129}
\leanlocation{RateFiltration.Paper.modulation_learnedFiltration_reaches}{RateFiltration/Paper.lean}{6174}
\leanlocation{RateFiltration.Paper.modulation_order_survives}{RateFiltration/Paper.lean}{6156}
\leanlocation{RateFiltration.Paper.modulation_root_unique}{RateFiltration/Paper.lean}{6142}
\leanlocation{RateFiltration.Paper.momentum_critical_damping}{RateFiltration/Paper.lean}{6811}
\leanlocation{RateFiltration.Paper.momentum_form_dissipative}{RateFiltration/Paper.lean}{6982}
\leanlocation{RateFiltration.Paper.momentum_lift_norm}{RateFiltration/Paper.lean}{6894}
\leanlocation{RateFiltration.Paper.momentum_lyapunov_form}{RateFiltration/Paper.lean}{6919}
\leanlocation{RateFiltration.Paper.momentum_lyapunov_rate}{RateFiltration/Paper.lean}{6872}
\leanlocation{RateFiltration.Paper.momentum_mode_reduction}{RateFiltration/Paper.lean}{6791}
\leanlocation{RateFiltration.Paper.momentum_pencil}{RateFiltration/Paper.lean}{6848}
\leanlocation{RateFiltration.Paper.momentum_perturbation_defect}{RateFiltration/Paper.lean}{6952}
\leanlocation{RateFiltration.Paper.momentum_underdamped_envelope}{RateFiltration/Paper.lean}{6834}
\leanlocation{RateFiltration.Paper.morphism}{RateFiltration/Paper.lean}{1951}
\leanlocation{RateFiltration.Paper.oblique}{RateFiltration/Paper.lean}{8283}
\leanlocation{RateFiltration.Paper.oblique_inner_product}{RateFiltration/Paper.lean}{8302}
\leanlocation{RateFiltration.Paper.one_sided_budget}{RateFiltration/Paper.lean}{4609}
\leanlocation{RateFiltration.Paper.one_sided_budget_edges}{RateFiltration/Paper.lean}{4862}
\leanlocation{RateFiltration.Paper.one_sided_budget_edges_extreme_eigenvalues}{RateFiltration/Paper.lean}{4759}
\leanlocation{RateFiltration.Paper.one_sided_budget_edges_weyl}{RateFiltration/Paper.lean}{4775}
\leanlocation{RateFiltration.Paper.one_sided_budget_point_window}{RateFiltration/Paper.lean}{4716}
\leanlocation{RateFiltration.Paper.one_sided_budget_slips}{RateFiltration/Paper.lean}{4662}
\leanlocation{RateFiltration.Paper.one_sided_budget_slips_le_motion}{RateFiltration/Paper.lean}{4792}
\leanlocation{RateFiltration.Paper.one_sided_budget_slips_point_window}{RateFiltration/Paper.lean}{4819}
\leanlocation{RateFiltration.Paper.order_preservation}{RateFiltration/Paper.lean}{4523}
\leanlocation{RateFiltration.Paper.order_preservation_budget}{RateFiltration/Paper.lean}{4501}
\leanlocation{RateFiltration.Paper.order_preservation_constant}{RateFiltration/Paper.lean}{4542}
\leanlocation{RateFiltration.Paper.order_preservation_sharp}{RateFiltration/Paper.lean}{4556}
\leanlocation{RateFiltration.Paper.order_preservation_sharp_root}{RateFiltration/Paper.lean}{4569}
\leanlocation{RateFiltration.Paper.per_mode_mirror_potential}{RateFiltration/Paper.lean}{279}
\leanlocation{RateFiltration.Paper.per_sample_confinement_block_diagonal}{RateFiltration/Paper.lean}{3457}
\leanlocation{RateFiltration.Paper.per_sample_confinement_law}{RateFiltration/Paper.lean}{3418}
\leanlocation{RateFiltration.Paper.per_sample_confinement_probability_floor}{RateFiltration/Paper.lean}{3482}
\leanlocation{RateFiltration.Paper.per_sample_confinement_probability_floor_of_law}{RateFiltration/Paper.lean}{3520}
\leanlocation{RateFiltration.Paper.per_sample_confinement_smoothed_target}{RateFiltration/Paper.lean}{3542}
\leanlocation{RateFiltration.Paper.plateau_shortening}{RateFiltration/Paper.lean}{8206}
\leanlocation{RateFiltration.Paper.polygon_breakpoints}{RateFiltration/Paper.lean}{946}
\leanlocation{RateFiltration.Paper.polygon_charge_domination}{RateFiltration/Paper.lean}{866}
\leanlocation{RateFiltration.Paper.polygon_cut_equality}{RateFiltration/Paper.lean}{851}
\leanlocation{RateFiltration.Paper.polygon_cut_inequality}{RateFiltration/Paper.lean}{838}
\leanlocation{RateFiltration.Paper.polygon_eq_iff_refines}{RateFiltration/Paper.lean}{935}
\leanlocation{RateFiltration.Paper.polygon_flag_domination}{RateFiltration/Paper.lean}{904}
\leanlocation{RateFiltration.Paper.polygon_flag_polygon}{RateFiltration/Paper.lean}{799}
\leanlocation{RateFiltration.Paper.polygon_flags}{RateFiltration/Paper.lean}{745}
\leanlocation{RateFiltration.Paper.polygon_hn_polygon}{RateFiltration/Paper.lean}{822}
\leanlocation{RateFiltration.Paper.polygon_hn_polygon_formula}{RateFiltration/Paper.lean}{885}
\leanlocation{RateFiltration.Paper.polygon_on_iff}{RateFiltration/Paper.lean}{918}
\leanlocation{RateFiltration.Paper.polygon_reached_any_tolerance}{RateFiltration/Paper.lean}{1858}
\leanlocation{RateFiltration.Paper.polygon_reached_below_threshold}{RateFiltration/Paper.lean}{1834}
\leanlocation{RateFiltration.Paper.polygon_reached_flag}{RateFiltration/Paper.lean}{760}
\leanlocation{RateFiltration.Paper.polygon_reached_flag_solvable}{RateFiltration/Paper.lean}{784}
\leanlocation{RateFiltration.Paper.polygon_weight_flag_gap}{RateFiltration/Paper.lean}{1881}
\leanlocation{RateFiltration.Paper.polygon_weight_flag_gap_sign_descent}{RateFiltration/Paper.lean}{1895}
\leanlocation{RateFiltration.Paper.polygon_weight_flag_refines}{RateFiltration/Paper.lean}{1911}
\leanlocation{RateFiltration.Paper.polygon_weight_flag_refines_sign_descent}{RateFiltration/Paper.lean}{1928}
\leanlocation{RateFiltration.Paper.potential_invariance}{RateFiltration/Paper.lean}{1255}
\leanlocation{RateFiltration.Paper.potential_invariance_factorization}{RateFiltration/Paper.lean}{1307}
\leanlocation{RateFiltration.Paper.potential_invariance_threshold}{RateFiltration/Paper.lean}{1282}
\leanlocation{RateFiltration.Paper.precursor_constant}{RateFiltration/Paper.lean}{8422}
\leanlocation{RateFiltration.Paper.precursor_principal_angles}{RateFiltration/Paper.lean}{8437}
\leanlocation{RateFiltration.Paper.precursor_rate_estimator}{RateFiltration/Paper.lean}{8450}
\leanlocation{RateFiltration.Paper.precursor_solvable_model}{RateFiltration/Paper.lean}{8461}
\leanlocation{RateFiltration.Paper.prefix_certificate}{RateFiltration/Paper.lean}{4911}
\leanlocation{RateFiltration.Paper.prefix_certificate_constant}{RateFiltration/Paper.lean}{4954}
\leanlocation{RateFiltration.Paper.prefix_certificate_constant_symmetric}{RateFiltration/Paper.lean}{4973}
\leanlocation{RateFiltration.Paper.prefix_certificate_last}{RateFiltration/Paper.lean}{4937}
\leanlocation{RateFiltration.Paper.prefix_certificate_ray_form}{RateFiltration/Paper.lean}{4997}
\leanlocation{RateFiltration.Paper.prefix_certificate_ray_root}{RateFiltration/Paper.lean}{5020}
\leanlocation{RateFiltration.Paper.prefix_certified_clause}{RateFiltration/Paper.lean}{5058}
\leanlocation{RateFiltration.Paper.prefix_certified_clause_of_budget}{RateFiltration/Paper.lean}{5211}
\leanlocation{RateFiltration.Paper.prefix_certified_clause_of_star}{RateFiltration/Paper.lean}{5136}
\leanlocation{RateFiltration.Paper.prefix_certified_clause_point}{RateFiltration/Paper.lean}{5295}
\leanlocation{RateFiltration.Paper.prefix_certified_clause_point_windows}{RateFiltration/Paper.lean}{5384}
\leanlocation{RateFiltration.Paper.prefix_inblock_half_spread}{RateFiltration/Paper.lean}{6000}
\leanlocation{RateFiltration.Paper.prefix_inblock_spread_edge}{RateFiltration/Paper.lean}{6023}
\leanlocation{RateFiltration.Paper.prefix_inside_deviation}{RateFiltration/Paper.lean}{5982}
\leanlocation{RateFiltration.Paper.prefix_local_data}{RateFiltration/Paper.lean}{5955}
\leanlocation{RateFiltration.Paper.prefix_local_threshold_first_entry}{RateFiltration/Paper.lean}{5434}
\leanlocation{RateFiltration.Paper.prefix_local_threshold_remainder}{RateFiltration/Paper.lean}{5971}
\leanlocation{RateFiltration.Paper.prefix_of_global_budget}{RateFiltration/Paper.lean}{6058}
\leanlocation{RateFiltration.Paper.prefix_printed_certificate}{RateFiltration/Paper.lean}{5920}
\leanlocation{RateFiltration.Paper.prefix_star_local}{RateFiltration/Paper.lean}{5940}
\leanlocation{RateFiltration.Paper.projection_commutator_chain}{RateFiltration/Paper.lean}{7420}
\leanlocation{RateFiltration.Paper.projection_commutator_constant}{RateFiltration/Paper.lean}{7447}
\leanlocation{RateFiltration.Paper.projection_commutator_norm}{RateFiltration/Paper.lean}{7464}
\leanlocation{RateFiltration.Paper.projection_commutator_obstruction}{RateFiltration/Paper.lean}{7435}
\leanlocation{RateFiltration.Paper.projection_commutator_order_defect}{RateFiltration/Paper.lean}{7484}
\leanlocation{RateFiltration.Paper.quadratic_criterion}{RateFiltration/Paper.lean}{1640}
\leanlocation{RateFiltration.Paper.quadratic_criterion_learning_times}{RateFiltration/Paper.lean}{1687}
\leanlocation{RateFiltration.Paper.quadratic_criterion_vanishing_amplitude}{RateFiltration/Paper.lean}{1718}
\leanlocation{RateFiltration.Paper.reach_scalar_schedule}{RateFiltration/Paper.lean}{8238}
\leanlocation{RateFiltration.Paper.reach_soft_targets}{RateFiltration/Paper.lean}{8256}
\leanlocation{RateFiltration.Paper.reachability_finest}{RateFiltration/Paper.lean}{1210}
\leanlocation{RateFiltration.Paper.reachability_fixed_profile}{RateFiltration/Paper.lean}{1180}
\leanlocation{RateFiltration.Paper.reachability_if}{RateFiltration/Paper.lean}{1041}
\leanlocation{RateFiltration.Paper.reachability_no_common_tolerance}{RateFiltration/Paper.lean}{1227}
\leanlocation{RateFiltration.Paper.reachability_only_if}{RateFiltration/Paper.lean}{1061}
\leanlocation{RateFiltration.Paper.reachability_slice_lighter_first}{RateFiltration/Paper.lean}{1141}
\leanlocation{RateFiltration.Paper.reachability_slice_split}{RateFiltration/Paper.lean}{1160}
\leanlocation{RateFiltration.Paper.reachability_some_profile}{RateFiltration/Paper.lean}{1195}
\leanlocation{RateFiltration.Paper.reachability_uniform_if}{RateFiltration/Paper.lean}{1121}
\leanlocation{RateFiltration.Paper.reachability_uniform_iff}{RateFiltration/Paper.lean}{1081}
\leanlocation{RateFiltration.Paper.reachability_uniform_range}{RateFiltration/Paper.lean}{1098}
\leanlocation{RateFiltration.Paper.residual_law}{RateFiltration/Paper.lean}{3054}
\leanlocation{RateFiltration.Paper.residual_law_dual_averaging}{RateFiltration/Paper.lean}{3085}
\leanlocation{RateFiltration.Paper.residual_law_fenchel_young_loss}{RateFiltration/Paper.lean}{3143}
\leanlocation{RateFiltration.Paper.residual_law_gram_psd}{RateFiltration/Paper.lean}{3121}
\leanlocation{RateFiltration.Paper.robust}{RateFiltration/Paper.lean}{7629}
\leanlocation{RateFiltration.Paper.rotation_band}{RateFiltration/Paper.lean}{6529}
\leanlocation{RateFiltration.Paper.rotation_band_almost_sure}{RateFiltration/Paper.lean}{6557}
\leanlocation{RateFiltration.Paper.rotation_band_deviation}{RateFiltration/Paper.lean}{6483}
\leanlocation{RateFiltration.Paper.rotation_band_fixed_frame}{RateFiltration/Paper.lean}{6511}
\leanlocation{RateFiltration.Paper.rotation_band_sharp}{RateFiltration/Paper.lean}{6543}
\leanlocation{RateFiltration.Paper.scaling}{RateFiltration/Paper.lean}{2913}
\leanlocation{RateFiltration.Paper.sign_data}{RateFiltration/Paper.lean}{1816}
\leanlocation{RateFiltration.Paper.sign_descent}{RateFiltration/Paper.lean}{1742}
\leanlocation{RateFiltration.Paper.slope_between}{RateFiltration/Paper.lean}{327}
\leanlocation{RateFiltration.Paper.slope_union_mediant}{RateFiltration/Paper.lean}{341}
\leanlocation{RateFiltration.Paper.solvable_model}{RateFiltration/Paper.lean}{604}
\leanlocation{RateFiltration.Paper.solvable_model_derivation}{RateFiltration/Paper.lean}{639}
\leanlocation{RateFiltration.Paper.solvable_model_derivation_graded}{RateFiltration/Paper.lean}{661}
\leanlocation{RateFiltration.Paper.solvable_model_energy}{RateFiltration/Paper.lean}{624}
\leanlocation{RateFiltration.Paper.solvable_model_learned_sets}{RateFiltration/Paper.lean}{615}
\leanlocation{RateFiltration.Paper.spectral_cluster}{RateFiltration/Paper.lean}{6707}
\leanlocation{RateFiltration.Paper.spectral_cluster_kato}{RateFiltration/Paper.lean}{6674}
\leanlocation{RateFiltration.Paper.spectral_cluster_kato_on_run}{RateFiltration/Paper.lean}{6758}
\leanlocation{RateFiltration.Paper.spectral_cluster_of_flow}{RateFiltration/Paper.lean}{6727}
\leanlocation{RateFiltration.Paper.spectral_data}{RateFiltration/Paper.lean}{117}
\leanlocation{RateFiltration.Paper.spectral_data_finite}{RateFiltration/Paper.lean}{134}
\leanlocation{RateFiltration.Paper.spectral_naturality}{RateFiltration/Paper.lean}{2875}
\leanlocation{RateFiltration.Paper.spectral_naturality_morphism}{RateFiltration/Paper.lean}{2896}
\leanlocation{RateFiltration.Paper.square_loss_instance}{RateFiltration/Paper.lean}{3166}
\leanlocation{RateFiltration.Paper.stability_function_charge}{RateFiltration/Paper.lean}{302}
\leanlocation{RateFiltration.Paper.stability_function_semistability}{RateFiltration/Paper.lean}{317}
\leanlocation{RateFiltration.Paper.stability_function_sum}{RateFiltration/Paper.lean}{292}
\leanlocation{RateFiltration.Paper.stacked_multitask_law}{RateFiltration/Paper.lean}{3338}
\leanlocation{RateFiltration.Paper.stacked_multitask_rescaling}{RateFiltration/Paper.lean}{3363}
\leanlocation{RateFiltration.Paper.superlevel_flag}{RateFiltration/Paper.lean}{2784}
\leanlocation{RateFiltration.Paper.superlevel_flag_atomic_limit}{RateFiltration/Paper.lean}{2849}
\leanlocation{RateFiltration.Paper.superlevel_flag_bounded}{RateFiltration/Paper.lean}{2834}
\leanlocation{RateFiltration.Paper.superlevel_flag_finite_dimensional}{RateFiltration/Paper.lean}{2799}
\leanlocation{RateFiltration.Paper.superlevel_flag_hereditary_necessary}{RateFiltration/Paper.lean}{2862}
\leanlocation{RateFiltration.Paper.superlevel_flag_multiplication}{RateFiltration/Paper.lean}{2816}
\leanlocation{RateFiltration.Paper.support_complementarity}{RateFiltration/Paper.lean}{7400}
\leanlocation{RateFiltration.Paper.symmetrization}{RateFiltration/Paper.lean}{3828}
\leanlocation{RateFiltration.Paper.symmetrization_energy_transfer}{RateFiltration/Paper.lean}{3851}
\leanlocation{RateFiltration.Paper.symmetrization_monotonicity_term_bound}{RateFiltration/Paper.lean}{3891}
\leanlocation{RateFiltration.Paper.symmetrization_sqrt_unique}{RateFiltration/Paper.lean}{3907}
\leanlocation{RateFiltration.Paper.symmetrization_with_defect}{RateFiltration/Paper.lean}{3865}
\leanlocation{RateFiltration.Paper.threshold}{RateFiltration/Paper.lean}{993}
\leanlocation{RateFiltration.Paper.threshold_sharp}{RateFiltration/Paper.lean}{1023}
\leanlocation{RateFiltration.Paper.tolerance_regimes}{RateFiltration/Paper.lean}{680}
\leanlocation{RateFiltration.Paper.transfer_head_start}{RateFiltration/Paper.lean}{8011}
\leanlocation{RateFiltration.Paper.transfer_restriction}{RateFiltration/Paper.lean}{7982}
\leanlocation{RateFiltration.Paper.two_level_core_completed_swap}{RateFiltration/Paper.lean}{6454}
\leanlocation{RateFiltration.Paper.two_level_core_leakage}{RateFiltration/Paper.lean}{6381}
\leanlocation{RateFiltration.Paper.two_level_core_order_preserved}{RateFiltration/Paper.lean}{6418}
\leanlocation{RateFiltration.Paper.two_level_core_quantum}{RateFiltration/Paper.lean}{6396}
\leanlocation{RateFiltration.Paper.two_level_core_roots}{RateFiltration/Paper.lean}{6341}
\leanlocation{RateFiltration.Paper.two_level_core_weighted}{RateFiltration/Paper.lean}{6362}
\leanlocation{RateFiltration.Paper.two_scale_flow}{RateFiltration/Paper.lean}{7036}
\leanlocation{RateFiltration.Paper.two_scale_flow_cluster}{RateFiltration/Paper.lean}{7050}
\leanlocation{RateFiltration.Paper.two_step_flag}{RateFiltration/Paper.lean}{7699}
\leanlocation{RateFiltration.Paper.two_step_flag_mirror}{RateFiltration/Paper.lean}{7735}
\leanlocation{RateFiltration.Paper.two_step_flag_plateau_bound}{RateFiltration/Paper.lean}{7765}
\leanlocation{RateFiltration.Paper.weight_decay}{RateFiltration/Paper.lean}{8165}
\leanlocation{RateFiltration.Paper.weight_flag}{RateFiltration/Paper.lean}{1769}
\leanlocation{RateFiltration.Paper.weight_flag_sharp_condition}{RateFiltration/Paper.lean}{1796}
\leanlocation{RateFiltration.Paper.weyl_clusters}{RateFiltration/Paper.lean}{1996}
\leanlocation{RateFiltration.Paper.weyl_order}{RateFiltration/Paper.lean}{2027}
\leanlocation{RateFiltration.Paper.weyl_positivity_needed}{RateFiltration/Paper.lean}{2200}
\leanlocation{RateFiltration.Paper.weyl_same_steps}{RateFiltration/Paper.lean}{2065}
\leanlocation{RateFiltration.Paper.weyl_split_cluster}{RateFiltration/Paper.lean}{2245}
\leanlocation{RateFiltration.Paper.weyl_split_cluster_threshold}{RateFiltration/Paper.lean}{2337}
\leanlocation{RateFiltration.Paper.weyl_split_cluster_weights}{RateFiltration/Paper.lean}{2295}
\leanlocation{RateFiltration.Paper.weyl_threshold_continuous}{RateFiltration/Paper.lean}{2140}
\leanlocation{RateFiltration.Paper.weyl_threshold_ratio}{RateFiltration/Paper.lean}{2175}
\leanlocation{RateFiltration.Paper.weyl_vanishing_weight}{RateFiltration/Paper.lean}{2379}
\leanlocation{RateFiltration.Paper.weyl_vanishing_weight_threshold}{RateFiltration/Paper.lean}{2428}
\leanlocation{RateFiltration.Refines.trans}{RateFiltration/LearnedFiltration/Polygon.lean}{924}
\leanlocation{RateFiltration.RelLearned}{RateFiltration/SpectralMeasure/Basic.lean}{78}
\leanlocation{RateFiltration.SpectralData}{RateFiltration/Setting/SpectralData.lean}{45}
\leanlocation{RateFiltration.SpectralData.Equiv}{RateFiltration/LearnedFiltration/Functoriality.lean}{37}
\leanlocation{RateFiltration.SpectralData.Equiv.hnStep_map}{RateFiltration/LearnedFiltration/Functoriality.lean}{135}
\leanlocation{RateFiltration.SpectralData.Equiv.learnedSet_map}{RateFiltration/LearnedFiltration/Functoriality.lean}{146}
\leanlocation{RateFiltration.SpectralData.Equiv.rateValues_eq}{RateFiltration/LearnedFiltration/Functoriality.lean}{114}
\leanlocation{RateFiltration.SpectralData.Equiv.semistable_map}{RateFiltration/LearnedFiltration/Functoriality.lean}{79}
\leanlocation{RateFiltration.SpectralData.Equiv.semistable_map_iff}{RateFiltration/LearnedFiltration/Functoriality.lean}{99}
\leanlocation{RateFiltration.SpectralData.Equiv.stabilityFunction_map}{RateFiltration/LearnedFiltration/Functoriality.lean}{72}
\leanlocation{RateFiltration.SpectralData.IsSchedule}{RateFiltration/Phenomena/Curriculum.lean}{363}
\leanlocation{RateFiltration.SpectralData.IsSchedule.energy_eq}{RateFiltration/Phenomena/Curriculum.lean}{389}
\leanlocation{RateFiltration.SpectralData.IsSchedule.makespan_eq}{RateFiltration/Phenomena/Curriculum.lean}{482}
\leanlocation{RateFiltration.SpectralData.IsSchedule.makespan_le}{RateFiltration/Phenomena/Curriculum.lean}{451}
\leanlocation{RateFiltration.SpectralData.IsSchedule.sum_work_eq}{RateFiltration/Phenomena/Curriculum.lean}{416}
\leanlocation{RateFiltration.SpectralData.IsSchedule.sum_work_le}{RateFiltration/Phenomena/Curriculum.lean}{399}
\leanlocation{RateFiltration.SpectralData.IsSchedule.waterfill_le}{RateFiltration/Phenomena/Curriculum.lean}{1342}
\leanlocation{RateFiltration.SpectralData.IsSchedule.work_nonneg}{RateFiltration/Phenomena/Curriculum.lean}{434}
\leanlocation{RateFiltration.SpectralData.IsSolvable}{RateFiltration/LearnedFiltration/Threshold.lean}{476}
\leanlocation{RateFiltration.SpectralData.IsSolvable.mem_residualLearnedSet_iff}{RateFiltration/LearnedFiltration/ReachedFlag.lean}{502}
\leanlocation{RateFiltration.SpectralData.IsSolvable.residualLearningTime_eq}{RateFiltration/LearnedFiltration/ReachedFlag.lean}{488}
\leanlocation{RateFiltration.SpectralData.ReachedForSmall}{RateFiltration/LearnedFiltration/Reachability.lean}{197}
\leanlocation{RateFiltration.SpectralData.Semistable}{RateFiltration/Setting/SpectralData.lean}{178}
\leanlocation{RateFiltration.SpectralData.abEnergy}{RateFiltration/LearnedFiltration/Energy.lean}{122}
\leanlocation{RateFiltration.SpectralData.abEnergyPartition}{RateFiltration/LearnedFiltration/Energy.lean}{362}
\leanlocation{RateFiltration.SpectralData.abEnergyPartition_eq_iff}{RateFiltration/LearnedFiltration/Energy.lean}{367}
\leanlocation{RateFiltration.SpectralData.abEnergyPartition_eq_sum_slope_sq}{RateFiltration/LearnedFiltration/Energy.lean}{536}
\leanlocation{RateFiltration.SpectralData.abEnergyPartition_hnPartition}{RateFiltration/LearnedFiltration/Energy.lean}{553}
\leanlocation{RateFiltration.SpectralData.abEnergyPartition_le}{RateFiltration/LearnedFiltration/Energy.lean}{544}
\leanlocation{RateFiltration.SpectralData.abEnergy_eq_iff}{RateFiltration/LearnedFiltration/Energy.lean}{142}
\leanlocation{RateFiltration.SpectralData.abEnergy_eq_slope_sq_mul_weight}{RateFiltration/LearnedFiltration/Energy.lean}{522}
\leanlocation{RateFiltration.SpectralData.abEnergy_le}{RateFiltration/LearnedFiltration/Energy.lean}{127}
\leanlocation{RateFiltration.SpectralData.amplitude_le_at_stepTimeLo}{RateFiltration/DefectBudget/Prefix.lean}{1111}
\leanlocation{RateFiltration.SpectralData.averagedData}{RateFiltration/DefectBudget/Modulated.lean}{124}
\leanlocation{RateFiltration.SpectralData.averagedData_learnTime}{RateFiltration/DefectBudget/Modulated.lean}{375}
\leanlocation{RateFiltration.SpectralData.band_of_rate_separation}{RateFiltration/DefectBudget/Prefix.lean}{1101}
\leanlocation{RateFiltration.SpectralData.bridgelandMass}{RateFiltration/LearnedFiltration/Energy.lean}{434}
\leanlocation{RateFiltration.SpectralData.bridgelandMass_eq_iff}{RateFiltration/LearnedFiltration/Energy.lean}{460}
\leanlocation{RateFiltration.SpectralData.bridgelandMass_le}{RateFiltration/LearnedFiltration/Energy.lean}{486}
\leanlocation{RateFiltration.SpectralData.commuting_hessian_learnedFiltration_reaches}{RateFiltration/LearnedFiltration/Mirror.lean}{1515}
\leanlocation{RateFiltration.SpectralData.commuting_radial_learnedFiltration_reaches}{RateFiltration/LearnedFiltration/Mirror.lean}{1557}
\leanlocation{RateFiltration.SpectralData.commuting_ratio_eq_learnedSet_ne}{RateFiltration/LearnedFiltration/Mirror.lean}{1912}
\leanlocation{RateFiltration.SpectralData.completionTime_eq_log}{RateFiltration/LearnedFiltration/Threshold.lean}{308}
\leanlocation{RateFiltration.SpectralData.completionTime_lt_completionTime}{RateFiltration/LearnedFiltration/Threshold.lean}{388}
\leanlocation{RateFiltration.SpectralData.composite_learned_filtration}{RateFiltration/Phenomena/Transfer.lean}{218}
\leanlocation{RateFiltration.SpectralData.composite_two_step}{RateFiltration/Phenomena/Transfer.lean}{173}
\leanlocation{RateFiltration.SpectralData.concatenation_learnedSet}{RateFiltration/LearnedFiltration/Threshold.lean}{875}
\leanlocation{RateFiltration.SpectralData.decayEnergy}{RateFiltration/LearnedFiltration/Threshold.lean}{60}
\leanlocation{RateFiltration.SpectralData.decayEnergy_learnTime}{RateFiltration/Phenomena/Instances.lean}{1149}
\leanlocation{RateFiltration.SpectralData.decayEnergy_zero}{RateFiltration/Phenomena/Instances.lean}{1143}
\leanlocation{RateFiltration.SpectralData.degenerateJordanHolder}{RateFiltration/LearnedFiltration/JordanHolder.lean}{152}
\leanlocation{RateFiltration.SpectralData.degenerate_jordanHolder_length_eq}{RateFiltration/LearnedFiltration/JordanHolder.lean}{174}
\leanlocation{RateFiltration.SpectralData.degree}{RateFiltration/Setting/SpectralData.lean}{64}
\leanlocation{RateFiltration.SpectralData.degree_pos}{RateFiltration/Setting/SpectralData.lean}{199}
\leanlocation{RateFiltration.SpectralData.degree_weightSublevel_eq_hnPolygon_iff}{RateFiltration/LearnedFiltration/ReachedFlag.lean}{1106}
\leanlocation{RateFiltration.SpectralData.destabilizer_subset_left}{RateFiltration/LearnedFiltration/Filtration.lean}{157}
\leanlocation{RateFiltration.SpectralData.edgeTime}{RateFiltration/DefectBudget/Prefix.lean}{220}
\leanlocation{RateFiltration.SpectralData.edgeTime_lt_edgeTime_two_tol}{RateFiltration/DefectBudget/Prefix.lean}{261}
\leanlocation{RateFiltration.SpectralData.epsilon0_eq_exp}{RateFiltration/LearnedFiltration/Threshold.lean}{624}
\leanlocation{RateFiltration.SpectralData.epsilon0_log}{RateFiltration/DefectBudget/Preservation.lean}{235}
\leanlocation{RateFiltration.SpectralData.epsilon0_mono}{RateFiltration/LearnedFiltration/Threshold.lean}{247}
\leanlocation{RateFiltration.SpectralData.epsilon0_strictMono}{RateFiltration/LearnedFiltration/Threshold.lean}{640}
\leanlocation{RateFiltration.SpectralData.epsilon_plus_lt_bMin}{RateFiltration/DefectBudget/Preservation.lean}{251}
\leanlocation{RateFiltration.SpectralData.exists_hnStep_eq_iff}{RateFiltration/LearnedFiltration/Reachability.lean}{125}
\leanlocation{RateFiltration.SpectralData.exists_hnStep_separates_of_phase_lt}{RateFiltration/LearnedFiltration/Filtration.lean}{550}
\leanlocation{RateFiltration.SpectralData.exists_learnedSet_eq_iff}{RateFiltration/LearnedFiltration/Reachability.lean}{240}
\leanlocation{RateFiltration.SpectralData.exists_mem_flagPolygon_fst}{RateFiltration/LearnedFiltration/Polygon.lean}{806}
\leanlocation{RateFiltration.SpectralData.exists_nonneg_learnedSet_eq_of_coarsens}{RateFiltration/LearnedFiltration/ReachedFlag.lean}{901}
\leanlocation{RateFiltration.SpectralData.exists_nonneg_learnedSet_eq_of_coarsens_of_weights_mem}{RateFiltration/LearnedFiltration/ReachedFlag.lean}{917}
\leanlocation{RateFiltration.SpectralData.exists_profile_learnedSet_ne_of_proper}{RateFiltration/LearnedFiltration/Reachability.lean}{175}
\leanlocation{RateFiltration.SpectralData.exists_profile_learnedSet_ne_of_slice_split}{RateFiltration/LearnedFiltration/Reachability.lean}{160}
\leanlocation{RateFiltration.SpectralData.exists_profile_not_reachedForSmall_of_slice_split}{RateFiltration/LearnedFiltration/Reachability.lean}{205}
\leanlocation{RateFiltration.SpectralData.exists_rate_separation}{RateFiltration/LearnedFiltration/Reachability.lean}{101}
\leanlocation{RateFiltration.SpectralData.exists_reachedForSmall_iff_no_inversion}{RateFiltration/LearnedFiltration/ReachedFlag.lean}{1013}
\leanlocation{RateFiltration.SpectralData.exists_weightSublevel_eq_hnStep_iff}{RateFiltration/LearnedFiltration/ReachedFlag.lean}{1149}
\leanlocation{RateFiltration.SpectralData.exists_weightSublevel_eq_superlevel_iff}{RateFiltration/LearnedFiltration/ReachedFlag.lean}{1118}
\leanlocation{RateFiltration.SpectralData.fiber_coe_nonempty}{RateFiltration/LearnedFiltration/JordanHolder.lean}{304}
\leanlocation{RateFiltration.SpectralData.filter_lt_eq_superlevel_of_gap}{RateFiltration/LearnedFiltration/Filtration.lean}{212}
\leanlocation{RateFiltration.SpectralData.flagPolygon_eq_flagPolygon_hnStep_iff}{RateFiltration/LearnedFiltration/Polygon.lean}{884}
\leanlocation{RateFiltration.SpectralData.flagPolygon_existsUnique}{RateFiltration/LearnedFiltration/Polygon.lean}{843}
\leanlocation{RateFiltration.SpectralData.flagPolygon_fst_mem}{RateFiltration/LearnedFiltration/Polygon.lean}{794}
\leanlocation{RateFiltration.SpectralData.flagPolygon_reachedFlag_eq_hnPolygon}{RateFiltration/LearnedFiltration/ReachedFlag.lean}{280}
\leanlocation{RateFiltration.SpectralData.flagPolygon_reachedFlag_eq_hnPolygon_iff}{RateFiltration/LearnedFiltration/ReachedFlag.lean}{296}
\leanlocation{RateFiltration.SpectralData.flagPolygon_reachedFlag_le_hnPolygon}{RateFiltration/LearnedFiltration/ReachedFlag.lean}{290}
\leanlocation{RateFiltration.SpectralData.flagPolygon_reachedFlag_sign_max_eq_hnPolygon_iff}{RateFiltration/LearnedFiltration/ReachedFlag.lean}{1235}
\leanlocation{RateFiltration.SpectralData.forall_reachedForSmall_iff_coarsens}{RateFiltration/LearnedFiltration/ReachedFlag.lean}{973}
\leanlocation{RateFiltration.SpectralData.free_flow_regret_nonneg}{RateFiltration/Phenomena/Curriculum.lean}{1381}
\leanlocation{RateFiltration.SpectralData.free_versus_controlled}{RateFiltration/Phenomena/Curriculum.lean}{1367}
\leanlocation{RateFiltration.SpectralData.gradient_flow_jordanHolder_slice}{RateFiltration/LearnedFiltration/JordanHolder.lean}{691}
\leanlocation{RateFiltration.SpectralData.hnPartition}{RateFiltration/LearnedFiltration/Energy.lean}{377}
\leanlocation{RateFiltration.SpectralData.hnPartition_coarsest}{RateFiltration/LearnedFiltration/Energy.lean}{413}
\leanlocation{RateFiltration.SpectralData.hnPartition_isGreatest_maximizer}{RateFiltration/LearnedFiltration/Energy.lean}{564}
\leanlocation{RateFiltration.SpectralData.hnPolygon_breakpoint}{RateFiltration/LearnedFiltration/Polygon.lean}{898}
\leanlocation{RateFiltration.SpectralData.hnPolygon_endpoints_of_isFlag}{RateFiltration/LearnedFiltration/Polygon.lean}{870}
\leanlocation{RateFiltration.SpectralData.hnSlice_rank_eq_fiber}{RateFiltration/LearnedFiltration/Threshold.lean}{519}
\leanlocation{RateFiltration.SpectralData.hnStep_eq_of_rate_eq}{RateFiltration/LearnedFiltration/Reachability.lean}{89}
\leanlocation{RateFiltration.SpectralData.hnStep_eq_superlevel_lyapunov}{RateFiltration/LearnedFiltration/Energy.lean}{345}
\leanlocation{RateFiltration.SpectralData.hnStep_finest_reached}{RateFiltration/LearnedFiltration/ReachedFlag.lean}{1053}
\leanlocation{RateFiltration.SpectralData.hnStep_sdiff_rank_eq_fiber}{RateFiltration/LearnedFiltration/Threshold.lean}{529}
\leanlocation{RateFiltration.SpectralData.hn_unique}{RateFiltration/LearnedFiltration/Filtration.lean}{418}
\leanlocation{RateFiltration.SpectralData.hn_unique_general}{RateFiltration/LearnedFiltration/Filtration.lean}{616}
\leanlocation{RateFiltration.SpectralData.identification}{RateFiltration/DefectBudget/Identification.lean}{65}
\leanlocation{RateFiltration.SpectralData.identification'}{RateFiltration/DefectBudget/Identification.lean}{92}
\leanlocation{RateFiltration.SpectralData.identification_moving}{RateFiltration/DefectBudget/RunIdentification.lean}{63}
\leanlocation{RateFiltration.SpectralData.identification_of_min_ratio}{RateFiltration/DefectBudget/Identification.lean}{145}
\leanlocation{RateFiltration.SpectralData.identification_of_mirror_flow_run}{RateFiltration/DefectBudget/RunIdentification.lean}{591}
\leanlocation{RateFiltration.SpectralData.identification_of_mirror_flow_run_of_bound}{RateFiltration/DefectBudget/RunIdentification.lean}{645}
\leanlocation{RateFiltration.SpectralData.identification_of_run}{RateFiltration/DefectBudget/RunIdentification.lean}{230}
\leanlocation{RateFiltration.SpectralData.identification_of_run_at_defect_total}{RateFiltration/DefectBudget/RunIdentification.lean}{293}
\leanlocation{RateFiltration.SpectralData.identification_prefix_moving}{RateFiltration/DefectBudget/RunIdentification.lean}{788}
\leanlocation{RateFiltration.SpectralData.identification_prefix_moving_mixed}{RateFiltration/DefectBudget/RunIdentification.lean}{1440}
\leanlocation{RateFiltration.SpectralData.identification_prefix_moving_mixed_of_star}{RateFiltration/DefectBudget/RunIdentification.lean}{1547}
\leanlocation{RateFiltration.SpectralData.identification_prefix_moving_of_star}{RateFiltration/DefectBudget/RunIdentification.lean}{1376}
\leanlocation{RateFiltration.SpectralData.identification_prefix_moving_point}{RateFiltration/DefectBudget/RunIdentification.lean}{1024}
\leanlocation{RateFiltration.SpectralData.identification_prefix_moving_sided}{RateFiltration/DefectBudget/RunIdentification.lean}{1302}
\leanlocation{RateFiltration.SpectralData.identification_prefix_of_global}{RateFiltration/DefectBudget/RunIdentification.lean}{1109}
\leanlocation{RateFiltration.SpectralData.identification_prefix_of_mirror_flow_run}{RateFiltration/DefectBudget/RunIdentification.lean}{952}
\leanlocation{RateFiltration.SpectralData.identification_prefix_of_run}{RateFiltration/DefectBudget/RunIdentification.lean}{873}
\leanlocation{RateFiltration.SpectralData.identification_run}{RateFiltration/DefectBudget/Identification.lean}{322}
\leanlocation{RateFiltration.SpectralData.identification_run_of_rotation}{RateFiltration/DefectBudget/Identification.lean}{387}
\leanlocation{RateFiltration.SpectralData.instHnMuEventuallyTopDCC}{RateFiltration/LearnedFiltration/YuanBridge.lean}{270}
\leanlocation{RateFiltration.SpectralData.instHnMuIsSlopeLike}{RateFiltration/LearnedFiltration/YuanBridge.lean}{218}
\leanlocation{RateFiltration.SpectralData.isHNFiltration_hnStep}{RateFiltration/LearnedFiltration/Filtration.lean}{349}
\leanlocation{RateFiltration.SpectralData.isHNFiltration_hnStep_general}{RateFiltration/LearnedFiltration/Filtration.lean}{598}
\leanlocation{RateFiltration.SpectralData.isHNFiltration_iff_arg}{RateFiltration/LearnedFiltration/Filtration.lean}{651}
\leanlocation{RateFiltration.SpectralData.isHNFiltration_iff_phase}{RateFiltration/LearnedFiltration/Filtration.lean}{585}
\leanlocation{RateFiltration.SpectralData.isHNFiltration_iff_yuan}{RateFiltration/LearnedFiltration/YuanFiltration.lean}{241}
\leanlocation{RateFiltration.SpectralData.isStabilityFunction}{RateFiltration/Setting/PhaseForm.lean}{331}
\leanlocation{RateFiltration.SpectralData.jordanHolderOfCovBy}{RateFiltration/LearnedFiltration/JordanHolder.lean}{202}
\leanlocation{RateFiltration.SpectralData.jordanHolderOfRun}{RateFiltration/LearnedFiltration/JordanHolder.lean}{431}
\leanlocation{RateFiltration.SpectralData.jordanHolder_card_add}{RateFiltration/LearnedFiltration/JordanHolder.lean}{219}
\leanlocation{RateFiltration.SpectralData.jordanHolder_covBy}{RateFiltration/LearnedFiltration/JordanHolder.lean}{254}
\leanlocation{RateFiltration.SpectralData.jordanHolder_factors}{RateFiltration/LearnedFiltration/JordanHolder.lean}{269}
\leanlocation{RateFiltration.SpectralData.jordan_holder_covBy_slice}{RateFiltration/LearnedFiltration/JordanHolder.lean}{331}
\leanlocation{RateFiltration.SpectralData.jordan_holder_factors_slice}{RateFiltration/LearnedFiltration/JordanHolder.lean}{340}
\leanlocation{RateFiltration.SpectralData.jordan_holder_length_slice}{RateFiltration/LearnedFiltration/JordanHolder.lean}{322}
\leanlocation{RateFiltration.SpectralData.le_epsilon0_of_weights_mem}{RateFiltration/LearnedFiltration/Reachability.lean}{266}
\leanlocation{RateFiltration.SpectralData.le_hnPartition_of_abEnergyPartition_eq}{RateFiltration/LearnedFiltration/Energy.lean}{423}
\leanlocation{RateFiltration.SpectralData.le_slope}{RateFiltration/Setting/SpectralData.lean}{214}
\leanlocation{RateFiltration.SpectralData.learnTime}{RateFiltration/LearnedFiltration/Threshold.lean}{76}
\leanlocation{RateFiltration.SpectralData.learnTime_injective_of_split}{RateFiltration/LearnedFiltration/JordanHolder.lean}{665}
\leanlocation{RateFiltration.SpectralData.learnTime_le_learnTime_iff}{RateFiltration/LearnedFiltration/Threshold.lean}{556}
\leanlocation{RateFiltration.SpectralData.learnTime_lt_learnTime}{RateFiltration/LearnedFiltration/Threshold.lean}{215}
\leanlocation{RateFiltration.SpectralData.learnTime_lt_learnTime_iff_of_rate_ne}{RateFiltration/LearnedFiltration/JordanHolder.lean}{613}
\leanlocation{RateFiltration.SpectralData.learnTime_lt_learnTime_iff_of_split}{RateFiltration/LearnedFiltration/JordanHolder.lean}{651}
\leanlocation{RateFiltration.SpectralData.learnTime_lt_learnTime_two_tol}{RateFiltration/DefectBudget/Preservation.lean}{126}
\leanlocation{RateFiltration.SpectralData.learnTime_nonneg}{RateFiltration/Phenomena/Instances.lean}{1161}
\leanlocation{RateFiltration.SpectralData.learnTime_of_b_eq_mul}{RateFiltration/Phenomena/Transfer.lean}{99}
\leanlocation{RateFiltration.SpectralData.learnedAt_sign_eq_weightSublevel}{RateFiltration/LearnedFiltration/ReachedFlag.lean}{331}
\leanlocation{RateFiltration.SpectralData.learnedAt_sign_max}{RateFiltration/LearnedFiltration/ReachedFlag.lean}{713}
\leanlocation{RateFiltration.SpectralData.learnedAt_sign_max_degree_eq_hnPolygon_iff}{RateFiltration/LearnedFiltration/ReachedFlag.lean}{1195}
\leanlocation{RateFiltration.SpectralData.learnedFiltration_preserved_of_budget}{RateFiltration/DefectBudget/Preservation.lean}{169}
\leanlocation{RateFiltration.SpectralData.learnedFiltration_preserved_of_constant}{RateFiltration/DefectBudget/Preservation.lean}{504}
\leanlocation{RateFiltration.SpectralData.learnedFiltration_preserved_prefix}{RateFiltration/DefectBudget/Prefix.lean}{343}
\leanlocation{RateFiltration.SpectralData.learnedFiltration_preserved_prefix_last}{RateFiltration/DefectBudget/Prefix.lean}{1270}
\leanlocation{RateFiltration.SpectralData.learnedFiltration_preserved_prefix_of_star_sided}{RateFiltration/DefectBudget/Prefix.lean}{1239}
\leanlocation{RateFiltration.SpectralData.learnedFiltration_preserved_prefix_sided}{RateFiltration/DefectBudget/Prefix.lean}{1147}
\leanlocation{RateFiltration.SpectralData.learnedFiltration_reaches_hnStep}{RateFiltration/LearnedFiltration/Threshold.lean}{407}
\leanlocation{RateFiltration.SpectralData.learnedSet}{RateFiltration/LearnedFiltration/Threshold.lean}{273}
\leanlocation{RateFiltration.SpectralData.learnedSet_eq_learnedAt}{RateFiltration/LearnedFiltration/ReachedFlag.lean}{254}
\leanlocation{RateFiltration.SpectralData.learnedSet_ne_hnStep_of_sharp}{RateFiltration/LearnedFiltration/Threshold.lean}{605}
\leanlocation{RateFiltration.SpectralData.learnedSet_ne_of_inversion}{RateFiltration/LearnedFiltration/Reachability.lean}{48}
\leanlocation{RateFiltration.SpectralData.learnedSet_ne_of_slice_split}{RateFiltration/LearnedFiltration/Reachability.lean}{148}
\leanlocation{RateFiltration.SpectralData.learnedSet_upper_closed}{RateFiltration/LearnedFiltration/Threshold.lean}{591}
\leanlocation{RateFiltration.SpectralData.localThreshold_ge_epsilon0}{RateFiltration/DefectBudget/Prefix.lean}{1063}
\leanlocation{RateFiltration.SpectralData.lt_epsilon0_iff}{RateFiltration/LearnedFiltration/Threshold.lean}{160}
\leanlocation{RateFiltration.SpectralData.lt_slope}{RateFiltration/Setting/SpectralData.lean}{225}
\leanlocation{RateFiltration.SpectralData.lyapunov}{RateFiltration/LearnedFiltration/Energy.lean}{252}
\leanlocation{RateFiltration.SpectralData.lyapunov_eq_rate}{RateFiltration/LearnedFiltration/Energy.lean}{257}
\leanlocation{RateFiltration.SpectralData.mem_fiber_iff_phase}{RateFiltration/LearnedFiltration/Threshold.lean}{535}
\leanlocation{RateFiltration.SpectralData.mem_hnStep_iff_of_phase_eq}{RateFiltration/LearnedFiltration/Filtration.lean}{543}
\leanlocation{RateFiltration.SpectralData.mem_learnedSet_restrict}{RateFiltration/Phenomena/Transfer.lean}{55}
\leanlocation{RateFiltration.SpectralData.mem_rateValues_of_restrict}{RateFiltration/Phenomena/Transfer.lean}{135}
\leanlocation{RateFiltration.SpectralData.mem_rateValues_shift}{RateFiltration/LearnedFiltration/Mirror.lean}{793}
\leanlocation{RateFiltration.SpectralData.mem_weightSublevel}{RateFiltration/LearnedFiltration/ReachedFlag.lean}{1079}
\leanlocation{RateFiltration.SpectralData.mirror_learnedFiltration_reaches}{RateFiltration/LearnedFiltration/Mirror.lean}{217}
\leanlocation{RateFiltration.SpectralData.mirror_learnedSet_upper_closed}{RateFiltration/LearnedFiltration/Mirror.lean}{740}
\leanlocation{RateFiltration.SpectralData.mirror_potential_invariance}{RateFiltration/LearnedFiltration/Mirror.lean}{1401}
\leanlocation{RateFiltration.SpectralData.mirror_time_lt}{RateFiltration/LearnedFiltration/Mirror.lean}{167}
\leanlocation{RateFiltration.SpectralData.modulated_averagedRate_pos}{RateFiltration/DefectBudget/Modulated.lean}{395}
\leanlocation{RateFiltration.SpectralData.modulated_learnedFiltration_reaches}{RateFiltration/DefectBudget/Modulated.lean}{147}
\leanlocation{RateFiltration.SpectralData.modulated_learnedSet_eq_averaged}{RateFiltration/DefectBudget/Modulated.lean}{417}
\leanlocation{RateFiltration.SpectralData.modulated_reaches_hnStep}{RateFiltration/DefectBudget/Modulated.lean}{444}
\leanlocation{RateFiltration.SpectralData.modulation_learnedFiltration_reaches}{RateFiltration/DefectBudget/Modulated.lean}{483}
\leanlocation{RateFiltration.SpectralData.norm_stabilityFunction_le_bridgelandMass}{RateFiltration/LearnedFiltration/Energy.lean}{478}
\leanlocation{RateFiltration.SpectralData.norm_stabilityFunction_lt_sum_of_not_semistable}{RateFiltration/LearnedFiltration/Energy.lean}{273}
\leanlocation{RateFiltration.SpectralData.not_exists_tolerance_forall_profile}{RateFiltration/LearnedFiltration/Reachability.lean}{223}
\leanlocation{RateFiltration.SpectralData.not_semistable_union}{RateFiltration/LearnedFiltration/Filtration.lean}{111}
\leanlocation{RateFiltration.SpectralData.ofStabilityFunction}{RateFiltration/Setting/PhaseForm.lean}{340}
\leanlocation{RateFiltration.SpectralData.one_sided_deviation_le_at_stepTimeLo}{RateFiltration/DefectBudget/Prefix.lean}{1126}
\leanlocation{RateFiltration.SpectralData.one_sub_div_le_completionTime_of_lt_epsilon0}{RateFiltration/Phenomena/Instances.lean}{1249}
\leanlocation{RateFiltration.SpectralData.one_sub_div_le_completionTime_of_plateau}{RateFiltration/Phenomena/Instances.lean}{1234}
\leanlocation{RateFiltration.SpectralData.one_sub_div_le_learnTime_of_plateau}{RateFiltration/Phenomena/Instances.lean}{1182}
\leanlocation{RateFiltration.SpectralData.perturbed_learned_subset}{RateFiltration/DefectBudget/Preservation.lean}{75}
\leanlocation{RateFiltration.SpectralData.phase_mem_Ioo}{RateFiltration/Setting/PhaseForm.lean}{288}
\leanlocation{RateFiltration.SpectralData.phase_singleton}{RateFiltration/Setting/PhaseForm.lean}{294}
\leanlocation{RateFiltration.SpectralData.phase_singleton_eq_arctan_iff}{RateFiltration/Setting/PhaseForm.lean}{310}
\leanlocation{RateFiltration.SpectralData.phase_singleton_eq_iff}{RateFiltration/Setting/PhaseForm.lean}{299}
\leanlocation{RateFiltration.SpectralData.precursor}{RateFiltration/LearnedFiltration/Threshold.lean}{765}
\leanlocation{RateFiltration.SpectralData.precursor_strictMono}{RateFiltration/LearnedFiltration/Threshold.lean}{781}
\leanlocation{RateFiltration.SpectralData.precursor_tendsto}{RateFiltration/LearnedFiltration/Threshold.lean}{795}
\leanlocation{RateFiltration.SpectralData.precursor_zero}{RateFiltration/LearnedFiltration/Threshold.lean}{774}
\leanlocation{RateFiltration.SpectralData.prefix_of_global}{RateFiltration/DefectBudget/Prefix.lean}{452}
\leanlocation{RateFiltration.SpectralData.prefix_pair_of_star}{RateFiltration/DefectBudget/Prefix.lean}{1219}
\leanlocation{RateFiltration.SpectralData.preservation_constant}{RateFiltration/DefectBudget/Preservation.lean}{287}
\leanlocation{RateFiltration.SpectralData.preservation_constant_sign}{RateFiltration/DefectBudget/Preservation.lean}{488}
\leanlocation{RateFiltration.SpectralData.preservation_of_prefix}{RateFiltration/DefectBudget/Prefix.lean}{509}
\leanlocation{RateFiltration.SpectralData.preservation_sharp}{RateFiltration/DefectBudget/Preservation.lean}{612}
\leanlocation{RateFiltration.SpectralData.preservation_sharp_root}{RateFiltration/DefectBudget/Preservation.lean}{407}
\leanlocation{RateFiltration.SpectralData.preservation_sharp_strictMonoOn}{RateFiltration/DefectBudget/Preservation.lean}{573}
\leanlocation{RateFiltration.SpectralData.preservation_star_iff}{RateFiltration/DefectBudget/Preservation.lean}{527}
\leanlocation{RateFiltration.SpectralData.preservation_star_iff_lt_root}{RateFiltration/DefectBudget/Preservation.lean}{589}
\leanlocation{RateFiltration.SpectralData.proportionalRate}{RateFiltration/Phenomena/Curriculum.lean}{526}
\leanlocation{RateFiltration.SpectralData.proportional_completes}{RateFiltration/Phenomena/Curriculum.lean}{92}
\leanlocation{RateFiltration.SpectralData.proportional_schedule_admissible}{RateFiltration/Phenomena/Curriculum.lean}{534}
\leanlocation{RateFiltration.SpectralData.rateValues_eq_of_rate_eq}{RateFiltration/LearnedFiltration/Reachability.lean}{81}
\leanlocation{RateFiltration.SpectralData.rate_eq_lyapunov_limit}{RateFiltration/LearnedFiltration/Energy.lean}{237}
\leanlocation{RateFiltration.SpectralData.reachedFlag_learnTime_eq_of_lt_epsilon0}{RateFiltration/LearnedFiltration/ReachedFlag.lean}{653}
\leanlocation{RateFiltration.SpectralData.reachedFlag_refinesHN}{RateFiltration/LearnedFiltration/ReachedFlag.lean}{264}
\leanlocation{RateFiltration.SpectralData.reachedFlag_refinesHN_of_split}{RateFiltration/LearnedFiltration/JordanHolder.lean}{632}
\leanlocation{RateFiltration.SpectralData.reachedFlag_sign_eq_weightSublevel}{RateFiltration/LearnedFiltration/ReachedFlag.lean}{341}
\leanlocation{RateFiltration.SpectralData.reachedFlag_sign_max_eq_weightSublevel}{RateFiltration/LearnedFiltration/ReachedFlag.lean}{750}
\leanlocation{RateFiltration.SpectralData.reachedFlag_sign_max_refinesHN_iff}{RateFiltration/LearnedFiltration/ReachedFlag.lean}{1220}
\leanlocation{RateFiltration.SpectralData.reachedForSmall_iff}{RateFiltration/LearnedFiltration/Reachability.lean}{284}
\leanlocation{RateFiltration.SpectralData.reachedForSmall_of_coarsens}{RateFiltration/LearnedFiltration/ReachedFlag.lean}{937}
\leanlocation{RateFiltration.SpectralData.reached_uniformly_iff_coarsens}{RateFiltration/LearnedFiltration/ReachedFlag.lean}{985}
\leanlocation{RateFiltration.SpectralData.reaches_hn_flag}{RateFiltration/DefectBudget/RunIdentification.lean}{192}
\leanlocation{RateFiltration.SpectralData.refinesHN_iff_of_steps_weightSublevel}{RateFiltration/LearnedFiltration/ReachedFlag.lean}{1170}
\leanlocation{RateFiltration.SpectralData.refines_hnStep_of_rate_order}{RateFiltration/LearnedFiltration/JordanHolder.lean}{584}
\leanlocation{RateFiltration.SpectralData.refines_of_forall_reachedForSmall}{RateFiltration/LearnedFiltration/ReachedFlag.lean}{952}
\leanlocation{RateFiltration.SpectralData.renormalize}{RateFiltration/Phenomena/DiscreteThreshold.lean}{106}
\leanlocation{RateFiltration.SpectralData.renormalize_decayEnergy}{RateFiltration/Phenomena/DiscreteThreshold.lean}{116}
\leanlocation{RateFiltration.SpectralData.renormalize_epsilon0}{RateFiltration/Phenomena/DiscreteThreshold.lean}{240}
\leanlocation{RateFiltration.SpectralData.renormalize_hnStep}{RateFiltration/Phenomena/DiscreteThreshold.lean}{209}
\leanlocation{RateFiltration.SpectralData.renormalize_learnTime}{RateFiltration/Phenomena/DiscreteThreshold.lean}{285}
\leanlocation{RateFiltration.SpectralData.renormalize_learnTime_le}{RateFiltration/Phenomena/DiscreteThreshold.lean}{299}
\leanlocation{RateFiltration.SpectralData.renormalize_rank}{RateFiltration/Phenomena/DiscreteThreshold.lean}{187}
\leanlocation{RateFiltration.SpectralData.renormalize_rate_separation}{RateFiltration/Phenomena/DiscreteThreshold.lean}{217}
\leanlocation{RateFiltration.SpectralData.renormalize_superlevel}{RateFiltration/Phenomena/DiscreteThreshold.lean}{170}
\leanlocation{RateFiltration.SpectralData.residualLearningTime_decayEnergy}{RateFiltration/LearnedFiltration/ReachedFlag.lean}{306}
\leanlocation{RateFiltration.SpectralData.residualLearningTime_sign_max}{RateFiltration/LearnedFiltration/ReachedFlag.lean}{699}
\leanlocation{RateFiltration.SpectralData.restart}{RateFiltration/LearnedFiltration/Threshold.lean}{864}
\leanlocation{RateFiltration.SpectralData.restrict}{RateFiltration/Phenomena/Transfer.lean}{40}
\leanlocation{RateFiltration.SpectralData.restrict_b}{RateFiltration/Phenomena/Transfer.lean}{80}
\leanlocation{RateFiltration.SpectralData.restrict_completionTime}{RateFiltration/Phenomena/Transfer.lean}{62}
\leanlocation{RateFiltration.SpectralData.restrict_decayEnergy}{RateFiltration/Phenomena/Transfer.lean}{118}
\leanlocation{RateFiltration.SpectralData.restrict_decayEnergy_sum}{RateFiltration/Phenomena/Transfer.lean}{158}
\leanlocation{RateFiltration.SpectralData.restrict_fiber_rate}{RateFiltration/LearnedFiltration/JordanHolder.lean}{311}
\leanlocation{RateFiltration.SpectralData.restrict_hnStep}{RateFiltration/Phenomena/Transfer.lean}{147}
\leanlocation{RateFiltration.SpectralData.restrict_learnTime}{RateFiltration/Phenomena/Transfer.lean}{48}
\leanlocation{RateFiltration.SpectralData.restrict_rate}{RateFiltration/Phenomena/Transfer.lean}{86}
\leanlocation{RateFiltration.SpectralData.scalar_schedule_learnedSet}{RateFiltration/LearnedFiltration/Threshold.lean}{814}
\leanlocation{RateFiltration.SpectralData.semistable_iff_rate_eq}{RateFiltration/LearnedFiltration/Filtration.lean}{69}
\leanlocation{RateFiltration.SpectralData.semistable_iff_top_slice_eq}{RateFiltration/LearnedFiltration/Energy.lean}{496}
\leanlocation{RateFiltration.SpectralData.serialDuration}{RateFiltration/Phenomena/Curriculum.lean}{714}
\leanlocation{RateFiltration.SpectralData.serialEnergy}{RateFiltration/Phenomena/Curriculum.lean}{733}
\leanlocation{RateFiltration.SpectralData.serialRate}{RateFiltration/Phenomena/Curriculum.lean}{720}
\leanlocation{RateFiltration.SpectralData.serialWork}{RateFiltration/Phenomena/Curriculum.lean}{727}
\leanlocation{RateFiltration.SpectralData.serial_schedule_admissible}{RateFiltration/Phenomena/Curriculum.lean}{742}
\leanlocation{RateFiltration.SpectralData.sharp_epsilon0}{RateFiltration/LearnedFiltration/Threshold.lean}{195}
\leanlocation{RateFiltration.SpectralData.shift}{RateFiltration/LearnedFiltration/Mirror.lean}{778}
\leanlocation{RateFiltration.SpectralData.shift_completionTime}{RateFiltration/LearnedFiltration/Mirror.lean}{846}
\leanlocation{RateFiltration.SpectralData.shift_epsilon0}{RateFiltration/LearnedFiltration/Mirror.lean}{840}
\leanlocation{RateFiltration.SpectralData.shift_fiber}{RateFiltration/LearnedFiltration/Mirror.lean}{800}
\leanlocation{RateFiltration.SpectralData.shift_hnStep}{RateFiltration/LearnedFiltration/Mirror.lean}{820}
\leanlocation{RateFiltration.SpectralData.shift_plateau}{RateFiltration/LearnedFiltration/Mirror.lean}{860}
\leanlocation{RateFiltration.SpectralData.shift_rank}{RateFiltration/LearnedFiltration/Mirror.lean}{806}
\leanlocation{RateFiltration.SpectralData.shift_separation}{RateFiltration/LearnedFiltration/Mirror.lean}{828}
\leanlocation{RateFiltration.SpectralData.signData}{RateFiltration/LearnedFiltration/ReachedFlag.lean}{1260}
\leanlocation{RateFiltration.SpectralData.signData_superlevel}{RateFiltration/LearnedFiltration/ReachedFlag.lean}{1269}
\leanlocation{RateFiltration.SpectralData.sign_descent_jordanHolder}{RateFiltration/LearnedFiltration/JordanHolder.lean}{457}
\leanlocation{RateFiltration.SpectralData.sign_descent_jordanHolder_slice}{RateFiltration/LearnedFiltration/JordanHolder.lean}{484}
\leanlocation{RateFiltration.SpectralData.sign_max_strict_order_iff}{RateFiltration/LearnedFiltration/ReachedFlag.lean}{727}
\leanlocation{RateFiltration.SpectralData.sign_time_injective}{RateFiltration/LearnedFiltration/JordanHolder.lean}{445}
\leanlocation{RateFiltration.SpectralData.slope}{RateFiltration/Setting/SpectralData.lean}{69}
\leanlocation{RateFiltration.SpectralData.slope_le}{RateFiltration/Setting/SpectralData.lean}{103}
\leanlocation{RateFiltration.SpectralData.slope_lt}{RateFiltration/Setting/SpectralData.lean}{116}
\leanlocation{RateFiltration.SpectralData.slope_mem_Icc}{RateFiltration/Setting/SpectralData.lean}{237}
\leanlocation{RateFiltration.SpectralData.slope_mem_Ioo}{RateFiltration/Setting/SpectralData.lean}{245}
\leanlocation{RateFiltration.SpectralData.slope_pos}{RateFiltration/Setting/SpectralData.lean}{204}
\leanlocation{RateFiltration.SpectralData.specEnergy_spectralMeasure}{RateFiltration/SpectralMeasure/Basic.lean}{323}
\leanlocation{RateFiltration.SpectralData.stabilityFunction}{RateFiltration/Setting/PhaseForm.lean}{243}
\leanlocation{RateFiltration.SpectralData.stabilityFunction_arg}{RateFiltration/Setting/PhaseForm.lean}{267}
\leanlocation{RateFiltration.SpectralData.stabilityFunction_eq_sum}{RateFiltration/Setting/PhaseForm.lean}{253}
\leanlocation{RateFiltration.SpectralData.stabilityFunction_ofStabilityFunction}{RateFiltration/Setting/PhaseForm.lean}{351}
\leanlocation{RateFiltration.SpectralData.stabilityFunction_union}{RateFiltration/Setting/PhaseForm.lean}{282}
\leanlocation{RateFiltration.SpectralData.stepEnergy}{RateFiltration/Phenomena/DiscreteThreshold.lean}{100}
\leanlocation{RateFiltration.SpectralData.stepFactor}{RateFiltration/Phenomena/DiscreteThreshold.lean}{57}
\leanlocation{RateFiltration.SpectralData.stepFactor_lt_iff}{RateFiltration/Phenomena/DiscreteThreshold.lean}{75}
\leanlocation{RateFiltration.SpectralData.stepFactor_lt_of_one_le}{RateFiltration/Phenomena/DiscreteThreshold.lean}{313}
\leanlocation{RateFiltration.SpectralData.stepFactor_lt_stepFactor}{RateFiltration/Phenomena/DiscreteThreshold.lean}{63}
\leanlocation{RateFiltration.SpectralData.stepLearnedSet}{RateFiltration/Phenomena/DiscreteThreshold.lean}{124}
\leanlocation{RateFiltration.SpectralData.stepLearnedSet_eq_hnStep}{RateFiltration/Phenomena/DiscreteThreshold.lean}{249}
\leanlocation{RateFiltration.SpectralData.stepLearnedSet_eq_learnedSet}{RateFiltration/Phenomena/DiscreteThreshold.lean}{131}
\leanlocation{RateFiltration.SpectralData.stepTimeLo}{RateFiltration/DefectBudget/Prefix.lean}{311}
\leanlocation{RateFiltration.SpectralData.stepTimeLo_eq_completionTime}{RateFiltration/DefectBudget/Prefix.lean}{414}
\leanlocation{RateFiltration.SpectralData.subset_perturbed_learned}{RateFiltration/DefectBudget/Preservation.lean}{102}
\leanlocation{RateFiltration.SpectralData.subset_top_slice_of_le_slope}{RateFiltration/LearnedFiltration/Filtration.lean}{98}
\leanlocation{RateFiltration.SpectralData.tendsto_epsilon0_nhdsGT_one}{RateFiltration/LearnedFiltration/Threshold.lean}{653}
\leanlocation{RateFiltration.SpectralData.tolerance_regimes_sandwich}{RateFiltration/SpectralMeasure/Basic.lean}{396}
\leanlocation{RateFiltration.SpectralData.two_step_flag}{RateFiltration/LearnedFiltration/Threshold.lean}{421}
\leanlocation{RateFiltration.SpectralData.two_step_flag_unique}{RateFiltration/LearnedFiltration/Threshold.lean}{738}
\leanlocation{RateFiltration.SpectralData.two_step_hnFlag}{RateFiltration/LearnedFiltration/Threshold.lean}{711}
\leanlocation{RateFiltration.SpectralData.two_step_superlevel}{RateFiltration/LearnedFiltration/Threshold.lean}{685}
\leanlocation{RateFiltration.SpectralData.union_filter_top_eq_left}{RateFiltration/LearnedFiltration/Filtration.lean}{131}
\leanlocation{RateFiltration.SpectralData.variance_identity}{RateFiltration/LearnedFiltration/Energy.lean}{113}
\leanlocation{RateFiltration.SpectralData.waterfillLevel_makespan}{RateFiltration/Phenomena/Curriculum.lean}{1300}
\leanlocation{RateFiltration.SpectralData.waterfill_completes_together}{RateFiltration/Phenomena/Curriculum.lean}{1316}
\leanlocation{RateFiltration.SpectralData.waterfill_isSchedule}{RateFiltration/Phenomena/Curriculum.lean}{1267}
\leanlocation{RateFiltration.SpectralData.waterfill_optimal}{RateFiltration/Phenomena/Curriculum.lean}{115}
\leanlocation{RateFiltration.SpectralData.weight}{RateFiltration/Setting/SpectralData.lean}{60}
\leanlocation{RateFiltration.SpectralData.weightSublevel}{RateFiltration/LearnedFiltration/ReachedFlag.lean}{325}
\leanlocation{RateFiltration.SpectralData.weightSublevel_eq_reachedFlag_sign_max_iff}{RateFiltration/LearnedFiltration/ReachedFlag.lean}{788}
\leanlocation{RateFiltration.SpectralData.weightSublevel_upper_iff}{RateFiltration/LearnedFiltration/ReachedFlag.lean}{1091}
\leanlocation{RateFiltration.SpectralData.weightSublevel_zero}{RateFiltration/LearnedFiltration/ReachedFlag.lean}{1084}
\leanlocation{RateFiltration.SpectralData.weight_flag}{RateFiltration/LearnedFiltration/ReachedFlag.lean}{607}
\leanlocation{RateFiltration.SpectralData.weight_flag_sharp}{RateFiltration/LearnedFiltration/ReachedFlag.lean}{859}
\leanlocation{RateFiltration.TelescopesIn}{RateFiltration/RiskGeometry/Decomposition.lean}{2255}
\leanlocation{RateFiltration.abel_window}{RateFiltration/SpectralMeasure/AbelWindow.lean}{471}
\leanlocation{RateFiltration.abel_window_ln_bound}{RateFiltration/SpectralMeasure/AbelWindow.lean}{558}
\leanlocation{RateFiltration.abel_window_lower}{RateFiltration/SpectralMeasure/AbelWindow.lean}{268}
\leanlocation{RateFiltration.abel_window_upper}{RateFiltration/SpectralMeasure/AbelWindow.lean}{346}
\leanlocation{RateFiltration.abelian_converse_decade}{RateFiltration/SpectralMeasure/Scaling.lean}{949}
\leanlocation{RateFiltration.abs_cos_sub_sin_le}{RateFiltration/SpectralMeasure/Scaling.lean}{691}
\leanlocation{RateFiltration.abs_perturbedWeight_sub_le}{RateFiltration/LearnedFiltration/Persistence.lean}{888}
\leanlocation{RateFiltration.abs_rayleigh_sub_le}{RateFiltration/DefectBudget/OneSided.lean}{298}
\leanlocation{RateFiltration.abs_runningEdge_sub_le}{RateFiltration/DefectBudget/OneSided.lean}{349}
\leanlocation{RateFiltration.abs_sub_le_sup'}{RateFiltration/DefectBudget/Budget.lean}{820}
\leanlocation{RateFiltration.absolute_frontier}{RateFiltration/SpectralMeasure/Basic.lean}{214}
\leanlocation{RateFiltration.adamSecondMoment}{RateFiltration/ResidualLaw/Adaptive.lean}{101}
\leanlocation{RateFiltration.adam_edge_of_stability}{RateFiltration/ResidualLaw/DiscreteMomentum.lean}{333}
\leanlocation{RateFiltration.adam_frozen_regimes}{RateFiltration/ResidualLaw/DiscreteMomentum.lean}{506}
\leanlocation{RateFiltration.adam_stability_iff}{RateFiltration/ResidualLaw/DiscreteMomentum.lean}{320}
\leanlocation{RateFiltration.adam_stable_iff}{RateFiltration/ResidualLaw/DiscreteMomentum.lean}{487}
\leanlocation{RateFiltration.adaptive_preconditioner_drift_defect}{RateFiltration/ResidualLaw/Adaptive.lean}{65}
\leanlocation{RateFiltration.adaptive_preconditioner_drift_defect_integral}{RateFiltration/ResidualLaw/Adaptive.lean}{232}
\leanlocation{RateFiltration.ae_mem_spectrum}{RateFiltration/SpectralMeasure/BoundedSelfAdjoint.lean}{170}
\leanlocation{RateFiltration.affine_pythagoras}{RateFiltration/RiskGeometry/Decomposition.lean}{104}
\leanlocation{RateFiltration.alignChain_prod}{RateFiltration/RiskGeometry/Decomposition.lean}{402}
\leanlocation{RateFiltration.alignChain_projection}{RateFiltration/RiskGeometry/Decomposition.lean}{1209}
\leanlocation{RateFiltration.antitone_eq_of_card_filter_eq}{RateFiltration/LearnedFiltration/Persistence.lean}{1309}
\leanlocation{RateFiltration.arg_sum_lt_sup'}{RateFiltration/Setting/PhaseForm.lean}{180}
\leanlocation{RateFiltration.arg_sum_mem_Icc}{RateFiltration/Setting/PhaseForm.lean}{109}
\leanlocation{RateFiltration.averagedRate}{RateFiltration/DefectBudget/Modulated.lean}{105}
\leanlocation{RateFiltration.blockDim_ne_zero_of_ne_zero}{RateFiltration/DefectBudget/Decomposition.lean}{693}
\leanlocation{RateFiltration.block_dissipation_nonneg}{RateFiltration/ResidualLaw/Flux.lean}{142}
\leanlocation{RateFiltration.block_dissipation_split}{RateFiltration/ResidualLaw/Flux.lean}{378}
\leanlocation{RateFiltration.block_energy_identity_hasDerivAt}{RateFiltration/ResidualLaw/Flux.lean}{256}
\leanlocation{RateFiltration.block_flux_decomposition}{RateFiltration/ResidualLaw/Flux.lean}{124}
\leanlocation{RateFiltration.block_plateau_bound}{RateFiltration/ResidualLaw/Flux.lean}{279}
\leanlocation{RateFiltration.block_plateau_bound_time_dependent}{RateFiltration/ResidualLaw/Flux.lean}{341}
\leanlocation{RateFiltration.boundary_flux_eq_zero_of_diagonal}{RateFiltration/ResidualLaw/Flux.lean}{267}
\leanlocation{RateFiltration.bregman}{RateFiltration/Foundations/Bregman.lean}{36}
\leanlocation{RateFiltration.bregman_exact_iff}{RateFiltration/Foundations/Bregman.lean}{73}
\leanlocation{RateFiltration.bregman_projection_factors}{RateFiltration/RiskGeometry/Decomposition.lean}{990}
\leanlocation{RateFiltration.bregman_projection_foc}{RateFiltration/RiskGeometry/Decomposition.lean}{930}
\leanlocation{RateFiltration.bregman_projection_unique}{RateFiltration/RiskGeometry/Decomposition.lean}{974}
\leanlocation{RateFiltration.bregman_pythagoras}{RateFiltration/Foundations/Bregman.lean}{57}
\leanlocation{RateFiltration.bregman_quadratic_bounds}{RateFiltration/RiskGeometry/Decomposition.lean}{1408}
\leanlocation{RateFiltration.bregman_quadratic_lower}{RateFiltration/RiskGeometry/Decomposition.lean}{1330}
\leanlocation{RateFiltration.bregman_quadratic_upper}{RateFiltration/RiskGeometry/Decomposition.lean}{1388}
\leanlocation{RateFiltration.budget_factor_bound}{RateFiltration/DefectBudget/Budget.lean}{421}
\leanlocation{RateFiltration.card_frozen_eigenvalues_eq}{RateFiltration/LearnedFiltration/Persistence.lean}{551}
\leanlocation{RateFiltration.card_timeValues_congr}{RateFiltration/LearnedFiltration/ReachedFlag.lean}{585}
\leanlocation{RateFiltration.card_timeValues_of_injective}{RateFiltration/LearnedFiltration/JordanHolder.lean}{369}
\leanlocation{RateFiltration.cartesian_unique}{RateFiltration/DefectBudget/Decomposition.lean}{485}
\leanlocation{RateFiltration.ce_eq_kl_add_entropy}{RateFiltration/ResidualLaw/PerSample.lean}{86}
\leanlocation{RateFiltration.chain_integrated_of_pointwise}{RateFiltration/DefectBudget/MovingGrading.lean}{644}
\leanlocation{RateFiltration.cleanBV3_of_rep}{RateFiltration/RiskGeometry/Boundary.lean}{301}
\leanlocation{RateFiltration.cleanBV_center_eq_mean}{RateFiltration/RiskGeometry/Boundary.lean}{280}
\leanlocation{RateFiltration.cleanBV_split_at_mean}{RateFiltration/RiskGeometry/Boundary.lean}{267}
\leanlocation{RateFiltration.cluster_block_sharp}{RateFiltration/DefectBudget/ClusterProjection.lean}{1100}
\leanlocation{RateFiltration.cluster_cut_bounds}{RateFiltration/DefectBudget/ClusterProjection.lean}{1043}
\leanlocation{RateFiltration.cluster_edge_padding}{RateFiltration/DefectBudget/TwoScale.lean}{219}
\leanlocation{RateFiltration.cluster_gap_ratio}{RateFiltration/LearnedFiltration/Persistence.lean}{206}
\leanlocation{RateFiltration.cluster_hnStep_persists}{RateFiltration/LearnedFiltration/Persistence.lean}{693}
\leanlocation{RateFiltration.cluster_index_invariant}{RateFiltration/LearnedFiltration/Persistence.lean}{490}
\leanlocation{RateFiltration.cluster_kato_applies}{RateFiltration/DefectBudget/ClusterProjection.lean}{835}
\leanlocation{RateFiltration.cluster_kato_applies_Icc}{RateFiltration/DefectBudget/ClusterProjection.lean}{1303}
\leanlocation{RateFiltration.cluster_order_iff}{RateFiltration/LearnedFiltration/Persistence.lean}{730}
\leanlocation{RateFiltration.cluster_order_preserved}{RateFiltration/LearnedFiltration/Persistence.lean}{607}
\leanlocation{RateFiltration.cluster_rank_constant}{RateFiltration/LearnedFiltration/Persistence.lean}{589}
\leanlocation{RateFiltration.cluster_ratio_bound}{RateFiltration/LearnedFiltration/Persistence.lean}{629}
\leanlocation{RateFiltration.cluster_superlevel_eq}{RateFiltration/LearnedFiltration/Persistence.lean}{661}
\leanlocation{RateFiltration.commutator_block_norm_sq}{RateFiltration/RiskGeometry/Decomposition.lean}{560}
\leanlocation{RateFiltration.commutator_block_norm_sq_angle}{RateFiltration/RiskGeometry/Decomposition.lean}{572}
\leanlocation{RateFiltration.commutator_eq_zero_iff}{RateFiltration/ResidualLaw/Frame.lean}{100}
\leanlocation{RateFiltration.commutator_opNorm_principal_angles}{RateFiltration/RiskGeometry/Decomposition.lean}{2151}
\leanlocation{RateFiltration.commutator_opNorm_sq}{RateFiltration/RiskGeometry/Decomposition.lean}{2040}
\leanlocation{RateFiltration.commute_invSqrtSeries}{RateFiltration/DefectBudget/SquareRoot.lean}{206}
\leanlocation{RateFiltration.commute_of_norm_eq}{RateFiltration/RiskGeometry/Decomposition.lean}{448}
\leanlocation{RateFiltration.commute_posInvSqrt}{RateFiltration/DefectBudget/ClusterProjection.lean}{62}
\leanlocation{RateFiltration.commuting_block_energy_bounds}{RateFiltration/LearnedFiltration/Mirror.lean}{407}
\leanlocation{RateFiltration.commuting_flow_mode_envelopes}{RateFiltration/LearnedFiltration/Mirror.lean}{1461}
\leanlocation{RateFiltration.commuting_mode_envelopes}{RateFiltration/LearnedFiltration/Mirror.lean}{439}
\leanlocation{RateFiltration.compressed_law_exact_iff}{RateFiltration/ResidualLaw/Frame.lean}{80}
\leanlocation{RateFiltration.compressed_law_hasDerivAt}{RateFiltration/ResidualLaw/Frame.lean}{59}
\leanlocation{RateFiltration.compressed_residual_eq_commutator}{RateFiltration/ResidualLaw/Frame.lean}{51}
\leanlocation{RateFiltration.compressed_residual_norm_le_of_norm_le}{RateFiltration/ResidualLaw/Frame.lean}{73}
\leanlocation{RateFiltration.conj_symmetric}{RateFiltration/DefectBudget/Kato.lean}{519}
\leanlocation{RateFiltration.conjugateOn}{RateFiltration/Foundations/FenchelYoung.lean}{52}
\leanlocation{RateFiltration.conjugateOn_convexOn}{RateFiltration/Foundations/FenchelYoung.lean}{199}
\leanlocation{RateFiltration.conjugateOn_hessian_symm_psd}{RateFiltration/Foundations/FenchelYoung.lean}{282}
\leanlocation{RateFiltration.contDiff_gradient_of_contDiff_two}{RateFiltration/Foundations/Bregman.lean}{160}
\leanlocation{RateFiltration.continuousAt_perturbedRatio}{RateFiltration/LearnedFiltration/Persistence.lean}{1070}
\leanlocation{RateFiltration.continuousAt_perturbedWeight}{RateFiltration/LearnedFiltration/Persistence.lean}{971}
\leanlocation{RateFiltration.continuousAt_perturbedWeight_of_simple}{RateFiltration/LearnedFiltration/Persistence.lean}{938}
\leanlocation{RateFiltration.continuousAt_perturbed_epsilon0}{RateFiltration/LearnedFiltration/Persistence.lean}{1171}
\leanlocation{RateFiltration.continuousOn_waterfillPath}{RateFiltration/Phenomena/Curriculum.lean}{988}
\leanlocation{RateFiltration.continuousOn_waterfillWork}{RateFiltration/Phenomena/Curriculum.lean}{1227}
\leanlocation{RateFiltration.controlled_energy}{RateFiltration/Phenomena/Curriculum.lean}{57}
\leanlocation{RateFiltration.controlled_energy_ge_of_stop_right}{RateFiltration/Phenomena/Curriculum.lean}{330}
\leanlocation{RateFiltration.controlled_energy_right}{RateFiltration/Phenomena/Curriculum.lean}{269}
\leanlocation{RateFiltration.coordSubmodule_mono}{RateFiltration/RiskGeometry/Decomposition.lean}{2360}
\leanlocation{RateFiltration.couplingData_perturbed}{RateFiltration/RiskGeometry/Decomposition.lean}{1191}
\leanlocation{RateFiltration.coupling_data_iff}{RateFiltration/RiskGeometry/Decomposition.lean}{1130}
\leanlocation{RateFiltration.crossFlux}{RateFiltration/ResidualLaw/MultiTask.lean}{44}
\leanlocation{RateFiltration.crossFlux_symm}{RateFiltration/ResidualLaw/MultiTask.lean}{50}
\leanlocation{RateFiltration.crossFlux_union}{RateFiltration/ResidualLaw/MultiTask.lean}{92}
\leanlocation{RateFiltration.cross_entropy_condition_number}{RateFiltration/Phenomena/Instances.lean}{1399}
\leanlocation{RateFiltration.cross_entropy_constants}{RateFiltration/Phenomena/Instances.lean}{1382}
\leanlocation{RateFiltration.cross_term_eq_zero_of_commute}{RateFiltration/ResidualLaw/PerSample.lean}{191}
\leanlocation{RateFiltration.crossing_quantum}{RateFiltration/DefectBudget/Crossings.lean}{188}
\leanlocation{RateFiltration.cumulative_ge_of_rate_ge}{RateFiltration/DefectBudget/Modulated.lean}{66}
\leanlocation{RateFiltration.cutProj}{RateFiltration/DefectBudget/ClusterProjection.lean}{285}
\leanlocation{RateFiltration.cutProj_commute}{RateFiltration/DefectBudget/ClusterProjection.lean}{304}
\leanlocation{RateFiltration.cutProj_inner_ge}{RateFiltration/DefectBudget/ClusterProjection.lean}{337}
\leanlocation{RateFiltration.cutProj_inner_le}{RateFiltration/DefectBudget/ClusterProjection.lean}{357}
\leanlocation{RateFiltration.cutProj_mul_of_le}{RateFiltration/DefectBudget/ClusterProjection.lean}{381}
\leanlocation{RateFiltration.cutProj_mul_self}{RateFiltration/DefectBudget/ClusterProjection.lean}{314}
\leanlocation{RateFiltration.cutProj_symmetric}{RateFiltration/DefectBudget/ClusterProjection.lean}{326}
\leanlocation{RateFiltration.cutoffRate}{RateFiltration/SpectralMeasure/Basic.lean}{72}
\leanlocation{RateFiltration.cutoffRate_continuousAt}{RateFiltration/SpectralMeasure/Basic.lean}{542}
\leanlocation{RateFiltration.cutoffRate_eq_iff}{RateFiltration/SpectralMeasure/Basic.lean}{259}
\leanlocation{RateFiltration.cutoffRate_tendsto_nhdsGT}{RateFiltration/SpectralMeasure/Basic.lean}{558}
\leanlocation{RateFiltration.cutoffRate_tendsto_nhdsLT}{RateFiltration/SpectralMeasure/Basic.lean}{548}
\leanlocation{RateFiltration.cyclicallyMonotone_iff_subgradient}{RateFiltration/Foundations/Classical/Rockafellar.lean}{215}
\leanlocation{RateFiltration.cyclicallyMonotone_of_subgradient}{RateFiltration/Foundations/Classical/Rockafellar.lean}{46}
\leanlocation{RateFiltration.damped_form_decay}{RateFiltration/ResidualLaw/Flux.lean}{420}
\leanlocation{RateFiltration.ddPair_hasDerivAt}{RateFiltration/Phenomena/DoubleDescent.lean}{692}
\leanlocation{RateFiltration.ddPair_tail_down_iff}{RateFiltration/Phenomena/DoubleDescent.lean}{285}
\leanlocation{RateFiltration.ddPair_tail_up}{RateFiltration/Phenomena/DoubleDescent.lean}{251}
\leanlocation{RateFiltration.ddPair_tendsto}{RateFiltration/Phenomena/DoubleDescent.lean}{702}
\leanlocation{RateFiltration.ddRisk_expectation}{RateFiltration/Phenomena/DoubleDescent.lean}{302}
\leanlocation{RateFiltration.ddRisk_expectation_integral}{RateFiltration/Phenomena/DoubleDescent.lean}{334}
\leanlocation{RateFiltration.ddRisk_hasDerivAt}{RateFiltration/Phenomena/DoubleDescent.lean}{53}
\leanlocation{RateFiltration.ddRisk_lt_of_ne}{RateFiltration/Phenomena/DoubleDescent.lean}{523}
\leanlocation{RateFiltration.ddRisk_optimal_stop_prefix}{RateFiltration/Phenomena/DoubleDescent.lean}{641}
\leanlocation{RateFiltration.ddRisk_plateau}{RateFiltration/Phenomena/DoubleDescent.lean}{90}
\leanlocation{RateFiltration.ddRisk_prefix_localization}{RateFiltration/Phenomena/DoubleDescent.lean}{139}
\leanlocation{RateFiltration.ddRisk_strictAntiOn}{RateFiltration/Phenomena/DoubleDescent.lean}{484}
\leanlocation{RateFiltration.ddRisk_strictMonoOn}{RateFiltration/Phenomena/DoubleDescent.lean}{503}
\leanlocation{RateFiltration.ddRisk_total_exists_minimizer}{RateFiltration/Phenomena/DoubleDescent.lean}{571}
\leanlocation{RateFiltration.ddRisk_total_minimizer_mem}{RateFiltration/Phenomena/DoubleDescent.lean}{539}
\leanlocation{RateFiltration.ddRisk_window_near_optimal}{RateFiltration/Phenomena/DoubleDescent.lean}{667}
\leanlocation{RateFiltration.ddStop}{RateFiltration/Phenomena/DoubleDescent.lean}{444}
\leanlocation{RateFiltration.ddStop_lt_ddStop}{RateFiltration/Phenomena/DoubleDescent.lean}{609}
\leanlocation{RateFiltration.dd_mode_flow}{RateFiltration/Phenomena/DoubleDescent.lean}{352}
\leanlocation{RateFiltration.dd_mode_risk}{RateFiltration/Phenomena/DoubleDescent.lean}{388}
\leanlocation{RateFiltration.dd_mode_risk_of_flow}{RateFiltration/Phenomena/DoubleDescent.lean}{426}
\leanlocation{RateFiltration.decay_fixed_point}{RateFiltration/LearnedFiltration/Mirror.lean}{906}
\leanlocation{RateFiltration.decay_plateau_strictAnti}{RateFiltration/LearnedFiltration/Mirror.lean}{501}
\leanlocation{RateFiltration.decay_ratio_gt_one}{RateFiltration/LearnedFiltration/Mirror.lean}{521}
\leanlocation{RateFiltration.decay_ratio_strictAnti}{RateFiltration/LearnedFiltration/Mirror.lean}{487}
\leanlocation{RateFiltration.decay_ratio_tendsto_one}{RateFiltration/LearnedFiltration/Mirror.lean}{936}
\leanlocation{RateFiltration.decay_residual_hasDerivAt}{RateFiltration/LearnedFiltration/Mirror.lean}{923}
\leanlocation{RateFiltration.defect_budget_inblock}{RateFiltration/DefectBudget/Budget.lean}{461}
\leanlocation{RateFiltration.defect_budget_moving}{RateFiltration/DefectBudget/MovingGrading.lean}{253}
\leanlocation{RateFiltration.defect_budget_moving_Icc}{RateFiltration/DefectBudget/MovingGrading.lean}{777}
\leanlocation{RateFiltration.defect_budget_moving_integral}{RateFiltration/DefectBudget/MovingGrading.lean}{388}
\leanlocation{RateFiltration.defect_budget_moving_profile}{RateFiltration/DefectBudget/MovingGrading.lean}{314}
\leanlocation{RateFiltration.defect_budget_of_law}{RateFiltration/DefectBudget/Budget.lean}{559}
\leanlocation{RateFiltration.defect_budget_of_law_five}{RateFiltration/DefectBudget/Budget.lean}{655}
\leanlocation{RateFiltration.defect_budget_of_mirror_flow_run}{RateFiltration/DefectBudget/RunIdentification.lean}{707}
\leanlocation{RateFiltration.defect_budget_of_run}{RateFiltration/DefectBudget/RunIdentification.lean}{359}
\leanlocation{RateFiltration.defect_decomposition}{RateFiltration/DefectBudget/Decomposition.lean}{543}
\leanlocation{RateFiltration.defect_decomposition_of_ne_zero}{RateFiltration/DefectBudget/Decomposition.lean}{712}
\leanlocation{RateFiltration.defect_decomposition_orthogonal_summands}{RateFiltration/DefectBudget/Decomposition.lean}{764}
\leanlocation{RateFiltration.defect_decomposition_unique}{RateFiltration/DefectBudget/Decomposition.lean}{560}
\leanlocation{RateFiltration.defect_decomposition_unique_of_ne_zero}{RateFiltration/DefectBudget/Decomposition.lean}{725}
\leanlocation{RateFiltration.defect_symmetrized_law}{RateFiltration/DefectBudget/Symmetrize.lean}{89}
\leanlocation{RateFiltration.degenerate_rates_ratio_conserved_on}{RateFiltration/LearnedFiltration/DegenerateRates.lean}{42}
\leanlocation{RateFiltration.degenerate_rates_ratio_eq_on}{RateFiltration/LearnedFiltration/DegenerateRates.lean}{55}
\leanlocation{RateFiltration.derivative_symm_psd_of_cyclicallyMonotone}{RateFiltration/Foundations/Classical/Rockafellar.lean}{345}
\leanlocation{RateFiltration.diag_energy}{RateFiltration/Phenomena/Instances.lean}{99}
\leanlocation{RateFiltration.diag_flow_hasDerivAt}{RateFiltration/Phenomena/Instances.lean}{82}
\leanlocation{RateFiltration.diag_flow_unique}{RateFiltration/Phenomena/Instances.lean}{107}
\leanlocation{RateFiltration.differentiableAt_invSqrtSeries}{RateFiltration/DefectBudget/SquareRoot.lean}{243}
\leanlocation{RateFiltration.discreteEnergy}{RateFiltration/Phenomena/Discrete.lean}{51}
\leanlocation{RateFiltration.discreteEnergy_eq_renormalized}{RateFiltration/Phenomena/Discrete.lean}{60}
\leanlocation{RateFiltration.discreteEnergy_of_recursion}{RateFiltration/Phenomena/Discrete.lean}{200}
\leanlocation{RateFiltration.discreteEnergy_tendsto_atTop}{RateFiltration/Phenomena/Discrete.lean}{182}
\leanlocation{RateFiltration.dissipative_inner_bound}{RateFiltration/DefectBudget/Budget.lean}{283}
\leanlocation{RateFiltration.dual_averaging_velocity}{RateFiltration/ResidualLaw/Residual.lean}{386}
\leanlocation{RateFiltration.duhamel_deviation}{RateFiltration/DefectBudget/Budget.lean}{302}
\leanlocation{RateFiltration.duhamel_deviation_form}{RateFiltration/DefectBudget/Momentum.lean}{589}
\leanlocation{RateFiltration.duhamel_formula}{RateFiltration/DefectBudget/Budget.lean}{937}
\leanlocation{RateFiltration.duhamel_formula_of_propagator}{RateFiltration/DefectBudget/Budget.lean}{895}
\leanlocation{RateFiltration.edges_within_compression_defect}{RateFiltration/DefectBudget/OneSided.lean}{863}
\leanlocation{RateFiltration.edges_within_inblock_defect}{RateFiltration/DefectBudget/OneSided.lean}{53}
\leanlocation{RateFiltration.eigenProblem}{RateFiltration/Phenomena/Instances.lean}{774}
\leanlocation{RateFiltration.eigenProblem_isSolvable}{RateFiltration/Phenomena/Instances.lean}{784}
\leanlocation{RateFiltration.eigenframe_of_population_frame}{RateFiltration/RiskGeometry/Decomposition.lean}{1154}
\leanlocation{RateFiltration.eigenprojection_energy_eq}{RateFiltration/Phenomena/Instances.lean}{681}
\leanlocation{RateFiltration.eigenprojection_flow_eq}{RateFiltration/Phenomena/Instances.lean}{646}
\leanlocation{RateFiltration.eigenprojection_flow_hasDerivAt}{RateFiltration/Phenomena/Instances.lean}{130}
\leanlocation{RateFiltration.eigenvalue_localization}{RateFiltration/LearnedFiltration/Persistence.lean}{56}
\leanlocation{RateFiltration.eigenvalue_localization_of_family}{RateFiltration/LearnedFiltration/Persistence.lean}{446}
\leanlocation{RateFiltration.eigenvector_localization}{RateFiltration/LearnedFiltration/Persistence.lean}{90}
\leanlocation{RateFiltration.eigenvector_offcluster_mass_le}{RateFiltration/LearnedFiltration/Persistence.lean}{395}
\leanlocation{RateFiltration.eigenvector_offcluster_mass_le_dist}{RateFiltration/LearnedFiltration/Persistence.lean}{420}
\leanlocation{RateFiltration.eigenvector_offcluster_mass_le_of_far}{RateFiltration/LearnedFiltration/Persistence.lean}{367}
\leanlocation{RateFiltration.emaRaw}{RateFiltration/ResidualLaw/Adaptive.lean}{92}
\leanlocation{RateFiltration.emaRaw_succ}{RateFiltration/ResidualLaw/Adaptive.lean}{256}
\leanlocation{RateFiltration.emaRaw_zero}{RateFiltration/ResidualLaw/Adaptive.lean}{251}
\leanlocation{RateFiltration.emaWeight_le_of_le}{RateFiltration/ResidualLaw/Adaptive.lean}{272}
\leanlocation{RateFiltration.ema_between}{RateFiltration/ResidualLaw/Adaptive.lean}{166}
\leanlocation{RateFiltration.ema_momentum_recurrence}{RateFiltration/ResidualLaw/DiscreteMomentum.lean}{373}
\leanlocation{RateFiltration.ema_weights_sum_one}{RateFiltration/ResidualLaw/Adaptive.lean}{116}
\leanlocation{RateFiltration.empiricalRisk_gradient}{RateFiltration/ResidualLaw/Residual.lean}{283}
\leanlocation{RateFiltration.empiricalRisk_hasFDerivAt}{RateFiltration/ResidualLaw/Residual.lean}{271}
\leanlocation{RateFiltration.energy_decay_ge}{RateFiltration/ResidualLaw/Flux.lean}{188}
\leanlocation{RateFiltration.energy_decrease_le}{RateFiltration/ResidualLaw/Flux.lean}{171}
\leanlocation{RateFiltration.energy_hasDerivAt}{RateFiltration/ResidualLaw/Flux.lean}{82}
\leanlocation{RateFiltration.energy_identity_hasDerivAt}{RateFiltration/ResidualLaw/Flux.lean}{244}
\leanlocation{RateFiltration.energy_law_bounded_selfAdjoint}{RateFiltration/SpectralMeasure/BoundedSelfAdjoint.lean}{370}
\leanlocation{RateFiltration.energy_law_finite_dimensional}{RateFiltration/SpectralMeasure/EnergyLaw.lean}{388}
\leanlocation{RateFiltration.energy_law_multiplication}{RateFiltration/SpectralMeasure/EnergyLaw.lean}{455}
\leanlocation{RateFiltration.energy_transfer}{RateFiltration/DefectBudget/Symmetrize.lean}{75}
\leanlocation{RateFiltration.energy_transfer_printed}{RateFiltration/DefectBudget/Symmetrize.lean}{137}
\leanlocation{RateFiltration.entropy_le_log_card}{RateFiltration/Phenomena/Instances.lean}{355}
\leanlocation{RateFiltration.epsilon0_continuousAt}{RateFiltration/LearnedFiltration/Persistence.lean}{334}
\leanlocation{RateFiltration.epsilon0_eq_bMin_of_bMin_eq_bMax}{RateFiltration/LearnedFiltration/Persistence.lean}{1264}
\leanlocation{RateFiltration.eq_of_hasDerivAt_zero}{RateFiltration/ResidualLaw/Flux.lean}{403}
\leanlocation{RateFiltration.eq_zero_of_form_bounds}{RateFiltration/DefectBudget/ClusterProjection.lean}{274}
\leanlocation{RateFiltration.eventually_perturbedData_eq}{RateFiltration/LearnedFiltration/Persistence.lean}{1149}
\leanlocation{RateFiltration.eventually_perturbed_pos}{RateFiltration/LearnedFiltration/Persistence.lean}{1128}
\leanlocation{RateFiltration.eventually_stackedPotential_hasFDerivAt}{RateFiltration/ResidualLaw/Residual.lean}{578}
\leanlocation{RateFiltration.example_residual_frozen}{RateFiltration/Phenomena/Instances.lean}{1414}
\leanlocation{RateFiltration.example_residual_frozen_coord}{RateFiltration/Phenomena/Instances.lean}{1432}
\leanlocation{RateFiltration.excess_risk_decomposition}{RateFiltration/RiskGeometry/Decomposition.lean}{1011}
\leanlocation{RateFiltration.excess_risk_decomposition_exists}{RateFiltration/RiskGeometry/Decomposition.lean}{1494}
\leanlocation{RateFiltration.excess_risk_decomposition_flag}{RateFiltration/RiskGeometry/Decomposition.lean}{2238}
\leanlocation{RateFiltration.excess_risk_decomposition_risk_orientation}{RateFiltration/RiskGeometry/Decomposition.lean}{1087}
\leanlocation{RateFiltration.excess_risk_eq_bregman}{RateFiltration/RiskGeometry/Decomposition.lean}{1041}
\leanlocation{RateFiltration.excess_risk_within_kappa}{RateFiltration/RiskGeometry/Decomposition.lean}{1066}
\leanlocation{RateFiltration.exists_bregman_projection}{RateFiltration/RiskGeometry/Decomposition.lean}{1436}
\leanlocation{RateFiltration.exists_cluster_cuts}{RateFiltration/DefectBudget/ClusterProjection.lean}{641}
\leanlocation{RateFiltration.exists_cluster_cuts_uniform}{RateFiltration/DefectBudget/ClusterProjection.lean}{1012}
\leanlocation{RateFiltration.exists_cluster_grading}{RateFiltration/DefectBudget/ClusterProjection.lean}{699}
\leanlocation{RateFiltration.exists_cluster_grading_Icc}{RateFiltration/DefectBudget/ClusterProjection.lean}{1179}
\leanlocation{RateFiltration.exists_cluster_grading_of_cuts}{RateFiltration/DefectBudget/ClusterProjection.lean}{415}
\leanlocation{RateFiltration.exists_commuting_ratio_eq_learnedSet_ne}{RateFiltration/LearnedFiltration/Mirror.lean}{1998}
\leanlocation{RateFiltration.exists_conj_propagator}{RateFiltration/DefectBudget/Kato.lean}{486}
\leanlocation{RateFiltration.exists_deriv_sgnOp}{RateFiltration/DefectBudget/ClusterProjection.lean}{169}
\leanlocation{RateFiltration.exists_extension_near_Icc}{RateFiltration/DefectBudget/ClusterProjection.lean}{924}
\leanlocation{RateFiltration.exists_grading_extension}{RateFiltration/DefectBudget/Kato.lean}{675}
\leanlocation{RateFiltration.exists_isKatoFrame}{RateFiltration/DefectBudget/MovingGrading.lean}{69}
\leanlocation{RateFiltration.exists_linear_ode_solution}{RateFiltration/Foundations/LinearODE.lean}{238}
\leanlocation{RateFiltration.exists_minimal_invariant}{RateFiltration/DefectBudget/Splitting.lean}{166}
\leanlocation{RateFiltration.exists_modeProjections}{RateFiltration/LearnedFiltration/Mirror.lean}{1866}
\leanlocation{RateFiltration.exists_momentum_form}{RateFiltration/DefectBudget/Momentum.lean}{1016}
\leanlocation{RateFiltration.exists_moving_grading_extension}{RateFiltration/DefectBudget/MovingGrading.lean}{754}
\leanlocation{RateFiltration.exists_orthogonal_decomposition_minimal_invariant}{RateFiltration/DefectBudget/Splitting.lean}{217}
\leanlocation{RateFiltration.exists_orthonormalBasis_eigen}{RateFiltration/DefectBudget/ClusterProjection.lean}{564}
\leanlocation{RateFiltration.exists_orthonormalBasis_of_orthogonal}{RateFiltration/LearnedFiltration/Persistence.lean}{1393}
\leanlocation{RateFiltration.exists_projection_curve}{RateFiltration/RiskGeometry/Decomposition.lean}{1755}
\leanlocation{RateFiltration.exists_propagator}{RateFiltration/Foundations/LinearODE.lean}{251}
\leanlocation{RateFiltration.exists_reachedFlag_trace}{RateFiltration/LearnedFiltration/JordanHolder.lean}{554}
\leanlocation{RateFiltration.exists_step_in_plateau}{RateFiltration/Phenomena/Discrete.lean}{217}
\leanlocation{RateFiltration.exists_waterfill_level}{RateFiltration/Phenomena/Curriculum.lean}{882}
\leanlocation{RateFiltration.exp_smul_neg_eq_cfc}{RateFiltration/SpectralMeasure/BoundedSelfAdjoint.lean}{290}
\leanlocation{RateFiltration.factorFiltration_gBregman_iff}{RateFiltration/RiskGeometry/Decomposition.lean}{2316}
\leanlocation{RateFiltration.fenchelYoung}{RateFiltration/ResidualLaw/Residual.lean}{235}
\leanlocation{RateFiltration.fenchelYoungLoss}{RateFiltration/Foundations/FenchelYoung.lean}{57}
\leanlocation{RateFiltration.fenchelYoungLoss_eq_bregman}{RateFiltration/Foundations/FenchelYoung.lean}{85}
\leanlocation{RateFiltration.fenchelYoungLoss_eq_bregman_of_hasGradientAt}{RateFiltration/Foundations/FenchelYoung.lean}{146}
\leanlocation{RateFiltration.fenchelYoungLoss_eq_zero_iff_of_hasGradientAt}{RateFiltration/Foundations/FenchelYoung.lean}{315}
\leanlocation{RateFiltration.fenchelYoungLoss_hasGradientAt}{RateFiltration/Foundations/FenchelYoung.lean}{187}
\leanlocation{RateFiltration.fenchelYoungLoss_nonneg}{RateFiltration/Foundations/FenchelYoung.lean}{68}
\leanlocation{RateFiltration.fenchelYoung_conjugateOn}{RateFiltration/ResidualLaw/Residual.lean}{242}
\leanlocation{RateFiltration.fenchelYoung_hasFDerivAt}{RateFiltration/ResidualLaw/Residual.lean}{249}
\leanlocation{RateFiltration.fenchelYoung_logSumExpE}{RateFiltration/ResidualLaw/PerSample.lean}{395}
\leanlocation{RateFiltration.fenchelYoung_sq}{RateFiltration/ResidualLaw/Residual.lean}{664}
\leanlocation{RateFiltration.finite_setOf_lt_of_summable}{RateFiltration/Setting/GradedProblem.lean}{72}
\leanlocation{RateFiltration.finrank_eigenspace_eq_card_rate}{RateFiltration/LearnedFiltration/Persistence.lean}{519}
\leanlocation{RateFiltration.flagSubspace}{RateFiltration/RiskGeometry/Decomposition.lean}{2210}
\leanlocation{RateFiltration.flagSubspace_antitone}{RateFiltration/RiskGeometry/Decomposition.lean}{2216}
\leanlocation{RateFiltration.flagSubspace_last}{RateFiltration/RiskGeometry/Decomposition.lean}{2229}
\leanlocation{RateFiltration.flow_contraction}{RateFiltration/DefectBudget/Budget.lean}{85}
\leanlocation{RateFiltration.flow_eq_cfc_exp}{RateFiltration/SpectralMeasure/BoundedSelfAdjoint.lean}{304}
\leanlocation{RateFiltration.flux_decomposition}{RateFiltration/ResidualLaw/Flux.lean}{99}
\leanlocation{RateFiltration.forcing_bound_of_law}{RateFiltration/DefectBudget/Budget.lean}{790}
\leanlocation{RateFiltration.form_inner_le_sqrt_mul_sqrt}{RateFiltration/DefectBudget/Momentum.lean}{562}
\leanlocation{RateFiltration.form_norm_lift_le}{RateFiltration/DefectBudget/Momentum.lean}{666}
\leanlocation{RateFiltration.form_trajectory_bound}{RateFiltration/DefectBudget/Momentum.lean}{723}
\leanlocation{RateFiltration.frozen_eigenvalue_eq_rate}{RateFiltration/LearnedFiltration/Persistence.lean}{457}
\leanlocation{RateFiltration.frozen_eigenvalues_gap}{RateFiltration/LearnedFiltration/Persistence.lean}{468}
\leanlocation{RateFiltration.frozen_eigenvalues_injective}{RateFiltration/LearnedFiltration/Persistence.lean}{567}
\leanlocation{RateFiltration.frozen_scalar_block}{RateFiltration/DefectBudget/Budget.lean}{375}
\leanlocation{RateFiltration.gronwall_norm_le}{RateFiltration/DefectBudget/Budget.lean}{104}
\leanlocation{RateFiltration.half_norm_sq_hasFDerivAt}{RateFiltration/ResidualLaw/Residual.lean}{673}
\leanlocation{RateFiltration.half_sin_two_mul}{RateFiltration/RiskGeometry/Decomposition.lean}{548}
\leanlocation{RateFiltration.hasCleanBV_cube}{RateFiltration/RiskGeometry/Boundary.lean}{148}
\leanlocation{RateFiltration.hasCleanBV_of_factorFiltration}{RateFiltration/RiskGeometry/Decomposition.lean}{721}
\leanlocation{RateFiltration.hasCleanBV_of_gBregman_continuous}{RateFiltration/RiskGeometry/Boundary.lean}{135}
\leanlocation{RateFiltration.hasCleanBV_of_gBregman_rep}{RateFiltration/RiskGeometry/Boundary.lean}{81}
\leanlocation{RateFiltration.hasDerivAt_clamp_of_Ioo}{RateFiltration/DefectBudget/Kato.lean}{531}
\leanlocation{RateFiltration.hasDerivAt_comp_line}{RateFiltration/Foundations/Bregman.lean}{90}
\leanlocation{RateFiltration.hasDerivAt_exp_const_mul}{RateFiltration/ResidualLaw/Flux.lean}{410}
\leanlocation{RateFiltration.hasDerivAt_exp_smul_neg_apply}{RateFiltration/SpectralMeasure/BoundedSelfAdjoint.lean}{278}
\leanlocation{RateFiltration.hasDerivAt_inner_comp_line}{RateFiltration/Foundations/Bregman.lean}{99}
\leanlocation{RateFiltration.hasDerivAt_linearODESol}{RateFiltration/Foundations/LinearODE.lean}{163}
\leanlocation{RateFiltration.hasDerivAt_logPeriodicWeight}{RateFiltration/SpectralMeasure/Scaling.lean}{705}
\leanlocation{RateFiltration.hasDerivAt_momentum_state}{RateFiltration/DefectBudget/Momentum.lean}{919}
\leanlocation{RateFiltration.hasDerivAt_neg_mul_div}{RateFiltration/LearnedFiltration/Mirror.lean}{1783}
\leanlocation{RateFiltration.hasDerivAt_posSqrt}{RateFiltration/DefectBudget/SquareRoot.lean}{858}
\leanlocation{RateFiltration.hasDerivAt_primitive}{RateFiltration/ResidualLaw/Flux.lean}{324}
\leanlocation{RateFiltration.hasDerivAt_sin_piece}{RateFiltration/DefectBudget/ClusterProjection.lean}{905}
\leanlocation{RateFiltration.hasDerivWithinAt_energy_of_work}{RateFiltration/Phenomena/Curriculum.lean}{295}
\leanlocation{RateFiltration.hasDerivWithinAt_min_const_zero}{RateFiltration/Phenomena/Curriculum.lean}{305}
\leanlocation{RateFiltration.hasDerivWithinAt_serial_ramp}{RateFiltration/Phenomena/Curriculum.lean}{681}
\leanlocation{RateFiltration.hasDerivWithinAt_waterfillPath}{RateFiltration/Phenomena/Curriculum.lean}{1029}
\leanlocation{RateFiltration.hasDerivWithinAt_waterfillWork}{RateFiltration/Phenomena/Curriculum.lean}{1240}
\leanlocation{RateFiltration.hasFDerivAt_gradient_of_contDiff_two}{RateFiltration/Foundations/Bregman.lean}{139}
\leanlocation{RateFiltration.hasFDerivAt_of_subgradient_continuous}{RateFiltration/Foundations/Classical/Rockafellar.lean}{236}
\leanlocation{RateFiltration.hasFDerivAt_quadraticGrad}{RateFiltration/LearnedFiltration/Mirror.lean}{1652}
\leanlocation{RateFiltration.hasFDerivAt_quadraticPotential}{RateFiltration/LearnedFiltration/Mirror.lean}{1634}
\leanlocation{RateFiltration.hasFDerivAt_radialGrad}{RateFiltration/LearnedFiltration/Mirror.lean}{1319}
\leanlocation{RateFiltration.hasFDerivAt_radialPotential}{RateFiltration/LearnedFiltration/Mirror.lean}{1298}
\leanlocation{RateFiltration.hasFactorFiltration_iff}{RateFiltration/RiskGeometry/Decomposition.lean}{849}
\leanlocation{RateFiltration.hasFactorFiltration_iff_telescopesIn}{RateFiltration/RiskGeometry/Decomposition.lean}{2269}
\leanlocation{RateFiltration.hasFactorFiltration_of_cleanBV_rep}{RateFiltration/RiskGeometry/Decomposition.lean}{817}
\leanlocation{RateFiltration.hasFactorFiltration_sq}{RateFiltration/RiskGeometry/Decomposition.lean}{864}
\leanlocation{RateFiltration.hasGradientAt_conjugateOn_eq}{RateFiltration/Foundations/FenchelYoung.lean}{165}
\leanlocation{RateFiltration.hasSum_inner_invSqrtSeries}{RateFiltration/DefectBudget/SquareRoot.lean}{513}
\leanlocation{RateFiltration.hasSum_invSqrtSeries}{RateFiltration/DefectBudget/SquareRoot.lean}{507}
\leanlocation{RateFiltration.hereditary_iff}{RateFiltration/SpectralMeasure/Basic.lean}{184}
\leanlocation{RateFiltration.hereditary_quantifier_necessary}{RateFiltration/SpectralMeasure/EnergyLaw.lean}{123}
\leanlocation{RateFiltration.hessianOp_symm_of_contDiff_two}{RateFiltration/Foundations/Bregman.lean}{151}
\leanlocation{RateFiltration.hessian_psd_of_convexOn}{RateFiltration/Foundations/FenchelYoung.lean}{220}
\leanlocation{RateFiltration.hessian_symm_psd_of_convexOn}{RateFiltration/Foundations/FenchelYoung.lean}{263}
\leanlocation{RateFiltration.hn_exists_unique_of_isStabilityFunction}{RateFiltration/LearnedFiltration/Filtration.lean}{687}
\leanlocation{RateFiltration.huber}{RateFiltration/RiskGeometry/Boundary.lean}{406}
\leanlocation{RateFiltration.idem_deriv}{RateFiltration/DefectBudget/Kato.lean}{51}
\leanlocation{RateFiltration.inblock_defect_ge_half_spread}{RateFiltration/DefectBudget/Prefix.lean}{947}
\leanlocation{RateFiltration.inblock_defect_ge_spread_of_edge}{RateFiltration/DefectBudget/Prefix.lean}{958}
\leanlocation{RateFiltration.inblock_display_of_chain}{RateFiltration/DefectBudget/OneSided.lean}{158}
\leanlocation{RateFiltration.inblock_integral_ge_half_spread}{RateFiltration/DefectBudget/Prefix.lean}{987}
\leanlocation{RateFiltration.inblock_integral_ge_of_pointwise}{RateFiltration/DefectBudget/Prefix.lean}{970}
\leanlocation{RateFiltration.inblock_integral_ge_spread_of_edge}{RateFiltration/DefectBudget/Prefix.lean}{1003}
\leanlocation{RateFiltration.inblock_motion_of_point_window}{RateFiltration/DefectBudget/OneSided.lean}{414}
\leanlocation{RateFiltration.inblock_term_ge_half_spread}{RateFiltration/DefectBudget/Prefix.lean}{1020}
\leanlocation{RateFiltration.inblock_term_ge_spread_of_edge}{RateFiltration/DefectBudget/Prefix.lean}{1037}
\leanlocation{RateFiltration.inf'_lt_arg_sum}{RateFiltration/Setting/PhaseForm.lean}{199}
\leanlocation{RateFiltration.inner_apply_apply_of_symm_idem}{RateFiltration/LearnedFiltration/Mirror.lean}{1290}
\leanlocation{RateFiltration.inner_apply_bounds_of_sandwich}{RateFiltration/LearnedFiltration/Mirror.lean}{350}
\leanlocation{RateFiltration.inner_bounds_of_eigen}{RateFiltration/DefectBudget/ClusterProjection.lean}{611}
\leanlocation{RateFiltration.inner_cfc_exp}{RateFiltration/SpectralMeasure/BoundedSelfAdjoint.lean}{321}
\leanlocation{RateFiltration.inner_deriv_nonneg_of_monotone}{RateFiltration/Foundations/Classical/Rockafellar.lean}{316}
\leanlocation{RateFiltration.inner_eigenvectorBasis_map}{RateFiltration/SpectralMeasure/EnergyLaw.lean}{295}
\leanlocation{RateFiltration.inner_eigenvectorBasis_specProj}{RateFiltration/SpectralMeasure/EnergyLaw.lean}{235}
\leanlocation{RateFiltration.inner_eq_sum_inner_mul_inner_of_mem_span}{RateFiltration/LearnedFiltration/DegenerateRates.lean}{75}
\leanlocation{RateFiltration.inner_ge_of_sgnOp_apply_eq}{RateFiltration/DefectBudget/ClusterProjection.lean}{144}
\leanlocation{RateFiltration.inner_invSqrtSeries_nonneg}{RateFiltration/DefectBudget/SquareRoot.lean}{542}
\leanlocation{RateFiltration.inner_le_of_sgnOp_apply_eq_neg}{RateFiltration/DefectBudget/ClusterProjection.lean}{152}
\leanlocation{RateFiltration.inner_mul_self_eq}{RateFiltration/DefectBudget/ClusterProjection.lean}{79}
\leanlocation{RateFiltration.inner_mul_self_ge}{RateFiltration/DefectBudget/ClusterProjection.lean}{85}
\leanlocation{RateFiltration.inner_pinch_nonneg}{RateFiltration/DefectBudget/Decomposition.lean}{824}
\leanlocation{RateFiltration.inner_posSqrt_ge}{RateFiltration/DefectBudget/SquareRoot.lean}{823}
\leanlocation{RateFiltration.inner_pow_nonneg}{RateFiltration/DefectBudget/SquareRoot.lean}{489}
\leanlocation{RateFiltration.inner_sampleProj}{RateFiltration/ResidualLaw/Residual.lean}{552}
\leanlocation{RateFiltration.inner_sgnOp_mul_ge}{RateFiltration/DefectBudget/ClusterProjection.lean}{135}
\leanlocation{RateFiltration.inner_specProj_left}{RateFiltration/SpectralMeasure/EnergyLaw.lean}{283}
\leanlocation{RateFiltration.inner_sub_le_of_convexOn_hasGradientAt}{RateFiltration/Foundations/FenchelYoung.lean}{133}
\leanlocation{RateFiltration.inner_sub_le_sub_of_convexOn_hasFDerivAt}{RateFiltration/Foundations/FenchelYoung.lean}{97}
\leanlocation{RateFiltration.inner_symGenerator_nonneg}{RateFiltration/DefectBudget/Symmetrize.lean}{206}
\leanlocation{RateFiltration.integrable_vectorSpectralMeasure}{RateFiltration/SpectralMeasure/BoundedSelfAdjoint.lean}{270}
\leanlocation{RateFiltration.integral_sq_vectorSpectralMeasure}{RateFiltration/SpectralMeasure/BoundedSelfAdjoint.lean}{208}
\leanlocation{RateFiltration.integral_vectorSpectralMeasure}{RateFiltration/SpectralMeasure/BoundedSelfAdjoint.lean}{178}
\leanlocation{RateFiltration.integral_vectorSpectralMeasure_compact}{RateFiltration/SpectralMeasure/BoundedSelfAdjoint.lean}{92}
\leanlocation{RateFiltration.invSqrtAt}{RateFiltration/DefectBudget/SquareRoot.lean}{641}
\leanlocation{RateFiltration.invSqrtCoeff}{RateFiltration/DefectBudget/SquareRoot.lean}{50}
\leanlocation{RateFiltration.invSqrtCoeff_conv}{RateFiltration/DefectBudget/SquareRoot.lean}{84}
\leanlocation{RateFiltration.invSqrtCoeff_le_one}{RateFiltration/DefectBudget/SquareRoot.lean}{69}
\leanlocation{RateFiltration.invSqrtCoeff_pos}{RateFiltration/DefectBudget/SquareRoot.lean}{61}
\leanlocation{RateFiltration.invSqrtCoeff_succ}{RateFiltration/DefectBudget/SquareRoot.lean}{56}
\leanlocation{RateFiltration.invSqrtSeries}{RateFiltration/DefectBudget/SquareRoot.lean}{151}
\leanlocation{RateFiltration.invSqrtSeries_mul_self}{RateFiltration/DefectBudget/SquareRoot.lean}{187}
\leanlocation{RateFiltration.invSqrtSeries_real}{RateFiltration/DefectBudget/SquareRoot.lean}{211}
\leanlocation{RateFiltration.invSqrtSeries_symmetric}{RateFiltration/DefectBudget/SquareRoot.lean}{526}
\leanlocation{RateFiltration.invariant_adjoin_iff}{RateFiltration/DefectBudget/Splitting.lean}{277}
\leanlocation{RateFiltration.invariant_splitting_adjoin}{RateFiltration/DefectBudget/Splitting.lean}{317}
\leanlocation{RateFiltration.invariant_subspace_flow}{RateFiltration/DefectBudget/Splitting.lean}{72}
\leanlocation{RateFiltration.isFiniteMeasure_multiplicationSpectralMeasure}{RateFiltration/SpectralMeasure/EnergyLaw.lean}{471}
\leanlocation{RateFiltration.isFiniteMeasure_sum_dirac}{RateFiltration/SpectralMeasure/EnergyLaw.lean}{98}
\leanlocation{RateFiltration.isFlag_reachedFlag}{RateFiltration/LearnedFiltration/ReachedFlag.lean}{146}
\leanlocation{RateFiltration.isGBregman_cube}{RateFiltration/RiskGeometry/Boundary.lean}{386}
\leanlocation{RateFiltration.isGBregman_matchingLoss}{RateFiltration/RiskGeometry/Boundary.lean}{57}
\leanlocation{RateFiltration.isGBregman_matchingLoss_comp}{RateFiltration/RiskGeometry/Boundary.lean}{66}
\leanlocation{RateFiltration.isGBregman_matchingLoss_of_hasDerivAt}{RateFiltration/RiskGeometry/Boundary.lean}{363}
\leanlocation{RateFiltration.isGrading_eigenProjections}{RateFiltration/Phenomena/Instances.lean}{729}
\leanlocation{RateFiltration.isInvertible_of_neg_coercive}{RateFiltration/Phenomena/Instances.lean}{1636}
\leanlocation{RateFiltration.isPosInvSqrt_invSqrtAt}{RateFiltration/DefectBudget/SquareRoot.lean}{709}
\leanlocation{RateFiltration.isPosInvSqrt_posInvSqrt}{RateFiltration/DefectBudget/SquareRoot.lean}{776}
\leanlocation{RateFiltration.karamataTauberian_holds}{RateFiltration/SpectralMeasure/Scaling.lean}{376}
\leanlocation{RateFiltration.karamata_abelian}{RateFiltration/SpectralMeasure/Scaling.lean}{223}
\leanlocation{RateFiltration.karamata_tauberian}{RateFiltration/Foundations/Classical/Tauberian.lean}{791}
\leanlocation{RateFiltration.kato_algebra_Icc}{RateFiltration/DefectBudget/Kato.lean}{545}
\leanlocation{RateFiltration.kato_conj_form}{RateFiltration/DefectBudget/Kato.lean}{408}
\leanlocation{RateFiltration.kato_conj_norm}{RateFiltration/DefectBudget/Kato.lean}{379}
\leanlocation{RateFiltration.kato_conj_skew}{RateFiltration/DefectBudget/Kato.lean}{416}
\leanlocation{RateFiltration.kato_conjugation_constant}{RateFiltration/DefectBudget/Kato.lean}{151}
\leanlocation{RateFiltration.kato_frame_law}{RateFiltration/DefectBudget/Kato.lean}{346}
\leanlocation{RateFiltration.kato_generator_inner_self}{RateFiltration/DefectBudget/MovingGrading.lean}{81}
\leanlocation{RateFiltration.kato_generator_skew}{RateFiltration/DefectBudget/Kato.lean}{222}
\leanlocation{RateFiltration.kato_generator_skew_Icc}{RateFiltration/DefectBudget/Kato.lean}{587}
\leanlocation{RateFiltration.kato_intertwine}{RateFiltration/DefectBudget/Kato.lean}{118}
\leanlocation{RateFiltration.kato_inverse_inner}{RateFiltration/DefectBudget/Kato.lean}{368}
\leanlocation{RateFiltration.kato_offBlock}{RateFiltration/DefectBudget/Kato.lean}{93}
\leanlocation{RateFiltration.kato_transformation_exists}{RateFiltration/DefectBudget/Kato.lean}{260}
\leanlocation{RateFiltration.kato_transformation_exists_Icc}{RateFiltration/DefectBudget/Kato.lean}{876}
\leanlocation{RateFiltration.kato_transformation_unique}{RateFiltration/DefectBudget/Kato.lean}{318}
\leanlocation{RateFiltration.kato_transformation_unique_Icc}{RateFiltration/DefectBudget/Kato.lean}{629}
\leanlocation{RateFiltration.kato_two_branch_AK}{RateFiltration/DefectBudget/Kato.lean}{437}
\leanlocation{RateFiltration.kernel_energy_deriv_pos}{RateFiltration/Phenomena/Instances.lean}{1740}
\leanlocation{RateFiltration.kernel_energy_hasDerivAt}{RateFiltration/Phenomena/Instances.lean}{1707}
\leanlocation{RateFiltration.kernel_energy_nonincreasing}{RateFiltration/Phenomena/Instances.lean}{1726}
\leanlocation{RateFiltration.kernel_invariance_pythagoras}{RateFiltration/RiskGeometry/Decomposition.lean}{160}
\leanlocation{RateFiltration.kernel_invariance_pythagoras'}{RateFiltration/RiskGeometry/Decomposition.lean}{354}
\leanlocation{RateFiltration.kernel_invariance_pythagoras_of_contDiff}{RateFiltration/RiskGeometry/Decomposition.lean}{1575}
\leanlocation{RateFiltration.kernel_invariance_pythagoras_of_hasFDerivAt}{RateFiltration/RiskGeometry/Decomposition.lean}{1545}
\leanlocation{RateFiltration.kernel_invariance_square_loss}{RateFiltration/RiskGeometry/Decomposition.lean}{1595}
\leanlocation{RateFiltration.kl_nonneg}{RateFiltration/Phenomena/Instances.lean}{325}
\leanlocation{RateFiltration.ladder_affine_generator}{RateFiltration/Phenomena/Instances.lean}{1678}
\leanlocation{RateFiltration.ladder_affine_generator_psd}{RateFiltration/Phenomena/Instances.lean}{428}
\leanlocation{RateFiltration.ladder_convex_gradient}{RateFiltration/Foundations/Classical/Rockafellar.lean}{290}
\leanlocation{RateFiltration.ladder_mean_map_exists}{RateFiltration/Phenomena/Instances.lean}{1604}
\leanlocation{RateFiltration.ladder_mean_map_of_coercive}{RateFiltration/Phenomena/Instances.lean}{1659}
\leanlocation{RateFiltration.laplace_layer_cake}{RateFiltration/SpectralMeasure/Scaling.lean}{70}
\leanlocation{RateFiltration.laplace_logPeriodic}{RateFiltration/SpectralMeasure/Scaling.lean}{408}
\leanlocation{RateFiltration.laplace_logPeriodic_norm}{RateFiltration/SpectralMeasure/Scaling.lean}{431}
\leanlocation{RateFiltration.le_of_hasDerivAt_fence}{RateFiltration/DefectBudget/OneSided.lean}{595}
\leanlocation{RateFiltration.leakage_kernel_abs_le}{RateFiltration/DefectBudget/Crossings.lean}{388}
\leanlocation{RateFiltration.leakage_kernel_bound}{RateFiltration/DefectBudget/Crossings.lean}{102}
\leanlocation{RateFiltration.leakage_kernel_sign}{RateFiltration/DefectBudget/Crossings.lean}{310}
\leanlocation{RateFiltration.learnedAt_eq_reachedFlag}{RateFiltration/LearnedFiltration/ReachedFlag.lean}{165}
\leanlocation{RateFiltration.learnedWeight_const_iff}{RateFiltration/SpectralMeasure/Basic.lean}{283}
\leanlocation{RateFiltration.learnedWeight_const_on_iff}{RateFiltration/SpectralMeasure/Basic.lean}{475}
\leanlocation{RateFiltration.learnedWeight_continuousAt_iff}{RateFiltration/SpectralMeasure/Basic.lean}{590}
\leanlocation{RateFiltration.learnedWeight_eq_atom_add_leftLimit}{RateFiltration/SpectralMeasure/Basic.lean}{583}
\leanlocation{RateFiltration.learnedWeight_jump}{RateFiltration/SpectralMeasure/Basic.lean}{269}
\leanlocation{RateFiltration.learnedWeight_mono}{RateFiltration/SpectralMeasure/Basic.lean}{467}
\leanlocation{RateFiltration.learnedWeight_tendsto_nhdsGT}{RateFiltration/SpectralMeasure/Basic.lean}{575}
\leanlocation{RateFiltration.learnedWeight_tendsto_nhdsLT}{RateFiltration/SpectralMeasure/Basic.lean}{568}
\leanlocation{RateFiltration.learned_block_stable}{RateFiltration/RiskGeometry/Decomposition.lean}{626}
\leanlocation{RateFiltration.learned_block_stable_cluster}{RateFiltration/RiskGeometry/Decomposition.lean}{883}
\leanlocation{RateFiltration.learningTime_lt_of_eventually_lt}{RateFiltration/Phenomena/Instances.lean}{1780}
\leanlocation{RateFiltration.learningTime_lt_of_zero}{RateFiltration/Phenomena/Instances.lean}{1822}
\leanlocation{RateFiltration.learning_time_bounds_of_envelopes}{RateFiltration/LearnedFiltration/Mirror.lean}{692}
\leanlocation{RateFiltration.linear_ode_unique}{RateFiltration/Foundations/LinearODE.lean}{214}
\leanlocation{RateFiltration.localThreshold}{RateFiltration/DefectBudget/Prefix.lean}{51}
\leanlocation{RateFiltration.localThreshold_eq_left_of_le}{RateFiltration/DefectBudget/Prefix.lean}{924}
\leanlocation{RateFiltration.localThreshold_eq_right_of_le}{RateFiltration/DefectBudget/Prefix.lean}{908}
\leanlocation{RateFiltration.logPeriodicWeight}{RateFiltration/SpectralMeasure/Scaling.lean}{699}
\leanlocation{RateFiltration.logPeriodicWeight_curve}{RateFiltration/SpectralMeasure/Scaling.lean}{875}
\leanlocation{RateFiltration.logPeriodicWeight_monotoneOn}{RateFiltration/SpectralMeasure/Scaling.lean}{769}
\leanlocation{RateFiltration.logPeriodicWeight_slope}{RateFiltration/SpectralMeasure/Scaling.lean}{799}
\leanlocation{RateFiltration.logPeriodicWeight_slope_eq}{RateFiltration/SpectralMeasure/Scaling.lean}{784}
\leanlocation{RateFiltration.logPeriodic_damping}{RateFiltration/SpectralMeasure/Scaling.lean}{447}
\leanlocation{RateFiltration.logPeriodic_damping_le}{RateFiltration/SpectralMeasure/Scaling.lean}{631}
\leanlocation{RateFiltration.logPeriodic_den_pos}{RateFiltration/SpectralMeasure/Scaling.lean}{756}
\leanlocation{RateFiltration.logPeriodic_frequency_gt}{RateFiltration/SpectralMeasure/Scaling.lean}{618}
\leanlocation{RateFiltration.logPeriodic_num_le}{RateFiltration/SpectralMeasure/Scaling.lean}{742}
\leanlocation{RateFiltration.logPeriodic_num_nonneg}{RateFiltration/SpectralMeasure/Scaling.lean}{729}
\leanlocation{RateFiltration.logSumExpE}{RateFiltration/ResidualLaw/PerSample.lean}{370}
\leanlocation{RateFiltration.logSumExpE_hasFDerivAt}{RateFiltration/ResidualLaw/PerSample.lean}{383}
\leanlocation{RateFiltration.logSumExp_hasFDerivAt}{RateFiltration/Phenomena/Instances.lean}{1332}
\leanlocation{RateFiltration.log_ten_lt}{RateFiltration/SpectralMeasure/Scaling.lean}{606}
\leanlocation{RateFiltration.log_threshold_entry}{RateFiltration/DefectBudget/Prefix.lean}{658}
\leanlocation{RateFiltration.map_specProj}{RateFiltration/SpectralMeasure/EnergyLaw.lean}{303}
\leanlocation{RateFiltration.map_specProj_singleton}{RateFiltration/SpectralMeasure/EnergyLaw.lean}{312}
\leanlocation{RateFiltration.matchingLoss}{RateFiltration/RiskGeometry/Boundary.lean}{52}
\leanlocation{RateFiltration.matchingLoss_eq_integral}{RateFiltration/RiskGeometry/Boundary.lean}{338}
\leanlocation{RateFiltration.matchingLoss_subgradient}{RateFiltration/RiskGeometry/Boundary.lean}{348}
\leanlocation{RateFiltration.matching_hessian_metric}{RateFiltration/RiskGeometry/Boundary.lean}{395}
\leanlocation{RateFiltration.matching_loss_post_link'}{RateFiltration/RiskGeometry/Boundary.lean}{371}
\leanlocation{RateFiltration.measure_Ici_eq_add_atom}{RateFiltration/SpectralMeasure/Basic.lean}{298}
\leanlocation{RateFiltration.mem_coordSubmodule}{RateFiltration/RiskGeometry/Decomposition.lean}{2354}
\leanlocation{RateFiltration.metricDrift}{RateFiltration/DefectBudget/Symmetrize.lean}{193}
\leanlocation{RateFiltration.metricDrift_eq_neg_invSqrt_mul_deriv}{RateFiltration/DefectBudget/Symmetrize.lean}{331}
\leanlocation{RateFiltration.mirrorF}{RateFiltration/LearnedFiltration/Mirror.lean}{1149}
\leanlocation{RateFiltration.mirror_F_bounds}{RateFiltration/LearnedFiltration/Mirror.lean}{1155}
\leanlocation{RateFiltration.mirror_envelopes_of_constants}{RateFiltration/LearnedFiltration/Mirror.lean}{136}
\leanlocation{RateFiltration.mirror_flow_dual_averaging_solved}{RateFiltration/ResidualLaw/Residual.lean}{175}
\leanlocation{RateFiltration.mirror_flow_dual_averaging_velocity}{RateFiltration/ResidualLaw/Residual.lean}{155}
\leanlocation{RateFiltration.mirror_flow_mem_Ioc}{RateFiltration/LearnedFiltration/Mirror.lean}{964}
\leanlocation{RateFiltration.mirror_flow_omd_iff}{RateFiltration/ResidualLaw/Residual.lean}{103}
\leanlocation{RateFiltration.mirror_flow_riemannian_gradient}{RateFiltration/ResidualLaw/Residual.lean}{114}
\leanlocation{RateFiltration.mirror_flow_time_eq_integral}{RateFiltration/LearnedFiltration/Mirror.lean}{1071}
\leanlocation{RateFiltration.mirror_flow_velocity}{RateFiltration/ResidualLaw/Residual.lean}{303}
\leanlocation{RateFiltration.mirror_integral_ge}{RateFiltration/LearnedFiltration/Mirror.lean}{1112}
\leanlocation{RateFiltration.mirror_integral_le}{RateFiltration/LearnedFiltration/Mirror.lean}{1130}
\leanlocation{RateFiltration.mirror_learning_time_factor}{RateFiltration/LearnedFiltration/Mirror.lean}{1179}
\leanlocation{RateFiltration.mirror_learning_time_isLeast}{RateFiltration/LearnedFiltration/Mirror.lean}{1228}
\leanlocation{RateFiltration.mirror_relation_velocity}{RateFiltration/ResidualLaw/Residual.lean}{133}
\leanlocation{RateFiltration.mod_time_lt}{RateFiltration/DefectBudget/Budget.lean}{754}
\leanlocation{RateFiltration.modeChain_covBy}{RateFiltration/LearnedFiltration/JordanHolder.lean}{120}
\leanlocation{RateFiltration.mode_dissipation_nonneg}{RateFiltration/ResidualLaw/Flux.lean}{365}
\leanlocation{RateFiltration.modulatedLearnTime}{RateFiltration/DefectBudget/Modulated.lean}{92}
\leanlocation{RateFiltration.modulatedLearnTime_le_iff_Ici}{RateFiltration/DefectBudget/Modulated.lean}{262}
\leanlocation{RateFiltration.modulatedLearnTime_lt_iff_Ici}{RateFiltration/DefectBudget/Modulated.lean}{250}
\leanlocation{RateFiltration.modulatedLearnTime_nonneg}{RateFiltration/DefectBudget/Modulated.lean}{244}
\leanlocation{RateFiltration.modulatedLearnTime_spec_Ici}{RateFiltration/DefectBudget/Modulated.lean}{221}
\leanlocation{RateFiltration.modulated_crossing_exists_Ici}{RateFiltration/DefectBudget/Modulated.lean}{195}
\leanlocation{RateFiltration.modulated_order_of_ratio_Ici}{RateFiltration/DefectBudget/Modulated.lean}{277}
\leanlocation{RateFiltration.modulated_ratio_of_pointwise}{RateFiltration/DefectBudget/Modulated.lean}{293}
\leanlocation{RateFiltration.modulated_time_window}{RateFiltration/DefectBudget/Budget.lean}{703}
\leanlocation{RateFiltration.modulated_transient_inversion_witness}{RateFiltration/DefectBudget/Modulated.lean}{311}
\leanlocation{RateFiltration.modulation_energy_of_law}{RateFiltration/DefectBudget/Modulated.lean}{567}
\leanlocation{RateFiltration.momentumGenerator}{RateFiltration/DefectBudget/Momentum.lean}{864}
\leanlocation{RateFiltration.momentumGenerator_apply}{RateFiltration/DefectBudget/Momentum.lean}{880}
\leanlocation{RateFiltration.momentumLift}{RateFiltration/DefectBudget/Momentum.lean}{873}
\leanlocation{RateFiltration.momentumLift_apply}{RateFiltration/DefectBudget/Momentum.lean}{886}
\leanlocation{RateFiltration.momentumLift_form_norm_le}{RateFiltration/DefectBudget/Momentum.lean}{906}
\leanlocation{RateFiltration.momentumLyapunov}{RateFiltration/DefectBudget/Momentum.lean}{986}
\leanlocation{RateFiltration.momentum_form_dissipative}{RateFiltration/DefectBudget/Momentum.lean}{541}
\leanlocation{RateFiltration.momentum_form_mode_ge}{RateFiltration/DefectBudget/Momentum.lean}{1000}
\leanlocation{RateFiltration.momentum_form_mode_le}{RateFiltration/DefectBudget/Momentum.lean}{993}
\leanlocation{RateFiltration.momentum_level_crossing}{RateFiltration/DefectBudget/Momentum.lean}{59}
\leanlocation{RateFiltration.momentum_lyapunov_rate_decay}{RateFiltration/DefectBudget/Momentum.lean}{298}
\leanlocation{RateFiltration.momentum_merged_rate_ge}{RateFiltration/DefectBudget/Momentum.lean}{451}
\leanlocation{RateFiltration.momentum_mode_reduction}{RateFiltration/DefectBudget/Momentum.lean}{392}
\leanlocation{RateFiltration.momentum_overdamped_rate_eq}{RateFiltration/DefectBudget/Momentum.lean}{78}
\leanlocation{RateFiltration.momentum_overdamped_root}{RateFiltration/DefectBudget/Momentum.lean}{415}
\leanlocation{RateFiltration.momentum_pencil_identities}{RateFiltration/DefectBudget/Momentum.lean}{501}
\leanlocation{RateFiltration.momentum_perturbation_deviation}{RateFiltration/DefectBudget/Momentum.lean}{791}
\leanlocation{RateFiltration.momentum_perturbation_deviation_lyapunov}{RateFiltration/DefectBudget/Momentum.lean}{1096}
\leanlocation{RateFiltration.momentum_perturbation_deviation_state}{RateFiltration/DefectBudget/Momentum.lean}{935}
\leanlocation{RateFiltration.momentum_rate_comparison}{RateFiltration/DefectBudget/Momentum.lean}{265}
\leanlocation{RateFiltration.momentum_rate_pos}{RateFiltration/DefectBudget/Momentum.lean}{464}
\leanlocation{RateFiltration.momentum_rate_root}{RateFiltration/DefectBudget/Momentum.lean}{144}
\leanlocation{RateFiltration.momentum_rate_strictMono}{RateFiltration/DefectBudget/Momentum.lean}{92}
\leanlocation{RateFiltration.momentum_solution_closed_form}{RateFiltration/ResidualLaw/DiscreteMomentum.lean}{99}
\leanlocation{RateFiltration.momentum_underdamped_envelope}{RateFiltration/DefectBudget/Momentum.lean}{433}
\leanlocation{RateFiltration.momentum_underdamped_re}{RateFiltration/DefectBudget/Momentum.lean}{129}
\leanlocation{RateFiltration.momentum_underdamped_root}{RateFiltration/DefectBudget/Momentum.lean}{116}
\leanlocation{RateFiltration.monotone_derivative_split}{RateFiltration/Foundations/Classical/Rockafellar.lean}{369}
\leanlocation{RateFiltration.monotonicityTerm}{RateFiltration/DefectBudget/Symmetrize.lean}{199}
\leanlocation{RateFiltration.monotonicity_term_norm_le}{RateFiltration/DefectBudget/Symmetrize.lean}{157}
\leanlocation{RateFiltration.mul_self_symmetric}{RateFiltration/DefectBudget/ClusterProjection.lean}{73}
\leanlocation{RateFiltration.multiplicationSpectralMeasure}{RateFiltration/SpectralMeasure/EnergyLaw.lean}{435}
\leanlocation{RateFiltration.multiplicationSpectralMeasure_real_apply}{RateFiltration/SpectralMeasure/EnergyLaw.lean}{441}
\leanlocation{RateFiltration.multiplicationSpectralMeasure_support}{RateFiltration/SpectralMeasure/EnergyLaw.lean}{482}
\leanlocation{RateFiltration.negEntropyE}{RateFiltration/ResidualLaw/PerSample.lean}{374}
\leanlocation{RateFiltration.nested_consistency}{RateFiltration/RiskGeometry/Decomposition.lean}{118}
\leanlocation{RateFiltration.nested_consistency_iff}{RateFiltration/RiskGeometry/Decomposition.lean}{920}
\leanlocation{RateFiltration.nested_consistency_sub}{RateFiltration/RiskGeometry/Decomposition.lean}{906}
\leanlocation{RateFiltration.no_factorFiltration_huber}{RateFiltration/RiskGeometry/Boundary.lean}{466}
\leanlocation{RateFiltration.no_factorFiltration_of_not_cleanBV}{RateFiltration/RiskGeometry/Decomposition.lean}{751}
\leanlocation{RateFiltration.no_level_crossing}{RateFiltration/LearnedFiltration/Persistence.lean}{136}
\leanlocation{RateFiltration.no_level_crossing_of_family}{RateFiltration/LearnedFiltration/Persistence.lean}{301}
\leanlocation{RateFiltration.no_level_crossing_of_family_abs}{RateFiltration/LearnedFiltration/Persistence.lean}{1221}
\leanlocation{RateFiltration.noise_response_gt}{RateFiltration/RiskGeometry/Decomposition.lean}{1143}
\leanlocation{RateFiltration.normSq_complex_gammaSeq}{RateFiltration/SpectralMeasure/Scaling.lean}{543}
\leanlocation{RateFiltration.norm_between_exponentials}{RateFiltration/DefectBudget/OneSided.lean}{635}
\leanlocation{RateFiltration.norm_blockScalar_le}{RateFiltration/DefectBudget/Decomposition.lean}{350}
\leanlocation{RateFiltration.norm_blockScalar_le_of_ne_zero}{RateFiltration/DefectBudget/Decomposition.lean}{752}
\leanlocation{RateFiltration.norm_complex_gamma_sq_le}{RateFiltration/SpectralMeasure/Scaling.lean}{572}
\leanlocation{RateFiltration.norm_dysonTerm_le}{RateFiltration/Foundations/LinearODE.lean}{89}
\leanlocation{RateFiltration.norm_invSqrtCoeff_smul_pow_le}{RateFiltration/DefectBudget/SquareRoot.lean}{155}
\leanlocation{RateFiltration.norm_invSqrtSeries_le}{RateFiltration/DefectBudget/SquareRoot.lean}{227}
\leanlocation{RateFiltration.norm_le_norm_add_apply_of_psd}{RateFiltration/DefectBudget/SquareRoot.lean}{346}
\leanlocation{RateFiltration.norm_le_norm_add_sylvester}{RateFiltration/DefectBudget/SquareRoot.lean}{365}
\leanlocation{RateFiltration.norm_le_of_symmetric_of_abs_inner_le}{RateFiltration/DefectBudget/SquareRoot.lean}{282}
\leanlocation{RateFiltration.norm_metricDrift_le}{RateFiltration/DefectBudget/Symmetrize.lean}{317}
\leanlocation{RateFiltration.norm_momentumLift_le}{RateFiltration/DefectBudget/Momentum.lean}{891}
\leanlocation{RateFiltration.norm_monotonicityTerm_le}{RateFiltration/DefectBudget/Symmetrize.lean}{357}
\leanlocation{RateFiltration.norm_one_sub_smul_lt_one}{RateFiltration/DefectBudget/SquareRoot.lean}{691}
\leanlocation{RateFiltration.norm_pinch_le}{RateFiltration/DefectBudget/Decomposition.lean}{290}
\leanlocation{RateFiltration.norm_posInvSqrt_le}{RateFiltration/DefectBudget/SquareRoot.lean}{830}
\leanlocation{RateFiltration.norm_sq_le_norm_mul_inner_of_psd}{RateFiltration/DefectBudget/SquareRoot.lean}{314}
\leanlocation{RateFiltration.norm_sq_order_defect}{RateFiltration/RiskGeometry/Decomposition.lean}{1277}
\leanlocation{RateFiltration.norm_sq_order_defect_le}{RateFiltration/RiskGeometry/Decomposition.lean}{1296}
\leanlocation{RateFiltration.norm_sq_specProj}{RateFiltration/SpectralMeasure/EnergyLaw.lean}{323}
\leanlocation{RateFiltration.norm_sub_smul_bounds_of_eigen}{RateFiltration/DefectBudget/ClusterProjection.lean}{575}
\leanlocation{RateFiltration.not_hasCleanBV_abs}{RateFiltration/RiskGeometry/Boundary.lean}{176}
\leanlocation{RateFiltration.not_hasCleanBV_huber}{RateFiltration/RiskGeometry/Boundary.lean}{423}
\leanlocation{RateFiltration.not_hasCleanBV_pinball_half}{RateFiltration/RiskGeometry/Boundary.lean}{224}
\leanlocation{RateFiltration.not_relLearned_of_lt_cutoffRate}{RateFiltration/SpectralMeasure/Basic.lean}{134}
\leanlocation{RateFiltration.oblique_lower}{RateFiltration/Phenomena/Instances.lean}{161}
\leanlocation{RateFiltration.oblique_orthogonal}{RateFiltration/Phenomena/Instances.lean}{147}
\leanlocation{RateFiltration.oblique_upper}{RateFiltration/Phenomena/Instances.lean}{174}
\leanlocation{RateFiltration.one_lt_perturbedRatio}{RateFiltration/LearnedFiltration/Persistence.lean}{1025}
\leanlocation{RateFiltration.one_sided_budget_direct}{RateFiltration/DefectBudget/OneSided.lean}{786}
\leanlocation{RateFiltration.one_sided_budget_edges_of_law}{RateFiltration/DefectBudget/MovingGrading.lean}{691}
\leanlocation{RateFiltration.one_sided_budget_of_law}{RateFiltration/DefectBudget/MovingGrading.lean}{478}
\leanlocation{RateFiltration.one_sided_budget_of_law_slips}{RateFiltration/DefectBudget/MovingGrading.lean}{604}
\leanlocation{RateFiltration.one_sided_budget_point_window}{RateFiltration/DefectBudget/MovingGrading.lean}{350}
\leanlocation{RateFiltration.one_sub_inner_sq_le_of_simple}{RateFiltration/LearnedFiltration/Persistence.lean}{838}
\leanlocation{RateFiltration.one_sub_smul_bounds}{RateFiltration/DefectBudget/SquareRoot.lean}{647}
\leanlocation{RateFiltration.orientation_comparison_at}{RateFiltration/RiskGeometry/Decomposition.lean}{1053}
\leanlocation{RateFiltration.orientation_comparison_of_hessian}{RateFiltration/RiskGeometry/Decomposition.lean}{1420}
\leanlocation{RateFiltration.orth_deriv}{RateFiltration/DefectBudget/Kato.lean}{62}
\leanlocation{RateFiltration.outputs_flow_of_mirror_flow}{RateFiltration/ResidualLaw/Residual.lean}{367}
\leanlocation{RateFiltration.overdamped_closed_form}{RateFiltration/ResidualLaw/DiscreteMomentum.lean}{228}
\leanlocation{RateFiltration.overdamped_discriminant_pos}{RateFiltration/ResidualLaw/DiscreteMomentum.lean}{389}
\leanlocation{RateFiltration.overdamped_rate_strictAnti}{RateFiltration/ResidualLaw/DiscreteMomentum.lean}{252}
\leanlocation{RateFiltration.overdamped_rate_strictAnti_of_lt}{RateFiltration/ResidualLaw/DiscreteMomentum.lean}{400}
\leanlocation{RateFiltration.overdamped_roots_vieta}{RateFiltration/ResidualLaw/DiscreteMomentum.lean}{216}
\leanlocation{RateFiltration.pair_inequality_iff_lt_ray_root}{RateFiltration/DefectBudget/Prefix.lean}{832}
\leanlocation{RateFiltration.pair_inequality_iff_rayForm}{RateFiltration/DefectBudget/Prefix.lean}{671}
\leanlocation{RateFiltration.pencil_smaller_root_psd}{RateFiltration/DefectBudget/Momentum.lean}{212}
\leanlocation{RateFiltration.perSampleLoss_hasFDerivAt}{RateFiltration/ResidualLaw/Residual.lean}{564}
\leanlocation{RateFiltration.per_mode_flow_mem_Ioc}{RateFiltration/LearnedFiltration/Mirror.lean}{577}
\leanlocation{RateFiltration.per_sample_confinement_abs_time_dependent}{RateFiltration/ResidualLaw/PerSample.lean}{177}
\leanlocation{RateFiltration.per_sample_confinement_of_law}{RateFiltration/ResidualLaw/PerSample.lean}{203}
\leanlocation{RateFiltration.per_sample_confinement_of_mirror_flow}{RateFiltration/ResidualLaw/PerSample.lean}{303}
\leanlocation{RateFiltration.per_sample_confinement_time_dependent}{RateFiltration/ResidualLaw/PerSample.lean}{156}
\leanlocation{RateFiltration.per_sample_deriv_split}{RateFiltration/ResidualLaw/PerSample.lean}{63}
\leanlocation{RateFiltration.per_sample_prob_floor}{RateFiltration/ResidualLaw/PerSample.lean}{105}
\leanlocation{RateFiltration.per_sample_prob_floor_of_flow_time_dependent}{RateFiltration/ResidualLaw/PerSample.lean}{239}
\leanlocation{RateFiltration.per_sample_prob_floor_of_law}{RateFiltration/ResidualLaw/PerSample.lean}{265}
\leanlocation{RateFiltration.per_sample_prob_floor_of_mirror_flow}{RateFiltration/ResidualLaw/PerSample.lean}{424}
\leanlocation{RateFiltration.perturbedData}{RateFiltration/LearnedFiltration/Persistence.lean}{1085}
\leanlocation{RateFiltration.perturbedData_b}{RateFiltration/LearnedFiltration/Persistence.lean}{1102}
\leanlocation{RateFiltration.perturbedData_rate}{RateFiltration/LearnedFiltration/Persistence.lean}{1113}
\leanlocation{RateFiltration.perturbedRatio}{RateFiltration/LearnedFiltration/Persistence.lean}{1015}
\leanlocation{RateFiltration.perturbedRatio_mul_le}{RateFiltration/LearnedFiltration/Persistence.lean}{1043}
\leanlocation{RateFiltration.perturbedWeight}{RateFiltration/LearnedFiltration/Persistence.lean}{869}
\leanlocation{RateFiltration.perturbedWeight_nonneg}{RateFiltration/LearnedFiltration/Persistence.lean}{875}
\leanlocation{RateFiltration.perturbed_eigenvalues_gap}{RateFiltration/LearnedFiltration/Persistence.lean}{758}
\leanlocation{RateFiltration.perturbed_eigenvalues_pos}{RateFiltration/LearnedFiltration/Persistence.lean}{986}
\leanlocation{RateFiltration.perturbed_eigenvalues_strictAnti}{RateFiltration/LearnedFiltration/Persistence.lean}{998}
\leanlocation{RateFiltration.pinch_mul_proj}{RateFiltration/DefectBudget/Decomposition.lean}{812}
\leanlocation{RateFiltration.pinch_unique}{RateFiltration/DefectBudget/Decomposition.lean}{169}
\leanlocation{RateFiltration.popoviciu_variance}{RateFiltration/Phenomena/Instances.lean}{194}
\leanlocation{RateFiltration.posInvSqrt}{RateFiltration/DefectBudget/SquareRoot.lean}{767}
\leanlocation{RateFiltration.posInvSqrt_eq_invSqrtAt}{RateFiltration/DefectBudget/SquareRoot.lean}{787}
\leanlocation{RateFiltration.posInvSqrt_mul_posSqrt}{RateFiltration/DefectBudget/SquareRoot.lean}{802}
\leanlocation{RateFiltration.posSqrt}{RateFiltration/DefectBudget/SquareRoot.lean}{771}
\leanlocation{RateFiltration.posSqrt_mul_posInvSqrt}{RateFiltration/DefectBudget/SquareRoot.lean}{809}
\leanlocation{RateFiltration.posSqrt_mul_self}{RateFiltration/DefectBudget/SquareRoot.lean}{795}
\leanlocation{RateFiltration.posSqrt_symmetric}{RateFiltration/DefectBudget/SquareRoot.lean}{816}
\leanlocation{RateFiltration.posSqrt_unique}{RateFiltration/DefectBudget/SquareRoot.lean}{838}
\leanlocation{RateFiltration.pow_symmetric}{RateFiltration/DefectBudget/SquareRoot.lean}{478}
\leanlocation{RateFiltration.precond_within_kappa}{RateFiltration/ResidualLaw/Adaptive.lean}{187}
\leanlocation{RateFiltration.preconditionedKernel_psd}{RateFiltration/ResidualLaw/Residual.lean}{475}
\leanlocation{RateFiltration.preconditionedKernel_psd_of_convexOn}{RateFiltration/ResidualLaw/Residual.lean}{489}
\leanlocation{RateFiltration.prefix_budget_symmetric_iff}{RateFiltration/DefectBudget/Prefix.lean}{629}
\leanlocation{RateFiltration.prefix_constant}{RateFiltration/DefectBudget/Prefix.lean}{61}
\leanlocation{RateFiltration.prefix_constant_symmetric}{RateFiltration/DefectBudget/Prefix.lean}{645}
\leanlocation{RateFiltration.prefix_sharp_ray}{RateFiltration/DefectBudget/Prefix.lean}{861}
\leanlocation{RateFiltration.prod_sq_div_le}{RateFiltration/SpectralMeasure/Scaling.lean}{509}
\leanlocation{RateFiltration.projKernel_const_of_exactness}{RateFiltration/RiskGeometry/Decomposition.lean}{1650}
\leanlocation{RateFiltration.projKernel_const_of_exactness_of_contDiff}{RateFiltration/RiskGeometry/Decomposition.lean}{1843}
\leanlocation{RateFiltration.projKernel_const_of_exactness_of_contDiff_two}{RateFiltration/RiskGeometry/Decomposition.lean}{1876}
\leanlocation{RateFiltration.projKernel_finrank_add}{RateFiltration/RiskGeometry/Decomposition.lean}{243}
\leanlocation{RateFiltration.projKernel_separable}{RateFiltration/RiskGeometry/Decomposition.lean}{2395}
\leanlocation{RateFiltration.proj_mul_pinch}{RateFiltration/DefectBudget/Decomposition.lean}{801}
\leanlocation{RateFiltration.proj_sum_smul_proj}{RateFiltration/LearnedFiltration/Mirror.lean}{1602}
\leanlocation{RateFiltration.projection_commutator_tfae}{RateFiltration/RiskGeometry/Decomposition.lean}{1242}
\leanlocation{RateFiltration.projection_correction_zero}{RateFiltration/RiskGeometry/Decomposition.lean}{177}
\leanlocation{RateFiltration.projection_curve_stationary}{RateFiltration/RiskGeometry/Decomposition.lean}{1614}
\leanlocation{RateFiltration.projection_curve_stationary_of_hasFDerivAt}{RateFiltration/RiskGeometry/Decomposition.lean}{1734}
\leanlocation{RateFiltration.propagator_comparison}{RateFiltration/DefectBudget/Budget.lean}{849}
\leanlocation{RateFiltration.propagator_unique}{RateFiltration/Foundations/LinearODE.lean}{312}
\leanlocation{RateFiltration.quadcrit_diag_ratio}{RateFiltration/Phenomena/Instances.lean}{596}
\leanlocation{RateFiltration.quadcrit_eventual_order}{RateFiltration/Phenomena/Instances.lean}{1075}
\leanlocation{RateFiltration.quadcrit_learning_order}{RateFiltration/Phenomena/Instances.lean}{1870}
\leanlocation{RateFiltration.quadcrit_mirror_flow_closed_form}{RateFiltration/Phenomena/Instances.lean}{951}
\leanlocation{RateFiltration.quadcrit_order_iff}{RateFiltration/Phenomena/Instances.lean}{449}
\leanlocation{RateFiltration.quadcrit_two_mode}{RateFiltration/Phenomena/Instances.lean}{471}
\leanlocation{RateFiltration.quadraticHessian_comm}{RateFiltration/LearnedFiltration/Mirror.lean}{1672}
\leanlocation{RateFiltration.quadraticHessian_inner}{RateFiltration/LearnedFiltration/Mirror.lean}{1682}
\leanlocation{RateFiltration.quadraticHessian_sandwich}{RateFiltration/LearnedFiltration/Mirror.lean}{1696}
\leanlocation{RateFiltration.quadraticHessian_symm}{RateFiltration/LearnedFiltration/Mirror.lean}{1661}
\leanlocation{RateFiltration.quadraticMirrorPath}{RateFiltration/LearnedFiltration/Mirror.lean}{1793}
\leanlocation{RateFiltration.quadraticMirrorPath_block}{RateFiltration/LearnedFiltration/Mirror.lean}{1822}
\leanlocation{RateFiltration.quadraticMirrorPath_hasDerivAt}{RateFiltration/LearnedFiltration/Mirror.lean}{1806}
\leanlocation{RateFiltration.quadraticMirrorPath_mirror}{RateFiltration/LearnedFiltration/Mirror.lean}{1836}
\leanlocation{RateFiltration.quadraticMirrorPath_zero}{RateFiltration/LearnedFiltration/Mirror.lean}{1799}
\leanlocation{RateFiltration.quadratic_mirror_block}{RateFiltration/LearnedFiltration/Mirror.lean}{1716}
\leanlocation{RateFiltration.quadratic_mirror_block_energy}{RateFiltration/LearnedFiltration/Mirror.lean}{1767}
\leanlocation{RateFiltration.radialGrad}{RateFiltration/LearnedFiltration/Mirror.lean}{1267}
\leanlocation{RateFiltration.radialGrad_quadratic}{RateFiltration/LearnedFiltration/Mirror.lean}{1615}
\leanlocation{RateFiltration.radialHessian}{RateFiltration/LearnedFiltration/Mirror.lean}{1274}
\leanlocation{RateFiltration.radialHessian_apply}{RateFiltration/LearnedFiltration/Mirror.lean}{1280}
\leanlocation{RateFiltration.radialHessian_comm}{RateFiltration/LearnedFiltration/Mirror.lean}{1348}
\leanlocation{RateFiltration.radialHessian_quadratic}{RateFiltration/LearnedFiltration/Mirror.lean}{1624}
\leanlocation{RateFiltration.radialHessian_symm}{RateFiltration/LearnedFiltration/Mirror.lean}{1368}
\leanlocation{RateFiltration.range_mul_of_commute}{RateFiltration/RiskGeometry/Decomposition.lean}{1221}
\leanlocation{RateFiltration.rayForm}{RateFiltration/DefectBudget/Prefix.lean}{532}
\leanlocation{RateFiltration.rayForm_continuousOn}{RateFiltration/DefectBudget/Prefix.lean}{562}
\leanlocation{RateFiltration.rayForm_exists_unique_root}{RateFiltration/DefectBudget/Prefix.lean}{583}
\leanlocation{RateFiltration.rayForm_exists_unique_root_quadrant}{RateFiltration/DefectBudget/Prefix.lean}{811}
\leanlocation{RateFiltration.rayForm_exists_unique_root_zero}{RateFiltration/DefectBudget/Prefix.lean}{779}
\leanlocation{RateFiltration.rayForm_lt_iff}{RateFiltration/DefectBudget/Prefix.lean}{795}
\leanlocation{RateFiltration.rayForm_one_strictMonoOn_minus}{RateFiltration/DefectBudget/Prefix.lean}{733}
\leanlocation{RateFiltration.rayForm_one_strictMonoOn_plus}{RateFiltration/DefectBudget/Prefix.lean}{719}
\leanlocation{RateFiltration.rayForm_root_zero}{RateFiltration/DefectBudget/Prefix.lean}{769}
\leanlocation{RateFiltration.rayForm_strictMonoOn}{RateFiltration/DefectBudget/Prefix.lean}{538}
\leanlocation{RateFiltration.rayForm_strictMonoOn_zero}{RateFiltration/DefectBudget/Prefix.lean}{753}
\leanlocation{RateFiltration.rayForm_zero}{RateFiltration/DefectBudget/Prefix.lean}{557}
\leanlocation{RateFiltration.rayForm_zero_plus}{RateFiltration/DefectBudget/Prefix.lean}{746}
\leanlocation{RateFiltration.rayleighSet_bddAbove_norm}{RateFiltration/DefectBudget/OneSided.lean}{291}
\leanlocation{RateFiltration.rayleighSet_bddBelow_norm}{RateFiltration/DefectBudget/OneSided.lean}{286}
\leanlocation{RateFiltration.rayleighSet_subset_Icc_norm}{RateFiltration/DefectBudget/OneSided.lean}{268}
\leanlocation{RateFiltration.re_cpow_logPeriodic}{RateFiltration/SpectralMeasure/Scaling.lean}{682}
\leanlocation{RateFiltration.reachedFlag}{RateFiltration/LearnedFiltration/ReachedFlag.lean}{126}
\leanlocation{RateFiltration.reachedFlag_compl_antitone}{RateFiltration/LearnedFiltration/JordanHolder.lean}{389}
\leanlocation{RateFiltration.reachedFlag_compl_covBy}{RateFiltration/LearnedFiltration/JordanHolder.lean}{397}
\leanlocation{RateFiltration.reachedFlag_congr}{RateFiltration/LearnedFiltration/ReachedFlag.lean}{576}
\leanlocation{RateFiltration.reachedFlag_succ_eq_learnedAt}{RateFiltration/LearnedFiltration/ReachedFlag.lean}{196}
\leanlocation{RateFiltration.reachedFlag_succ_eq_residualLearnedSet}{RateFiltration/LearnedFiltration/ReachedFlag.lean}{434}
\leanlocation{RateFiltration.reachedFlag_trace}{RateFiltration/LearnedFiltration/JordanHolder.lean}{521}
\leanlocation{RateFiltration.readout_continuousAt_iff}{RateFiltration/SpectralMeasure/Basic.lean}{615}
\leanlocation{RateFiltration.relLearned_congr_of_null_diff}{RateFiltration/SpectralMeasure/Basic.lean}{169}
\leanlocation{RateFiltration.relLearned_map}{RateFiltration/SpectralMeasure/Basic.lean}{713}
\leanlocation{RateFiltration.relLearned_of_subset_superlevel}{RateFiltration/SpectralMeasure/Basic.lean}{111}
\leanlocation{RateFiltration.renormalizedRate_ge}{RateFiltration/Phenomena/Discrete.lean}{75}
\leanlocation{RateFiltration.renormalizedRate_mul_le}{RateFiltration/Phenomena/Discrete.lean}{129}
\leanlocation{RateFiltration.renormalizedRate_strictMono}{RateFiltration/Phenomena/Discrete.lean}{88}
\leanlocation{RateFiltration.renormalizedRate_tendsto}{RateFiltration/Phenomena/Discrete.lean}{153}
\leanlocation{RateFiltration.residualLearnedSet}{RateFiltration/LearnedFiltration/ReachedFlag.lean}{226}
\leanlocation{RateFiltration.residualLearnedSet_eq_learnedAt}{RateFiltration/LearnedFiltration/ReachedFlag.lean}{419}
\leanlocation{RateFiltration.residualLearnedSet_eq_reachedFlag}{RateFiltration/LearnedFiltration/ReachedFlag.lean}{446}
\leanlocation{RateFiltration.residualLearnedSet_mono}{RateFiltration/LearnedFiltration/ReachedFlag.lean}{386}
\leanlocation{RateFiltration.residualLearningTime}{RateFiltration/LearnedFiltration/ReachedFlag.lean}{240}
\leanlocation{RateFiltration.residualLearningTime_nonneg}{RateFiltration/LearnedFiltration/ReachedFlag.lean}{398}
\leanlocation{RateFiltration.residual_law}{RateFiltration/ResidualLaw/Residual.lean}{65}
\leanlocation{RateFiltration.residual_law_dual_averaging}{RateFiltration/ResidualLaw/Residual.lean}{81}
\leanlocation{RateFiltration.residual_law_dual_averaging_of_mirror_flow}{RateFiltration/ResidualLaw/Residual.lean}{451}
\leanlocation{RateFiltration.residual_law_dual_averaging_of_mirror_flow_of_eventually}{RateFiltration/ResidualLaw/Residual.lean}{409}
\leanlocation{RateFiltration.residual_law_dual_averaging_of_mirror_flow_samples}{RateFiltration/ResidualLaw/Residual.lean}{623}
\leanlocation{RateFiltration.residual_law_of_mirror_flow}{RateFiltration/ResidualLaw/Residual.lean}{325}
\leanlocation{RateFiltration.residual_law_of_mirror_flow_fenchelYoungLoss}{RateFiltration/ResidualLaw/Residual.lean}{347}
\leanlocation{RateFiltration.residual_law_of_mirror_flow_samples}{RateFiltration/ResidualLaw/Residual.lean}{594}
\leanlocation{RateFiltration.residual_mem_kernel_of_constancy}{RateFiltration/RiskGeometry/Decomposition.lean}{287}
\leanlocation{RateFiltration.rockafellarRepresentation_holds}{RateFiltration/Foundations/Classical/Rockafellar.lean}{207}
\leanlocation{RateFiltration.roots_in_unit_disc_iff}{RateFiltration/ResidualLaw/DiscreteMomentum.lean}{425}
\leanlocation{RateFiltration.rotation_band_almost_sure}{RateFiltration/DefectBudget/Stochastic.lean}{490}
\leanlocation{RateFiltration.rotation_band_budget_root}{RateFiltration/DefectBudget/Stochastic.lean}{65}
\leanlocation{RateFiltration.rotation_band_deviation}{RateFiltration/DefectBudget/Stochastic.lean}{237}
\leanlocation{RateFiltration.rotation_band_exists_of_continuous}{RateFiltration/DefectBudget/Stochastic.lean}{429}
\leanlocation{RateFiltration.rotation_band_norm_le}{RateFiltration/DefectBudget/Stochastic.lean}{198}
\leanlocation{RateFiltration.rotation_band_pathwise_deviation}{RateFiltration/DefectBudget/Stochastic.lean}{113}
\leanlocation{RateFiltration.rotation_band_rates_ordered}{RateFiltration/DefectBudget/Stochastic.lean}{183}
\leanlocation{RateFiltration.rotation_band_sharp}{RateFiltration/DefectBudget/Stochastic.lean}{403}
\leanlocation{RateFiltration.rotation_band_within_budget}{RateFiltration/DefectBudget/Stochastic.lean}{385}
\leanlocation{RateFiltration.rotation_commutator}{RateFiltration/DefectBudget/Crossings.lean}{561}
\leanlocation{RateFiltration.rotation_corotated_norm}{RateFiltration/DefectBudget/Stochastic.lean}{174}
\leanlocation{RateFiltration.rotation_generator_norm}{RateFiltration/DefectBudget/Crossings.lean}{571}
\leanlocation{RateFiltration.rotation_kato_core}{RateFiltration/DefectBudget/Crossings.lean}{223}
\leanlocation{RateFiltration.rotation_kato_generator}{RateFiltration/DefectBudget/Crossings.lean}{240}
\leanlocation{RateFiltration.rotation_mismatch_norm}{RateFiltration/DefectBudget/Crossings.lean}{207}
\leanlocation{RateFiltration.rotation_projection_hasDerivAt}{RateFiltration/DefectBudget/Crossings.lean}{540}
\leanlocation{RateFiltration.runningEdges_are_extreme_eigenvalues}{RateFiltration/DefectBudget/OneSided.lean}{551}
\leanlocation{RateFiltration.runningEdges_are_extreme_eigenvalues_of_finite_rank}{RateFiltration/DefectBudget/OneSided.lean}{464}
\leanlocation{RateFiltration.runningEdges_block_form_norm}{RateFiltration/DefectBudget/OneSided.lean}{881}
\leanlocation{RateFiltration.runningEdges_chain}{RateFiltration/DefectBudget/OneSided.lean}{133}
\leanlocation{RateFiltration.runningEdges_chain_compression}{RateFiltration/DefectBudget/OneSided.lean}{904}
\leanlocation{RateFiltration.runningEdges_le_of_rayleigh_le}{RateFiltration/DefectBudget/OneSided.lean}{323}
\leanlocation{RateFiltration.sampleProj}{RateFiltration/ResidualLaw/Residual.lean}{537}
\leanlocation{RateFiltration.sampleProj_apply}{RateFiltration/ResidualLaw/Residual.lean}{546}
\leanlocation{RateFiltration.scalar_schedule_flow}{RateFiltration/LearnedFiltration/Threshold.lean}{823}
\leanlocation{RateFiltration.scalarization_rescale}{RateFiltration/ResidualLaw/MultiTask.lean}{137}
\leanlocation{RateFiltration.scaling_exponent_iff'}{RateFiltration/SpectralMeasure/Scaling.lean}{383}
\leanlocation{RateFiltration.self_term_nonneg}{RateFiltration/ResidualLaw/PerSample.lean}{71}
\leanlocation{RateFiltration.separable_exact_risk_orientation}{RateFiltration/RiskGeometry/Decomposition.lean}{2424}
\leanlocation{RateFiltration.separable_excess_risk_decomposition}{RateFiltration/RiskGeometry/Decomposition.lean}{2461}
\leanlocation{RateFiltration.serialStart}{RateFiltration/Phenomena/Curriculum.lean}{588}
\leanlocation{RateFiltration.serialStart_add}{RateFiltration/Phenomena/Curriculum.lean}{594}
\leanlocation{RateFiltration.serialStart_add_le_serialStart}{RateFiltration/Phenomena/Curriculum.lean}{609}
\leanlocation{RateFiltration.serialStart_add_le_sum}{RateFiltration/Phenomena/Curriculum.lean}{619}
\leanlocation{RateFiltration.serial_tiling}{RateFiltration/Phenomena/Curriculum.lean}{628}
\leanlocation{RateFiltration.sgnOp}{RateFiltration/DefectBudget/ClusterProjection.lean}{58}
\leanlocation{RateFiltration.sgnOp_commute}{RateFiltration/DefectBudget/ClusterProjection.lean}{68}
\leanlocation{RateFiltration.sgnOp_mul_eq_posSqrt}{RateFiltration/DefectBudget/ClusterProjection.lean}{93}
\leanlocation{RateFiltration.sgnOp_mul_self}{RateFiltration/DefectBudget/ClusterProjection.lean}{103}
\leanlocation{RateFiltration.sgnOp_symmetric}{RateFiltration/DefectBudget/ClusterProjection.lean}{119}
\leanlocation{RateFiltration.sign_completion}{RateFiltration/LearnedFiltration/Selection.lean}{28}
\leanlocation{RateFiltration.sign_descent}{RateFiltration/LearnedFiltration/Selection.lean}{183}
\leanlocation{RateFiltration.sign_energy_le_iff}{RateFiltration/LearnedFiltration/Selection.lean}{82}
\leanlocation{RateFiltration.sign_eq_inv_abs_mul}{RateFiltration/LearnedFiltration/Selection.lean}{40}
\leanlocation{RateFiltration.sign_flow_abs_unique}{RateFiltration/LearnedFiltration/Selection.lean}{153}
\leanlocation{RateFiltration.sign_flow_hasDerivAt}{RateFiltration/LearnedFiltration/Selection.lean}{34}
\leanlocation{RateFiltration.sign_flow_hasDerivWithinAt}{RateFiltration/LearnedFiltration/Selection.lean}{65}
\leanlocation{RateFiltration.sign_flow_unique}{RateFiltration/LearnedFiltration/Selection.lean}{115}
\leanlocation{RateFiltration.sign_mul_of_pos}{RateFiltration/LearnedFiltration/Selection.lean}{54}
\leanlocation{RateFiltration.single_mem_coordSubmodule}{RateFiltration/RiskGeometry/Decomposition.lean}{2366}
\leanlocation{RateFiltration.singular_supports_disjoint}{RateFiltration/RiskGeometry/Decomposition.lean}{616}
\leanlocation{RateFiltration.slice_weight_rotation_invariant}{RateFiltration/LearnedFiltration/DegenerateRates.lean}{88}
\leanlocation{RateFiltration.slip_bounds_of_posPart}{RateFiltration/DefectBudget/OneSided.lean}{189}
\leanlocation{RateFiltration.slip_form_of_one_sided}{RateFiltration/DefectBudget/OneSided.lean}{218}
\leanlocation{RateFiltration.slips_le_inblock_defect_of_point_window}{RateFiltration/DefectBudget/OneSided.lean}{428}
\leanlocation{RateFiltration.slips_le_inblock_motion}{RateFiltration/DefectBudget/OneSided.lean}{369}
\leanlocation{RateFiltration.smooth_floor_mono}{RateFiltration/LearnedFiltration/Threshold.lean}{835}
\leanlocation{RateFiltration.smooth_prob_floor}{RateFiltration/Phenomena/Instances.lean}{378}
\leanlocation{RateFiltration.smoothed_target}{RateFiltration/Phenomena/Instances.lean}{1310}
\leanlocation{RateFiltration.softmax}{RateFiltration/Phenomena/Instances.lean}{1288}
\leanlocation{RateFiltration.softmaxE}{RateFiltration/ResidualLaw/PerSample.lean}{378}
\leanlocation{RateFiltration.softmax_eq_exp_sub}{RateFiltration/Phenomena/Instances.lean}{1325}
\leanlocation{RateFiltration.softmax_hasFDerivAt}{RateFiltration/Phenomena/Instances.lean}{1346}
\leanlocation{RateFiltration.softmax_hessian_quadratic_form}{RateFiltration/Phenomena/Instances.lean}{1362}
\leanlocation{RateFiltration.softmax_pos}{RateFiltration/Phenomena/Instances.lean}{1297}
\leanlocation{RateFiltration.softmax_quad_floor}{RateFiltration/Phenomena/Instances.lean}{288}
\leanlocation{RateFiltration.softmax_quad_le_half}{RateFiltration/Phenomena/Instances.lean}{230}
\leanlocation{RateFiltration.softmax_sum}{RateFiltration/Phenomena/Instances.lean}{1302}
\leanlocation{RateFiltration.sorted_eigenvalue_localization}{RateFiltration/LearnedFiltration/Persistence.lean}{255}
\leanlocation{RateFiltration.sorted_eigenvalues_eq_of_eigenbasis}{RateFiltration/LearnedFiltration/Persistence.lean}{1344}
\leanlocation{RateFiltration.sorted_eigenvalues_eq_of_orthogonal}{RateFiltration/LearnedFiltration/Persistence.lean}{1415}
\leanlocation{RateFiltration.specEnergy}{RateFiltration/SpectralMeasure/Basic.lean}{66}
\leanlocation{RateFiltration.specEnergy_Ici_zero}{RateFiltration/SpectralMeasure/Basic.lean}{458}
\leanlocation{RateFiltration.specEnergy_map}{RateFiltration/SpectralMeasure/Basic.lean}{360}
\leanlocation{RateFiltration.specEnergy_sum_dirac}{RateFiltration/SpectralMeasure/EnergyLaw.lean}{61}
\leanlocation{RateFiltration.specEnergy_zero}{RateFiltration/SpectralMeasure/EnergyLaw.lean}{53}
\leanlocation{RateFiltration.specProj}{RateFiltration/SpectralMeasure/EnergyLaw.lean}{216}
\leanlocation{RateFiltration.specProj_apply}{RateFiltration/SpectralMeasure/EnergyLaw.lean}{225}
\leanlocation{RateFiltration.specProj_inter}{RateFiltration/SpectralMeasure/EnergyLaw.lean}{254}
\leanlocation{RateFiltration.specProj_union}{RateFiltration/SpectralMeasure/EnergyLaw.lean}{270}
\leanlocation{RateFiltration.specProj_univ}{RateFiltration/SpectralMeasure/EnergyLaw.lean}{263}
\leanlocation{RateFiltration.spectralFunctional}{RateFiltration/SpectralMeasure/BoundedSelfAdjoint.lean}{60}
\leanlocation{RateFiltration.spectralFunctional_apply}{RateFiltration/SpectralMeasure/BoundedSelfAdjoint.lean}{80}
\leanlocation{RateFiltration.spectralRadius_lt_one_iff}{RateFiltration/ResidualLaw/DiscreteMomentum.lean}{286}
\leanlocation{RateFiltration.spectral_morphism_transport}{RateFiltration/SpectralMeasure/Basic.lean}{730}
\leanlocation{RateFiltration.sq_div_le_exp_neg}{RateFiltration/SpectralMeasure/Scaling.lean}{490}
\leanlocation{RateFiltration.sq_inner_eigenvectorBasis_eq_of_orthogonal}{RateFiltration/LearnedFiltration/Persistence.lean}{1428}
\leanlocation{RateFiltration.sq_inner_eigenvectorBasis_eq_of_simple}{RateFiltration/LearnedFiltration/Persistence.lean}{1360}
\leanlocation{RateFiltration.sq_inner_sq_sub_inner_sq_le}{RateFiltration/LearnedFiltration/Persistence.lean}{805}
\leanlocation{RateFiltration.sqrt_unique_of_sq_eq}{RateFiltration/DefectBudget/SquareRoot.lean}{462}
\leanlocation{RateFiltration.square_loss_instance_of_gradient_flow}{RateFiltration/ResidualLaw/Residual.lean}{708}
\leanlocation{RateFiltration.square_loss_instance_of_mirror_flow}{RateFiltration/ResidualLaw/Residual.lean}{684}
\leanlocation{RateFiltration.stackedMap}{RateFiltration/ResidualLaw/Residual.lean}{510}
\leanlocation{RateFiltration.stackedPotential}{RateFiltration/ResidualLaw/Residual.lean}{506}
\leanlocation{RateFiltration.stackedPotential_hasFDerivAt}{RateFiltration/ResidualLaw/Residual.lean}{524}
\leanlocation{RateFiltration.starProjection_eigenspace_apply}{RateFiltration/Phenomena/Instances.lean}{716}
\leanlocation{RateFiltration.star_closed_orthogonal_invariant}{RateFiltration/DefectBudget/Splitting.lean}{44}
\leanlocation{RateFiltration.star_local_of_star}{RateFiltration/DefectBudget/Prefix.lean}{886}
\leanlocation{RateFiltration.strictMonoOn_of_rate_pos}{RateFiltration/DefectBudget/Modulated.lean}{181}
\leanlocation{RateFiltration.sub_smul_one_apply}{RateFiltration/DefectBudget/ClusterProjection.lean}{290}
\leanlocation{RateFiltration.sub_smul_one_symmetric}{RateFiltration/DefectBudget/ClusterProjection.lean}{296}
\leanlocation{RateFiltration.sum_dirac_real_apply}{RateFiltration/SpectralMeasure/EnergyLaw.lean}{89}
\leanlocation{RateFiltration.sum_dirac_support}{RateFiltration/SpectralMeasure/EnergyLaw.lean}{108}
\leanlocation{RateFiltration.sum_exp_pos}{RateFiltration/Phenomena/Instances.lean}{1292}
\leanlocation{RateFiltration.sum_fenchelYoung_eq}{RateFiltration/ResidualLaw/Residual.lean}{516}
\leanlocation{RateFiltration.sum_waterfillRate}{RateFiltration/Phenomena/Curriculum.lean}{1133}
\leanlocation{RateFiltration.summable_invSqrtCoeff_mul_pow}{RateFiltration/DefectBudget/SquareRoot.lean}{166}
\leanlocation{RateFiltration.summable_norm_invSqrtSeries}{RateFiltration/DefectBudget/SquareRoot.lean}{177}
\leanlocation{RateFiltration.superlevel_eq_of_orderIso}{RateFiltration/LearnedFiltration/Persistence.lean}{222}
\leanlocation{RateFiltration.superlevel_flag_bounded_selfAdjoint}{RateFiltration/SpectralMeasure/BoundedSelfAdjoint.lean}{391}
\leanlocation{RateFiltration.superlevel_flag_finite_dimensional}{RateFiltration/SpectralMeasure/EnergyLaw.lean}{410}
\leanlocation{RateFiltration.superlevel_flag_multiplication}{RateFiltration/SpectralMeasure/EnergyLaw.lean}{493}
\leanlocation{RateFiltration.superlevel_preimage}{RateFiltration/SpectralMeasure/Basic.lean}{374}
\leanlocation{RateFiltration.support_complementarity}{RateFiltration/RiskGeometry/Decomposition.lean}{594}
\leanlocation{RateFiltration.support_complementarity_frames}{RateFiltration/RiskGeometry/Decomposition.lean}{1171}
\leanlocation{RateFiltration.sylvester_norm_le}{RateFiltration/DefectBudget/SquareRoot.lean}{429}
\leanlocation{RateFiltration.symAmplitude}{RateFiltration/DefectBudget/Symmetrize.lean}{185}
\leanlocation{RateFiltration.symGenerator}{RateFiltration/DefectBudget/Symmetrize.lean}{189}
\leanlocation{RateFiltration.symmetric_flow_component}{RateFiltration/Phenomena/Instances.lean}{753}
\leanlocation{RateFiltration.symmetric_of_hasDerivAt}{RateFiltration/DefectBudget/Kato.lean}{205}
\leanlocation{RateFiltration.symmetric_of_hasDerivWithinAt_Icc}{RateFiltration/DefectBudget/ClusterProjection.lean}{886}
\leanlocation{RateFiltration.symmetrization_of_metric}{RateFiltration/DefectBudget/Symmetrize.lean}{223}
\leanlocation{RateFiltration.symmetrization_of_metric_monotone}{RateFiltration/DefectBudget/Symmetrize.lean}{270}
\leanlocation{RateFiltration.symmetrized_generator_psd}{RateFiltration/DefectBudget/Symmetrize.lean}{129}
\leanlocation{RateFiltration.symmetrized_law}{RateFiltration/DefectBudget/Symmetrize.lean}{54}
\leanlocation{RateFiltration.targetSpectralMeasure}{RateFiltration/SpectralMeasure/EnergyLaw.lean}{334}
\leanlocation{RateFiltration.targetSpectralMeasure_eq_zero_iff}{RateFiltration/SpectralMeasure/EnergyLaw.lean}{355}
\leanlocation{RateFiltration.targetSpectralMeasure_real_apply}{RateFiltration/SpectralMeasure/EnergyLaw.lean}{347}
\leanlocation{RateFiltration.targetSpectralMeasure_support}{RateFiltration/SpectralMeasure/EnergyLaw.lean}{371}
\leanlocation{RateFiltration.task_energy_hasDerivAt}{RateFiltration/ResidualLaw/MultiTask.lean}{80}
\leanlocation{RateFiltration.telescopesIn_iff_cleanBV}{RateFiltration/RiskGeometry/Decomposition.lean}{2282}
\leanlocation{RateFiltration.tendsto_epsilon0_of_extremes}{RateFiltration/LearnedFiltration/Persistence.lean}{1276}
\leanlocation{RateFiltration.tendsto_measure_Ici_nhdsGT}{RateFiltration/SpectralMeasure/Basic.lean}{514}
\leanlocation{RateFiltration.tendsto_measure_Ici_nhdsLT}{RateFiltration/SpectralMeasure/Basic.lean}{489}
\leanlocation{RateFiltration.tendsto_norm_sq_cfc_of_isClosed}{RateFiltration/SpectralMeasure/BoundedSelfAdjoint.lean}{227}
\leanlocation{RateFiltration.threshold_readout_jumps_once}{RateFiltration/SpectralMeasure/Basic.lean}{641}
\leanlocation{RateFiltration.timeRank_comp_injective}{RateFiltration/LearnedFiltration/JordanHolder.lean}{362}
\leanlocation{RateFiltration.timeRank_congr}{RateFiltration/LearnedFiltration/ReachedFlag.lean}{550}
\leanlocation{RateFiltration.timeRank_lt_iff}{RateFiltration/LearnedFiltration/JordanHolder.lean}{375}
\leanlocation{RateFiltration.timeRank_mono}{RateFiltration/LearnedFiltration/JordanHolder.lean}{510}
\leanlocation{RateFiltration.total_energy_antitoneOn}{RateFiltration/ResidualLaw/MultiTask.lean}{107}
\leanlocation{RateFiltration.trace_blockScalar_inPart_of_ne_zero}{RateFiltration/DefectBudget/Decomposition.lean}{741}
\leanlocation{RateFiltration.twoStep_closed_form}{RateFiltration/ResidualLaw/DiscreteMomentum.lean}{68}
\leanlocation{RateFiltration.twoStep_unique}{RateFiltration/ResidualLaw/DiscreteMomentum.lean}{51}
\leanlocation{RateFiltration.two_level_core_char_factor}{RateFiltration/DefectBudget/Crossings.lean}{57}
\leanlocation{RateFiltration.two_level_core_charpoly}{RateFiltration/DefectBudget/Crossings.lean}{265}
\leanlocation{RateFiltration.two_level_core_completed_swap}{RateFiltration/DefectBudget/Crossings.lean}{275}
\leanlocation{RateFiltration.two_level_core_completed_swap_learnedSet}{RateFiltration/DefectBudget/Crossings.lean}{605}
\leanlocation{RateFiltration.two_level_core_complex_root}{RateFiltration/DefectBudget/Crossings.lean}{78}
\leanlocation{RateFiltration.two_level_core_leakage_of_flow}{RateFiltration/DefectBudget/Crossings.lean}{510}
\leanlocation{RateFiltration.two_level_core_merged_rate}{RateFiltration/DefectBudget/Crossings.lean}{91}
\leanlocation{RateFiltration.two_level_core_no_real_root}{RateFiltration/DefectBudget/Crossings.lean}{69}
\leanlocation{RateFiltration.two_level_core_weighted}{RateFiltration/DefectBudget/Crossings.lean}{293}
\leanlocation{RateFiltration.two_mode_energy_tendsto}{RateFiltration/Phenomena/Instances.lean}{886}
\leanlocation{RateFiltration.two_mode_energy_tendsto_zero}{RateFiltration/Phenomena/Instances.lean}{1845}
\leanlocation{RateFiltration.two_mode_eventual_lt}{RateFiltration/Phenomena/Instances.lean}{912}
\leanlocation{RateFiltration.two_mode_eventual_order}{RateFiltration/Phenomena/Instances.lean}{925}
\leanlocation{RateFiltration.two_mode_mirror_flow_solution}{RateFiltration/Phenomena/Instances.lean}{810}
\leanlocation{RateFiltration.twoscale_cluster_comparison}{RateFiltration/DefectBudget/TwoScale.lean}{104}
\leanlocation{RateFiltration.twoscale_energy_decay_le}{RateFiltration/DefectBudget/TwoScale.lean}{74}
\leanlocation{RateFiltration.twoscale_subflag_threshold}{RateFiltration/DefectBudget/TwoScale.lean}{50}
\leanlocation{RateFiltration.twoscale_subflag_threshold'}{RateFiltration/DefectBudget/TwoScale.lean}{136}
\leanlocation{RateFiltration.twoscale_subflag_threshold_of_flow}{RateFiltration/DefectBudget/TwoScale.lean}{157}
\leanlocation{RateFiltration.twoscale_subflag_threshold_sep}{RateFiltration/DefectBudget/TwoScale.lean}{199}
\leanlocation{RateFiltration.underdampedRoot_norm}{RateFiltration/ResidualLaw/DiscreteMomentum.lean}{156}
\leanlocation{RateFiltration.underdamped_window_iff}{RateFiltration/ResidualLaw/DiscreteMomentum.lean}{163}
\leanlocation{RateFiltration.vectorSpectralMeasure}{RateFiltration/SpectralMeasure/BoundedSelfAdjoint.lean}{87}
\leanlocation{RateFiltration.vectorSpectralMeasure_compl_spectrum}{RateFiltration/SpectralMeasure/BoundedSelfAdjoint.lean}{148}
\leanlocation{RateFiltration.vectorSpectralMeasure_flow}{RateFiltration/SpectralMeasure/BoundedSelfAdjoint.lean}{345}
\leanlocation{RateFiltration.vectorSpectralMeasure_support}{RateFiltration/SpectralMeasure/BoundedSelfAdjoint.lean}{381}
\leanlocation{RateFiltration.vectorSpectralMeasure_univ}{RateFiltration/SpectralMeasure/BoundedSelfAdjoint.lean}{197}
\leanlocation{RateFiltration.vectorSpectralMeasure_univ_le}{RateFiltration/SpectralMeasure/BoundedSelfAdjoint.lean}{113}
\leanlocation{RateFiltration.waterfillEnergy}{RateFiltration/Phenomena/Curriculum.lean}{1088}
\leanlocation{RateFiltration.waterfillEnergy_eq_exp}{RateFiltration/Phenomena/Curriculum.lean}{1115}
\leanlocation{RateFiltration.waterfillEntryTime}{RateFiltration/Phenomena/Curriculum.lean}{1109}
\leanlocation{RateFiltration.waterfillEntryTime_lt}{RateFiltration/Phenomena/Curriculum.lean}{1219}
\leanlocation{RateFiltration.waterfillLevel}{RateFiltration/Phenomena/Curriculum.lean}{917}
\leanlocation{RateFiltration.waterfillLevel_add}{RateFiltration/Phenomena/Curriculum.lean}{1012}
\leanlocation{RateFiltration.waterfillLevel_eq}{RateFiltration/Phenomena/Curriculum.lean}{932}
\leanlocation{RateFiltration.waterfillLevel_lt}{RateFiltration/Phenomena/Curriculum.lean}{943}
\leanlocation{RateFiltration.waterfillLevel_spec}{RateFiltration/Phenomena/Curriculum.lean}{924}
\leanlocation{RateFiltration.waterfillPath_sub_le}{RateFiltration/Phenomena/Curriculum.lean}{972}
\leanlocation{RateFiltration.waterfillProfile}{RateFiltration/Phenomena/Curriculum.lean}{160}
\leanlocation{RateFiltration.waterfillProfile_mul_exp}{RateFiltration/Phenomena/Curriculum.lean}{856}
\leanlocation{RateFiltration.waterfillProfile_nonneg}{RateFiltration/Phenomena/Curriculum.lean}{837}
\leanlocation{RateFiltration.waterfillRate}{RateFiltration/Phenomena/Curriculum.lean}{1101}
\leanlocation{RateFiltration.waterfillRate_eq_of_pos}{RateFiltration/Phenomena/Curriculum.lean}{1161}
\leanlocation{RateFiltration.waterfillRate_nonneg}{RateFiltration/Phenomena/Curriculum.lean}{1124}
\leanlocation{RateFiltration.waterfillRate_pos_iff}{RateFiltration/Phenomena/Curriculum.lean}{1143}
\leanlocation{RateFiltration.waterfillRate_pos_iff_energy_max}{RateFiltration/Phenomena/Curriculum.lean}{1178}
\leanlocation{RateFiltration.waterfillRate_pos_iff_entryTime_le}{RateFiltration/Phenomena/Curriculum.lean}{1199}
\leanlocation{RateFiltration.waterfillWork}{RateFiltration/Phenomena/Curriculum.lean}{1094}
\leanlocation{RateFiltration.waterfill_active_card_pos}{RateFiltration/Phenomena/Curriculum.lean}{1002}
\leanlocation{RateFiltration.waterfill_anytime}{RateFiltration/Phenomena/Curriculum.lean}{956}
\leanlocation{RateFiltration.waterfill_anytime_path}{RateFiltration/Phenomena/Curriculum.lean}{235}
\leanlocation{RateFiltration.waterfill_level_antitone}{RateFiltration/Phenomena/Curriculum.lean}{217}
\leanlocation{RateFiltration.waterfill_risk_eq}{RateFiltration/Phenomena/Curriculum.lean}{843}
\exppath{EV1}{experiments/verification/threshold_sharpness.py}
\exppath{EV1b}{experiments/verification/_potential_invariance.py}
\exppath{EV2}{experiments/verification/residual_law.py}
\exppath{EV2b}{experiments/verification/_law_sharpness.py}
\exppath{EV3}{experiments/verification/decoupled_decay.py}
\exppath{EV4}{experiments/verification/defect_budget.py}
\exppath{EV4a}{experiments/verification/_modulation_budget.py}
\exppath{EV4b}{experiments/verification/_two_level_rotation.py}
\exppath{EV4c}{experiments/verification/_rotation_band.py}
\exppath{EV4d}{experiments/verification/_momentum.py}
\exppath{EV5}{experiments/verification/optimizer_selection.py}
\exppath{EV5b}{experiments/verification/_sign_descent_selection.py}
\exppath{EV6}{experiments/verification/spectral_measure_scaling.py}
\exppath{EV6b}{experiments/verification/_hereditary_tolerance.py}
\exppath{EV7}{experiments/verification/excess_risk_decomposition.py}
\exppath{EV8}{experiments/verification/double_descent.py}
\exppath{EV9}{experiments/verification/transfer_forgetting.py}
\exppath{EV10}{experiments/verification/curriculum_control.py}
\exppath{EV11}{experiments/verification/weyl_radius.py}
\exppath{EV12}{experiments/verification/discrete_renormalization.py}
\exppath{ET1}{experiments/test_programme/two_step_flag.py}
\exppath{ET1a}{experiments/test_programme/_two_step_flag_hub.py}
\exppath{ET1b}{experiments/test_programme/_two_step_flag_spectral_data.py}
\exppath{ET2}{experiments/test_programme/function_space_law.py}
\exppath{ET3}{experiments/test_programme/saddle_to_saddle.py}
\exppath{ET4}{experiments/test_programme/train_population_bridge.py}
\exppath{ET5}{experiments/test_programme/public_curve_tauberian.py}
\exppath{ET5a}{experiments/test_programme/_tauberian_fit.py}
\exppath{ET5b}{experiments/test_programme/_lifted_tauberian.py}
\exppath{ET6}{experiments/test_programme/defect_certificate_network.py}
\exppath{ET7}{experiments/test_programme/learning_order_real_data.py}
\exppath{EG1}{experiments/generality/generality.py}
\exppath{EG1a}{experiments/generality/_ridge_estimator.py}
\exppath{EG1b}{experiments/generality/_logistic_regression.py}
\exppath{EG1c}{experiments/generality/_random_features.py}
\providecommand{\rftrunkname}[2]{\expandafter\gdef\csname rf@trunkname@#1\endcsname{#2}}
\rftrunkname{thm:threshold}{the threshold theorem}
\rftrunkname{thm:residual-law}{the residual law}
\rftrunkname{thm:defect-budget}{the defect budget theorem}
\rftrunkname{thm:superlevel-flag}{the superlevel-flag theorem}
\rftrunkname{thm:excess-risk-decomposition}{the excess-risk decomposition}
\rftrunkname{thm:identification}{the identification theorem}

\providecommand{\leanaxiomset}{\texttt{propext}, \texttt{Classical.choice}, \texttt{Quot.sound}}

\ShortHeadings{The HN Filtration of Training Dynamics}{Sandhu}
\firstpageno{1}

\begin{document}

\title{The Harder--Narasimhan Filtration of Training Dynamics}

\author{\name Akramjit Singh Sandhu\,\orcidlink{0000-0001-5047-1706} \email akramjit.s@gmail.com \\
        \addr Independent Researcher \\
        Monmouth Junction, NJ, USA}

\maketitle

\begin{abstract}%
A training run learns the spectral modes of its target in order.
We focus on the order defined by the Harder--Narasimhan filtration of a stability function built from the modes' weights and decay rates, where modes with larger rates are learned first, and modes with equal rates are learned as one group.
We also find an alternative order in which lighter modes are learned first, depending on the optimizer.
For differentiable architectures, Fenchel--Young losses of finite condition number and mirror flows, the residual obeys a linear law whose generator at initialization supplies the modes and rates.
The order is certified a posteriori, while a measured defect total stays within an explicit budget that marks where the model in our theory can be used in practice, and we demonstrate this through experiments.
They certify the first groups of the order on small fully connected and convolutional networks in the lazy regime.
Elsewhere, the certificate does not hold, and three experiments fail, marking where further theory is needed.
The results interpret spectral bias and give a corollary on epoch-wise double descent.
We formalize the theory in Lean~4.
\end{abstract}

{\leftskip 20pt\rightskip 20pt \small\noindent{\bf MSC 2020:} 68T07, 37N40, 34D10, 06C05, 68V20\par}

\setcounter{tocdepth}{2}
\clearpage
\tableofcontents

\section{Introduction}\label{sec:introduction}\label{unit:introduction}

Trained models show a spectral bias: they fit their target progressively, through its spectral modes
\citepx{Rahaman19}{XuFP19}. In the grokking phenomenon the test accuracy rises long after the training accuracy
saturates \citep{Power22}. In kernel regression and wide networks the modes are learned
in eigenvalue order as the sample grows \citep{BCP20}, and two-layer networks under stochastic gradient descent learn a sparse Boolean
target in linear sample size only if it has the merged-staircase property \citep{Abbe22}. In tractable models the order is explicit
\citepx{Saxe14}{AS20}, but each model has its own. Three questions follow:
what the order of the modes is, whether it holds at finite width, and which changes of
architecture, loss and optimizer leave it unchanged. We answer the first exactly in the solvable
model, in which every mode decays exponentially at its own rate: below an explicit tolerance threshold the modes
are learned by decreasing rate, modes of equal rate as one group. For a training run at finite width the modes and
rates are those of the run's generator at initialization. The order is certified a posteriori while a measured
defect total stays within an explicit budget. Architecture, loss and the optimizer's mirror potential change the
certified order only through these modes and rates. They also enter the defect total, which measures how far a run departs from the solvable model.

The main results, in the order of the text:
\begin{enumerate}[label=(\arabic*),leftmargin=2em,itemsep=1pt]
\item \emph{The threshold theorem} (Theorem~\ref{thm:threshold}). 
A run at tolerance $\varepsilon$ has an
$\varepsilon$-learned filtration, the family of sets of modes whose residual energy has fallen below $\varepsilon$. The
spectral data $(b,\lambda)$, the target's spectral weights and the modes' decay rates, define a
stability function on sets of modes \citep{Br07}. Its Harder--Narasimhan (HN) filtration \citep{HN75}, termed
the HN flag, is the chain of rate superlevel sets, the faster modes first. For every tolerance below an
explicit sharp threshold $\varepsilon_0$, the learned filtration of the solvable model reaches the HN flag
step by step. Sign descent reaches the weight flag instead, starting with the lighter modes (Corollary~\ref{cor:weight-flag}).
\item \emph{The superlevel-flag theorem} (Theorem~\ref{thm:superlevel-flag}).
In the solvable model a spectral measure on the rates replaces the finite set of modes. A rate superlevel set, with all
its subsets, is relatively learned at time $t$ exactly when its part below the cutoff rate $s(t)$ carries no
spectral weight. For the set alone, without its subsets, the statement is false.
\item \emph{The residual law} (Theorem~\ref{thm:residual-law}). 
For every differentiable architecture, twice differentiable Fenchel--Young
loss and mirror flow, the residual obeys a linear equation with a measured generator. The tangent-kernel law is
its instance for the square loss and gradient flow.
\item \emph{The defect budget theorem} (Theorem~\ref{thm:defect-budget}).
Every HN-factor amplitude stays within an explicit distance of its frozen exponential.
The distance is computed from the run, through five defect integrals and the forcing integral.
\item \emph{The identification theorem} (Theorem~\ref{thm:identification}).
Below the threshold $\varepsilon_0$, and while the
measured defect total stays within the budget, the learned filtration of the run's symmetrized residual reaches the HN
flag of the frozen spectral data, those of the run's generator and residual at initialization. At a single step of
the flag, below that step's own threshold, the prefix budget on the one-sided deviations certifies that step.
\item \emph{The excess-risk decomposition} (Theorem~\ref{thm:excess-risk-decomposition}).
The excess risk decomposes along the flag, one term per step.
The decomposition is exact for the square loss and holds up to the loss's condition number in general.
A corollary applies it to early stopping and epoch-wise double descent, in noisy linear least squares under gradient flow (Corollary~\ref{cor:double-descent}).
There each mode has its own optimal stopping time, after which its risk rises.
When faster modes have earlier optimal stops, a time that minimizes the total expected risk splits the flag at one step.
The modes already past their own stop form a prefix of the flag: all of its earlier steps and part of at most one more.
\end{enumerate}
\noindent Figures~\ref{fig:lattice} and~\ref{fig:learned-filtration} draw result (1).

We formalize the theory in Lean~4 using Mathlib and the Harder--Narasimhan library of \citet{Yuan25}.
Every theorem, proposition, lemma and corollary is checked.
Appendix~\ref{app:formalization} lists the declaration of each statement and the cited classical results the library does not check.
The experiments
of \secref{sec:experiments}, tabulated in Appendix~\ref{app:record}, test the claims against criteria and
tolerances stated in code. Three of the experiments fail. On CIFAR-10 a further
4 of 21 and 13 of
39 checks fail, in two experiments.
There the order is certified only for the first steps of the flag and only on
networks trained by gradient descent in the lazy regime, in which the tangent kernel stays near its value at initialization \citep{JGH18}. These
outcomes mark the limits of the current theory. \availabilitystatement

The paper has five parts. Part~I (Sections~\ref{sec:setting} and~\ref{sec:filtration}) fixes the objects.
Part~II (Sections~\ref{sec:atomic}--\ref{sec:risk}) proves the six main results.
Part~III (Sections~\ref{sec:order}--\ref{sec:phenomena}) reads the phenomena of the literature through them.
Part~IV (\secref{sec:experiments}) reports the experiments. Part~V (Sections~\ref{sec:related}
and~\ref{sec:discussion}) positions the results and states the open problems. Four appendices follow: the
dictionary of the objects under their other names, the proofs not given in the text, the formalization and the
experiment record.

\rfpart{Objects}
The first section of Part I imports the objects of other fields under their names and definitions. The second
defines the paper's own object, the learned filtration of a trajectory, and computes the HN flag with which the
theorems of Part~II compare it.
\section{Setting}\label{sec:setting}\label{unit:setting}
This section recalls the objects the theorems quantify
over. It assumes Hilbert-space linear algebra and spectral projections, convex conjugacy and Bregman
divergences, the well-posedness of gradient flows, the kernel-regression description of training
\citep{JGH18} and the spectral theorem for a self-adjoint operator \citep{ReedSimon}.

\subsection{Notation}\label{sec:setting-notation}

{\footnotesize
\begin{longtable}{@{}p{0.20\linewidth}p{0.76\linewidth}@{}}
\toprule
$\rho,\ \Sigma_b$ & a mode, the support (Def.~\ref{def:spectral-data})\\
$b_\rho,\ \lambda_\rho,\ (b,\lambda)$ & spectral weight, decay rate, the spectral data, with $b_{\min},b_{\max}$ the extreme weights on the support\\
$\lambda^{(j)},\ k$ & the distinct rate values and their number (Prop.~\ref{prop:hn-flag}, \secref{sec:filtration-case})\\
$\nu,\ E(d\lambda)$ & the spectral measure of the target and the spectral projections of the generator (Def.~\ref{def:learned-filtration})\\
$e_\rho(t),\ L_\varepsilon(t),\ t_\rho(\varepsilon)$ & residual energy, the $\varepsilon$-learned set, the $\varepsilon$-learning time (Def.~\ref{def:learned-filtration})\\
$\varepsilon,\ \varepsilon_0,\ r,\ s(t)$ & tolerance, threshold (Thm.~\ref{thm:threshold}), rate-separation ratio (\secref{sec:filtration-case}), the cutoff rate of the relative convention $\log(1/\varepsilon)/(2t)$ (Def.~\ref{def:learned-filtration})\\
$\Omega,\ \Omega^\ast,\ L_\Omega,\ \nabla\Omega^\ast,\ v$ & loss potential, its conjugate, the Fenchel--Young loss, the mean map, the Fenchel--Young residual (Def.~\ref{def:fenchel-young-loss})\\
$H_t,\ (m,M),\ \kappa$ & the Hessian metric $\nabla^2\Omega^\ast(f_t)$ (Def.~\ref{def:fenchel-young-loss}), its strong-convexity and smoothness constants, the condition number $M/m$\\
$\Phi_t,\ P_t,\ \omega,\ \kappa_\omega$ & mirror potential, its preconditioner $(\nabla^2\Phi_t)^{-1}$, the per-mode potential and its condition number (Defs.~\ref{def:mirror-flow}, \ref{def:per-mode-mirror-potential})\\
$J_t,\ K^\Phi_t,\ G_t,\ r_t$ & network Jacobian, the preconditioned tangent kernel $\tfrac1NJ_tP_tJ_t^{\top}$, the time-dependent generator $H_tK^\Phi_t$ (symmetrized in \secref{sec:budget}), the forcing term (\secref{sec:law})\\
$z,\ \Pi_j,\ \Lambda_j$ & the symmetrized amplitude $H_t^{-1/2}v$, the projection on the $j$-th HN factor, its integrated rate profile (\secref{sec:budget})\\
$\mathfrak E_{\mathrm{off}}$, $\mathfrak E_{\mathrm{drift}}$, $\mathfrak E_{\mathrm{rot}}$, $\mathfrak E_{\mathrm{mono}}$, $\mathfrak E_{\mathrm{in}}$, $\delta$ & the five defect integrals and the defect total (Thm.~\ref{thm:defect-budget})\\
$\mathcal C(X),\ X_{\mathrm{sc}},\ \mathfrak D_t$ & the pinching of an operator by the grading, its block-scalar part (Lemma~\ref{lem:defect-decomposition}), the defect operator (\secref{sec:budget-theorem})\\
$Z,\ \mu,\ \phi,\ \operatorname{Re}Z$ & stability function, slope, phase, weight of a block (Def.~\ref{def:stability-function})\\
$V_j,\ \mathrm{gr}_jV,\ \Sigma_c$ & the steps and HN factors of the HN flag, the rate-$c$ slice (Def.~\ref{def:hn})\\
$r_W$ & the Weyl radius (Thm.~\ref{thm:weyl})\\
$Q(t),\ Q_\nu(t)$ & the precursor (\secref{sec:phenomena}), the learned weight $\nu(\{\lambda\ge s(t)\})$\\
\bottomrule
\end{longtable}}

\noindent Three uses of $J$ are disjoint by context: $J_t$ the Jacobian (\secref{sec:law}), $J_{\rho\sigma}$ the pairwise flux (Proposition~\ref{prop:energy-identity}), and $J$ the rotation generator (\secref{sec:budget-calculus}).
The budget's trajectory envelope $\mathcal Z(t)$ is distinct from the charge $Z(S)$, and the learned-block threshold $\vartheta$ in \secref{sec:risk} is distinct from the threshold $\varepsilon_0$. The moving projections $P_j(t)$ and the monotonicity term $M_t$ of \secref{sec:budget} are distinct from the preconditioner $P_t$ and the smoothness constant $M$. The constants $(m,M)$ bound the Hessian metric of the loss in Definition~\ref{def:fenchel-young-loss} and the Hessian of a mirror potential in Definition~\ref{def:per-mode-mirror-potential}, as well as in Propositions~\ref{prop:potential-invariance} and~\ref{prop:commuting}. The mass $m(\mathcal P)$ of Proposition~\ref{prop:energy} is a function of a partition. The subscript of the support $\Sigma_b$ is the weight function, and that of a slice $\Sigma_c$ is a rate.

\subsection{Graded Learning Problems and Spectral Data}\label{sec:setting-modes}

\begin{definition}[graded learning problem and spectral data]
\label{def:spectral-data}\leantag{def:spectral-data}
\definitionlist
\begin{enumerate}[label=(\roman*),leftmargin=2em,itemsep=1pt]
\item A \defterm{graded learning problem} is a tuple $(\mathcal H,\{\Pi_\rho\}_{\rho\in R},f^\ast,\lambda)$. Here
$\mathcal H$ is a separable Hilbert space. The $\Pi_\rho$ are countably many mutually orthogonal projections with
$\sum_\rho\Pi_\rho=\mathrm{id}$, a \defterm{grading} of $\mathcal H$ (a resolution of the identity),
indexed by the \defterm{spectral modes} $\rho\in R$ \citep{BCP20,Saxe14}.
The target is $f^\ast\in\mathcal H$. Each mode has a \defterm{decay rate} $\lambda_\rho>0$ (in
\secref{sec:law}, an eigenvalue of the frozen generator).
\item The \defterm{spectral weight} of a mode is $b_\rho:=\|\Pi_\rho f^\ast\|^2$, and the \defterm{support} is
$\Sigma_b:=\{\rho:b_\rho>0\}$.
\item The pair $(b,\lambda)$ restricted to $\Sigma_b$ is the \defterm{spectral data} of the problem.
\end{enumerate}
\end{definition}

The instances are standard. Linear and kernel regression take $\Pi_\rho$ as the projections
onto covariance or kernel eigenfunctions and $\lambda_\rho$ the eigenvalues \citep{BCP20}. Networks in the
lazy regime take the eigenbasis of the neural tangent kernel at initialization \citep{JGH18}. Algorithmic
tasks take the Fourier basis on $\mathbb Z_p$ \citep{Nanda23}. \secref{sec:instances-instances} lists them with the losses
and optimizers for which they are worked out.

\subsection{Fenchel--Young Losses and Mirror Flows}\label{sec:setting-losses}

\begin{definition}[Fenchel--Young loss, mean map, residual, Hessian metric and constants]
\label{def:fenchel-young-loss}\leantag{def:fenchel-young-loss}
Let $\Omega$ be a proper convex lower-semicontinuous function on the output space.
\begin{enumerate}[label=(\roman*),leftmargin=2em,itemsep=1pt]
\item The \defterm{Fenchel--Young loss} is $L_\Omega(f;y):=\Omega^\ast(f)+\Omega(y)-\langle f,y\rangle$ \citep[Def.~2]{BMN20}.
For Legendre-type $\Omega$ it is the Bregman divergence $D_\Omega(y,\hat y)$ from the mean map $\hat y$ of (ii) \citep[Prop.~3]{BMN20}.
\item Its \defterm{mean map} is $\hat y=\nabla\Omega^\ast(f)$, where $\Omega^\ast$ is finite near $f$ and
differentiable at $f$. It is the maximizer of $\langle f,y\rangle-\Omega(y)$ over the domain of $\Omega$, the
regularized prediction of \citet[Def.~1]{BMN20}. The loss vanishes exactly when $\hat y=y$.
\item Its gradient in $f$ is the \defterm{Fenchel--Young residual}
\[
v:=\nabla\Omega^\ast(f)-y ,
\]
the residual vector of \citet[Prop.~2]{BMN20} in the mean coordinates $\hat y$.
It differs from the dual residual of ADMM \citep{Boyd11}.
\item The operator $H:=\nabla^2\Omega^\ast$, symmetric positive semidefinite, is the \defterm{Hessian metric} of the conjugate
potential and, where positive definite, the Riemannian metric of the dually flat structure that $\Omega^\ast$ generates \citep{AmariNagaoka00}.
For an exponential family whose log-partition function is $\Omega^\ast$, it is the Fisher information
matrix in the natural parameters. Throughout, $\Omega^\ast$ is $C^3$ on the region of the output space that a training run traverses. Its
\defterm{strong-convexity and smoothness constants $(m,M)$} there satisfy $mI\preceq H\preceq MI$ with $0<m\le M$. The
\defterm{condition number} is $\kappa:=M/m$.
\end{enumerate}
\evidence{EV2}
\end{definition}

\emph{Instances.} Square loss takes $\Omega=\tfrac12\|\cdot\|^2$, with $H=I$ and $\kappa=1$. Cross-entropy takes $\Omega$ to be the negative
entropy on the simplex, so that $\Omega^\ast$ is log-sum-exp and $H=\operatorname{diag}(p)-pp^{\top}$ is the Fisher information of
the categorical family in its logits. It is definite on the centered subspace alone, where its constants are taken
(Lemma~\ref{lem:cross-entropy-constants}).
Generalized Fenchel--Young losses
replace the pairing by a coupling \citep{BLDHG22}. Their mean-map hypotheses are ordered by strength in
Proposition~\ref{prop:ladder} (Appendix~\ref{app:proofs}).

\begin{definition}[mirror flow, preconditioner and the two conventions]
\label{def:mirror-flow}\leantag{def:mirror-flow}
\definitionlist
\begin{enumerate}[label=(\roman*),leftmargin=2em,itemsep=1pt]
\item A \defterm{mirror flow} has a time-varying \defterm{mirror potential} $\Phi_t$ that is $C^2$ on parameter space with a positive definite Hessian, hence strictly convex, the distance-generating function of mirror descent (\citealp{NY83}, see also
\citealp{BT03}). Its gradient $\nabla\Phi_t$ is the \defterm{mirror map}.
\item The matrix $P_t:=(\nabla^2\Phi_t)^{-1}$ is the \defterm{preconditioner} of the flow: the inverse of the Hessian metric
of the mirror potential, and the matrix that a preconditioned gradient method applies to the gradient. In the first
convention of (iii) the flow is the Riemannian gradient flow of that metric \citep{RaskuttiMukherjee15}.
\item Two conventions are in use \citep{McMahan17}. In the \defterm{online-mirror-descent convention} the metric acts on the
primal velocity, $\nabla^2\Phi_t(w)\,\dot w=-\nabla\mathcal L(w)$ for a training loss $\mathcal L$, that is,
$\dot w=-P_t\nabla\mathcal L(w)$ (time-varying mirror descent). In the \defterm{dual-averaging convention} the potential acts on the dual
average, $\nabla\Phi_t(w(t))=-\int_0^t\nabla\mathcal L(w(s))\,ds$\extracite{XiaoRDA}. There, for $\nabla\Phi_t(w)$ differentiable in $(t,w)$, the time dependence of
$\Phi_t$ adds the term $-P_t\,\partial_t\nabla\Phi_t(w)$ to $\dot w$. Along a run, the integrand of every time integral is assumed continuous in $t$.
\end{enumerate}
\end{definition}

\emph{Instances.} Without momentum, the AdaGrad--RMSProp--Adam class is the instance with diagonal preconditioner $P_t$. The continuous-time limit of Adam is the globally well-posed flow of \citet{BdSG20}.
AdamW adds decoupled weight decay \citep{LoshchilovHutter19}. Sign descent is the
$\ell^\infty$ boundary of the class.

\begin{definition}[per-mode mirror potential and its constants]
\label{def:per-mode-mirror-potential}\leantag{def:per-mode-mirror-potential}
In the atomic theory of \secref{sec:atomic}, where the solvable model has finitely many modes, potentials can enter mode by mode.
\begin{enumerate}[label=(\roman*),leftmargin=2em,itemsep=1pt]
\item A \defterm{per-mode mirror potential} is a $C^2$ strictly convex $\omega:I\to\R$ on an interval
$I\supseteq[0,\sqrt{b_{\max}}]$ with \defterm{strong-convexity and smoothness constants} $0<m\le\omega''\le M$ on $I$ and
\defterm{condition number} $\kappa_\omega:=M/m$.
\item The mirror flow of a scalar coordinate $u$ under the quadratic per-mode loss $\tfrac12\lambda_\rho u^2$
is $\omega''(u)\,\dot u=-\lambda_\rho u$. Started in $(0,\sqrt{b_{\max}}]$, the flow stays in $(0,u(0)]\subseteq I$,
where it reads $\dot u=-\lambda_\rho u/\omega''(u)$ with $m\le\omega''(u)\le M$. The square $u^2$ is the residual
energy of the mode, defined with the learned filtration in the next section.
\end{enumerate}
\end{definition}

The quadratic potential $\omega=\tfrac12x^2$ is self-dual with $\kappa_\omega=1$ and gives the solvable model of Definition~\ref{def:solvable-model}.

\subsection{Stability Functions and the HN Filtration on the Mode Lattice}\label{sec:setting-hn}

A subset $S$ of $\Sigma_b$ is a \emph{block}. The Boolean lattice of blocks is the \emph{mode lattice}, finite when
the support is. The Harder--Narasimhan filtration of \citet{HN75} is recalled below in the lattice form of
\citet[\S4.2]{HKKP23} on the mode lattice. There it groups the modes by decreasing rate
(Proposition~\ref{prop:hn-flag}).

\begin{definition}[stability function, charge, weight, slope, phase and semistability]
\label{def:stability-function}\leantag{def:stability-function}
\definitionlist
\begin{enumerate}[label=(\roman*),leftmargin=2em,itemsep=1pt]
\item The \defterm{stability function} of the spectral data $(b,\lambda)$ is the additive map
\[
Z(S):=\sum_{\rho\in S} b_\rho\,(1+i\lambda_\rho)\in\mathbb C ,\qquad S\subseteq\Sigma_b\ \text{finite}.
\]
Its values on nonempty blocks lie in the open first quadrant, so it is a stability function in the sense of \citet[Def.~2.1]{Br07} on the
mode lattice. The value $Z(S)$ is the \defterm{central charge} of the block.
\item Its real part $\operatorname{Re}Z(S)=\sum_Sb_\rho$ is the \defterm{weight} of the block
and its imaginary part $\sum_Sb_\rho\lambda_\rho$ the \defterm{degree}.\footnote{The weight is the analog of the rank.} Their ratio
\[
\mu(S):=\frac{\operatorname{Im}Z(S)}{\operatorname{Re}Z(S)}=\frac{\sum_Sb_\rho\lambda_\rho}{\sum_Sb_\rho}
\]
is the \defterm{slope}, the mean rate weighted by spectral weight. The \defterm{phase} is
$\phi(S):=\arg Z(S)=\arctan\mu(S)\in(0,\tfrac\pi2)$. Bridgeland divides the phase by $\pi$ and writes
the charge of a bundle as $-\deg+i\operatorname{rk}$, the present convention turned by a quarter turn, with the same
order of phases \citep{Br07}.
\item A block $S$ is \defterm{semistable} when every nonempty $B\subseteq S$ has
$\phi(B)\le\phi(S)$. The empty block is semistable vacuously. Since $\arctan$ is increasing, this is $\mu(B)\le\mu(S)$, Mumford's slope semistability as in
\citet{HN75}.
\end{enumerate}
\end{definition}

\begin{remark}[slope order is rate order, and $Z$ is additive]
\label{rem:slope}\leantag{rem:slope}
The slope $\mu(S)$ is a weighted mean of the rates of $S$, so it lies between the least and the greatest rate present,
and strictly between them as soon as two distinct rates carry weight.
For disjoint blocks $\mu$ is a mediant: $\mu(S)<\mu(T)$ forces $\mu(S)<\mu(S\sqcup T)<\mu(T)$, the seesaw property
\citep{Ru97}. The strict bounds are the strict form of the seesaw.
The complex-number form of the seesaw is Lemma~\ref{lem:angle} (Appendix~\ref{app:proofs}). The only
structure of $Z$ used beyond the order of the slopes is additivity, $Z(S\sqcup T)=Z(S)+Z(T)$.
\end{remark}

\begin{definition}[Harder--Narasimhan filtration, its steps, factors and slices]
\label{def:hn}\leantag{def:hn}
\definitionlist
\begin{enumerate}[label=(\roman*),leftmargin=2em,itemsep=1pt]
\item A \defterm{Harder--Narasimhan filtration} of the mode lattice is a chain $\emptyset=V_0\subsetneq\cdots\allowbreak\subsetneq V_k=\Sigma_b$
whose \defterm{HN factors} $\mathrm{gr}_jV:=V_j\setminus V_{j-1}$ are semistable with strictly
decreasing phase, $\phi(\mathrm{gr}_1V)>\cdots>\phi(\mathrm{gr}_kV)$. The blocks $V_j$ are its \defterm{steps}.
\item For a rate value $c$ the \defterm{slice} $\Sigma_c:=\{\rho\in\Sigma_b:\lambda_\rho=c\}$, the rate-$c$ slice, is the set of modes
of one phase (Bridgeland's slicing). Two modes of equal rate have \defterm{degenerate rates}.
\item A \defterm{wall} is a locus in the space of stability functions where two phases coincide, across which
the HN filtration changes. It is distinct from the level crossing of \secref{sec:budget}, which is
an event on the generator.
\end{enumerate}
\end{definition}

\begin{theorem}[existence and uniqueness of the HN filtration, \citealpx{HN75,CJ23,HKKP23}{Ru97}]
\label{thm:hn}\leantag{thm:hn}
For the stability function of spectral data with finite support, the Harder--Narasimhan filtration of
Definition~\ref{def:hn} exists and is unique.
\end{theorem}

The unique filtration is the \emph{HN flag} of $Z$, also called its canonical flag \citep{Chen10}.
Proposition~\ref{prop:hn-flag}(i) proves it directly and computes the flag.
The formalization proves the theorem as stated, and it identifies the HN flag of the mode lattice with the canonical
filtration of the order-theoretic formalization of \citet{Yuan25}.%

\section{The Learned Filtration}\label{sec:filtration}\label{unit:filtration}
This section defines the object of the paper, the $\varepsilon$-learned filtration of a trajectory,
and the solvable model, whose learning times are explicit. It then computes the HN flag of the mode lattice from the
spectral data.

\subsection{Residual Energies, Learned Sets and Learning Times}\label{sec:filtration-learned}

\begin{definition}[residual energies, the $\varepsilon$-learned filtration and the tolerance conventions]
\label{def:learned-filtration}\leantag{def:learned-filtration}
Let the \defterm{residual trajectory} be a curve $u:[0,\infty)\to\mathcal H$ with $u(0)=f^\ast$. In \secref{sec:law} it is the Fenchel--Young residual of a training run. In the solvable model of \secref{sec:setting-solvable} it is the target minus the current predictor.
\begin{enumerate}[label=(\roman*),leftmargin=2em,itemsep=1pt]
\item Its \defterm{residual energies} are $e_\rho(t):=\|\Pi_\rho u(t)\|^2$, so $e_\rho(0)=b_\rho$.
\item For a \defterm{tolerance} $\varepsilon>0$ (absolute here and relative in clause (iii)) a mode is
\defterm{$\varepsilon$-learned} at time $t$ when $e_\rho(t)\le\varepsilon$. The \defterm{$\varepsilon$-learned set} is
\[
L_\varepsilon(t):=\{\rho\in\Sigma_b:\ e_\rho(t)\le\varepsilon\}.
\]
The \defterm{$\varepsilon$-learned filtration} is the family $t\mapsto L_\varepsilon(t)$, increasing in $t$ when the residual
energies are nonincreasing. Its graph is, informally, the
\defterm{learning staircase} (cf.\ \citealp{Abbe21}). The \defterm{$\varepsilon$-learning time} of a mode is
$t_\rho(\varepsilon):=\inf\{t\ge0:\ e_\rho(t)\le\varepsilon\}$, with $\inf\emptyset=\infty$.
\item In the \defterm{spectral-measure case} (\secref{sec:spectral}) let $G\succeq0$ be a self-adjoint operator, called the
generator, with spectral projections $E(d\lambda)$. The modes are replaced by the
\defterm{spectral measure} $\nu(B):=\|E(B)f^\ast\|^2$ of the target with respect to $G$. A Borel set $B$ of rates is \defterm{relatively}
$\varepsilon$-learned at time $t$ when $e_B(t)\le\varepsilon\,\nu(B)$, where $e_B(t):=\|E(B)u(t)\|^2$. The \defterm{cutoff rate} of
the relative convention is $s(t):=\log(1/\varepsilon)/(2t)$, the rate at which $e^{-2st}=\varepsilon$. The atomic case is
$\nu=\sum_\rho b_\rho\delta_{\lambda_\rho}$.
\item The third convention, the \defterm{excess-risk convention} (per-factor excess risk at most $\varepsilon$ in the loss's own divergence), is stated in
\secref{sec:risk} once the risk geometry exists. The absolute, the relative and this convention are the
\defterm{tolerance conventions}.
\end{enumerate}
\end{definition}

\subsection{The Solvable Model and the Tolerance Conventions}\label{sec:setting-solvable}

\begin{definition}[the solvable model]
\label{def:solvable-model}\leantag{def:solvable-model}
The residual trajectory is in the \defterm{solvable model} \citepx{AS20}{JGH18} when every residual energy decays
exponentially at twice its rate,
\begin{equation}
\label{eq:solvable-model}
e_\rho(t)=b_\rho\,e^{-2\lambda_\rho t}\qquad(\rho\in\Sigma_b,\ t\ge0).
\end{equation}
The $\varepsilon$-learning time of a mode of the support is then the closed form
\[
t_\rho(\varepsilon)=\frac{1}{2\lambda_\rho}\log\frac{b_\rho}{\varepsilon}\qquad(\varepsilon\le b_\rho).
\]
Here $(2\lambda_\rho)^{-1}$ is the mode's \defterm{relaxation time}. A mode is learned at $t$, that is $\rho\in L_\varepsilon(t)$,
exactly when $t_\rho(\varepsilon)\le t$.
\end{definition}

\begin{lemma}[derivation of the solvable model]
\label{lem:solvable-model}\leantag{lem:solvable-model}
Let $\dot u=-Gu$ on a finite-dimensional real inner-product space with $G$ symmetric, $u(0)=f^\ast$, and let
$\Pi_\rho$ be the eigenprojections of $G$ with eigenvalues $\lambda_\rho$. Then every spectral component $u_\rho:=\Pi_\rho u$ solves the
decoupled equation $\dot u_\rho=-\lambda_\rho u_\rho$. Its unique solution on every $[0,T]$ is
$u_\rho(t)=u_\rho(0)e^{-\lambda_\rho t}$, and $\|u_\rho(t)\|^2=\|\Pi_\rho f^\ast\|^2e^{-2\lambda_\rho t}$. The
eigenprojections are a grading. If $G$ is positive definite, the space with the grading $\{\Pi_\rho\}$, the target
$f^\ast$ and the rates $\lambda_\rho$ is a graded learning problem and \eqref{eq:solvable-model} holds exactly.
\end{lemma}
\begin{proof}
A vector splits into its part in the eigenspace of $\lambda_\rho$, which $G$ multiplies by $\lambda_\rho$, and its
part in the orthogonal complement, which the symmetric $G$ preserves. Hence $\Pi_\rho G=\lambda_\rho\Pi_\rho$, the
form of the spectral theorem that the proof uses. Applying $\Pi_\rho$ to the flow gives
$\dot u_\rho=-\lambda_\rho u_\rho$. The curve $e^{-\lambda_\rho t}\Pi_\rho f^\ast$ solves the same linear equation
from the same initial value, so it equals $u_\rho$ on $[0,T]$ by the uniqueness theorem for ordinary differential
equations. Taking the squared norm gives the energy law. The eigenprojections are idempotent, mutually orthogonal
because eigenspaces of distinct eigenvalues are orthogonal, symmetric, and they sum to the identity because the
eigenspaces span the space. With positive eigenvalues the energy law is \eqref{eq:solvable-model} for the spectral
data of the problem.
\end{proof}

For a linear predictor $f(x)=\langle w,\psi(x)\rangle$ with population second-moment operator
$C=\E[\psi\otimes\psi]$, target $f^\ast=\langle w^\ast,\psi\rangle$ and population square loss, gradient flow from
$w(0)=0$ is the equation of Lemma~\ref{lem:solvable-model} for $u=w^\ast-w$, with $G=C$,
$\lambda_\rho$ the eigenvalues of $C$ and $b_\rho=\|\Pi_\rho w^\ast\|^2$.

\begin{remark}[the absolute convention against the cutoff rate]
\label{rem:tolerance-regimes}\leantag{rem:tolerance-regimes}
In the solvable model with a finite nonempty support, put $b_{\min}:=\min_\rho b_\rho$ and $b_{\max}:=\max_\rho
b_\rho$, and let $s(t)$ be the cutoff rate of Definition~\ref{def:learned-filtration}(iii). For $t>0$ the absolute
condition $b_\rho e^{-2\lambda_\rho t}\le\varepsilon$ holds if and only if $\lambda_\rho\ge s(t)+\log b_\rho/(2t)$. Hence the
absolute $\varepsilon$-learned set lies between the rate superlevel sets $\{\rho:\lambda_\rho\ge c\}$ at
$c=s(t)+\log b_{\max}/(2t)$ and $c=s(t)+\log b_{\min}/(2t)$. These two levels differ by
$\log(b_{\max}/b_{\min})/(2t)\to0$ as $t\to\infty$, and each is within
$\max(\lvert\log b_{\min}\rvert,\lvert\log b_{\max}\rvert)/(2t)$ of $s(t)$.
\evidence{EV6}
\end{remark}

\subsection{The HN Flag of the Mode Lattice and the Polygon of a Flag}\label{sec:filtration-hnflag}

\begin{proposition}[the HN flag of the mode lattice]
\label{prop:hn-flag}\leantag{prop:hn-flag}
Let $(b,\lambda)$ be the spectral data of a graded learning problem with finite support $\Sigma_b$, and let
$\lambda^{(1)}>\cdots>\lambda^{(k)}$ be its distinct rate values.
\begin{enumerate}[label=(\roman*),leftmargin=2em,itemsep=1pt]
\item \emph{(Dichotomy and the HN flag as sets.)} A block is semistable if and only if all its modes share one rate.
The HN flag of $Z_{(b,\lambda)}$ has length $k$ and steps
\[
V_j=\{\rho\in\Sigma_b:\ \lambda_\rho\ge\lambda^{(j)}\}\qquad(j=1,\dots,k).
\]
The HN factors are the slices $\Sigma_{\lambda^{(j)}}$. Every HN filtration of the mode lattice equals this
chain as sets, not merely up to isomorphism.
\item \emph{(Cuts in a gap.)} A \emph{cut} is a real number $c$. If $c<c'$ and no rate value lies in the gap $(c,c')$, then
$\{\rho:\lambda_\rho>c\}=\{\rho:\lambda_\rho\ge c'\}$, which is $V_j$ when $c'=\lambda^{(j)}$. Every cut in a gap
produces the same step.
\end{enumerate}
\end{proposition}
\begin{proof}
\emph{(i)} A block of one rate $c$ has slope $c$, as does each of its nonempty sub-blocks, so it is semistable. If a
block $S$ meets two rates, let $c$ be the largest rate on $S$ and $B\subseteq S$ the modes of rate $c$. Then $\mu(B)=c$.
A mode of $S$ of smaller rate carries positive weight, so $\mu(S)<c$ by the strict seesaw of
Remark~\ref{rem:slope}. Hence $\phi(B)>\phi(S)$ and $S$ is not semistable. This is the dichotomy. The
displayed chain has single-rate factors of strictly decreasing slope $\lambda^{(j)}$, so it is an HN filtration. In any
HN filtration each factor is single-rate by the dichotomy, with the slope of that rate. The factors partition
$\Sigma_b$, so their slopes enumerate the rates of the support in decreasing order, which forces the steps. \emph{(ii)} If $\lambda_\rho>c$,
then $\lambda_\rho\ge c'$, because no rate value lies in $(c,c')$. Conversely $\lambda_\rho\ge c'>c$.
\end{proof}

\noindent The HN flag of the mode lattice is also called the rate flag, and the order of the modes by decreasing rate is the HN order.
What the
Harder--Narasimhan form adds to a sorting by rate is a characterization: the flag is the unique chain with semistable factors
of strictly decreasing slope (Theorem~\ref{thm:hn}). The flag asserts no order inside a
slice, it does not depend on the values of the weights, and the other flags a run can reach are compared with it in
the same lattice. The moment-map form of Proposition~\ref{prop:hn-flag} is in Appendix~\ref{app:dictionary}, under \emph{The moment map and geometric invariant theory}.

\begin{definition}[flags of blocks, the polygon of a flag and the HN polygon]
\label{def:polygon}\leantag{def:polygon}
Let the support be finite and nonempty. Write $V(c):=\{\rho\in\Sigma_b:\lambda_\rho\ge c\}$ for the rate superlevel
set at a cut $c$, so that
$V_j=V(\lambda^{(j)})$. In the indexing by slopes of \citet[Def.~1.4.5]{Andre09}, $V(c)$ is the step $F^{\ge c}$ of the
descending slope filtration.
\begin{enumerate}[label=(\roman*),leftmargin=2em,itemsep=1pt]
\item A \defterm{flag of blocks} is a chain $\emptyset=W_0\subsetneq W_1\subsetneq\cdots\subsetneq W_m=\Sigma_b$.
Its \defterm{steps} are the blocks $W_i$ and its \defterm{factors} the differences $W_i\setminus W_{i-1}$. A flag $\mathcal W$ \defterm{refines} a flag
$\mathcal W'$ when every step of $\mathcal W'$ is a step of $\mathcal W$. The \defterm{reached flag} of a run at a tolerance $\varepsilon$, for a run that learns every mode of the support at
some time, is
$\emptyset$ followed by the distinct nonempty sets $\{\rho\in\Sigma_b:t_\rho(\varepsilon)\le t\}$, $t\ge0$, in order
of time. These sets are its
$\varepsilon$-learned sets when the residual energies are continuous and nonincreasing (Definition~\ref{def:learned-filtration}).
A run \defterm{reaches} a flag at $\varepsilon$ when every nonempty step of the flag is an $\varepsilon$-learned set of the run at some time.
\item The \defterm{polygon of a flag} $\mathcal W=(W_i)_{i\le m}$ is the piecewise-linear path $P(\mathcal W)$ in the charge plane
through the charges $Z(W_0)=0,Z(W_1),\dots,Z(W_m)=Z(\Sigma_b)$ of its steps.\footnote{The polygon of a flag of \citet[Def.~1.4.15(1)]{Andre09} is the
convex hull of the region beneath this path, with rank in place of weight. The path is used here so that polygons are functions of
the weight.} The weights $\operatorname{Re}Z(W_i)$
increase strictly, so $P(\mathcal W)$ is the graph of a function $p_{\mathcal W}$ on $[0,\operatorname{Re}Z(\Sigma_b)]$.
The function is affine on each $[\operatorname{Re}Z(W_{i-1}),\operatorname{Re}Z(W_i)]$ with
$p_{\mathcal W}(\operatorname{Re}Z(W_i))=\operatorname{Im}Z(W_i)$. The $i$-th edge has slope $\mu(W_i\setminus W_{i-1})$
and horizontal length the weight of the factor. Polygons are compared pointwise: $P(\mathcal W)$ lies on or below
$P(\mathcal W')$ when $p_{\mathcal W}\le p_{\mathcal W'}$.
\item The \defterm{HN polygon} $P_{\mathrm{HN}}$ is the polygon of the HN flag (Definition~\ref{def:hn}), with
function $p_{\mathrm{HN}}$ and vertices the step charges $Z(V_j)$. Its edge lines are
\[
\ell_j(x):=\operatorname{Im}Z(V_j)+\lambda^{(j)}\bigl(x-\operatorname{Re}Z(V_j)\bigr)\qquad(1\le j\le k).
\]
Proposition~\ref{prop:polygon}(ii) shows that $p_{\mathrm{HN}}=\min_i\ell_i$, and that $\ell_j$ is the least of them on the $j$-th edge.
The edge slopes of $P_{\mathrm{HN}}$ are therefore the rates $\lambda^{(1)}>\cdots>\lambda^{(k)}$, and it is concave, as a minimum of
affine functions.
It is the Harder--Narasimhan polygon of \citet{Shatz77}, with weight in place of rank (\citealp[Def.~1.4.15(2)]{Andre09},
\citealp[\S5.1]{EKMZ18} and \citealp[\S1]{Yu18}).
\end{enumerate}
\end{definition}

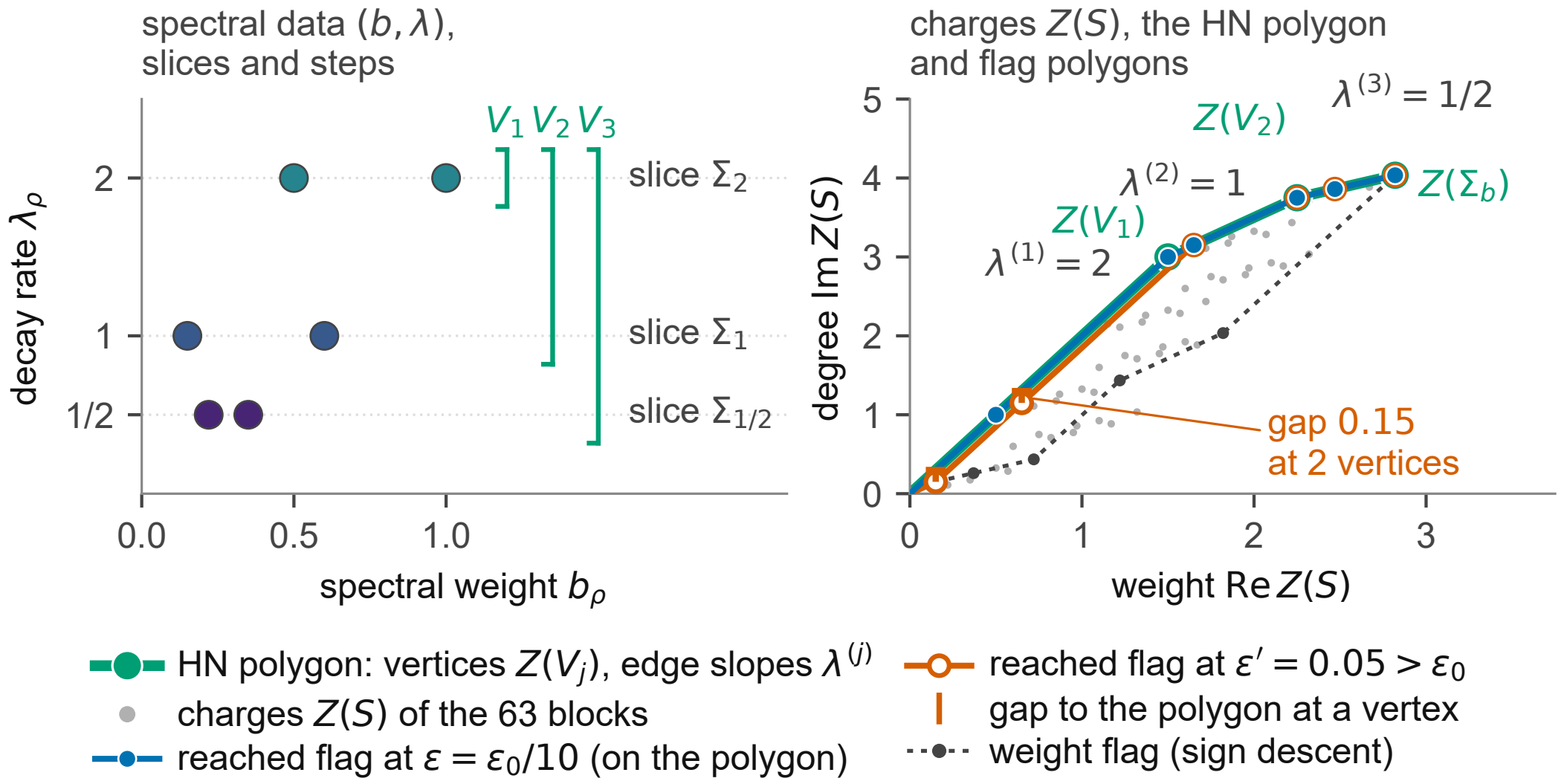
\rfigure{fig-lattice}{lattice}{A six-mode example: its spectral data $(b,\lambda)$ as points of the weight-rate plane with the slices and the
steps of the HN flag (left), and the charge plane, the degree $\operatorname{Im}Z(S)$ against the weight
$\operatorname{Re}Z(S)$, with the charges of the $63$ blocks, the HN polygon and the polygons of three flags
(right). Left: rates $2,1,\tfrac12$ (ratio $r=2$), weights $1,0.5\mid0.6,0.15\mid0.35,0.22$. The slices
$\Sigma_c$ are the rows of equal rate and the steps $V_1\subset V_2\subset V_3$ the rate superlevel sets
(Proposition~\ref{prop:hn-flag}(i)). Right: the HN polygon (green) runs through the step charges $Z(V_j)$, and
every charge lies on or below it (Proposition~\ref{prop:polygon}(ii)). The reached flag at
$\varepsilon=\varepsilon_0/10$ (blue) refines the HN flag and lies on the polygon. At
$\varepsilon'=0.05>\varepsilon_0$ (vermillion) it leaves the polygon at its first two vertices, by the gap
$b_\rho(\lambda^{(1)}-\lambda_\rho)=0.15$ (a tick). The weight flag of sign descent (dotted, lighter first) meets it at its
end-points only (Proposition~\ref{prop:polygon}(iii)). Here
$\varepsilon_0=(b_{\min}^{\,r}/b_{\max})^{1/(r-1)}=0.0225$.}

\begin{proposition}[the HN polygon dominates every flag polygon]
\label{prop:polygon}\leantag{prop:polygon}
Let the support be finite and nonempty, with the notation of Definition~\ref{def:polygon}.
\begin{enumerate}[label=(\roman*),leftmargin=2em,itemsep=1pt]
\item \emph{(Cut inequality.)} For every cut $c$ and every block $S$,
\[
\sum_{\rho\in S}b_\rho(\lambda_\rho-c)\ \le\ \sum_{\rho\in V(c)}b_\rho(\lambda_\rho-c).
\]
The difference of the two sides is
$\sum_{\rho\in V(c)\setminus S}b_\rho(\lambda_\rho-c)+\sum_{\rho\in S\setminus V(c)}b_\rho(c-\lambda_\rho)$.
Equality holds if and only if $\{\rho:\lambda_\rho>c\}\subseteq S\subseteq V(c)$.
\item \emph{(Domination and the gap.)} On $[\operatorname{Re}Z(V_{j-1}),\operatorname{Re}Z(V_j)]$ the HN polygon is the
edge line $\ell_j$, and $p_{\mathrm{HN}}=\min_i\ell_i$. Every charge lies on or below the HN polygon,
$\operatorname{Im}Z(S)\le p_{\mathrm{HN}}(\operatorname{Re}Z(S))$. When
$\operatorname{Re}Z(V_{j-1})\le\operatorname{Re}Z(S)\le\operatorname{Re}Z(V_j)$ the gap is, with $c=\lambda^{(j)}$,
\[
p_{\mathrm{HN}}(\operatorname{Re}Z(S))-\operatorname{Im}Z(S)
=\sum_{\rho\in V_j\setminus S}b_\rho(\lambda_\rho-c)+\sum_{\rho\in S\setminus V_j}b_\rho(c-\lambda_\rho),
\]
the \emph{inversion sum} of $S$ against the cut, over the modes of $V_j$ that $S$ omits and the modes outside $V_j$
that it contains, each weighted by its spectral weight and its rate distance to $c$.
Consequently $p_{\mathcal W}\le p_{\mathrm{HN}}$ for every flag $\mathcal W$: every flag polygon lies on or below the
HN polygon, with the same end-points.
\item \emph{(Equality.)} The charge $Z(S)$ lies on $P_{\mathrm{HN}}$ if and only if $V_{j-1}\subseteq S\subseteq V_j$ for some $j$, that is,
if and only if $S$ contains, with each of its modes, every faster mode. The equality $P(\mathcal W)=P_{\mathrm{HN}}$ holds if and only if $\mathcal W$ refines the
HN flag. The HN flag is thus the coarsest flag whose polygon is the HN polygon. At the charge of each step $V_j$ with $0<j<k$ the slope
of $P_{\mathrm{HN}}$ changes, from $\lambda^{(j)}$ to $\lambda^{(j+1)}$.
\end{enumerate}
\end{proposition}
\begin{proof}
The argument is Shatz's refinement argument for the Harder--Narasimhan polygon \citep[Thm.~2 and its
corollary]{Shatz77}, in the form of \citet[Prop.~1.4.18]{Andre09}. On the mode lattice it reduces to the cut inequality (i),
the weak-majorization form of the comparison of polygons \citep[\S4]{Yu18}.
\emph{(i)} The right side minus the left side equals
$\sum_{\rho\in V(c)\setminus S}b_\rho(\lambda_\rho-c)+\sum_{\rho\in S\setminus V(c)}b_\rho(c-\lambda_\rho)$, two sums of
nonnegative terms. The second sum vanishes if and only if $S\setminus V(c)=\emptyset$, every term there being strictly positive.
The first vanishes if and only if every $\rho\in V(c)\setminus S$ has $\lambda_\rho=c$. Together this is $\{\rho:\lambda_\rho>c\}\subseteq S\subseteq V(c)$.
\emph{(ii)} With $c=\lambda^{(j)}$ one has $V(c)=V_j$ and $\ell_j(x)=\sum_{\rho\in V_j}b_\rho(\lambda_\rho-c)+cx$. Then (i)
reads $\operatorname{Im}Z(S)\le\ell_j(\operatorname{Re}Z(S))$ for every $j$. Both end-points of the $j$-th edge of the HN polygon lie
on $\ell_j$, by the equality case of (i) at $c=\lambda^{(j)}$ for $S=V_{j-1}$ and $S=V_j$. For $i\ne j$ the affine
function $\ell_i-\ell_j$ is nonnegative at both ends of the edge, by (i) at $c=\lambda^{(i)}$, hence on the edge.
Therefore $p_{\mathrm{HN}}=\ell_j=\min_i\ell_i$ there. Hence
$\operatorname{Im}Z(S)\le\min_j\ell_j=p_{\mathrm{HN}}$ at $\operatorname{Re}Z(S)$. On the $j$-th edge
the difference computed in (i) is then the gap identity. A chord whose end-points lie on or
below an affine function lies on or below it. Therefore every edge of $P(\mathcal W)$ lies on or below every $\ell_j$, and thus on
or below $p_{\mathrm{HN}}$.
\emph{(iii)} Block: if $\operatorname{Im}Z(S)=p_{\mathrm{HN}}(\operatorname{Re}Z(S))=\ell_j(\operatorname{Re}Z(S))$ for a
minimizing edge $j$, equality holds in (i) at $c=\lambda^{(j)}$, that is, $V_{j-1}\subseteq S\subseteq V_j$. Conversely,
these inclusions give equality in (i), so $\operatorname{Im}Z(S)=\ell_j\ge p_{\mathrm{HN}}\ge\operatorname{Im}Z(S)$ at
$\operatorname{Re}Z(S)$. The inclusions for some $j$ say that $S$ contains, with each of its modes, every faster
mode: for nonempty $S$ take $\lambda^{(j)}$ the slowest rate of $S$. For $S=\emptyset$ take $j=1$. Flag: if $\mathcal W$ refines the HN flag, two consecutive steps $W_{i-1}\subsetneq W_i$ lie between the same two
consecutive HN steps, because every HN step is a step of $\mathcal W$. Their common cut is the slowest rate of the
factor $W_i\setminus W_{i-1}$. Consecutive
vertices and their chord then lie on one edge line, and $P(\mathcal W)=P_{\mathrm{HN}}$. Conversely, if
$P(\mathcal W)=P_{\mathrm{HN}}$, every step of $\mathcal W$ satisfies the block case. The steps $V_0$ and $V_k$ are $W_0$ and $W_m$. Fix $j$ with $0<j<k$ and take $i$ maximal with
$W_i\subseteq V_j$. Then $W_{i+1}$ contains a mode slower than $\lambda^{(j)}$, hence, by the block case, contains $V_j$.
If $W_i\neq V_j$, the chord from $Z(W_i)$ to $Z(W_{i+1})$ passes over the abscissa $\operatorname{Re}Z(V_j)$. Its left
end-point is on or below $\ell_j$ by (i). Its right end-point is strictly below $\ell_j$, since $W_{i+1}\not\subseteq V_j$
fails the equality case of (i) at $c=\lambda^{(j)}$. Thus the chord is strictly below
$\ell_j(\operatorname{Re}Z(V_j))=\operatorname{Im}Z(V_j)=p_{\mathrm{HN}}(\operatorname{Re}Z(V_j))$ there, a contradiction.
Hence $W_i=V_j$, and every $V_j$ is a step of $\mathcal W$.
\end{proof}

\noindent Figure~\ref{fig:lattice} draws the two propositions of this subsection on a six-mode example.

\subsection{Standing Assumptions}\label{sec:filtration-case}

Throughout the atomic theory the support is finite and nonempty, and the residual is in the solvable model
\eqref{eq:solvable-model} unless a statement names another flow. The distinct rate values are $\lambda^{(1)}>\cdots>\lambda^{(k)}>0$,
with rate-separation ratio
\[
r:=\min_{j<k}\ \lambda^{(j)}/\lambda^{(j+1)}\ >1 .
\]
When $k=1$ the minimum is over an empty set, and every $r>1$ is admitted.
Degenerate rates are admitted in every statement on a general support except Theorem~\ref{thm:weyl}(iv) (Remark~\ref{rem:degenerate-rates}).
The atomic theory of \secref{sec:atomic} is exact in this model. Sections~\ref{sec:law}--\ref{sec:budget} quantify how far a training run is from it.

\begin{remark}[countable support]
\label{rem:countable-support}\leantag{rem:countable-support}
For countable support with rates accumulating only at $0$ and
$\inf_\rho b_\rho=0$, the absolute convention declares the cofinite tail $\{\rho:b_\rho\le\varepsilon\}$ learned
at $t=0$. Every statement on the solvable model then holds on each finite truncation of the support. The spectral-measure case of
\secref{sec:spectral} is the general form.
\end{remark}

\rfpart{Theory}
Part II proves the six main results, exactly in the solvable model and within a measured budget for a training run.
\secref{sec:atomic} and \secref{sec:spectral} treat the solvable model. \secref{sec:law} and \secref{sec:budget} carry the atomic theory to a training run. \secref{sec:risk} decomposes the excess risk along the flag. The identification theorem uses Sections~\ref{sec:atomic}, \ref{sec:law} and~\ref{sec:budget} alone, so \secref{sec:spectral} can be passed over on the way to it.
\section{The Atomic Theory}\label{sec:atomic}\label{unit:atomic}
In the solvable model with finitely many modes, this section answers four questions about the HN flag of
the spectral data. The threshold theorem and the reachability criterion say at which
tolerances the run reaches it. Potential-invariance gives a class of optimizers that preserve it at a smaller
threshold, the mirror flows of per-mode potentials whose condition number is below the rate separation. Sign descent
selects the weight flag instead.
Functoriality and persistence within the Weyl radius say which changes of the problem preserve it. The energy
characterization says what singles it out.

\subsection{The Threshold Theorem}\label{sec:atomic-threshold}

\begin{trunktheorem}{thm:threshold}
\label{thm:threshold}\leantag{thm:threshold}
Under the standing assumptions of \secref{sec:filtration-case}, with spectral data $(b,\lambda)$, let
$b_{\min}$ and $b_{\max}$ be the extreme spectral weights on the support. The threshold is
\[
\varepsilon_0:=\Bigl(\frac{b_{\min}^{\,r}}{b_{\max}}\Bigr)^{1/(r-1)}\ \le b_{\min}.
\]
For a tolerance $\varepsilon\le b_{\min}$ the completion time of the $j$-th HN factor is
\[
\tau_j:=\max_{\rho\in\Sigma_{\lambda^{(j)}}}t_\rho(\varepsilon)=\frac{1}{2\lambda^{(j)}}\log\frac{b^{(j)}_{\max}}{\varepsilon},
\]
with $b^{(j)}_{\max}$ the largest weight in the slice. Then every tolerance $\varepsilon<\varepsilon_0$ has
$L_\varepsilon(\tau_j)=V_j$ for every $j$ and $\tau_1<\cdots<\tau_k$, and the reached flag does not depend on
$\varepsilon$. The threshold is sharp: if a mode carrying $b_{\max}$ has rate exactly $r$ times that of a mode carrying
$b_{\min}$, as on two-mode data whose faster mode is no lighter, then at every tolerance $\varepsilon\ge\varepsilon_0$ the slower mode is learned no
later than the faster one, and the step of the HN flag at the faster rate is not a learned set at any time.
\evidence{EV1, EG1}%
\end{trunktheorem}
\noindent The dynamics therefore reaches the HN flag step by step (Figure~\ref{fig:learned-filtration}). Above the
threshold a light slow mode can cross the tolerance before a heavy fast one.

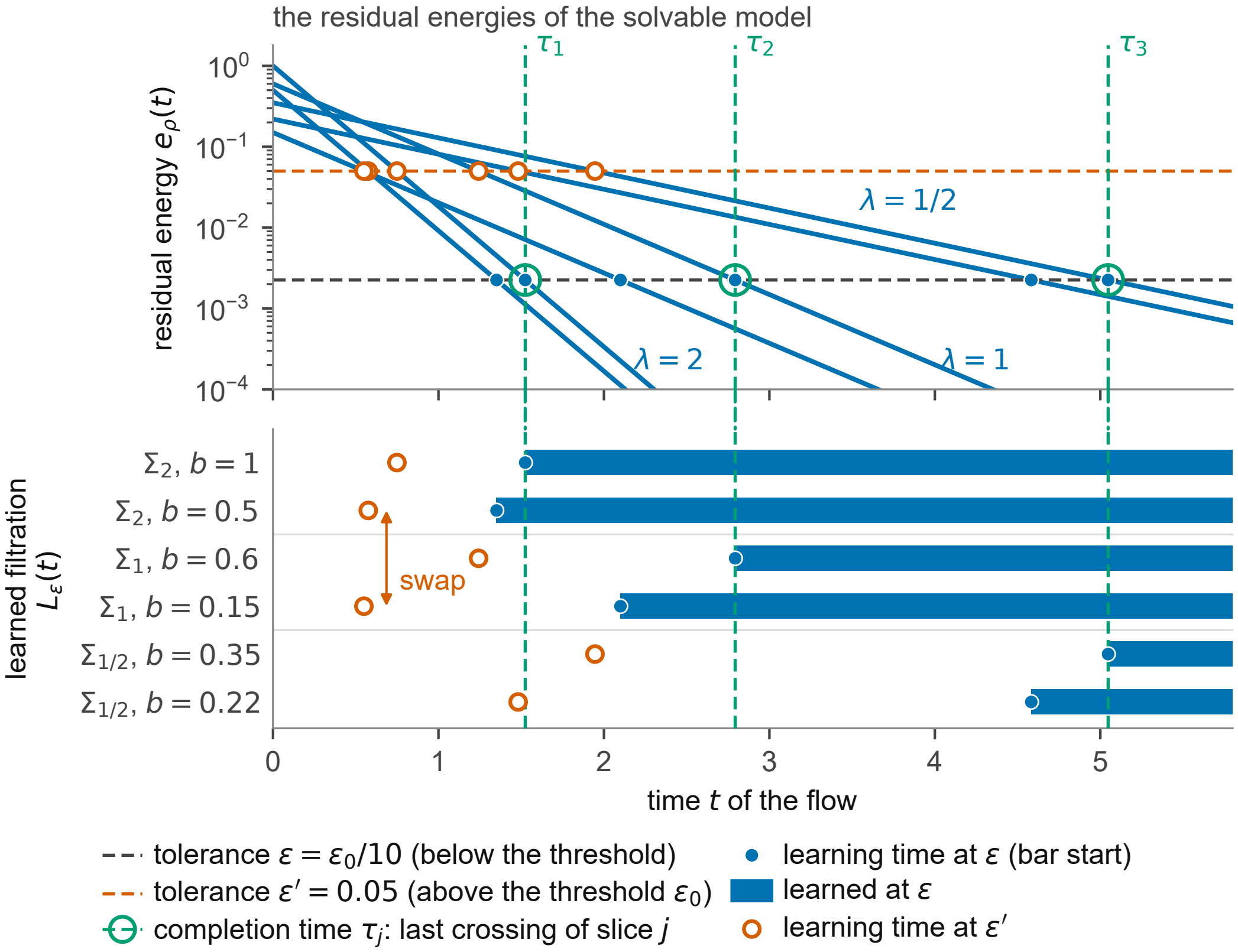
\rfigure{fig-learned-filtration}{learned-filtration}{The residual energies in the solvable model of the six-mode example of
Figure~\ref{fig:lattice}
against the time $t$, with tolerances below and above the threshold
(top), and, on the same time axis, the learned filtration as a staircase of bars, one row per mode (bottom).
Top: on a logarithmic energy axis the residual energies are lines of
slope $-2\lambda_\rho$, a tolerance is a horizontal line, and the crossings are the learning times
$t_\rho(\varepsilon)$. Bottom: each bar starts under the crossing that
defines it. The completion time $\tau_j$ of slice $j$, its last crossing (ringed), runs through both panels: at
$\varepsilon=\varepsilon_0/10$ (blue learning times) the slices complete in rate order and the learned set at $\tau_j$ is the
step $V_j$ (Theorem~\ref{thm:threshold}). At $\varepsilon'=0.05>\varepsilon_0$ (vermillion) the lightest
mode of the second slice enters before the first slice completes, and the learned set is not a step of the flag.}

The threshold, its sharpness and the independence of the reached flag from the tolerance below it are new. Below the threshold the modes of larger rate are learned first, which is the solvable-model form of
spectral bias. The threshold rises to $b_{\min}$ as the rates separate and falls as two rates
approach one another or as the weights spread.

\smallskip
\begin{proof}
A mode of the $j$-th slice enters the learned set at
\[
t_\rho=\frac{1}{2\lambda^{(j)}}\log\frac{b_\rho}{\varepsilon}\in
\Bigl[\frac{1}{2\lambda^{(j)}}\log\frac{b_{\min}}{\varepsilon},\ \frac{1}{2\lambda^{(j)}}\log\frac{b_{\max}}{\varepsilon}\Bigr].
\]
The condition $\varepsilon<\varepsilon_0$ is equivalent to
$\log(b_{\max}/\varepsilon)<r\log(b_{\min}/\varepsilon)$. At $\varepsilon=b_{\min}$ the right side vanishes and the inequality fails, so $\varepsilon_0\le b_{\min}$.
Rate values $v>w$ have $v\ge rw$, because the value next above $w$ is at least $rw$ and at most $v$. Two modes with
$\lambda_\rho>\lambda_\sigma$ therefore have
$t_\rho\le\log(b_{\max}/\varepsilon)/(2\lambda_\rho)<r\log(b_{\min}/\varepsilon)/(2\lambda_\rho)
\le\log(b_{\min}/\varepsilon)/(2\lambda_\sigma)\le t_\sigma$.
Hence $\tau_1<\cdots<\tau_k$, and at $\tau_j$ exactly the modes of rate at least $\lambda^{(j)}$ have entered. Within a
slice the learning time increases with the weight, which gives the closed form of $\tau_j$. The order of the learning
times, by decreasing rate and within a rate by increasing weight, does not involve $\varepsilon$, and the reached flag
depends on the learning times through their order alone. For sharpness the reverse inequality gives
$t_\sigma\le t_\rho$ at every $\varepsilon_0\le\varepsilon\le b_{\min}$ for the faster mode $\rho$ and the slower mode $\sigma$ of the
statement, $t_\sigma=0$ above $b_{\min}$, and the step of the HN flag at the faster rate contains $\rho$ and not $\sigma$.
\end{proof}

\begin{proposition}[reachability criterion]
\label{prop:reachability}\leantag{prop:reachability}
Let $(b,\lambda)$ and $\varepsilon_0$ be as in Theorem~\ref{thm:threshold}, and say that a flag \emph{coarsens} another
when the other refines it. \emph{(i)} For $\varepsilon<\varepsilon_0$ every step of the rate flag, hence every step of
every coarsening of it, is an $\varepsilon$-learned set at some time. \emph{(ii)} If a block $W$ contains a mode $\sigma$
and omits a mode $\rho$ with $\lambda_\rho>\lambda_\sigma$, an \emph{inversion}, then $W$ is not an $\varepsilon$-learned set at any time once
$\varepsilon<\varepsilon_0(\lambda_\rho/\lambda_\sigma)$, the threshold of Theorem~\ref{thm:threshold} computed at the
pair's rate ratio.
\evidence{EV1}
\end{proposition}
\begin{proof}
Clause (i) is Theorem~\ref{thm:threshold}. For (ii), below the pairwise threshold $\rho$ enters before $\sigma$, so no
learned set contains $\sigma$ without $\rho$.
\end{proof}
\noindent Consequently a flag coarsens the rate flag if and only if, at every weight profile on the support,
$L_\varepsilon$ reaches it for all sufficiently small $\varepsilon$. The tolerance depends on the weights through
$b_{\min}$ and $b_{\max}$ alone. A coarsening is reached by (i), and a flag with an inversion is not, by (ii).
A flag without inversion that splits a slice is reached at the weight profiles whose weights are ordered along the
split, and at no tolerance at a profile in which the omitted mode is no heavier than the contained one. The rate flag
is thus the finest flag reached for all possible weights.

\subsection{Invariance under the Mirror Potential and the Optimizer's Selection}\label{sec:atomic-invariance}

\begin{proposition}[the rate flag under per-mode potentials]
\label{prop:potential-invariance}\leantag{prop:potential-invariance}
Let each mode of the support follow the mirror flow of a per-mode potential $\omega_\rho$ with common constants
$(m,M)$ (Definition~\ref{def:per-mode-mirror-potential}), started at $u_\rho(0)=\sqrt{b_\rho}$, and put $\kappa_\omega=M/m$. If $r>\kappa_\omega$
then for every $\varepsilon<\varepsilon_0(r/\kappa_\omega)$ (the threshold of Theorem~\ref{thm:threshold} with $r$
replaced by $r/\kappa_\omega$) and every rate value $c=\lambda^{(j)}$ of the support,
\[
\bigl\{\rho:\ u_\rho\bigl(T_c\bigr)^2\le\varepsilon\bigr\}=V_j ,\qquad T_c:=\frac{M}{2c}\log\frac{b_{\max}}{\varepsilon},
\]
and the learning times factor as $t_\rho(\varepsilon)=\lambda_\rho^{-1}F_\rho(b_\rho,\varepsilon)$ with
$F_\rho(b,\varepsilon):=\int_{\sqrt\varepsilon}^{\sqrt b}\omega_\rho''(x)\,x^{-1}\,dx$, where
$\tfrac m2\log(b/\varepsilon)\le F_\rho(b,\varepsilon)\le\tfrac M2\log(b/\varepsilon)$ for
$0<\varepsilon\le b\le b_{\max}$. The learned filtration
therefore reaches the rate flag for every potential in the class.
\evidence{EV1, EV3}%
\end{proposition}
\begin{proof}
The proof is by two-sided comparison of scalar ODEs (Gr\"onwall's inequality). The amplitude started at $\sqrt{b_\rho}$ stays in $(0,\sqrt{b_\rho}]\subseteq I$
(Definition~\ref{def:per-mode-mirror-potential}(ii)). It cannot cross $\sqrt{b_\rho}$ upward, because its derivative there is
negative. It cannot reach $0$, because up to a first zero $\dot u\ge-(\lambda/m)u$ and hence
$u(t)\ge u(0)e^{-\lambda t/m}$. From $\omega''(u)\dot u=-\lambda u$ and
$m\le\omega''\le M$, every potential in the class is squeezed between
the two exponentials, $e^{-2\lambda_\rho t/m}\le u_\rho(t)^2/u_\rho(0)^2\le e^{-2\lambda_\rho t/M}$. Separating
variables, by the substitution $x=u_\rho(s)$, gives
$\lambda_\rho t=\int_{u_\rho(t)}^{\sqrt{b_\rho}}\omega_\rho''(x)\,x^{-1}\,dx$. The right side decreases strictly in
$u_\rho(t)$, so that $u_\rho(t)^2\le\varepsilon$ exactly when $t\ge\lambda_\rho^{-1}F_\rho(b_\rho,\varepsilon)$. The
bounds compare the integrand with $m/x$ and $M/x$. By the upper envelope every mode of rate at least $c$ has $u_\rho(T_c)^2\le b_{\max}e^{-2cT_c/M}=\varepsilon$. By the
lower envelope a mode of rate $\lambda_\sigma<c$, hence $\lambda_\sigma\le c/r$, has
$u_\sigma(T_c)^2\ge b_{\min}e^{-2cT_c/(rm)}$, which exceeds $\varepsilon$ exactly when
$\log(b_{\max}/\varepsilon)<(r/\kappa_\omega)\log(b_{\min}/\varepsilon)$, that is, $\varepsilon<\varepsilon_0(r/\kappa_\omega)$.
At any time a learned mode $\sigma$ has $t\ge(m/2\lambda_\sigma)\log(b_\sigma/\varepsilon)$ by its lower
envelope. Under the same condition this time exceeds $(M/2\lambda_\rho)\log(b_\rho/\varepsilon)$ for every faster mode
$\rho$, which is then learned by its upper envelope. Every learned set is therefore closed under faster modes.
\end{proof}

\noindent The quadratic potential recovers Theorem~\ref{thm:threshold} exactly.\ The incremental-learning mechanism of \citet{BPV26}, general across mirror flows started near the boundary of the domain, corresponds to $\kappa_\omega=\infty$. There the order depends on the potential through its domain.

\begin{proposition}[nonseparable potentials with commuting Hessian]
\label{prop:commuting}\leantag{prop:commuting}
Let $\Phi$ be $C^2$ with $mI\preceq\nabla^2\Phi(w(t))\preceq MI$ along the trajectory, $0<m\le M$, and let the
mirror flow $\tfrac d{dt}\nabla\Phi(w)=-\nabla\mathcal L(w)$ descend
the quadratic loss $\tfrac12\langle w-w^\ast,G_0(w-w^\ast)\rangle$ with $G_0=\sum_\rho\lambda_\rho\Pi_\rho$ from
$w(0)=0$. If $\nabla^2\Phi(w(t))$ commutes with every $\Pi_\rho$ along the trajectory, then each residual energy
obeys $b_\rho e^{-2\lambda_\rho t/m}\le e_\rho(t)\le b_\rho e^{-2\lambda_\rho t/M}$, and the bounds
$\tfrac m{2\lambda_\rho}\log(b_\rho/\varepsilon)\le t_\rho(\varepsilon)\le\tfrac M{2\lambda_\rho}\log(b_\rho/\varepsilon)$
hold for $\varepsilon\le b_\rho$. If moreover $r>\kappa_\Phi:=M/m$, the display of
Proposition~\ref{prop:potential-invariance} holds for every $\varepsilon<\varepsilon_0(r/\kappa_\Phi)$. The factorization of the learning times through a function that is free of the rates
is not claimed: the Hessian along the trajectory can depend on every coordinate. The blockwise-radial family
$\Phi(w)=\sum_\rho\varphi_\rho(\|\Pi_\rho w\|^2)$ with $\varphi_\rho$ of class $C^2$ satisfies the commutation
hypothesis identically. Its Hessian
$\sum_\rho\bigl(2\varphi_\rho'\,\Pi_\rho+4\varphi_\rho''\,(\Pi_\rho w)\langle\Pi_\rho w,\cdot\rangle\bigr)$, with
$\varphi_\rho'$ and $\varphi_\rho''$ evaluated at $\|\Pi_\rho w\|^2$, is symmetric and commutes with every $\Pi_\sigma$
at every $w$.
\evidence{EG1}
\end{proposition}
\begin{proof}
By the chain rule $\nabla^2\Phi(w)\dot u=-G_0u$ for the residual $u=w^\ast-w$. Apply $\Pi_\rho$ and the commutation
hypothesis: $B\Pi_\rho\dot u=-\lambda_\rho\Pi_\rho u$ with $B=\nabla^2\Phi(w)$. A symmetric $B$ with
$mI\preceq B\preceq MI$ satisfies $m\langle Bx,x\rangle\le\|Bx\|^2\le M\langle Bx,x\rangle$ for every $x$. With
$x=\Pi_\rho\dot u$ this reads
\[
-(2\lambda_\rho/m)\,e_\rho\le\dot e_\rho=2\langle\Pi_\rho u,\Pi_\rho\dot u\rangle\le-(2\lambda_\rho/M)\,e_\rho ,
\]
and Gr\"onwall's inequality on both sides gives the envelopes. The bounds on the learning times follow from the
envelopes, and under $r>\kappa_\Phi$ and $\varepsilon<\varepsilon_0(r/\kappa_\Phi)$ so does the display at $T_c$, as in the
proof of Proposition~\ref{prop:potential-invariance}. The Hessian is not
inverted. For the blockwise-radial family the gradient is
$\nabla\Phi(w)=\sum_\rho2\varphi_\rho'\,\Pi_\rho w$ and its derivative is the Hessian of the statement, by the
chain rule and $\langle\Pi_\rho w,\Pi_\rho x\rangle=\langle\Pi_\rho w,x\rangle$. In
$\Pi_\sigma\nabla^2\Phi(w)x$ and in $\nabla^2\Phi(w)\Pi_\sigma x$ only the summand $\rho=\sigma$ remains, because
the $\Pi_\rho$ are self-adjoint, idempotent and mutually orthogonal.
\end{proof}

\begin{proposition}[the two-mode quadratic criterion]
\label{prop:quadratic-criterion}\leantag{prop:quadratic-criterion}
Let $G_0=\operatorname{diag}(\lambda_1,\lambda_2)$ with $\lambda_1>\lambda_2>0$ and $\Phi(w)=\tfrac12\langle
w,Aw\rangle$ with $A=\bigl(\begin{smallmatrix}a&d\\d&c\end{smallmatrix}\bigr)$ positive definite with $d\ne0$, in the mirror flow of Proposition~\ref{prop:commuting}.
Let
$\mu_{\min}$ be the smallest eigenvalue of $A^{-1}G_0$ with eigenvector $z$, and let
$\langle z,G_0w^\ast\rangle\ne0$, that is, let the target have a nonzero component on $z$. Then
$z_1,z_2\ne0$,
$\lambda_1-\mu_{\min}a>0$, $\lambda_2-\mu_{\min}c>0$ and $z_1^2(\lambda_1-\mu_{\min}a)=z_2^2(\lambda_2-\mu_{\min}c)$.
If $\mu_{\min}(a-c)<\lambda_1-\lambda_2$, then the residual energies $e_i(t)=(w_i^\ast-w_i(t))^2$ satisfy
$e_1(t)<e_2(t)$ for all large $t$, the order of the rates. If the reverse strict inequality holds, then
$e_2(t)<e_1(t)$ for all large $t$, the inverted order. If the amplitude $w_i^\ast-w_i(t)$ of the
mode with the larger energy has no zero on $[0,\infty)$, the learning times $t_i(\varepsilon)$ follow the same order
for every small $\varepsilon$. The first inequality holds when
$a/c<\lambda_1/\lambda_2$, in particular when $\operatorname{cond}(A)<\lambda_1/\lambda_2$, and when $a=c$.
Off-diagonal mixing alone does not invert the order of the energies at large times.
\evidence{EV7}
\end{proposition}
\proofinappendix

Within the commuting class
the condition $r>\kappa_\Phi$ of Proposition~\ref{prop:commuting} cannot be improved. For
$\Phi(w)=\tfrac12\sum_\rho\gamma_\rho\|\Pi_\rho w\|^2$ the residual energies are $b_\rho e^{-2\lambda_\rho t/\gamma_\rho}$.
With $\gamma_\rho=M$ on a mode of rate $r\lambda$ and $\gamma_\sigma=m$ on a mode of rate $\lambda$, the two energies decay
at one rate when $r=\kappa_\Phi$. At every tolerance $\varepsilon\le b_{\max}$ both modes are then learned at the time $T_c$ of the faster
rate, so the learned set there is not the step of the HN flag at that rate.

The hypothesis on the zeros in Proposition~\ref{prop:quadratic-criterion} cannot be dropped. An amplitude can change
sign. Its energy then vanishes at a finite time, and its learning time stays bounded as $\varepsilon\to0$. For
$\lambda=(2,1)$, $a=c=1$, $d=\tfrac12$ and $w^\ast=(1,-\tfrac15)$, the energies are in the order of the rates at large
times, since $a=c$. The second amplitude vanishes at $t\approx0.17$, while the learning time of the first mode grows
without bound. The second mode is therefore learned first at every small tolerance.

\begin{remark}[scope of the potential apparatus]
\label{rem:potential-scope}
For a general smooth uniformly convex potential with Lipschitz Hessian
the order of the residual energies at large times is conjectured to be that of the osculating quadratic at the target, with matrix $A_\ast=\nabla^2\Phi(w^\ast)$, to
which Proposition~\ref{prop:quadratic-criterion} then applies. The multi-mode form of the criterion, the component order
of the slow generalized eigenvector of the pencil $(G_0,A_\ast)$, is conjectured as well and untested. \expref{EV7} tests the first on a three-class instance of two modes. The predicted order holds on every cell, and \expref{EV7} fails two checks of another statement.\ The state-dependent rich-regime case is listed among the open problems of \secref{sec:discussion}.%
\evidence{EV7}
\end{remark}

\noindent Steepest descent in $\ell^\infty$ is sign gradient descent \citepx{BernsteinNewhouse24}{Bernstein18,BPL20,Lion23}.
\begin{lemma}[sign descent]
\label{lem:sign}\leantag{lem:sign}
Let the loss be the diagonal quadratic $\tfrac12\sum_\rho\lambda_\rho u_\rho^2$ with $\lambda_\rho>0$ and
$u_\rho(0)^2=b_\rho$. Under sign gradient descent $\dot u_\rho=-\operatorname{sign}(u_\rho)$, so
$|u_\rho(t)|=(\sqrt{b_\rho}-t)_+$. The amplitude vanishes exactly from $t=\sqrt{b_\rho}$ on, and its
$\varepsilon$-learning time is $\sqrt{b_\rho}-\sqrt\varepsilon$ for $\varepsilon\le b_\rho$. Both are in order of weight and independent of the rates.
\evidence{EV5}
\end{lemma}
\begin{proof}
The gradient component is $\lambda_\rho u_\rho$ with $\lambda_\rho>0$, so its sign is that of $u_\rho$ and
$\dot u_\rho=-\operatorname{sign}(u_\rho)$, read as a right derivative of a continuous function. The closed form
$\lvert u_\rho(t)\rvert=(\sqrt{b_\rho}-t)_+$, with the sign of $u_\rho(0)$, solves the equation from $u_\rho(0)^2=b_\rho$,
with right derivative $0=-\operatorname{sign}0$ from that time on. It is the only solution: the squared
distance of two solutions has a nonpositive right derivative, because the sign is nondecreasing. Both times are read
off from $\lvert u_\rho(t)\rvert^2\le\varepsilon$, which holds exactly when $t\ge\sqrt{b_\rho}-\sqrt\varepsilon$.
\end{proof}

\begin{corollary}[sign descent reaches the weight flag]
\label{cor:weight-flag}\leantag{cor:weight-flag}
Let the loss and the flow be those of Lemma~\ref{lem:sign}. Every mode has vanished from
$t=\sqrt{b_{\max}}$ on. The following two hold when the tolerance is below every weight larger than $b_{\min}$, and only then. Of two modes
of different weights, the lighter is learned strictly earlier. The reached
flag is the weight flag, the chain of the weight sublevel sets with the smaller weights first, whatever the rates.
\evidence{EV5}
\end{corollary}
\begin{proof}
By Lemma~\ref{lem:sign} the energy of a mode is at most $\varepsilon$ exactly from
$(\sqrt{b_\rho}-\sqrt\varepsilon)_+$ on, so this is its $\varepsilon$-learning time. For $b_\rho<b_\sigma$ it is
strictly smaller than that of $\sigma$ exactly when $\varepsilon<b_\sigma$. Since $u_\rho(t)=0$ for
$t\ge\sqrt{b_\rho}$, every mode has vanished at $t=\sqrt{b_{\max}}$. The $\varepsilon$-learned set at a time $t\ge0$
is $\{\rho:\ b_\rho\le(t+\sqrt\varepsilon)^2\}$, so the learned sets are the weight sublevel sets at the levels
$\beta\ge\varepsilon$. The sublevel set at a level $b_{\min}\le\beta<\varepsilon$ is one of them exactly when no
weight lies in $(\beta,\varepsilon]$, and this holds at every such level exactly when $\varepsilon$ is below every
weight above $b_{\min}$. A lower level gives the empty block. The learned filtration is then the chain of weight
sublevel sets whatever the rates.
\end{proof}
\noindent Below their thresholds gradient flow (Theorem~\ref{thm:threshold}) and the mirror flows of
Proposition~\ref{prop:potential-invariance} reach the rate flag, and sign descent reaches the weight flag. The optimizer therefore
selects which flag of the spectral data is reached.\ The rate-blindness of sign descent against the rate-weighting of gradient flow has its
analog for class frequencies in \citet[Thm.~3]{Kunstner24}. The $\ell^\infty$ premise is that of \citet[Prop.~2]{BernsteinNewhouse24}. The
identification of the sign-descent order as the weight flag and its interpretation as a selection are new.

\begin{remark}[sign descent as a flow of its own data]
\label{rem:sign-data}\leantag{rem:sign-data}
Where $u_\rho\neq0$, the sign flow of Lemma~\ref{lem:sign} is $\dot u_\rho=-\lvert u_\rho\rvert^{-1}u_\rho$, a flow
of the mode with the rate $\lvert u_\rho\rvert^{-1}$. At the start this rate is $b_\rho^{-1/2}$. For every level
$c>0$ the rate superlevel set of the spectral data $(b,b^{-1/2})$ is the weight sublevel set at the level $c^{-2}$,
and the weight sublevel set at a level $\beta>0$ is their rate superlevel set at the level $\beta^{-1/2}$.
\end{remark}
\noindent By Proposition~\ref{prop:hn-flag}(i) the weight flag is therefore the HN flag of the data
$(b,b^{-1/2})$. In this sense sign descent changes the rates and not the construction. Its rates change along the
flow, so Theorem~\ref{thm:threshold} does not apply to them, and Corollary~\ref{cor:weight-flag} is proved from the
closed form.

\begin{remark}[the polygon of the learned filtration]
\label{rem:polygon}\leantag{rem:polygon}
Below the threshold every step of the HN flag is the $\varepsilon$-learned set at its completion time
(Theorem~\ref{thm:threshold}), so the reached flag refines the HN flag
and its polygon is the HN polygon (Proposition~\ref{prop:polygon}(iii)), for every $\varepsilon<\varepsilon_0$. Every
$\varepsilon$-learned set then contains, with each mode, every faster mode. At any tolerance and for any run the
reached flag's polygon lies on or below the HN polygon. It equals it if and only if the reached flag refines the HN
flag. This covers $\varepsilon\ge\varepsilon_0$ and sign descent, whose reached flag at a tolerance below every weight
is the weight flag (Corollary~\ref{cor:weight-flag}). The gap at a learned set is the inversion sum of Proposition~\ref{prop:polygon}(ii),
a function of the set and of $(b,\lambda)$.
\end{remark}
\noindent The first sentence of the remark holds for every mirror potential within the constants, below the potential's
threshold (Proposition~\ref{prop:potential-invariance}). For the weight flag the gap vanishes at every learned set if and only if every
faster mode is at most as heavy as every slower one. The weight flag refines the HN flag, and so has the HN polygon,
if and only if every faster mode is strictly lighter than every slower one (Corollary~\ref{cor:weight-flag}).

\subsection{Functoriality and Persistence}\label{sec:atomic-functoriality}
This subsection changes the problem: by a
relabeling of the modes, by a restriction to a block, and by a perturbation of the generator.

\begin{definition}[morphisms]
\label{def:morphism}\leantag{def:morphism}
\definitionlist
\begin{enumerate}[label=(\roman*),leftmargin=2em,itemsep=1pt]
\item An \defterm{isomorphism} from the spectral data $(b,\lambda)$ to $(b',\lambda')$ is a bijection $\sigma$ of
mode indices with $b'_{\sigma(\rho)}=b_\rho$ and $\lambda'_{\sigma(\rho)}=\lambda_\rho$.
\item A \defterm{sub-problem embedding} is the restriction of the spectral data to a block of modes.
\end{enumerate}
\end{definition}
\noindent On the graded Hilbert space an isomorphism is given by a unitary $T$ with $T\Pi_\rho T^\ast=\Pi'_{\sigma(\rho)}$
and $Tf^\ast=g^\ast$, the target of the second problem. A sub-problem embedding is given by a graded isometry onto a block of the target, with $Tf^\ast$ the
block projection of the ambient target. Of these maps, the spectral data retain only the index bijection $\sigma$ and the restriction to the block.

\begin{proposition}[functoriality]
\label{prop:functoriality}\leantag{prop:functoriality}
An isomorphism preserves the stability function, the phases and semistability of every block, and carries the HN
flag of the source onto that of the target exactly. In the solvable model it carries the $\varepsilon$-learned
filtration onto the $\varepsilon$-learned filtration for every $\varepsilon$. Under a sub-problem embedding the HN
flag of the source is the restriction of the ambient flag to its block (Proposition~\ref{prop:hn-flag}(ii)). The HN flag
is therefore an invariant of the isomorphism class of the problem.
\end{proposition}
\begin{proof}
By definition $b'\circ\sigma=b$ and $\lambda'\circ\sigma=\lambda$, so $Z$, the phases and the semistability inequalities are transported
verbatim. The rate values and their order are the same for the two problems, so the steps
$V_j=\{\lambda\ge\lambda^{(j)}\}$ correspond under $\sigma$. The closed form \eqref{eq:solvable-model}
depends only on $(b_\rho,\lambda_\rho)$, so the learning times match. Under a sub-problem embedding the cut
$\{\lambda\ge c\}$ at a rate value $c$ of the block is the HN step of the block at $c$ and the trace of the ambient
HN step at $c$.
\end{proof}
\noindent This is the mode-lattice case of the functoriality of slope filtrations \citep[Def.~1.4.5,
Thm.~1.4.7]{Andre09}, restricted to isomorphisms and block embeddings.

\begin{theorem}[persistence within the Weyl radius]
\label{thm:weyl}\leantag{thm:weyl}
Let the distinct rate values of the support, together with the spectrum outside the support, be pairwise
separated by at least $g>0$, and let the \defterm{Weyl radius} be $r_W:=g/2$, half the Davis--Kahan eigengap (half the isolation distance of
perturbation theory, \citealp{Kato}).
Let $G=\operatorname{diag}(\lambda)$ be the frozen generator and $G_s=G+s\,\Xi$ a symmetric perturbation with
$|s|\,\|\Xi\|<r_W$. Write $\nu_1(s)\ge\nu_2(s)\ge\cdots$ for the eigenvalues of $G_s$ in decreasing order, counted with
multiplicity, and call the eigenvalues within $|s|\|\Xi\|$ of a frozen rate value $\lambda$ the cluster of $\lambda$.
Then \emph{(i)} every eigenvalue of $G_s$ stays within $|s|\|\Xi\|$ of a frozen rate. The eigenvalue $\nu_j(s)$ lies in
the cluster of $\lambda$ if and only if $\nu_j(0)=\lambda$. The clusters therefore keep their ranks, the rank of the
cluster of $\lambda$ being the number of modes of rate $\lambda$, and they never meet (no level crossing).
\emph{(ii)} The rate order of the clusters is unchanged: $\nu_i(0)<\nu_j(0)$ implies $\nu_i(s)<\nu_j(s)$. If moreover
$|s|\|\Xi\|<\nu_i(0)$, then $\nu_i(s)>0$ and
$\nu_j(s)/\nu_i(s)\ge(\nu_j(0)-|s|\|\Xi\|)/(\nu_i(0)+|s|\|\Xi\|)>1$.
\emph{(iii)} For every frozen rate value $\lambda$, the step $\{j:\nu_j(0)\ge\lambda\}$ of the flag of rate superlevel sets of $G$ is the
superlevel set of the eigenvalues of $G_s$ at the mid-gap value $\lambda-g/2$, and at the least eigenvalue of the
cluster of $\lambda$. The flag of rate superlevel sets of $G_s$ therefore refines that of $G$. The two flags
have the same steps when no cluster splits, in particular when the frozen rates are pairwise distinct.
\emph{(iv)} Let the frozen rates be pairwise distinct and at least two in number, let $|s|\|\Xi\|$ be below the
smallest of them, and let no spectral weight $b_j(s)=\langle x^{(j)}(s),f^\ast\rangle^2$ of the target on a unit
eigenvector $x^{(j)}(s)$ of $\nu_j(s)$ vanish. Then the eigenvalues of $G_s$ are simple and positive, and the
spectral weights $b_j$, the rate-separation ratio $\min_j\nu_j/\nu_{j+1}>1$ and the threshold of the spectral data
$(b,\nu)$ of the perturbed generator are continuous at $s$.
\evidence{EV11, ET4}
\end{theorem}
\noindent The cluster projections move by at most $|s|\|\Xi\|/(g-|s|\|\Xi\|)\le2|s|\|\Xi\|/g$
(\citealp{DK70}, see also \citealp{YuWangSamworth15}).
The added hypotheses of (ii), (iii) and (iv) cannot be dropped. For $G=\operatorname{diag}(1,\,0.1)$ and
$s\,\Xi=\operatorname{diag}(0,-0.3)$ the Weyl radius is $0.45$ and $G_s$ has the eigenvalue $-0.2$. For
$G=\operatorname{diag}(1,1,3)$ and $\Xi$ the exchange of the first two coordinates, the eigenvalues of $G_s$ are $3$,
$1+s$ and $1-s$, so the flag of $G_s$ has three steps for $0<|s|<1$ where that of $G$ has two. For a target
$f^\ast=(f_1,f_2,f_3)$ with $f_3\ne0$ and $f_1\ne\pm f_2$ the weights of the split cluster are $(f_1+f_2)^2/2$ and
$(f_1-f_2)^2/2$ for every $s$ with $0<|s|<1$ and $f_1^2$, $f_2^2$ at $s=0$. The rate-separation ratio tends to one as $s\to0$, and
the threshold tends to $0$ unless the three perturbed weights are equal, while it is positive at $s=0$. For
$G=\operatorname{diag}(2,1)$, the target $f^\ast=(1,0)$ and the same exchange, the weight on the second eigenvector is of
order $s^2$ for $s\ne0$, and the threshold tends to $0$ as $s\to0$, while at $s=0$ the support is the first mode alone.

\begin{proposition}[the eigenvector bound]
\label{prop:eigenvector-bound}\leantag{prop:eigenvector-bound}
Under the hypotheses of Theorem~\ref{thm:weyl}, a unit eigenvector $x$ of $G_s$ with eigenvalue $\nu$ in the cluster of the frozen rate $\lambda_i$ has
off-cluster energy $\sum_{\lambda_\rho\ne\lambda_i}x_\rho^2\le s^2\|\Xi\|^2/g_{\mathrm{sep}}^2$, where
$g_{\mathrm{sep}}\ge g-|s|\|\Xi\|$ is the distance from $\nu$ to the frozen rates of the other clusters. For
every $d<g/2$ with $|s|\,\|\Xi\|\le d$, the sorted eigenvalue branches of $G+u\Xi$, $|u|\le|s|$, stay within $d$ of the
frozen rates at which they start.
\evidence{EV11}
\end{proposition}
\noindent Both statements are classical (Weyl's inequality, \citealp{Kato}, \citealp{DK70}).
\begin{proof}[Proof of Theorem~\ref{thm:weyl} and Proposition~\ref{prop:eigenvector-bound}]
For a unit eigenvector $x$ of $G_s$ with eigenvalue $\nu$ the eigen-equation reads componentwise $(\lambda_\rho-\nu)x_\rho=-s(\Xi x)_\rho$, so
$\sum_\rho(\lambda_\rho-\nu)^2x_\rho^2=s^2\|\Xi x\|^2\le s^2\|\Xi\|^2$, and $\sum_\rho x_\rho^2=1$ forces
$\min_\rho(\lambda_\rho-\nu)^2\le s^2\|\Xi\|^2$: every eigenvalue lies within $|s|\|\Xi\|$ of a frozen rate. The
eigenvector bound is the same eigen-equation summed over the off-cluster modes, where
$(\lambda_\rho-\nu)^2\ge g_{\mathrm{sep}}^2$, and $g_{\mathrm{sep}}\ge g-|s|\|\Xi\|$ by the triangle inequality. A
continuous eigenvalue branch that stays within $d<g/2$ of the frozen rates cannot cross the mid-gap value
$\lambda\pm g/2$ of its initial cluster, by the intermediate value theorem. The sorted eigenvalues obey Weyl's
inequality $|\nu_j(s)-\nu_j(u)|\le|s-u|\,\|\Xi\|$, so the sorted branches of $G+u\Xi$, $|u|\le|s|$, are continuous and
keep their clusters.

\emph{Part (i).} At $s=0$ the localization shows that every $\nu_j(0)$ is a frozen rate. If $\nu_j(0)=\lambda$, Weyl's
inequality gives $|\nu_j(s)-\lambda|\le|s|\|\Xi\|$. Conversely, if $|\nu_j(s)-\lambda|\le|s|\|\Xi\|$, the frozen rate
$\nu_j(0)$ is within $2|s|\|\Xi\|<g$ of $\lambda$ and therefore equals $\lambda$. An eigenvector of $G$ at $\lambda$ has
no component on a mode of another rate, so the multiplicity of $\lambda$ is the number of modes of rate $\lambda$, and
this number is the rank of the cluster.

\emph{Part (ii).} If $\nu_i(0)<\nu_j(0)$, the two frozen values are at least $g$ apart and each moves by at most
$|s|\|\Xi\|<g/2$, so $\nu_i(s)<\nu_j(s)$. If moreover $|s|\|\Xi\|<\nu_i(0)$, then $\nu_i(s)\ge\nu_i(0)-|s|\|\Xi\|>0$. The
bounds $\nu_j(s)\ge\nu_j(0)-|s|\|\Xi\|$ and $\nu_i(s)\le\nu_i(0)+|s|\|\Xi\|$ give the ratio, which exceeds one because
$\nu_j(0)-\nu_i(0)\ge g>2|s|\|\Xi\|$.

\emph{Part (iii).} An index with $\nu_j(0)\ge\lambda$ has $\nu_j(s)\ge\lambda-|s|\|\Xi\|>\lambda-g/2$. An index with
$\nu_j(0)<\lambda$ has $\nu_j(0)\le\lambda-g$ and $\nu_j(s)\le\lambda-g+|s|\|\Xi\|<\lambda-g/2$. Let $j_0$ be an index of
the cluster of $\lambda$ at which $\nu_{j_0}(s)$ is least. By part (ii) the indices with $\nu_j(s)\ge\nu_{j_0}(s)$ are
those with $\nu_j(0)\ge\lambda$. When no cluster splits, part (ii) shows that the eigenvalues of $G_s$ and of $G$ are
ordered alike, equalities included, so their superlevel sets agree. When the frozen rates are pairwise distinct,
every cluster has rank one by part (i) and cannot split.

\emph{Part (iv).} The frozen eigenvalues are pairwise distinct, hence at least $g$ apart, so by Weyl's inequality
the eigenvalues of $G_s$ are at least $g_0:=g-2|s|\|\Xi\|>0$ apart. For unit vectors $x$ and $y$ the Cauchy--Schwarz
inequality gives
\[
\bigl(\langle y,f^\ast\rangle^2-\langle x,f^\ast\rangle^2\bigr)^2
=\langle y-x,f^\ast\rangle^2\,\langle y+x,f^\ast\rangle^2\le4\|f^\ast\|^4\bigl(1-\langle x,y\rangle^2\bigr).
\]
For $u$ with $2|u-s|\,\|\Xi\|<g_0$ write $G_u=G_s+(u-s)\Xi$. The eigenvector bound in the eigenbasis of $G_s$, with
$g_0$ in the place of $g$, gives
$1-\langle x^{(j)}(s),x^{(j)}(u)\rangle^2\le(u-s)^2\|\Xi\|^2/(g_0-|u-s|\|\Xi\|)^2$. The two bounds give
$|b_j(u)-b_j(s)|\le4\|f^\ast\|^2\|\Xi\|\,|u-s|/g_0$, so every $b_j$ is continuous at $s$. The eigenvalues
$\nu_j(s)\ge\nu_j(0)-|s|\|\Xi\|$ are positive and strictly decreasing in $j$, and they are continuous by Weyl's
inequality, so the ratio $\min_j\nu_j/\nu_{j+1}$ exceeds one at $s$ and is continuous there. The weights are positive
at $s$, hence on a neighborhood of $s$, and $\varepsilon_0=(b_{\min}^r/b_{\max})^{1/(r-1)}$ is a continuous function
of positive weights and of $r>1$.
\end{proof}

With $n$ samples the generator is the empirical covariance or the kernel Gram matrix. Let the samples
in dimension $d$ be $C^{1/2}$ times vectors of independent, identically distributed entries of mean zero, variance one
and finite fourth moment, with empirical covariance $\hat C$. The limits of the extreme eigenvalues
\citep[Thm.~2, eqs.~(1.1)--(1.2)]{BY93} give $\limsup\|\hat C-C\|/\|C\|\le2\sqrt y+y$ almost surely as
$n,d\to\infty$ with $d/n\to y\in(0,1)$. The empirical rates are then eventually within the Weyl radius of
Theorem~\ref{thm:weyl} when $\limsup\|C\|(2\sqrt y+y)/g<\tfrac12$ along the sequence.

\begin{remark}[degenerate rates and the conserved in-block ratios]
\label{rem:degenerate-rates}\leantag{rem:degenerate-rates}
No statement on a general support other than Theorem~\ref{thm:weyl}(iv) assumes that the rate map is injective: a block of equal rate is the semistable case, the
learned filtration completes it as one HN factor, and every constant uses only the separation ratio $r$
between distinct values. Such blocks are typical in the instances (spherical-harmonic multiplets in kernel
regression, cosine--sine Fourier pairs mod $p$), being forced by task symmetry. Under \eqref{eq:solvable-model} the ratio
$e_\rho(t)/e_\sigma(t)$ is constant for $\lambda_\rho=\lambda_\sigma$.
Degeneracy affects the threshold in two ways. First, the threshold $\varepsilon_0$ is computed from $b_{\min}$ and
$b_{\max}$, which a change of the grading inside a slice redistributes (the slice weights are invariant). Second,
$\varepsilon_0\to0$ as $r\to1^+$ when $b_{\min}<b_{\max}$, and this is sharp by the two-mode data of
Theorem~\ref{thm:threshold}.
\evidence{ET1}
\end{remark}

\begin{remark}[what refines a degenerate factor is Jordan--H\"older]
\label{rem:jordan-holder}\leantag{rem:jordan-holder}
The HN flag does not refine inside a slice, which is its finest canonical unit. A complete mode-by-mode refinement
of a slice is a Jordan--H\"older filtration. Its steps are covers, and its length is forced. Its factors, the single modes, are unique
up to order, and its associated graded object, the slice itself, is what S-equivalence retains
\citepx{Seshadri67}{HL10}. A run whose learning times are pairwise distinct inside a slice chooses a Jordan--H\"older representative, the order in which it learns the modes of the slice. Under a split of the rates, at a tolerance below the threshold of the split, gradient flow chooses the rate-refined one. Sign descent chooses the weight-ordered one when the slice weights are pairwise distinct and the tolerance is at most each of them. That representative is the trace on the slice of the weight flag (Corollary~\ref{cor:weight-flag}), which orders the whole support by weight. The slice is the part that does not depend on the choice.
\end{remark}

\subsection{The Energy Characterization}\label{sec:atomic-energy}
The following proposition characterizes the flag by extremal properties.

\begin{proposition}[the HN partition is the coarsest energy maximizer, and the Oseledets characterization]
\label{prop:energy}\leantag{prop:energy}
For a partition $\mathcal P$ of $\Sigma_b$ into blocks let
$E(\mathcal P):=\sum_{S\in\mathcal P}\mu(S)^2\operatorname{Re}Z(S)$ be its Kirwan--Ness energy and
$m(\mathcal P):=\sum_{S\in\mathcal P}\lvert Z(S)\rvert$ its mass, Bridgeland's mass when $\mathcal P$ is the HN partition. Then \emph{(i)}
$E(\mathcal P)\le\sum_\rho b_\rho\lambda_\rho^2$, with equality if and only if every block is semistable. Every maximizer
refines the partition into slices, the \emph{HN partition}, which achieves the maximum. The HN partition is thus the coarsest energy maximizer.
\emph{(ii)} The mass satisfies $\lvert Z(\Sigma_b)\rvert\le m(\mathcal P)\le\sum_\rho\lvert Z(\{\rho\})\rvert$, the upper bound
achieved if and only if every block is semistable (at the HN partition the lower bound is the mass inequality of \citealp{Br07}, in the lattice form of
\citealp[eq.~(4.19)]{HKKP23}, cf.\ \citealp{HKKP26}). \emph{(iii)} Under \eqref{eq:solvable-model} the decay exponent
$\lim_{t\to\infty}-\log e_\rho(t)/(2t)=\lambda_\rho$ exists for every mode of the support and the steps $V_j$ are the
superlevel sets of this decay exponent, the negative of the Lyapunov exponent: the rate flag is the Oseledets filtration \citep{Oseledets68}
of the frozen flow, restricted to the support of the target.
\end{proposition}
\proofinappendix

Clause (i) is the analog on the mode lattice of the maximizer theorem for unstable points
\citep{Kempf78,RamananRamanathan84}. The identification of the maximizer with the HN filtration is stated as Theorem~1.6 of
\citet{HalpernLeistner18} for coherent sheaves and as Theorem~5.5 of \citet{Hoskins14} for quiver representations. Both sources credit earlier work for it. Under the flow, $\mu(S)\operatorname{Re}Z(S)=\sum_Sb_\rho\lambda_\rho$
is the rate at which the block's energy $\tfrac12\sum_Se_\rho$ falls at $t=0$. The maximum $E_{\max}=\sum_\rho b_\rho\lambda_\rho^2$ of clause (i) is the initial squared speed $\|\dot u(0)\|^2$. This interpretation
is new.

By (iii), the Lyapunov polygon of the frozen flow weighted by the spectral weights is the polygon of the flag that adds the
modes one at a time in order of decreasing rate. This flag refines the HN flag, so its polygon is the HN polygon
itself (Proposition~\ref{prop:polygon}(iii)). In the analog on the mode lattice of the comparison of \citet[Cor.~5.1]{EKMZ18} the two polygons therefore coincide,
and the polygon of every flag of blocks lies on or below them.

\section{The Spectral-Measure Case}\label{sec:spectral}\label{unit:spectral}
The atomic theory requires gaps between the rates: its threshold $\varepsilon_0$ tends to zero as $r\to1$ when the weights differ, and
a continuous part of the spectrum has no gaps. This section replaces the modes by the spectral measure
$\nu(B)=\|E(B)f^\ast\|^2$ of the target with respect to a self-adjoint generator $G\succeq0$, and the absolute
convention by the relative one of Definition~\ref{def:learned-filtration}(iii), with its cutoff rate
$s(t)$. There the identification is exact, with no threshold and for every spectrum. In
the solvable model $u(t)=e^{-tG}f^\ast$, and the spectral theorem \citep{ReedSimon} gives the \emph{energy law}
\[
e_B(t)=\|E(B)u(t)\|^2=\int_Be^{-2\lambda t}\,\nu(d\lambda)\qquad(B\ \text{Borel}).
\]
For $B=[0,\infty)$ it is the gradient-flow risk
integral of \citet{AS20}.

\begin{trunktheorem}{thm:superlevel-flag}
\label{thm:superlevel-flag}\leantag{thm:superlevel-flag}
Under the energy law, let $\nu$ be a finite measure carried by $[0,\infty)$, $\varepsilon>0$ and $t>0$.
\emph{(i)} For every level $s'$, \emph{every} measurable subset of $\{\lambda\ge s'\}$ is relatively
$\varepsilon$-learned at $t$ if and only if the excess band $[s',s(t))$ is $\nu$-null. In particular every
measurable $B\subseteq\{\lambda\ge s(t)\}$ is relatively $\varepsilon$-learned.
\emph{(ii)} On the spectral measure of finitely many modes the energy law is the atomic one,
$e_B(t)=\sum_{\lambda_\rho\in B}b_\rho e^{-2\lambda_\rho t}$, so the solvable model \eqref{eq:solvable-model} is the purely atomic case of
the energy law.
\evidence{EV6}
\end{trunktheorem}
\noindent The learned family is exactly the rate superlevel flag. The quantifier over
all subsets in (i), the hereditary quantifier, is necessary, because the enlarged set
$\{\lambda\ge s'\}$ itself can be relatively $\varepsilon$-learned despite a $\nu$-positive excess band, when the heavy learned
part of the set averages the band away. Two atoms suffice, one above the cutoff carrying most of the weight and one in the band.
By Remark~\ref{rem:tolerance-regimes} the absolute learned sets of a finitely supported measure lie between rate superlevel
sets at levels within $O(1/t)$ of the cutoff rate. The hereditary quantifier and the null-band clause are new.\ Figure~\ref{fig:spectral}
draws a measure with three atoms, three gaps and a bulk, its continuous part, and its learned weight
$Q_\nu(t):=\nu(\{\lambda\ge s(t)\})$, the weight of the rate superlevel set at the cutoff rate.
\par\smallskip
\begin{proof}
(i) For $B\subseteq\{\lambda\ge s(t)\}$, $e^{-2\lambda t}\le\varepsilon$ pointwise on $B$, so
$e_B\le\varepsilon\nu(B)$. For the equivalence, a $\nu$-null band changes no defining inequality. Conversely the witness
is the band itself: $e^{-2\lambda t}>\varepsilon$ pointwise on $B=[s',s(t))$, so $e_B>\varepsilon\nu(B)$ when $\nu(B)>0$. (ii) Evaluate the
integral on a purely atomic measure.
\end{proof}

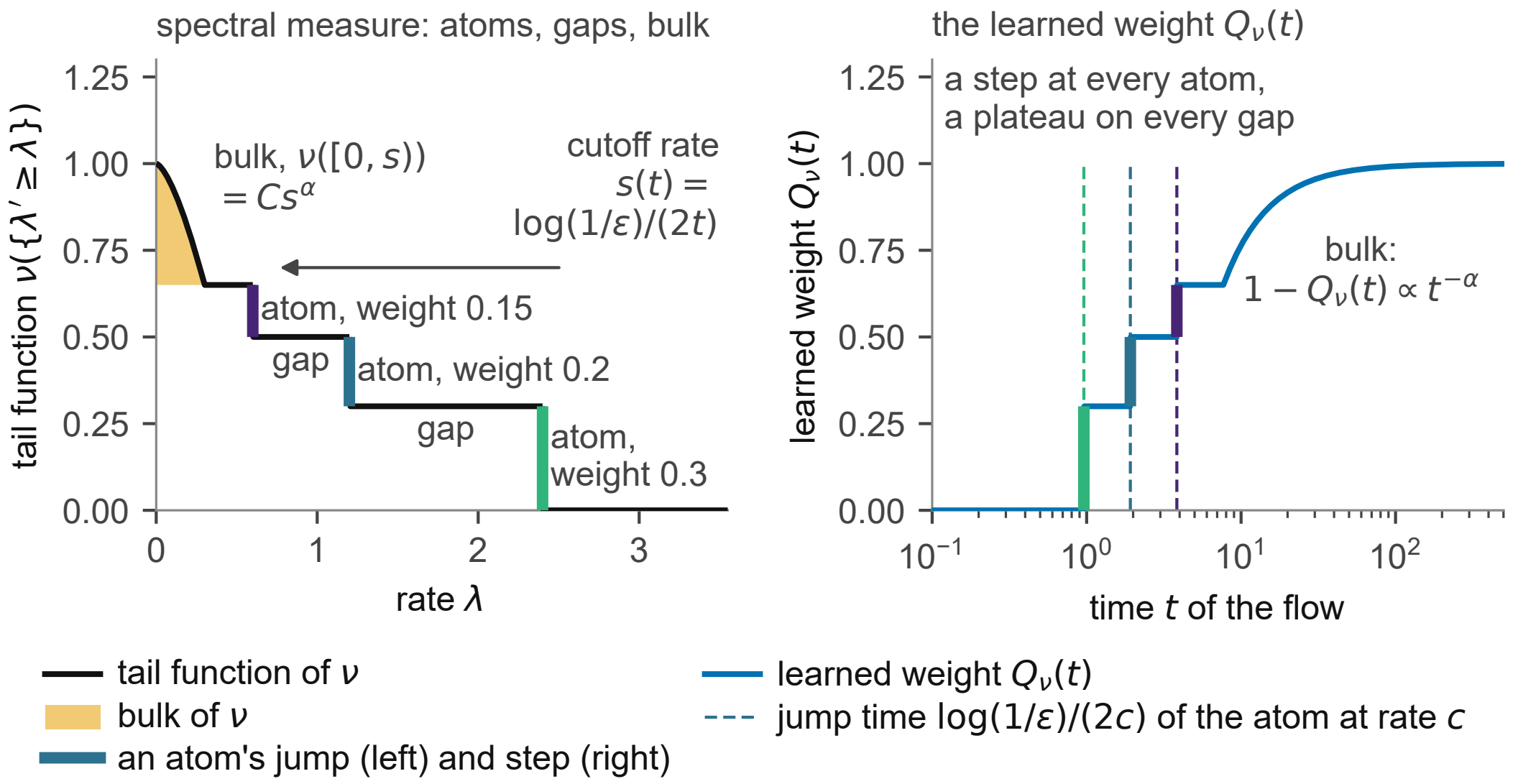
\rfigure{fig-spectral}{spectral}{A spectral measure with three atoms and a bulk, as its tail function against the rate (left), and its learned
weight $Q_\nu(t)$ against the time $t$ of the flow under the relative convention (right). Left: $\nu$ has atoms
at the rates $2.4$, $1.2$, $0.6$ of weights $0.3$, $0.2$, $0.15$ and a bulk on $[0,0.3]$ with
$\nu([0,s))=Cs^{\alpha}$, $\alpha=1.5$, weight $0.35$. Its tail function $\nu(\{\lambda'\geq\lambda\})$ jumps by
the atom's weight at each atom, is flat on each gap and rises through the bulk. Right: the learned weight
$Q_\nu(t)=\nu(\{\lambda\geq s(t)\})$ of Theorem~\ref{thm:superlevel-flag} on a logarithmic time axis starting at
$t=0.1$, at $\varepsilon=0.01$: the tail function read through the cutoff rate $s(t)=\log(1/\varepsilon)/(2t)$,
which sweeps the rate axis downward, so $Q_\nu$ jumps at $t=\log(1/\varepsilon)/(2c)$ when the cutoff rate
crosses an atom of rate $c$ (each jump in its atom's color), is constant while it crosses a gap, and rises
through the bulk with $1-Q_\nu(t)=Cs(t)^{\alpha}\propto t^{-\alpha}$.}

At tolerance $\varepsilon$ the low-pass filter that early stopping applies \citep{YRC07}
therefore acts as a spectral cutoff \citep{EnglHankeNeubauer96} at the level $s(t)$.

\begin{remark}[naturality of the spectral energy]
\label{rem:spectral-naturality}\leantag{rem:spectral-naturality}
Pushing the spectral measure forward along a rate-preserving measurable map transports the energy law, and
superlevel sets pull back to superlevel sets. A morphism of spectral-measure problems is a unitary that maps the first target to the second, intertwining
the spectral measures over a Borel isomorphism of the spectra that preserves the rate, and it carries the learned
family of Theorem~\ref{thm:superlevel-flag} to that of the second problem.
\end{remark}

\subsection{Scaling Exponents and the Finite-Window Bound}\label{sec:continuum-scaling}

\begin{corollary}[the scaling exponent is the bottom weight exponent]
\label{cor:scaling}\leantag{cor:scaling}
Let $\mathcal E(t):=\int e^{-2\lambda t}\,\nu(d\lambda)=e_{[0,\infty)}(t)$ be the learning curve, the total residual
energy, and let $\alpha>0$ and $C\ge0$. Then
\[
\nu([0,s))/s^{\alpha}\to C\ (s\downarrow0)\qquad\Longleftrightarrow\qquad(2t)^{\alpha}\mathcal E(t)\to C\,\Gamma(1+\alpha)\ (t\to\infty):
\]
for $C>0$ the training-time scaling exponent of the learning curve equals the weight exponent of $\nu$ near rate
zero, with exactly Karamata's constant.
\evidence{EV6, ET5}
\end{corollary}
\proofinappendix

Both directions are Karamata's theorem \citepx{Korevaar04}{FellerII}. A finitely supported spectrum with
$\lambda_{\min}>0$ satisfies both sides with $C=0$ for every $\alpha$ and is assigned no exponent.

\begin{proposition}[the finite-window Abelian bound]
\label{prop:finite-window-abelian-bound}\leantag{prop:finite-window-abelian-bound}
Let $\nu$ be a finite measure on $[0,\infty)$, let $\alpha>0$, $C\ge0$ and $\eta\in[0,1]$, let $0<s_1\le s_2$, and
suppose that $\lvert\nu([0,s))-Cs^{\alpha}\rvert\le\eta\,Cs^{\alpha}$ on $[s_1,s_2]$. Put
$K(t):=C\Gamma(1+\alpha)/(2t)^{\alpha}$. Then for every $t>0$ with $ts_2\ge\alpha$,
\[
\bigl\lvert\mathcal E(t)-K(t)\bigr\rvert\ \le\ \eta K(t)
+\frac{2C}{(2t)^{\alpha}}\Bigl((2ts_1)^{1+\alpha}+(2ts_2)^{\alpha}e^{-2ts_2}\Bigr)
+\nu([s_2,\infty))\,e^{-2ts_2}:
\]
that is, a power law for the spectral weight with relative accuracy $\eta$ on a window determines the learning curve
as Karamata's form $K(t)$ up to the relative error, a head term in $2ts_1$, a tail term in $2ts_2$ and the
above-window weight. In logarithmic form, for $C>0$ and $\mathcal E(t)>0$,
$\lvert\log(\mathcal E(t)/K(t))\rvert\le R(t)/\min(K(t),\mathcal E(t))$, with $R(t)$ the right side of the display.%
\evidence{ET5}
\end{proposition}
\proofinappendix

Declare the head term $(2ts_1)^{1+\alpha}$ negligible when $2ts_1\le x_1^\ast$ and the tail term
$(2ts_2)^{\alpha}e^{-2ts_2}$ negligible when $2ts_2\ge x_2^\ast$, for chosen $x_1^\ast\le1\le x_2^\ast$. Both terms are then negligible
on the time interval $t\in[x_2^\ast/(2s_2),\,x_1^\ast/(2s_1)]$, which is nonempty if and only if
$s_2/s_1\ge x_2^\ast/x_1^\ast$. The Abelian half of
Corollary~\ref{cor:scaling} follows for $C>0$: let $s_1\to0$, then $t\to\infty$ at fixed $s_2$, then $s_2\to0$, along which
$\eta\to0$. The proposition is an Abelian
theorem with remainder \citep{Korevaar04}, stated with explicit constants.

\begin{remark}[the converse cannot be finite-window]
\label{rem:abelian-converse}\leantag{rem:abelian-converse}
The map $\nu([0,\cdot))\mapsto\mathcal E$ damps log-periodic perturbations of period $10^P$ in $s$ by the factor
$\lvert\Gamma(1+\alpha+i\tau)\rvert/\Gamma(1+\alpha)$, where $\tau:=2\pi/(P\log10)$, the modulus of the Mellin transform of
$x^{\alpha}e^{-x}$ (log-periodic corrections in the sense of \citealp{Sornette98}). At $P=1$ and $\alpha=0.37$ the
factor is at most $0.095$. The weight $\nu([0,s))=s^\alpha\bigl(1+a\cos(\tau\log s)\bigr)$ with
$a=\alpha/\sqrt{\alpha^2+\tau^2}$ is monotone, and its local log-log slope sweeps the whole interval from $0$ to $2\alpha$. Its learning
curve nevertheless deviates from the power law $K(t)=\Gamma(1+\alpha)(2t)^{-\alpha}$ of the weight $s^\alpha$ by at
most the relative amount $0.013$ at every $t>0$, $\lvert\mathcal E(t)-K(t)\rvert\le0.013\,K(t)$, the deviation being at most $a$ times the factor.
Remainder-form Tauberian theorems yield only $O(1/\log x)$ on the measure from a
power-like remainder on the transform (for the remainder theory see \citealp[Ch.~VII]{Korevaar04}). A finite window of a learning curve therefore tests only
the Abelian direction (\expref{ET5}).
\end{remark}

\section{The Residual Law}\label{sec:law}\label{unit:law}
The residual law is the first of the two theorems that carry the atomic theory to training.\ It is
linear in the residual, which lets
\secref{sec:budget} account for cross-entropy and any time-varying metric.

\begin{trunktheorem}{thm:residual-law}
\label{thm:residual-law}\leantag{thm:residual-law}
Let $f_w$ be a differentiable architecture trained on the empirical risk
$\tfrac1N\sum_iL_\Omega(f_w(x_i);y_i)$ by a mirror flow with potential $\Phi_t$ (either convention of
Definition~\ref{def:mirror-flow}), let $f_t:=f_{w_t}(X)$ be its outputs and $J_t:=\partial_wf_w(X)$ its Jacobian on the
training inputs $X$, and
let $v:=\nabla\Omega^\ast(f_t)-y$ be the stacked Fenchel--Young residual. Then, exactly,
\[
\dot v=-\,H_t\,K^\Phi_t\,v+r_t ,\qquad K^\Phi_t:=\tfrac1N\,J_tP_tJ_t^{\top}\succeq0 ,\qquad H_t=\nabla^2\Omega^\ast(f_t),
\]
with $r_t=0$ in the online-mirror-descent convention and $r_t=-H_tJ_tP_t\,\partial_t\nabla\Phi_t(w_t)$ in the
dual-averaging convention at $t>0$. Here $K^\Phi_t$ is the preconditioned tangent kernel: the tangent kernel of \citet{JGH18} with
the parameter-space preconditioner $P_t$. Nonlinearity enters only through the trajectory $t\mapsto(H_t,K^\Phi_t,r_t)$.
\evidence{EV2, EG1, ET2, ET1}%
\end{trunktheorem}

\begin{proof}
The proof is by the chain rule through the Legendre correspondence, with the residual vector of
\citet[Prop.~2]{BMN20} as the loss gradient. Online mirror descent: $\nabla^2\Phi_t\dot w=-\nabla_w\mathcal L
=-\tfrac1NJ_t^{\top}\nabla_fL_\Omega$ and $\nabla_fL_\Omega=\nabla\Omega^\ast(f)-y=v$, so
$\dot w=-\tfrac1NP_tJ_t^{\top}v$. Then $\dot f=J_t\dot w$ and $\dot v=H_t\dot f$. Dual averaging: differentiating
the defining relation $\nabla\Phi_t(w_t)=-\int_0^t\nabla\mathcal L(w_s)\,ds$ in $t$ gives
$\partial_t\nabla\Phi_t(w_t)+\nabla^2\Phi_t(w_t)\,\dot w=-\nabla\mathcal L(w_t)$.
Hence $\dot w=-P_t\partial_t\nabla\Phi_t(w_t)-P_t\nabla\mathcal L$, and the first term propagates through
$\dot v=H_tJ_t\dot w$ to give $r_t$. The Hessian of $\Phi_t$ is positive definite (Definition~\ref{def:mirror-flow}), hence so is
$P_t$, and the Gram form gives $K^\Phi_t\succeq0$.
\end{proof}

\noindent The operator $G_t:=H_tK^\Phi_t$ is the time-dependent generator of an evolution family
\citep{EngelNagel00}, not of a semigroup. The frozen generator at a time $t_0$ is $G_{t_0}$ with the time
dependence stopped (the frozen-coefficients principle of numerical analysis). The atomic theory is applied to
the generator frozen at $t_0=0$ and symmetrized in the next section: its eigenvalues are the rates, its eigenspaces the modes, and the
symmetrized initial residual takes the place of the target $f^\ast$. These are the \emph{frozen spectral data} of
the run. The rates and the modes depend on the architecture through the Jacobian $J_0$, on the loss through $H_0$ and on
the optimizer through the preconditioner $P_0$. The weights depend on the initial residual as well. The forcing term $r_t$ is read from the run and does not act on
$v$. It alone distinguishes the two conventions. Natural gradient, with the pseudo-inverse $F^{\dagger}$
of the Fisher matrix in the place of $P$, has the preconditioned kernel of \citet[Appendix~B, eq.~(21)]{ZMG19}.

\begin{proposition}[the square-loss instance]
\label{prop:square-loss-instance}\leantag{prop:square-loss-instance}
For $\Omega=\tfrac12\|\cdot\|^2$ and gradient flow ($P_t=I$) the Fenchel--Young residual is $v=f-y$ and the law
reads $\dot v=-K_tv$ with $K_t=\tfrac1NJ_tJ_t^{\top}$ the empirical tangent kernel along the trajectory. This is the
function-space law of \citet[\S3]{JGH18} and \citet[eq.~(3)]{Lee19}, exact at finite width for every differentiable architecture and depth.
\evidence{ET2}
\end{proposition}
\begin{proof}
In Theorem~\ref{thm:residual-law} with $\Omega=\tfrac12\|\cdot\|^2$ the mean map is the identity, so $H_t=I$ and $v=f-y$.
With $P_t=I$ the law reads $\dot v=-\tfrac1NJ_tJ_t^{\top}v=-K_tv$.
\end{proof}
\noindent This statement is not new. It gives the objects of \secref{sec:budget} their classical name.
Outside the square loss the same sources give the primal law $\dot f=-K_t\nabla_f\mathcal L(f)$
\citep[eq.~(3)]{Lee19}. That law is not linear in the residual $f-y$ and is left to numerics in
\citet[App.~B.2]{Lee19}. The residual law is the same computation carried out in the mean coordinates, where it is
linear.

\subsection{Energy Identities}\label{sec:law-bookkeeping}

\begin{proposition}[contraction and the Duhamel deviation]
\label{prop:duhamel}\leantag{prop:duhamel}
Let $\dot z=-D_tz+F_t$ and $\dot w=-D_tw$ on $[0,T]$, with $F_t$ continuous in $t$, $\langle D_tx,x\rangle\ge0$ for every $x$ and
$z(0)=w(0)$. Then $\|w(T)\|\le\|w(0)\|$ and $\|z(T)-w(T)\|\le\int_0^T\|F_t\|\,dt$. If $\Pi D_t=\lambda(t)\Pi$ for an
orthogonal projection $\Pi$, as when a symmetric $D_t$ acts on the factor $\Pi$ as the scalar $\lambda(t)$, then, with $\Lambda(T):=\int_0^T\lambda(t)\,dt$,
$\bigl|\|\Pi z(T)\|-e^{-\Lambda(T)}\|\Pi z(0)\|\bigr|\le\int_0^T\|F_t\|\,dt$.
\end{proposition}
\proofinappendix

The deviation is the variation-of-constants integral $\int_0^TU_0(T,t)F_t\,dt$ with the propagator $U_0$ of
$\dot w=-D_tw$ (Duhamel, \citealp{Coppel65}). Let $U$ be the propagator of $\dot v=-G_tv$ for a symmetric positive semidefinite $G_t$,
split as $G_t=D_t+E_t$ into block-diagonal and off-block parts along a fixed grading. The deviation bound applied to
$z=Uv_0$ and $w=U_0v_0$, with $F_t=-E_tz$ and $\|z\|\le\|v_0\|$, gives
$\|U(T,0)-U_0(T,0)\|\le\int_0^T\|E_t\|\,dt$. In the Magnus expansion of $\log U$
\citepx{Mag54}{BCOR09} the first term beyond the commuting part is the commutator
$\tfrac12\int_0^T\!\int_0^s[G_s,G_u]\,du\,ds$. The off-block part measures the same obstruction in a fixed frame.

\begin{proposition}[the energy identity]
\label{prop:energy-identity}\leantag{prop:energy-identity}
Let $c(t)$ solve $\dot c=-G(t)c+h(t)$ on a finite mode index, with $\langle x,G(t)x\rangle\ge0$ for every $x$
(symmetry of $G(t)$ is not used), and put
$e_\rho=c_\rho^2$, the pairwise flux $J_{\rho\sigma}:=2c_\rho G_{\rho\sigma}c_\sigma$ ($\sigma\ne\rho$), the
dissipation $D_\rho:=2G_{\rho\rho}e_\rho\ge0$ and the forcing $I_\rho:=2c_\rho h_\rho$. Then
$\dot e_\rho+\sum_{\sigma\ne\rho}J_{\rho\sigma}=-D_\rho+I_\rho$. For a block $A$ the intra-block dissipation
$D_A:=2\langle c_A,G_{AA}c_A\rangle=\sum_{\rho\in A}D_\rho+\sum_{\rho\ne\sigma\in A}J_{\rho\sigma}$ is nonnegative.
Moreover $\dot e_A=-D_A-J_{\partial A}+I_A$, with $J_{\partial A}$ the flux across the boundary of $A$. With no forcing
on $[0,T]$ and $D_A+\lvert J_{\partial A}\rvert\le R$ on $[0,T]$, the energy moved out of $A$ satisfies
$e_A(0)-e_A(T)\le RT$. For $R>0$ this is the plateau bound $T\ge\bigl(e_A(0)-e_A(T)\bigr)/R$. In the solvable model
$J_{\partial A}=0$, and learning a slow factor of rate $\lambda_{\mathrm s}$ to a tolerance
$\varepsilon\le b^{\mathrm s}_{\max}$ takes $T\ge(1-\varepsilon/b^{\mathrm s}_{\max})/(2\lambda_{\mathrm s})$, with
$b^{\mathrm s}_{\max}$ the largest spectral weight among its modes.
\end{proposition}
\begin{proof}
Differentiate $e_\rho$ and split $(Gc)_\rho$ into its diagonal and off-diagonal parts. Sum over $A$, noting that
the internal fluxes are absorbed into $D_A$, which is nonnegative because it is twice the quadratic form of $G$ at
the restriction of $c$ to $A$. The one-mode block gives $D_\rho\ge0$. Integrate for the plateau bound. In the
solvable model the generator is diagonal, so $J_{\partial A}=0$. For the mode $\rho$ of largest weight of the slow
factor, $D_\rho=2\lambda_{\mathrm s}e_\rho\le2\lambda_{\mathrm s}b^{\mathrm s}_{\max}$ and $e_\rho$ falls from
$b^{\mathrm s}_{\max}$ to $\varepsilon$ over its learning time, so the plateau bound gives the last claim.
\end{proof}
\noindent This is the energy identity $\tfrac d{dt}\|c\|^2=-2\langle c,Gc\rangle$ of gradient flows
\citep{AGS08} applied mode by mode.\ Its use is that $D$ and $J$ are measurable during a run, by projecting the
residual on a fixed reference basis, so the plateau bound is a lower bound on a plateau's length measured on the run. It applies verbatim to the
symmetrized residual of \secref{sec:budget}.

\begin{proposition}[the stacked multi-task law]
\label{prop:stacked}\leantag{prop:stacked}
For finitely many learning problems sharing parameters, with modes indexed by the union of their mode sets, let $G$ be the block Gram
coupling (symmetric positive semidefinite for static scalarization weights once each task's residual is rescaled by the
square root of its weight), and let
$J_{AB}$ be the signed cross-task flux between task blocks, $J_{AB}:=\sum_{\rho\in A,\sigma\in B}2c_\rho G_{\rho\sigma}c_\sigma$.
Then each task's energy obeys $\dot e_A=-J_{AA}-J_{A,A^c}+I_A$. The exchange is symmetric,
$J_{AB}=J_{BA}$, and for two disjoint task blocks $A$ and $B$ the dissipation of their union is
$J_{A\cup B,A\cup B}=J_{AA}+J_{BB}+2J_{AB}$, their intra-task dissipations plus twice the cross-flux. With
no forcing, the weighted total energy is nonincreasing.
\end{proposition}
\begin{proof}
Proposition~\ref{prop:energy-identity} at a task block. The symmetry is termwise from that of $G$. The split of the union is bilinearity and the symmetry
$J_{AB}=J_{BA}$. The total follows from
$\tfrac d{dt}\|c\|^2=-2\langle c,Gc\rangle\le0$.
\end{proof}
\noindent Interference is the off-diagonal Gram block entering as a measurable signed exchange rate. The single-flow
budget of \secref{sec:budget} bounds $\lvert J_{AB}\rvert$ in norm, not its sign.

\begin{lemma}[the compressed law]
\label{lem:compressed-law}\leantag{lem:compressed-law}
Let $\Pi$ be an orthogonal projection and $G_t$ the generator of Theorem~\ref{thm:residual-law} in the
online-mirror-descent convention. The compressed residual $v_\Pi:=\Pi v$ obeys
$\dot v_\Pi=-(\Pi G_t\Pi)v_\Pi-\Pi[\Pi,G_t]v$. The discrepancy between $\dot v_\Pi$ and the compressed generator's
prediction is $-\Pi G_t(I-\Pi)v$, bounded in norm by $\|[\Pi,G_t]\|\,\|v\|$. It vanishes for every $v$ if and only if
$\Pi G_t(I-\Pi)=0$, and for symmetric $G_t$ if and only if $[\Pi,G_t]=0$.
\evidence{ET2}
\end{lemma}
\begin{proof}
Since $\Pi$ is constant, $\dot v_\Pi=\Pi\dot v=-\Pi G_tv=-(\Pi G_t\Pi)v_\Pi-\Pi G_t(I-\Pi)v$, and
$\Pi[\Pi,G_t]=\Pi G_t-\Pi G_t\Pi=\Pi G_t(I-\Pi)$, which gives the identity and, since $\|\Pi\|\le1$, the bound. The discrepancy vanishes
for every $v$ if and only if $\Pi G_t(I-\Pi)=0$. For symmetric $G_t$ the adjoint of this operator is $(I-\Pi)G_t\Pi$ and
$[\Pi,G_t]=\Pi G_t(I-\Pi)-(I-\Pi)G_t\Pi$, so the vanishing is equivalent to $[\Pi,G_t]=0$.
\end{proof}
\noindent Every compression of the law contributes exactly the term $-\Pi[\Pi,G_t]v$. The commutator
$[\Pi,G_t]$ is the invariance defect of the projection. Its norm is measured along the run and is not a hypothesis. The defect integrals of
\secref{sec:budget} bound this discrepancy $\Pi G_t(I-\Pi)$ along the trajectory. \expref{ET2} measures the commutator
term on a network. In the linearized square-loss cell it accounts for the frame residual.

\subsection{Per-Sample Confinement and the Cross-Entropy Constants}\label{sec:law-persample}

\begin{lemma}[per-sample confinement]
\label{lem:per-sample-confinement}\leantag{lem:per-sample-confinement}
Along the flow of Theorem~\ref{thm:residual-law} (online-mirror-descent convention), each per-sample loss
$\ell_i=L_\Omega(f_i;y_i)$ has $\nabla_{f_i}\ell_i=v_i$ and obeys
$\dot\ell_i=-\langle v_i,K_{ii}v_i\rangle-\sum_{j\ne i}\langle v_i,K_{ij}v_j\rangle$, a dissipation plus a
cross-sample flux, where $K_{ij}$ is the $(i,j)$ sample block of $K^\Phi_t$. Therefore
$\ell_i(T)\le\ell_i(0)-D_i(T)$, with the measured cross-sample defect
$D_i(t):=\int_0^t\sum_{j\ne i}\langle v_i,K_{ij}v_j\rangle$. For cross-entropy with $C$ classes and label smoothing
$y\mapsto(1-q)y+q\mathbf 1/C$ \citep{Szegedy16}, every class probability satisfies
\[
p_{ic}(T)\ \ge\ \exp\Bigl(-\tfrac Cq\bigl(\mathrm{KL}(y_i\Vert p_i(0))+\lvert D_i(T)\rvert+\log C\bigr)\Bigr).
\]
The bound involves the sample's own initial gap plus the flux it received, with no factor $N$. If the
kernel is sample-block-diagonal,
$D_i\equiv0$ and every per-sample loss is nonincreasing.
\evidence{EV2}
\end{lemma}
\proofinappendix

The lemma is the exact continuous-time form of TracIn \citep{TracIn20}, with the measured flux.

\begin{lemma}[the cross-entropy constants]
\label{lem:cross-entropy-constants}\leantag{lem:cross-entropy-constants}
For softmax cross-entropy, $H=\operatorname{diag}(p)-pp^{\top}$ satisfies $\langle x,Hx\rangle\le\tfrac12\|x\|^2$
and, on the centered subspace, $\langle x,Hx\rangle\ge(\min_cp_c)\|x\|^2$. With label smoothing $q$ and $\mathrm{KL}(y_i\Vert p_i)\le\mathcal K$,
every class has $p_c\ge p_\star:=\exp(-\tfrac Cq(\mathcal K+\log C))$. Under this bound a smoothed
cross-entropy instance satisfies Definition~\ref{def:fenchel-young-loss} on the centered subspace, with constants $m\ge p_\star$ and $M\le\tfrac12$.
\evidence{EV2}
\end{lemma}
\begin{proof}
The upper bound is Popoviciu's variance bound at the midpoint, $\operatorname{Var}_p(x)\le(\max x-\min x)^2/4$,
followed by $(a-b)^2\le2(a^2+b^2)\le2\|x\|^2$ for the two extreme coordinates $a$ and $b$. The lower bound shifts the weights by $\min_cp_c$ and
applies weighted Cauchy--Schwarz on $\mathbf 1^\perp$. The floor $p_\star$ follows from $y_c\log(1/p_c)\le\mathrm{KL}+H(y)\le
\mathcal K+\log C$, termwise with $y_c\ge q/C$.
\end{proof}
\noindent The floor bounds the condition number of the loss, $\kappa\le1/(2p_\star)$, and the bound grows as the
smoothing decreases. The floor is a worst case: it assigns the whole divergence of a sample to a single
class. The runs use the measured $(m,M)$ instead. The lemma
shows that the constants exist along the whole trajectory, and Lemma~\ref{lem:per-sample-confinement} replaces the
global bound by the sample's own.

\expref{EV2b} measures the sharpness of the staircase on a designed instance, the gap between consecutive completions
relative to the width of a transition, and tests that it does not rise as the smoothing decreases.

\subsection{Adaptive Preconditioners}\label{sec:law-adaptive}

\begin{proposition}[adaptive preconditioners]
\label{prop:adaptive-preconditioner}\leantag{prop:adaptive-preconditioner}
\emph{(i)} Let $\dot w=-P_t\nabla\mathcal L(w)$ with a time-varying invertible operator $P_t$, which need not be the inverse Hessian of a potential. Then the equation of Theorem~\ref{thm:residual-law} holds with $r_t=0$, and $K^\Phi_t\succeq0$ when $P_t\succeq0$. For a time-varying potential in the dual-averaging convention, the time dependence enters only through the forcing term $r_t$ of the theorem. \emph{(ii)} If the residual obeys $\dot v=-G_tv$ on $[0,T]$ and
$\langle K_{\mathrm{ref}}x,x\rangle\ge0$ for a reference generator $K_{\mathrm{ref}}$, the reference flow
$\dot w=-K_{\mathrm{ref}}w$ with $w(0)=v(0)$ satisfies
$\|v(T)-w(T)\|\le\int_0^T\|G_t-K_{\mathrm{ref}}\|\,\|v_t\|\,dt$, the deviation from the reference generator
(Proposition~\ref{prop:duhamel}). For the square loss $G_t=K^\Phi_t$.
\emph{(iii)} For $0<\beta_2<1$ and $\epsilon>0$, Adam's bias-corrected second moment is a convex combination of the
squared gradients of the run so far,
weighted toward the most recent ones (its averaging window). Its diagonal preconditioner entry
$1/(\sqrt{\hat v_k}+\epsilon)$ therefore lies within the factor $(\sqrt{\max g^2}+\epsilon)/(\sqrt{\min g^2}+\epsilon)$
of the sign-descent entry $1/(\lvert g_k\rvert+\epsilon)$\ \citep{BallesHennig18}, the extremes taken over
the averaged gradients.
\emph{(iv)} Let $0<\beta_1<1$ and $\eta>0$. With the preconditioner frozen and without bias correction, Adam on a mode of
preconditioned rate $\lambda$ is exponential-moving-average
momentum, $z_{k+1}=(1+\beta_1-\eta(1-\beta_1)\lambda)z_k-\beta_1z_{k-1}$. Put
$\lambda_\eta:=\eta(1-\beta_1)\lambda$. For $\lambda_\eta<(1-\sqrt{\beta_1})^2$ the mode is overdamped and its per-step
factor strictly decreases in $\lambda$, so these factors are in the HN order. For
$(1-\sqrt{\beta_1})^2<\lambda_\eta<(1+\sqrt{\beta_1})^2$ it is underdamped and both characteristic roots have modulus
$\sqrt{\beta_1}$ at every rate. The recurrence is stable (both characteristic roots in the open unit disc) if and only if
$0<\eta\lambda<2(1+\beta_1)/(1-\beta_1)$.
\evidence{EV5}
\end{proposition}
\proofinappendix

By clause (i) the adaptive flows have a frozen generator, with its rate flag. On its averaging window, however, Adam is
sign descent to within the factor of clause (iii), and sign descent reaches the weight flag (Corollary~\ref{cor:weight-flag}).
Clause (iv) is the stability analysis of \citet[App.~A.1]{CohenAEoS22} for the frozen-preconditioner
recurrence, with the classical heavy-ball regimes of \citet{Polyak64} under
$\alpha\mapsto\eta(1-\beta_1)$. The bound of clause (ii) is classical as well.
What is added is using the bound as a deviation measured along the run and observing that the underdamped regime is rate-blind.

\section{The Defect Budget and the Identification Theorem}\label{sec:budget}\label{unit:budget}
The defect budget theorem gives an a posteriori certificate. Inserting the
frozen block-diagonal model into the true residual law leaves a remainder, the model's \defterm{defect} in the sense
of numerical analysis \citepx{Stetter78}{Zadunaisky76,Enright00}. The integral of the defect's operator norm along
the run controls the deviation of every HN-factor amplitude from its frozen exponential. A
deviation within a budget coupled to the threshold of Theorem~\ref{thm:threshold} certifies the order.

\subsection{Symmetrization and the Moving Grading}\label{sec:budget-symm}

\begin{lemma}[symmetrization]
\label{lem:symmetrization}\leantag{lem:symmetrization}
Let $H_t$ be $C^1$ along the run with $mI\preceq H_t\preceq MI$ (the regularity of Definition~\ref{def:fenchel-young-loss}). In the
\defterm{symmetrized amplitude} $z:=H_t^{-1/2}v$ the residual law reads
\[
\begin{gathered}
\dot z=-G_tz+N_tz+\tilde r_t ,\\
G_t:=H_t^{1/2}K^\Phi_tH_t^{1/2}\succeq0,\qquad
N_t:=\bigl(\tfrac d{dt}H_t^{-1/2}\bigr)H_t^{1/2},\qquad \tilde r_t:=H_t^{-1/2}r_t ,
\end{gathered}
\]
and the energies transfer within the constants: $M^{-1}\|v\|^2\le\|z\|^2\le m^{-1}\|v\|^2$. If the mean map is merely monotone (Proposition~\ref{prop:ladder}), so that $H_t=S_t+A_t$ with $S_t$ symmetric and $A_t$
skew, then the same conjugation by $S_t^{-1/2}$ carries the extra term $-S_t^{-1/2}A_tK^\Phi_tS_t^{1/2}z$, whose
operator has norm at most $\kappa_S^{1/2}\|A_t\|\,\|K^\Phi_t\|$, with $\kappa_S$ the condition number of $S_t$.
\end{lemma}
\begin{proof}
The square roots $H_t^{\pm1/2}$ exist and are differentiable in $t$: $H_t^{-1/2}$ is $M^{-1/2}$ times the
binomial series of the inverse square root in $I-H_t/M$, an operator of norm at most $1-m/M$.
The product rule gives $\dot z=\bigl(\tfrac d{dt}H_t^{-1/2}\bigr)v+H_t^{-1/2}\dot v$.
Substituting $v=H_t^{1/2}z$ and the residual law $\dot v=-H_tK^\Phi_tv+r_t$ (Theorem~\ref{thm:residual-law})
gives the display. Also $\langle G_tx,x\rangle=\langle K^\Phi_tH_t^{1/2}x,H_t^{1/2}x\rangle\ge0$, and
$\|v\|^2=\langle H_tz,z\rangle$ gives the energy bounds. For the monotone clause,
$\|S_t^{-1/2}\|\,\|S_t^{1/2}\|=\kappa_S^{1/2}$.
\end{proof}

\begin{remark}[the metric-drift bound]
\label{rem:metric-drift}\leantag{rem:metric-drift}
The operator $N_t$ of Lemma~\ref{lem:symmetrization}, the \emph{metric drift}, satisfies $\|N_t\|\le\|\dot H_t\|/(2m)$.
Write $R_t:=H_t^{1/2}$. Differentiating $R_t^{-1}R_t=I$ gives $N_t=-R_t^{-1}\dot R_t$, and differentiating
$R_t^2=H_t$ gives the Sylvester equation $R_t\dot R_t+\dot R_tR_t=\dot H_t$. Every operator
$Y$ satisfies $2\sqrt m\,\|Y\|\le\|R_tY+YR_t\|$. Indeed $Q:=(R_t-\sqrt m\,I)/(2\sqrt m)\succeq0$, because
$R_t\succeq\sqrt m\,I$, and $Y+QY+YQ=(R_tY+YR_t)/(2\sqrt m)$. For $0<\varsigma\le1$ the operator $I+\varsigma Q$ is
onto and does not decrease a norm, so
$\|Y\|\le\|(I+\varsigma Q)Y(I+\varsigma Q)\|\le(1-\varsigma)\|Y\|+\varsigma\|Y+QY+YQ\|+\varsigma^2\|QYQ\|$. Dividing by
$\varsigma$ and letting $\varsigma\to0$ gives $\|Y\|\le\|Y+QY+YQ\|$. Hence
$\|\dot R_t\|\le\|\dot H_t\|/(2\sqrt m)$, and $\|R_t^{-1}\|\le1/\sqrt m$ gives the bound. The metric-drift defect is the
integral of $\|N_t\|$ along the run, computed from $H_t$ and $\dot H_t$. The bound is an a priori estimate of it.
\end{remark}

\begin{lemma}[Kato's transformation function]
\label{lem:kato}\leantag{lem:kato}
Let $P_j(t)$, $t\in\R$, be a continuously differentiable resolution of the identity by orthogonal projections, a
moving grading. With
$A_K:=\sum_j\dot P_jP_j$ one has $P_iA_KP_i=0$ (purely off-block) and $[A_K,P_i]=\dot P_i$, and $A_K$ is skew. The equation
$\dot W=A_KW$ with $W(0)=I$ has a unique solution for all $t$. It is orthogonal, its inverse solves
$\dot{(W^{-1})}=-W^{-1}A_K$, and it conjugates the projections to constants, $W^{-1}P_i(t)W=P_i(0)$
\citep{Kato50}. For a trajectory $y$ of a linear law, the transformed trajectory $x:=W^{-1}y$ sees a constant
grading, and $\|P_i(t)y(t)\|=\|P_i(0)x(t)\|$ identically.
\end{lemma}
\proofinappendix

A grading given on $[0,T]$, $T>0$, as along a run, with one-sided derivatives at the two ends, extends to the line with the same regularity, by conjugation with
$e^{(t-T)A_K(T)}$ beyond $T$ and likewise before $0$.

\subsection{The Defect Budget Theorem}\label{sec:budget-theorem}

Fix an orthogonal grading $\{\Pi_j\}$ of the symmetrized space (its elements are the \emph{factors}) and write
$d_j:=\operatorname{tr}\Pi_j$ for the factor dimensions. In the applications the factors are the HN factors and the grading
consists of the spectral clusters of the frozen generator (groups of eigenvalues separated from the rest by gaps
that persist along the run, Lemma~\ref{lem:spectral-cluster}), transported
along the run by Kato's transformation function (Lemma~\ref{lem:kato}). From here on $G_t$ is the symmetrized
generator, no longer the $H_tK^\Phi_t$ of \secref{sec:law}. Split it into its
block-diagonal and off-block parts, $G_t=D_t+E_t$ with $D_t:=\sum_j\Pi_jG_t\Pi_j$.

\begin{lemma}[the defect decomposition]
\label{lem:defect-decomposition}\leantag{lem:defect-decomposition}
Let $\{\Pi_j\}$ be an orthogonal grading by nonzero projections of a finite-dimensional inner-product space. Write
$X^{\top}$ for the
adjoint of an operator $X$ on it, $X_{\mathrm{sym}}:=\tfrac12(X+X^{\top})$ and $X_{\mathrm{sk}}:=\tfrac12(X-X^{\top})$
for its symmetric and skew parts, $\mathcal C(X):=\sum_j\Pi_jX\Pi_j$ for its \defterm{pinching} by the grading
\citep{Davis59}, and $X_{\mathrm{sc}}:=\sum_jd_j^{-1}\operatorname{tr}(\Pi_jX)\,\Pi_j$ for its \defterm{block-scalar part}.
Every operator $X$ is uniquely the sum
\[
X=\sum_jx_j\Pi_j+X_{\mathrm{in}}+X_{\mathrm{off}}+X_{\mathrm{sk}}
\]
of a block-scalar operator, a symmetric block-diagonal operator with $\operatorname{tr}(\Pi_jX_{\mathrm{in}})=0$ for
every $j$, a symmetric off-block operator, with $\Pi_jX_{\mathrm{off}}\Pi_j=0$ for every $j$, and a skew operator. The
summands are $x_j=d_j^{-1}\operatorname{tr}(\Pi_jX_{\mathrm{sym}})$, $X_{\mathrm{in}}=\mathcal C(X_{\mathrm{sym}})-(X_{\mathrm{sym}})_{\mathrm{sc}}$
and $X_{\mathrm{off}}=X_{\mathrm{sym}}-\mathcal C(X_{\mathrm{sym}})$. They are pairwise orthogonal for the trace inner
product $\langle X,Y\rangle:=\operatorname{tr}(X^{\top}Y)$. Symmetrization, pinching and the block-scalar map are
contractions of the operator norm \citep{Davis59}.
\end{lemma}
\proofinappendix

In the Kato frame, the coordinates $W^{-1}z$ of Lemma~\ref{lem:kato}, the symmetrized law of
Lemma~\ref{lem:symmetrization} reads $\dot z=L_tz+\tilde r_t$ with
\[
L_t=-G_t-A_K(t)+N_t-M_t ,\qquad M_t:=S_t^{-1/2}A_tK^\Phi_tS_t^{1/2},
\]
where $A_K$ is the rotation generator of the grading, $N_t$ is
the metric drift, and $M_t$ is the monotonicity term of a merely monotone mean map (Proposition~\ref{prop:ladder}(iv), and
$M_t=0$ for a gradient mean map). The conjugated operators and the amplitude keep their names, since conjugation by the orthogonal
transformation function preserves every norm used.

Choose a scalar rate profile $\lambda_j(t)\ge0$ per factor, put $\Lambda_j(t):=\int_0^t\lambda_j$, and call
$\mathfrak D_t:=L_t+\sum_j\lambda_j(t)\Pi_j$ the \defterm{defect operator}: it is the part of the generator that
the frozen block-diagonal model $\dot w=-\sum_j\lambda_j\Pi_jw$ omits. In that model each factor amplitude is the
\emph{frozen exponential} $e^{-\Lambda_j(t)}\|\Pi_jz(0)\|$. By Lemma~\ref{lem:defect-decomposition},
\[
\mathfrak D_t=\sum_j\bigl(\lambda_j-g_j\bigr)\Pi_j-\Bigl(D_t-\sum_jg_j\Pi_j\Bigr)-E_t-A_K(t)+N_t-M_t ,\qquad
g_j(t):=d_j^{-1}\operatorname{tr}(\Pi_jG_t).
\]
The first term is the rate mismatch. It is block-scalar, so it modulates the learning times, and the block-averaged profile $\lambda_j=g_j$ removes it. The second term is
the block-traceless in-block part of the generator. The third term is its off-block part and the fourth, $A_K$, is skew.
The last two terms come from the loss: the motion of its metric and the skew part of the mean map's Jacobian. Their components spread over all four parts of
the decomposition, and each is bounded by its full operator norm.

The five \defterm{defect integrals} of a run on $[0,T]$ are the
integrated operator norms of these sources,
\[
\begin{aligned}
&\mathfrak E_{\mathrm{off}}(T):=\int_0^T\|E_t\|\,dt,\qquad
\mathfrak E_{\mathrm{drift}}(T):=\int_0^T\|N_t\|\,dt,\qquad
\mathfrak E_{\mathrm{rot}}(T):=\int_0^T\Bigl\|\sum_j\dot P_jP_j\Bigr\|\,dt,\\
&\mathfrak E_{\mathrm{mono}}(T):=\int_0^T\kappa_S^{1/2}\|A_t\|\,\|K^\Phi_t\|\,dt,\qquad
\mathfrak E_{\mathrm{in}}^{(j)}(T):=\int_0^T\bigl\|\Pi_jD_t\Pi_j-\lambda_j(t)\Pi_j\bigr\|\,dt ,
\end{aligned}
\]
the off-block, metric-drift, frame-rotation, monotonicity and in-block defects. Here $P_j(t)$ are the moving
cluster projections of Lemma~\ref{lem:kato}, with $P_j(0)=\Pi_j$.
In-block rotation leaves the factor projections fixed, so it contributes no frame-rotation defect.
The monotonicity defect dominates $\int_0^T\|M_t\|\,dt$ by Lemma~\ref{lem:symmetrization}. The in-block defect
combines the first two terms of $\mathfrak D_t$ on the factor. For the block-averaged profile it vanishes exactly when the factor is a scalar
block: one-dimensional modes, or an HN factor of equal in-factor rates. Two further quantities enter: the forcing
integral $\mathcal R(T):=\int_0^T\|\tilde r_t\|\,dt$ and the trajectory envelope
$\mathcal Z(T):=e^{(\mathfrak E_{\mathrm{drift}}+\mathfrak E_{\mathrm{mono}})(T)}\bigl(\|z(0)\|+\mathcal R(T)\bigr)$.
The monotonicity term appears in the exponent because it is not skew. Each of these quantities is
computed from the run. None is a hypothesis.

\begin{trunktheorem}{thm:defect-budget}
\label{thm:defect-budget}\leantag{thm:defect-budget}
Fix a grading $\{\Pi_j\}$ and a rate profile $\lambda_j\ge0$ as above. Along every run of Theorem~\ref{thm:residual-law},
symmetrized by Lemma~\ref{lem:symmetrization} and written in the Kato frame of the grading, every factor amplitude tracks its
frozen exponential within the bound
\[
\begin{aligned}
\Bigl|\ \|\Pi_jz(T)\|-e^{-\Lambda_j(T)}\|\Pi_jz(0)\|\ \Bigr|
&\le\bigl(\mathfrak E_{\mathrm{off}}+\mathfrak E_{\mathrm{drift}}+\mathfrak E_{\mathrm{rot}}+\mathfrak E_{\mathrm{mono}}
+\mathfrak E_{\mathrm{in}}^{(j)}\bigr)(T)\,\mathcal Z(T)+\mathcal R(T)\\
&=:\delta_j(T),
\end{aligned}
\]
and $\|z(t)\|\le\mathcal Z(T)$ on $[0,T]$. In particular, with $\delta(T):=\max_j\delta_j(T)$ the \defterm{defect total}, the run's amplitude
profile at $T$ lies within $\delta(T)$ of the frozen profile $\bigl(e^{-\Lambda_j(T)}\|\Pi_jz(0)\|\bigr)_j$.
\evidence{EV4, ET3, ET6}%
\end{trunktheorem}
\proofinappendix

\emph{Lineage.} The two-sided bound is the variation-of-constants bound for a nonautonomous linear system whose
unperturbed part is a block-diagonal contraction \citep{Coppel65}. The transformation function is that of
\citet{Kato50}, read as a kinematic similarity, a Lyapunov transformation between linear systems \citep{Adrianova95}. In the adiabatic scaling the
frame-rotation term is the pre-adiabatic $O(1)$ Duhamel term. The adiabatic theorems with a gap, unitary with explicit constants \citep{JRS07} and dissipative
\citepx{NenciuRasche92}{AFGG12}, improve it by a factor $1/T$ through integration by parts against the gap, so the theorem
here is weaker in the slow limit and more general otherwise. The persistence of the order under the budget is the
finite-time, explicit analog of the roughness of exponential dichotomies \citep{Coppel78} and of the
finite-time dichotomy spectrum \citep{BDS09}. The statement follows the convention of a posteriori estimation
\citep{Estep95}, in that it reports both the estimator and the computed quantity it bounds. Four points are new: the
measurement of the defects along the run (an a posteriori certificate against the frozen data), the in-block defect as a measured
term in place of a scalar-blocks hypothesis, the coupling to the
threshold below, and the use of the decomposition of Lemma~\ref{lem:defect-decomposition} to enumerate the terms of the defect total.

\emph{Two sources outside the decomposition.} The defect operator exhausts the continuous-time deterministic
law, and two sources of deviation lie outside it. The first is the local truncation error of a discrete-time
optimizer, which would enter the bound of Theorem~\ref{thm:defect-budget} as one more integrated term and
is treated here only where it is exact (Proposition~\ref{prop:discrete-time}, the solvable model at a renormalized rate).
The second is the martingale term of minibatch sampling, which no theorem here bounds in general (\secref{sec:discussion}).

\subsection{From the Budget to the Order}\label{sec:budget-order}

The \defterm{defect budget} is the amount the defect total may reach for the order to be certified.

\begin{proposition}[budget implies order]
\label{prop:order-preservation}\leantag{prop:order-preservation}
Let $(b,\lambda)$ be spectral data with rate separation $r>1$, let $0<\varepsilon<\varepsilon_0$, and let
$0\le\delta<\sqrt\varepsilon$ satisfy the \emph{budget inequality}
\[
\delta\ \le\ \min\Bigl(\frac{\sqrt\varepsilon}{2},\ c_0\sqrt\varepsilon\,\frac{\sqrt{\varepsilon_0}-\sqrt\varepsilon}{\sqrt{\varepsilon_0}}\Bigr),
\qquad c_0:=\frac{r-1}{r+2}.
\]
Put $\varepsilon_\pm:=(\sqrt\varepsilon\pm\delta)^2$. Then for every step $j$ of the flag and
every amplitude profile $(a_\rho)$ within $\delta$ of the frozen amplitudes $e^{-\lambda_\rho t}\sqrt{b_\rho}$ at
the frozen $\varepsilon_-$-completion time $t=\tau_j(\varepsilon_-)$ of the $j$-th factor, the $\varepsilon$-learned set
$\{\rho:\ a_\rho^2\le\varepsilon\}$ equals $V_j$. The set equality holds already under the pair
inequality $(\star)$: $\log\bigl(b_{\max}/\varepsilon_-\bigr)<r\log\bigl(b_{\min}/\varepsilon_+\bigr)$ together
with $\varepsilon_+<b_{\min}$, without the hypothesis $\varepsilon<\varepsilon_0$. The budget inequality, with
$\varepsilon<\varepsilon_0$, implies both. For $\varepsilon<\varepsilon_0$ the pair inequality $(\star)$ holds if and only if
$\delta<\delta_{\max}:=\sqrt\varepsilon\,x^\ast$, with
$x^\ast\in(0,1)$ the unique root of $r\log(1+x)-\log(1-x)=\tfrac{r-1}2\log(\varepsilon_0/\varepsilon)$. In this
sense $\delta_{\max}$ is the sharp admissible budget.%
\evidence{EV4, ET6}%
\end{proposition}
\proofinappendix

Figure~\ref{fig:budget-certificate} draws Theorem~\ref{thm:defect-budget} and Proposition~\ref{prop:order-preservation}
on two factors. The leading factor $\sqrt\varepsilon$ of the budget is not an artifact of the estimate. The two-sided bound
requires $\delta<\sqrt\varepsilon$, so the admissible budget vanishes like $\sqrt\varepsilon$ for every $\varepsilon_0$.

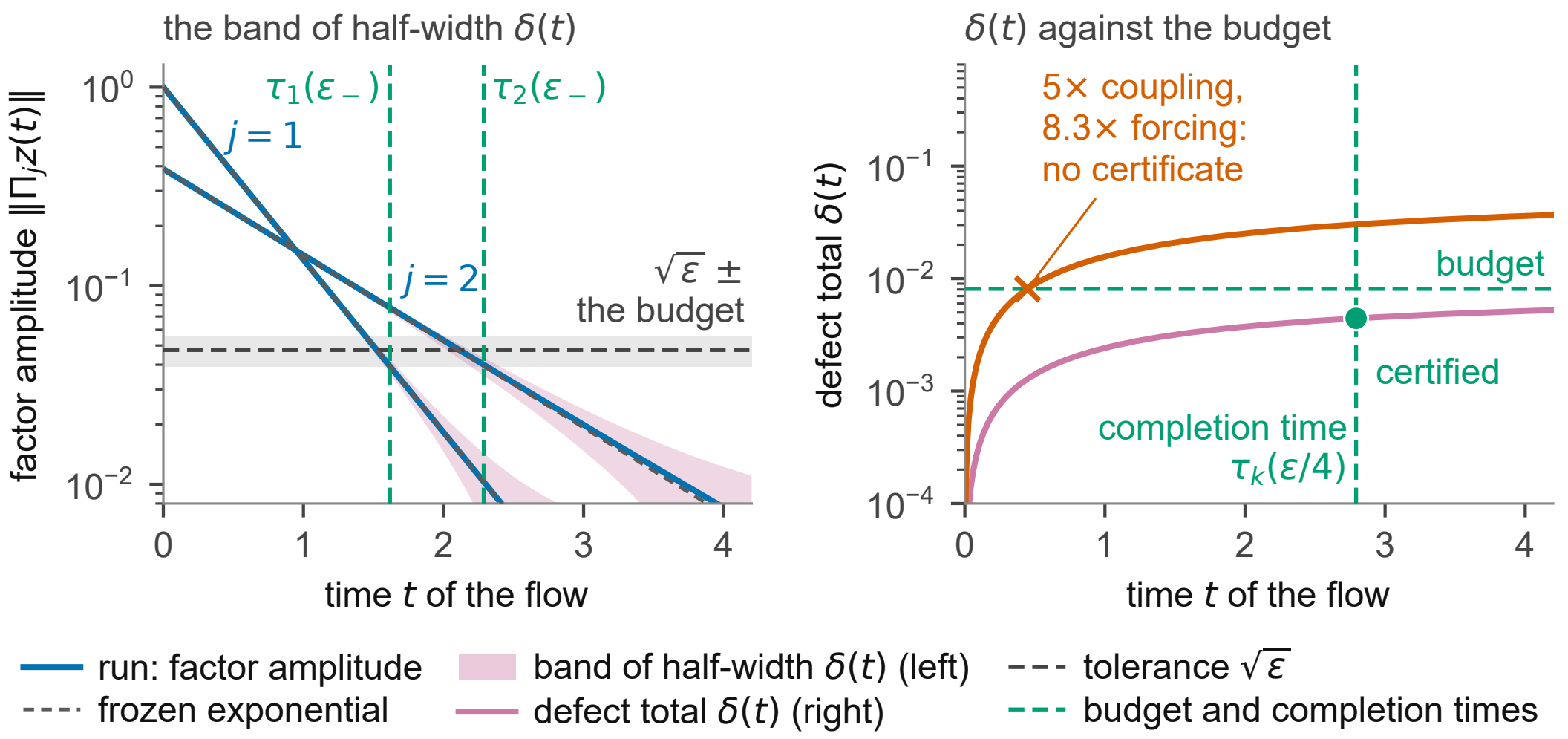
\rfigure{fig-budget-certificate}{budget-certificate}{For a two-factor run of the symmetrized law, the factor amplitudes against the time $t$ of the flow with their
frozen exponentials, the band of half-width $\delta(t)$ and the tolerance band (left), and the defect total
$\delta(t)$ of this run and of a run with stronger coupling against the budget (right), on one time axis,
vertical axes logarithmic. Left: rates $2$ and $1$, weights $1$ and $0.15$, $\varepsilon=\varepsilon_0/10$. The
purple band is frozen$\,\pm\,\delta(t)$ (Theorem~\ref{thm:defect-budget}) around the frozen exponentials
$e^{-\lambda_jt}\sqrt{b_j}$, and the tolerance band has half-width equal to the budget of
Proposition~\ref{prop:order-preservation}. Factor $j=1$ leaves the tolerance band before factor $j=2$ enters it, so
every run in the purple band has learned set $V_1$ at $\tau_1(\varepsilon_-)$ and $V_2$ at $\tau_2(\varepsilon_-)$.
Right: $\delta(t)$ is below the budget at $\tau_k(\varepsilon/4)$, which bounds every $\tau_j(\varepsilon_-)$. With five times the coupling
and $8.3$ times the forcing, the second run (vermillion) exceeds the budget early.}

\subsection{The Prefix Certificate}\label{sec:budget-prefix}

The hypothesis of Proposition~\ref{prop:order-preservation} compares one number, the defect total of
Theorem~\ref{thm:defect-budget} (a maximum over every factor), with one budget computed from
the extreme weights and the smallest rate ratio of the whole flag. One step $V_j$ of the flag needs less. Its
conclusion is an equality of sets at one time, and its proof uses the amplitudes of
the factors inside $V_j$ only from above and those outside only from below.
The pair inequality that keeps the two sides apart involves only the $j$-th gap of the flag. The
one-sided form of the budget is exact for the frozen block flow $\dot w=-D_tw$, in which a factor decays no
faster than its fastest rate and no slower than its slowest one. The spread of a factor's rates,
which the term $\mathfrak E_{\mathrm{in}}^{(j)}$ bounds, therefore enters a one-sided bound only through one
edge of the factor's interval of rates (its rate window, defined next): the slow edge for a bound from above, the
fast edge for a bound from below. One-sided bounds then suffice. Figure~\ref{fig:prefix} draws the certificate at one gap.

\emph{Windows, edges, slips.} Fix the grading and the frame of Theorem~\ref{thm:defect-budget} and index
the factors by the modes $\rho\in\Sigma_b$ of the spectral data of the frozen generator: the weights
$b_\rho=\|\Pi_\rho z(0)\|^2$, the rates $\lambda_\rho$, and the steps $V_j=\{\rho:\lambda_\rho\ge\lambda^{(j)}\}$.
The \defterm{rate window} of a factor is the interval $[\lambda_\rho^-,\lambda_\rho^+]$
spanned by the eigenvalues of the frozen generator $G_0$ on its range. For an exact eigenspace it is a point, the scalar-block case of \secref{sec:budget-theorem} at $t=0$. For an unresolved remainder of the spectrum taken as one factor, $\lambda_\rho^-=0$ and
$\lambda_\rho^+$ is its largest eigenvalue. Along the run the \emph{running edges} are the extreme
Rayleigh quotients of the in-block generator, its extreme eigenvalues when the factor has finite rank,
\[
\lambda_\rho^-(t):=\min\operatorname{spec}\bigl(\Pi_\rho G_t\Pi_\rho\big|_{\operatorname{ran}\Pi_\rho}\bigr),\qquad
\lambda_\rho^+(t):=\max\operatorname{spec}\bigl(\Pi_\rho G_t\Pi_\rho\big|_{\operatorname{ran}\Pi_\rho}\bigr),
\]
with primitives $\Lambda_\rho^\pm(T):=\int_0^T\lambda_\rho^\pm(t)\,dt$. At $t=0$ the running edges are the
frozen ones, $\lambda_\rho^\pm(0)=\lambda_\rho^\pm$. In the Kato frame they are the extreme Rayleigh
quotients of $G_t$ on the moving cluster subspace $\operatorname{ran}P_\rho(t)$. The \emph{edge slips}
\[
S_\rho^-(T):=\int_0^T\bigl(\lambda_\rho^--\lambda_\rho^-(t)\bigr)_+\,dt ,\qquad
S_\rho^+(T):=\int_0^T\bigl(\lambda_\rho^+(t)-\lambda_\rho^+\bigr)_+\,dt
\]
measure how far the slow running edge falls below the rate window and the fast one rises above it. The
\defterm{comparison total}
\[
\delta^\flat(T):=\bigl(\mathfrak E_{\mathrm{off}}+\mathfrak E_{\mathrm{drift}}+\mathfrak E_{\mathrm{rot}}
+\mathfrak E_{\mathrm{mono}}\bigr)(T)\,\mathcal Z(T)+\mathcal R(T)
\]
is the defect total without its in-block term, the same number for every factor. The
\emph{one-sided deviations} of a factor, $\delta_\rho^+$ from above and $\delta_\rho^-$ from below, are
\[
\delta_\rho^+(T):=\delta^\flat(T)+\bigl(e^{S_\rho^-(T)}-1\bigr)e^{-\lambda_\rho^-T}\sqrt{b_\rho},\qquad
\delta_\rho^-(T):=\delta^\flat(T)+\bigl(1-e^{-S_\rho^+(T)}\bigr)e^{-\lambda_\rho^+T}\sqrt{b_\rho}.
\]
The spread of a factor's rates enters neither deviation. By Weyl's inequality the slips are dominated by the
\emph{in-block motion} $\mathfrak E_{\mathrm{mov}}^{(\rho)}(T):=\int_0^T\|\Pi_\rho(G_t-G_0)\Pi_\rho\|\,dt$.
For a point window with the constant profile $\lambda_\rho$, the motion is the in-block defect,
$S_\rho^\pm(T)\le\mathfrak E_{\mathrm{mov}}^{(\rho)}(T)=\mathfrak E_{\mathrm{in}}^{(\rho)}(T)$.

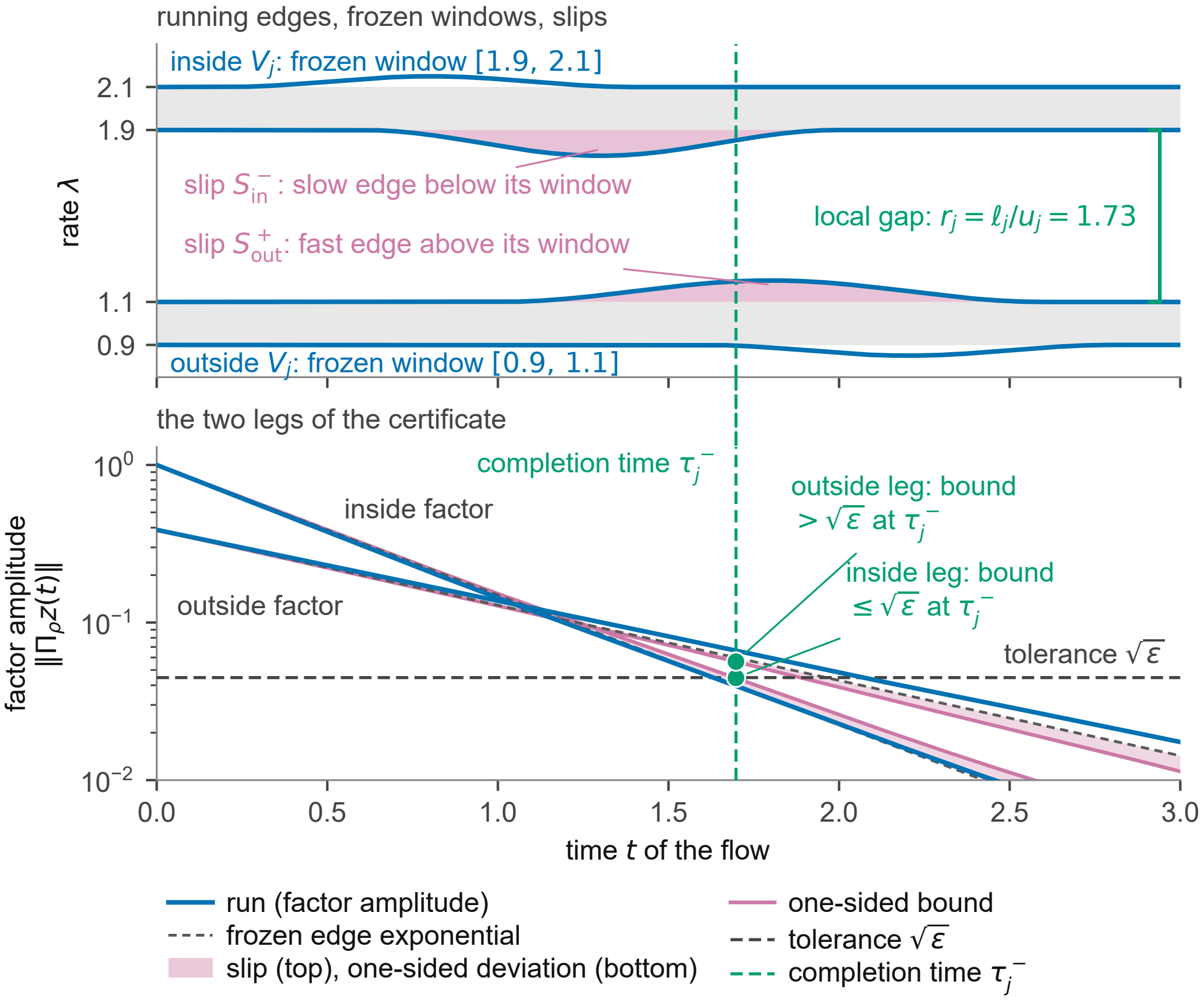
\rfigure{fig-prefix}{prefix}{At one gap of the flag, the running edges of the two factors that bracket it against the time $t$ of the flow,
with their frozen windows and slips (top), and, on the same time axis, the factor amplitudes with the one-sided
bounds of the prefix certificate (bottom). The slowest factor inside $V_j$ (window $[1.9,2.1]$, weight $1$) and
the fastest outside it (window $[0.9,1.1]$, weight $0.15$) give $r_j=\ell_j/u_j=1.73$ and
$\varepsilon_0^{(j)}=0.011$, and the tolerance is $\varepsilon=0.002$. Top: the bounds count only the slip of the inside factor's
slow edge below its window and of the outside factor's fast edge above its window (purple). Bottom
(logarithmic): the amplitudes with the bounds of Lemma~\ref{lem:one-sided-budget}(ii), the inside factor from
above and the outside from below. At the completion time $\tau_j^-$ the upper bound is at most $\sqrt\varepsilon$
and the lower exceeds it, so the learned set is $V_j$ (Proposition~\ref{prop:prefix}(iii)).}

\begin{lemma}[the one-sided bounds]
\label{lem:one-sided-budget}\leantag{lem:one-sided-budget}
Along every run of Theorem~\ref{thm:residual-law}, symmetrized by
Lemma~\ref{lem:symmetrization} and written in the
frame of Theorem~\ref{thm:defect-budget}, every factor amplitude satisfies, for every $T\ge0$,
\begin{enumerate}[label=(\roman*),leftmargin=2em,itemsep=1pt]
\item $e^{-\Lambda_\rho^+(T)}\sqrt{b_\rho}-\delta^\flat(T)\ \le\ \|\Pi_\rho z(T)\|\ \le\ e^{-\Lambda_\rho^-(T)}\sqrt{b_\rho}+\delta^\flat(T)$,
\item $e^{-\lambda_\rho^+T}\sqrt{b_\rho}-\delta_\rho^-(T)\ \le\ \|\Pi_\rho z(T)\|\ \le\ e^{-\lambda_\rho^-T}\sqrt{b_\rho}+\delta_\rho^+(T)$,
\item for a nonzero factor and every profile $\lambda_\rho(t)$, of either sign,
$\Lambda_\rho(T)-\mathfrak E_{\mathrm{in}}^{(\rho)}(T)\le\Lambda_\rho^-(T)\le\Lambda_\rho^+(T)\le\Lambda_\rho(T)+\mathfrak E_{\mathrm{in}}^{(\rho)}(T)$.
\end{enumerate}
When the window is a point, (ii) holds with the deviation $\delta_\rho(T)$ of Theorem~\ref{thm:defect-budget}
at the constant profile $\lambda_\rho$ in place of $\delta_\rho^\pm(T)$. Inserting (iii) in (i) yields the display of Theorem~\ref{thm:defect-budget} with
the in-block term bounded as $\bigl(e^{\mathfrak E_{\mathrm{in}}^{(\rho)}(T)}-1\bigr)e^{-\Lambda_\rho(T)}\sqrt{b_\rho}$
in place of $\mathfrak E_{\mathrm{in}}^{(\rho)}(T)\mathcal Z(T)$.
\end{lemma}
\begin{proof}
\emph{Frame.} By Lemma~\ref{lem:kato} the trajectory $y$ of the moving grading and its Kato-frame amplitude
$z=W^{-1}y$ satisfy $\|P_\rho(t)y(t)\|=\|\Pi_\rho z(t)\|$, with $\Pi_\rho=P_\rho(0)$ constant (the $x$ of the lemma is
written $z$ here). Write $G_t=D_t+E_t$. Then $\dot z=-D_tz+F_t$ with $F_t=-E_tz-A_Kz+N_tz-M_tz+\tilde r_t$. On
$[0,T]$, $\|F_t\|\le f_t$, where $f_t$ is the sum of the four defect integrands of $\delta^\flat$ times the trajectory
envelope $\mathcal Z(T)$ of Theorem~\ref{thm:defect-budget}, plus $\|\tilde r_t\|$, so that
$\int_0^Tf_t\,dt=\delta^\flat(T)$. \emph{Factor amplitude.} Put $\zeta:=\Pi_\rho z$. Since $D_t$ is block-diagonal,
$\langle\dot\zeta,\zeta\rangle=-\langle G_t\zeta,\zeta\rangle+\langle\Pi_\rho F_t,\zeta\rangle$. The block form
$\langle G_t\zeta,\zeta\rangle$ lies between $\lambda_\rho^-(t)\|\zeta\|^2$ and $\lambda_\rho^+(t)\|\zeta\|^2$, because
the running edges are the extreme Rayleigh quotients of $G_t$ on $\operatorname{ran}\Pi_\rho$. They are nonnegative,
because $G_t\succeq0$. The last term is at most $f_t\|\zeta\|$ in absolute value, by $\|\Pi_\rho\|\le1$.
\emph{Barriers.} For $\varsigma>0$ the regularized amplitude $n_\varsigma:=(\|\zeta\|^2+\varsigma^2)^{1/2}$ has
$\dot n_\varsigma=\langle\dot\zeta,\zeta\rangle/n_\varsigma$ and
$n_\varsigma-\varsigma\le\|\zeta\|^2/n_\varsigma\le n_\varsigma$. A function that starts below a barrier, and whose
derivative is at most the barrier's wherever it is not below the barrier, stays below it (otherwise their difference
would be positive at the end of an interval on which it starts at zero and has nonpositive derivative, against the
mean value theorem). Take
$\bar n(t):=e^{-\Lambda_\rho^-(t)}(\sqrt{b_\rho}+\varsigma)+\int_0^tf+\varsigma$. Where $n_\varsigma\ge\bar n$,
$\|\zeta\|^2/n_\varsigma\ge\bar n-\varsigma\ge e^{-\Lambda_\rho^-(t)}(\sqrt{b_\rho}+\varsigma)$, so
$\dot n_\varsigma\le-\lambda_\rho^-(t)\|\zeta\|^2/n_\varsigma+f_t\le\dot{\bar n}$. Hence $n_\varsigma\le\bar n$. In the
same way $n_\varsigma$ stays above $e^{-\Lambda_\rho^+(t)}\sqrt{b_\rho}-\int_0^tf$, by the upper bound of the block
form and $\|\zeta\|^2/n_\varsigma\le n_\varsigma$. Since $\|\zeta\|\le n_\varsigma\le\|\zeta\|+\varsigma$, letting
$\varsigma\to0$ gives (i). \emph{Slips.} By the definition of the slips,
$\Lambda_\rho^-(T)\ge\lambda_\rho^-T-S_\rho^-(T)$ and $\Lambda_\rho^+(T)\le\lambda_\rho^+T+S_\rho^+(T)$,
so $e^{-\Lambda_\rho^-(T)}\le e^{S_\rho^-(T)}e^{-\lambda_\rho^-T}$ and
$e^{-\Lambda_\rho^+(T)}\ge e^{-S_\rho^+(T)}e^{-\lambda_\rho^+T}$. Inserted in (i) these are the two
inequalities of (ii). For a point window, Theorem~\ref{thm:defect-budget} is a two-sided bound by
$\delta_\rho(T)$ about the same frozen exponential, which gives both one-sided inequalities with
$\delta_\rho(T)$. \emph{Edges within the defects.} For a unit vector $x$ in $\operatorname{ran}\Pi_\rho$,
$\lvert\langle G_tx,x\rangle-\lambda_\rho(t)\rvert=\lvert\langle(\Pi_\rho D_t\Pi_\rho-\lambda_\rho(t)\Pi_\rho)x,x\rangle\rvert
\le\|\Pi_\rho D_t\Pi_\rho-\lambda_\rho(t)\Pi_\rho\|$, so each running edge differs from the profile by at most the in-block
defect integrand. Integrating gives (iii). Inserting (iii) in (i) gives the
stated bound, since $e^{-\Lambda_\rho^-}\le e^{\mathfrak E_{\mathrm{in}}^{(\rho)}}e^{-\Lambda_\rho}$
and $e^{-\Lambda_\rho^+}\ge e^{-\mathfrak E_{\mathrm{in}}^{(\rho)}}e^{-\Lambda_\rho}$ with
$1-e^{-a}\le e^a-1$. The Weyl bound on the slips is the same computation with the constant
$G_0$ in place of the profile. The compressions of $G_t$ and $G_0$ to the block differ in norm by
$\|\Pi_\rho(G_t-G_0)\Pi_\rho\|$, so each edge moves by at most that amount. For a point window
$\Pi_\rho G_0\Pi_\rho=\lambda_\rho\Pi_\rho$ makes the motion the in-block defect of the constant
profile. For a
fixed grading the same proof applies with $\mathfrak E_{\mathrm{rot}}=0$ and the off-block part taken
against that grading.
\end{proof}

\emph{Local data of a step.} For a step $V_j$ with $1\le j\le k$ put
\[
\ell_j:=\min_{\rho\in V_j}\lambda_\rho^-,\qquad u_j:=\max_{\rho\notin V_j}\lambda_\rho^+,\qquad
r_j:=\ell_j/u_j,\qquad \bar b_j:=\max_{\rho\in V_j}b_\rho,\qquad \underline b_j:=\min_{\rho\notin V_j}b_\rho .
\]
Here $r_j$ is the \emph{local separation} at the $j$-th gap, defined when $\lambda_\rho^+>0$ outside $V_j$, and
$\bar b_j$ and $\underline b_j$ are the local extreme weights. For windows
ordered as the flag, $\ell_j$ is the slow edge of the $j$-th factor and $u_j$ the fast edge of
the $(j+1)$-st, so for point windows $r_j=\lambda^{(j)}/\lambda^{(j+1)}\ge r$.
The \emph{local threshold} is
\[
\varepsilon_0^{(j)}:=\min\Bigl(\bigl(\underline b_j^{\,r_j}/\bar b_j\bigr)^{1/(r_j-1)},\ \underline b_j\Bigr),
\]
whose first entry, written $\varepsilon_0'^{(j)}$, is the threshold of Theorem~\ref{thm:threshold} computed from the local data
and is the minimum whenever $r_j>1$ and $\underline b_j\le\bar b_j$. For $j=k$ the complement of $V_k$ is empty
and every quantity involving it is void. Extending the notation of Proposition~\ref{prop:order-preservation} to two deviations
$0\le\delta^+<\sqrt\varepsilon$ and $\delta^-\ge0$, put
$\varepsilon_-:=(\sqrt\varepsilon-\delta^+)^2$ and $\varepsilon_+:=(\sqrt\varepsilon+\delta^-)^2$. When
$\lambda_\rho^->0$ on $V_j$, let
\[
\tau_j^-:=\max_{\rho\in V_j}\ \frac1{2\lambda_\rho^-}\log_+\frac{b_\rho}{\varepsilon_-},\qquad \log_+:=\max(\log,0),
\]
be the frozen $\varepsilon_-$-completion time of $V_j$ at its slow edges: the time by which every
factor of $V_j$, decaying at its slowest frozen rate, has fallen below $\varepsilon_-$. For point
windows and $\varepsilon_-$ below the threshold of Theorem~\ref{thm:threshold} it is the frozen
$\varepsilon_-$-completion time of the $j$-th factor.

\begin{proposition}[the prefix certificate]
\label{prop:prefix}\leantag{prop:prefix}
Let $(b,\lambda)$ be the spectral data of the factors with rate windows, let $\varepsilon>0$, let
$1\le j\le k$ with $\lambda_\rho^->0$ on $V_j$ and $\lambda_\rho^+>0$ outside it, and let $\delta^+\in[0,\sqrt\varepsilon)$ and $\delta^-\ge0$.
\begin{enumerate}[label=(\roman*),leftmargin=2em,itemsep=1pt]
\item \emph{(The pair inequality.)} Suppose
\[
(\star_j)\qquad \log\bigl(\bar b_j/\varepsilon_-\bigr)<r_j\log\bigl(\underline b_j/\varepsilon_+\bigr),\qquad
\varepsilon_+<\underline b_j .
\]
Then every nonnegative amplitude profile $(a_\rho)$ with
\[
a_\rho\le e^{-\lambda_\rho^-\tau_j^-}\sqrt{b_\rho}+\delta^+\quad(\rho\in V_j),\qquad
a_\rho\ge e^{-\lambda_\rho^+\tau_j^-}\sqrt{b_\rho}-\delta^-\quad(\rho\notin V_j)
\]
satisfies $\{\rho:\ a_\rho^2\le\varepsilon\}=V_j$. For $j=k$ the conclusion needs only the first
family of inequalities and $\delta^+<\sqrt\varepsilon$.
\item \emph{(The prefix budget.)} For $j<k$ and $r_j>1$, the inequality $(\star_j)$ and its sign condition are
implied by
$\varepsilon<\varepsilon_0^{(j)}$, $\delta^+\le\sqrt\varepsilon/2$ and
\[
r_j\,\delta^-+2\,\delta^+\ \le\ (r_j-1)\sqrt\varepsilon\,\frac{\sqrt{\varepsilon_0^{(j)}}-\sqrt\varepsilon}{\sqrt{\varepsilon_0^{(j)}}} .
\]
For $\delta^+=\delta^-=\delta$ this is the budget of Proposition~\ref{prop:order-preservation} with the local
data in place of the global ones,
$\delta\le\min\bigl(\sqrt\varepsilon/2,\,c_0(r_j)\sqrt\varepsilon(\sqrt{\varepsilon_0^{(j)}}-\sqrt\varepsilon)/\sqrt{\varepsilon_0^{(j)}}\bigr)$
with $c_0(r_j)=(r_j-1)/(r_j+2)$. In the variables
$x^\pm:=\delta^\pm/\sqrt\varepsilon$ the inequality $(\star_j)$ reads
$r_j\log(1+x^-)-\log(1-x^+)<\tfrac{r_j-1}2\log\bigl(\varepsilon_0'^{(j)}/\varepsilon\bigr)$. Its left side is strictly increasing in each
variable. For $\varepsilon<\varepsilon_0'^{(j)}$ the sharp admissible deviation along any ray
$(x^+,x^-)=s\,(x_0^+,x_0^-)$ is therefore the unique root in $s$.
\item \emph{(The certified clause.)} Along a run as in Lemma~\ref{lem:one-sided-budget}: if $\delta^\pm$ satisfy the hypotheses of (i) or
of (ii) and the one-sided deviations of Lemma~\ref{lem:one-sided-budget} at the completion time $\tau_j^-$ obey
\[
\max_{\rho\in V_j}\delta_\rho^+(\tau_j^-)\le\delta^+,\qquad \max_{\rho\notin V_j}\delta_\rho^-(\tau_j^-)\le\delta^-
\]
(with $\delta_\rho(\tau_j^-)$ of Theorem~\ref{thm:defect-budget} admissible in place of $\delta_\rho^\pm(\tau_j^-)$
for a point window), then the $\varepsilon$-learned set of the run's symmetrized amplitudes at
$\tau_j^-$ is $V_j$.
\end{enumerate}
\evidence{ET7}
\end{proposition}
\begin{proof}
\emph{(i), inside.} For $\rho\in V_j$ the definition
of $\tau_j^-$ gives $e^{-2\lambda_\rho^-\tau_j^-}b_\rho\le\varepsilon_-$: if $b_\rho\le\varepsilon_-$
because $\tau_j^-\ge0$, and otherwise because $\tau_j^-\ge(2\lambda_\rho^-)^{-1}\log(b_\rho/\varepsilon_-)$.
Hence $a_\rho\le\sqrt{\varepsilon_-}+\delta^+=\sqrt\varepsilon$ and, $a_\rho$ being nonnegative,
$a_\rho^2\le\varepsilon$. \emph{(i), outside.} For $\rho\notin V_j$ it suffices that
$\tau_j^-<(2\lambda_\rho^+)^{-1}\log(b_\rho/\varepsilon_+)$, the right side being positive by the sign
condition: then $e^{-2\lambda_\rho^+\tau_j^-}b_\rho>\varepsilon_+$, so
$a_\rho>\sqrt{\varepsilon_+}-\delta^-=\sqrt\varepsilon$ and $a_\rho^2>\varepsilon$. If
$\bar b_j\le\varepsilon_-$ then $\tau_j^-=0$ and there is nothing to prove. Otherwise every term
of the maximum defining $\tau_j^-$ is at most $(2\ell_j)^{-1}\log(\bar b_j/\varepsilon_-)$, since
$\lambda_\rho^-\ge\ell_j>0$ and $\log_+(b_\rho/\varepsilon_-)\le\log(\bar b_j/\varepsilon_-)$. By
$(\star_j)$ and $\ell_j=r_ju_j$,
\[
\tau_j^-\le\frac{\log(\bar b_j/\varepsilon_-)}{2\ell_j}<\frac{r_j\log(\underline b_j/\varepsilon_+)}{2\ell_j}
=\frac{\log(\underline b_j/\varepsilon_+)}{2u_j}\le\frac{\log(b_\rho/\varepsilon_+)}{2\lambda_\rho^+},
\]
the last step by $\lambda_\rho^+\le u_j$, $b_\rho\ge\underline b_j$ and the positivity of
$\log(\underline b_j/\varepsilon_+)$. For $j=k$ only the inside leg occurs. \emph{(ii).} With
$x^\pm=\delta^\pm/\sqrt\varepsilon$ one has $\log(\bar b_j/\varepsilon_-)=\log(\bar b_j/\varepsilon)-2\log(1-x^+)$
and $r_j\log(\underline b_j/\varepsilon_+)=r_j\log(\underline b_j/\varepsilon)-2r_j\log(1+x^-)$. The
identity $(r_j-1)\log\varepsilon_0'^{(j)}=r_j\log\underline b_j-\log\bar b_j$ turns $(\star_j)$ into
$2r_j\log(1+x^-)-2\log(1-x^+)<(r_j-1)\log(\varepsilon_0'^{(j)}/\varepsilon)$, and this is the stated
form. The elementary bounds $\log(1+x)\le x$ for $x\ge0$ and $-\log(1-x)\le2x$ on $[0,\tfrac12]$
bound the left side by $2r_jx^-+4x^+$. Also $\log(\varepsilon_0'^{(j)}/\varepsilon)\ge\log(\varepsilon_0^{(j)}/\varepsilon)
>2(\sqrt{\varepsilon_0^{(j)}}-\sqrt\varepsilon)/\sqrt{\varepsilon_0^{(j)}}$ by $\log u>1-1/u$ at
$u=\sqrt{\varepsilon_0^{(j)}/\varepsilon}\ne1$. The budget, divided by $\sqrt\varepsilon$, is
$r_jx^-+2x^+\le(r_j-1)(\sqrt{\varepsilon_0^{(j)}}-\sqrt\varepsilon)/\sqrt{\varepsilon_0^{(j)}}$, and
the chain closes. The sign condition follows from the budget alone:
$r_jx^-\le(r_j-1)(\sqrt{\varepsilon_0^{(j)}}-\sqrt\varepsilon)/\sqrt{\varepsilon_0^{(j)}}$ gives
$\delta^-<\sqrt\varepsilon(\sqrt{\varepsilon_0^{(j)}}-\sqrt\varepsilon)/\sqrt{\varepsilon_0^{(j)}}<\sqrt{\varepsilon_0^{(j)}}-\sqrt\varepsilon$,
so $\sqrt{\varepsilon_+}<\sqrt{\varepsilon_0^{(j)}}$ and $\varepsilon_+<\varepsilon_0^{(j)}\le\underline b_j$.
Monotonicity of the left side of the ray form is that of $\log(1+x^-)$ and $-\log(1-x^+)$.
Write $c>0$ for the right side, positive since $\varepsilon<\varepsilon_0'^{(j)}$. A root exists because the left
side vanishes at $s=0$ and is at least $c$ at $s=(1-e^{-c})/x_0^+$. When $x_0^+=0$ the root is
$s=(e^{c/r_j}-1)/x_0^-$. The root is unique by the monotonicity, and $(\star_j)$ holds along the ray exactly below
it. \emph{(iii).} Lemma~\ref{lem:one-sided-budget}(ii)
at $T=\tau_j^-$ places the run's amplitudes $a_\rho=\|\Pi_\rho z(\tau_j^-)\|$ within the two families of
(i), with $\delta^\pm$ dominating the measured deviations on the respective sides. Then (i) gives the
set equality.
\end{proof}
\noindent Clause (iii) makes no hypothesis on the other gaps of the flag, on the spread of any factor's rates,
on the order of completion inside $V_j$, or on the global threshold.

\subsection{The Identification Theorem}\label{sec:budget-identification}

\begin{trunktheorem}{thm:identification}
\label{thm:identification}\leantag{thm:identification}
Let a run satisfy the hypotheses of Theorem~\ref{thm:residual-law}: a differentiable architecture, a Fenchel--Young
loss within its constants $(m,M)$, either mirror-flow convention and a mirror potential $\Phi_t$. Let $(b,\lambda)$ be
the spectral data of the frozen symmetrized generator (the spectral weights $b_\rho=\|\Pi_\rho z(0)\|^2$ on the clusters of
$G_0$, the rates $\lambda_\rho>0$ assigned to the clusters, their eigenvalues for eigenspaces), with rate
separation $r>1$ and threshold $\varepsilon_0$ as in
Theorem~\ref{thm:threshold}. Suppose one of the two budgets holds.
\begin{enumerate}[label=(\roman*),leftmargin=2em,itemsep=1pt]
\item \emph{(The global budget.)} For a tolerance $\varepsilon<\varepsilon_0$, the defect total of Theorem~\ref{thm:defect-budget},
computed with the constant rate profiles $\lambda_\rho(t)=\lambda_\rho$,
up to the frozen completion time $\tau_k(\varepsilon/4)$ of the last factor at tolerance $\varepsilon/4$
satisfies
\[
\delta\bigl(\tau_k(\varepsilon/4)\bigr)\ \le\ \min\Bigl(\frac{\sqrt\varepsilon}{2},\ c_0\sqrt\varepsilon\,\frac{\sqrt{\varepsilon_0}-\sqrt\varepsilon}{\sqrt{\varepsilon_0}}\Bigr),
\qquad c_0=\frac{r-1}{r+2}.
\]
\item \emph{(The prefix budget.)} Take a tolerance $\varepsilon$ and a
step $V_j$, $j<k$, with $\lambda_\rho^->0$ on $V_j$, $\lambda_\rho^+>0$ outside it, local separation $r_j>1$ and local
threshold $\varepsilon_0^{(j)}$. Two numbers $\delta_j^+\ge0$ and $\delta_j^-\ge0$ bound the one-sided deviations of
Lemma~\ref{lem:one-sided-budget} at the completion time $\tau_j^-$ of Proposition~\ref{prop:prefix}, taken at
$\varepsilon_-=(\sqrt\varepsilon-\delta_j^+)^2$: $\max_{\rho\in V_j}\delta_\rho^+(\tau_j^-)\le\delta_j^+$ and
$\max_{\rho\notin V_j}\delta_\rho^-(\tau_j^-)\le\delta_j^-$. They satisfy
\[
r_j\,\delta_j^-+2\,\delta_j^+\ \le\ (r_j-1)\sqrt\varepsilon\,\frac{\sqrt{\varepsilon_0^{(j)}}-\sqrt\varepsilon}{\sqrt{\varepsilon_0^{(j)}}},
\qquad \delta_j^+\le\frac{\sqrt\varepsilon}2,\qquad \varepsilon<\varepsilon_0^{(j)}.
\]
\end{enumerate}
Then under (i), for every step $j$ of the flag, the
$\varepsilon$-learned set of the frozen model at $\tau_j$ is $V_j$, and the $\varepsilon$-learned set of the run's
symmetrized amplitudes at the frozen $\varepsilon_-$-completion time of the $j$-th factor is $V_j$, where
$\varepsilon_-=\bigl(\sqrt\varepsilon-\delta(\tau_k(\varepsilon/4))\bigr)^2$. Under (ii) the $\varepsilon$-learned set
of the run's symmetrized amplitudes at $\tau_j^-$ is $V_j$. Under (i) the run thus reaches every step of the HN flag
of the stability function $Z_{(b,\lambda)}$ of its frozen spectral data, and under (ii) the step $V_j$.
\evidence{ET6, ET7}%
\end{trunktheorem}
\begin{proof}
The residual law (Theorem~\ref{thm:residual-law}) gives the equation.
Symmetrization (Lemma~\ref{lem:symmetrization}) makes the generator self-adjoint. Kato's transformation function
(Lemma~\ref{lem:kato}) freezes the grading. The defect budget theorem (Theorem~\ref{thm:defect-budget}) places the run's
amplitude profile within $\delta(\tau_k(\varepsilon/4))$ of the frozen one at every completion time
$\tau_j(\varepsilon_-)\le\tau_k(\varepsilon/4)$, the total being nondecreasing. The inequality holds because
$\delta\le\sqrt\varepsilon/2$ gives $\varepsilon_-\ge\varepsilon/4$, the completion time decreases in the
tolerance, and $\tau_j\le\tau_k$ at the tolerance $\varepsilon/4$ by Theorem~\ref{thm:threshold}. Proposition~\ref{prop:order-preservation} turns
that deviation into the step at every rate, and Proposition~\ref{prop:prefix} turns the one-sided deviations
into the step at the chosen gap. Theorem~\ref{thm:threshold} supplies the frozen half.
\end{proof}

\noindent In words, under (i): a run whose defect total stays within the budget learns the spectral clusters of its
frozen generator in decreasing order of rate, each by a frozen completion time. Whether a run meets the budget is
measured, not proved. Sign descent lies outside the
hypotheses: on the diagonal quadratic it selects the weight flag (Corollary~\ref{cor:weight-flag}).

\begin{remark}[relation to Proposition~\ref{prop:order-preservation} and Theorem~\ref{thm:identification}]
\label{rem:prefix}\leantag{rem:prefix}
Proposition~\ref{prop:order-preservation}, for nonnegative profiles, is Proposition~\ref{prop:prefix} specialized
four times: point windows,
the global extremes $(b_{\min},b_{\max},r)$ in place of the local ones, a symmetric deviation
$\delta^+=\delta^-=\delta$, and the two-sided bound of Theorem~\ref{thm:defect-budget} in place of the
one-sided deviations. Each specialization makes the hypothesis more demanding. For point windows below the threshold, the completion
time $\tau_j^-$ is the frozen $\varepsilon_-$-completion time of the $j$-th factor. For the extremes, $r_j\ge r$ and
$\varepsilon_0^{(j)}\ge\varepsilon_0$ (the threshold is increasing in $r$ and in $b_{\min}$ and decreasing
in $b_{\max}$), and $(\star)$ with its sign condition implies $(\star_j)$ because $\bar b_j\le b_{\max}$, $\underline b_j\ge b_{\min}$
and $r_j\ge r$. For the last two, the maxima over the two sides of a step are at most the maximum over every factor.
Hence, when every window is a point, hypothesis (i) of Theorem~\ref{thm:identification} implies the hypothesis
of Proposition~\ref{prop:prefix}(iii) at every step. In that case the prefix budget (ii) of the theorem relaxes
the global one. The four specializations have two costs. First, for a flag of
small resolved factors above an unresolved remainder $\rho_0$ carrying most of the energy, the global deviation
contains the in-block term of the remainder, $\mathfrak E_{\mathrm{in}}^{(\rho_0)}(\tau_j)\mathcal Z(\tau_j)\ge\tfrac12m_{\rho_0}\,\tau_j\|z(0)\|$
with $m_{\rho_0}$ the smallest spread of the remainder's running edges up to $\tau_j$. The factor $\tfrac12$ drops when
the rate assigned to the remainder lies at or beyond an edge of its running window. This lower bound exceeds the
budget $\sqrt\varepsilon/2$ at the completion time $\tau_j$ of a fast factor once $m_{\rho_0}\tau_j\|z(0)\|>\sqrt\varepsilon$. Second, for $r$ near $1$ the
exponent $1/(r-1)$ makes the global threshold $\varepsilon_0=b_{\min}(b_{\min}/b_{\max})^{1/(r-1)}$ smaller than
every tolerance in use. The prefix certificate avoids both costs. It takes nothing from the remainder on the inside legs, and on the
outside leg it bounds the remainder by the comparison total $\delta^\flat$ and its fast-edge slip against its own weight. It computes
the threshold from the two sides of the gap, so that $\varepsilon_0^{(j)}=b_{\max}$ for a step whose complement
is the remainder alone, the remainder carrying the largest weight. On the inside legs both certificates bound the in-block motion, the prefix
certificate at the scale of the tolerance,
$\delta_\rho^+(\tau_j^-)\le\delta^\flat(\tau_j^-)+(e^{S_\rho^-(\tau_j^-)}-1)\sqrt{\varepsilon_-}$, and
Theorem~\ref{thm:defect-budget} at the scale of the envelope, $\mathfrak E_{\mathrm{in}}^{(\rho)}\mathcal Z$.
\end{remark}

\subsection{The Defect Calculus}\label{sec:budget-calculus}

The statements below compute, for each event (a modulation, a rotation, a
crossing, a concatenation), its defect or its reparametrization of the learning times, and state when
the order is preserved. Most are computations on a scalar or two-level model, each by the method named in
its row. The last splits the law exactly along invariant subspaces.

{\footnotesize
\begin{longtable}{@{}>{\raggedright\arraybackslash}p{0.17\linewidth}>{\raggedright\arraybackslash}p{0.15\linewidth}>{\raggedright\arraybackslash}p{0.22\linewidth}>{\raggedright\arraybackslash}p{0.23\linewidth}>{\raggedright\arraybackslash}p{0.09\linewidth}@{}}
\toprule
event class & statement & defect term & method & tested by\\
\midrule
\endfirsthead
\toprule
event class & statement & defect term & method & tested by\\
\midrule
\endhead
dissipative comparison & Prop.~\ref{prop:duhamel} & $\int\|F\|$ & a differential inequality on the deviation & ---\\
rate modulation on a fixed grading & Props.~\ref{prop:modulation}, \ref{prop:modulated-selection} & none (the learning times are reparametrized) & averaging & \expref{EV4}, \expref{ET3}\\
frame rotation & Lemma~\ref{lem:kato} & $\mathfrak E_{\mathrm{rot}}$ & Kato's transformation function & ---\\
level crossing of two factors & Lemma~\ref{lem:two-level-core} & at least the crossing quantum $\pi/2$ per completed swap & exceptional point & \expref{EV4}\\
stochastic rotation & Lemma~\ref{lem:rotation-band} & the rotation band, pathwise & comparison in the fixed frame, frame mismatch & \expref{EV4c}\\
concatenation, rank-$k$ surgery & Lemma~\ref{lem:concatenation} & $(2\sin\tfrac\theta2)^2$ per junction (tested at $\theta=0$ only) & Cauchy interlacing & \expref{EV9}\\
spectral clusters along the flow & Lemma~\ref{lem:spectral-cluster} & cluster rotation and edge separation & Kato at cluster resolution & ---\\
momentum & Lemma~\ref{lem:momentum} & $\kappa_{Q_a}^{1/2}\mathfrak E_{\mathrm{off}}/\mu$ & Lyapunov (Polyak) & \expref{EV4d}\\
monotone, non-gradient mean map & Prop.~\ref{prop:ladder}(iv) & $\mathfrak E_{\mathrm{mono}}$, in the envelope and in the bracket & symmetrization on the symmetric part & ---\\
adaptive preconditioner & Prop.~\ref{prop:adaptive-preconditioner}(ii) & $\int\|G_s-K_{\mathrm{ref}}\|\,\|v_s\|\,ds$ & the deviation bound of Prop.~\ref{prop:duhamel} & ---\\
invariant splitting & Prop.~\ref{prop:invariant-splitting} & none & the complement step iterated, Gr\"onwall & ---\\
\bottomrule
\end{longtable}}

\begin{proposition}[modulation on a fixed grading reparametrizes the learning times]
\label{prop:modulation}\leantag{prop:modulation}
For spectral data $(b,\lambda)$ with rate separation $r$, let $\dot z=-G_tz$ with $G_t=\sum_\rho\lambda_\rho(t)\Pi_\rho$ and $\Lambda_\rho(t):=\int_0^t\lambda_\rho$. If $c\lambda^{(j)}\le\lambda_\rho(t)\le C\lambda^{(j)}$ on the $j$-th
slice for constants $0<c\le C$, then $e_\rho(t)=b_\rho e^{-2\Lambda_\rho(t)}$ and, for $\varepsilon<b_\rho$, the learning time $t_\rho$, the root of $\Lambda_\rho(t_\rho)=\tfrac12\log(b_\rho/\varepsilon)$,
satisfies
\[
\frac{\log(b_\rho/\varepsilon)}{2C\lambda^{(j)}}\ \le\ t_\rho\ \le\ \frac{\log(b_\rho/\varepsilon)}{2c\lambda^{(j)}}.
\]
If $r>\kappa_{\mathrm{dyn}}:=C/c$, then below
$\varepsilon_0(rc/C)$ the crossing intervals of a faster and a slower slice are disjoint in the right order.
The learned filtration then reaches the rate flag, with the threshold evaluated at the reduced rate separation
$r/\kappa_{\mathrm{dyn}}$, as in Proposition~\ref{prop:potential-invariance}.
\evidence{EV4, ET3}
\end{proposition}
\proofinappendix

\begin{proposition}[selection under modulation]
\label{prop:modulated-selection}\leantag{prop:modulated-selection}
Let each mode carry a cumulative rate $\Lambda_\rho(t)=\int_0^t\lambda_\rho$ with $\lambda_\rho\ge c_\rho>0$, so
for $\varepsilon<b_\rho$ the learning time $t_\rho$ is the unique root of
$\Lambda_\rho(t_\rho)=\tfrac12\log(b_\rho/\varepsilon)$. If modes $\mathrm f$, $\mathrm s$ and a number $r$ satisfy $\Lambda_{\mathrm f}(t_{\mathrm s})\ge r\Lambda_{\mathrm s}(t_{\mathrm s})$ and
$\log(b_{\mathrm f}/\varepsilon)<r\log(b_{\mathrm s}/\varepsilon)$, then $t_{\mathrm f}<t_{\mathrm s}$. A pointwise ratio on $[0,t_{\mathrm s}]$ implies
the integrated one. The integrated condition allows transient inversions. With the averaged spectral data
$(b,\bar\lambda)$ at the tolerance $\varepsilon$, in which $\bar\lambda_\rho:=\Lambda_\rho(t_\rho)/t_\rho$, the frozen learning time of $\bar\lambda_\rho$
is $t_\rho$. At that tolerance the modulated learned filtration is the frozen one of these data. It reaches
their HN flag below $\varepsilon_0$ under rate separation of the averaged rates.
\evidence{ET3}
\end{proposition}
\proofinappendix

\begin{remark}[gauge]
\label{rem:gauge}
The frame in which $G_t$ is instantaneously diagonal is a gauge. In it the off-block part is the frame's
rotation, the adiabatic connection of eigenvector perturbation theory \citep{Kato}. The Magnus commutator of \secref{sec:law-bookkeeping}
corresponds to its leading holonomy. This correspondence is an interpretation and is not proved here. Empirically the off-block defect $\mathfrak E_{\mathrm{off}}$ integrates the norm of the off-block part of the generator. For a grading that diagonalizes the generator at initialization, this part is the off-block displacement of the generator since initialization. The defect is related to the motion of the kernel that the lazy-to-rich sweep varies \citep{KBPC24} and to
the kernel alignment that alignment studies measure \citepx{ABP22}{Baratin21}.
\end{remark}

Modulation keeps the grading fixed, and rotation moves it. The frame-rotation defect is
$\mathfrak E_{\mathrm{rot}}=\int\|A_K\|$. For two eigenvector branches of $G_t$ rotating by the angle $\theta(t)$ from $\theta(0)=0$ one
has $A_K=\theta'J$
with $J$ the rotation generator, and $\mathfrak E_{\mathrm{rot}}=\int\lvert\theta'\rvert$ is the swept angle.

\begin{lemma}[the two-level core and the crossing quantum]
\label{lem:two-level-core}\leantag{lem:two-level-core}
For two branches of rates $\lambda_1>\lambda_2$, with $\Delta\lambda:=\lambda_1-\lambda_2$, rotating at speed $\omega$, the co-rotating generator
$\bigl(\begin{smallmatrix}\lambda_1&\omega\\-\omega&\lambda_2\end{smallmatrix}\bigr)$ (the two-level core) has
eigenvalues $\tfrac{\lambda_1+\lambda_2}2\pm\sqrt{(\Delta\lambda/2)^2-\omega^2}$: below $\omega_\ast=\Delta\lambda/2$ two real
branches track, above it a conjugate pair at the mean rate, the branches having merged. The speed $\omega_\ast$ is the
exceptional point of the non-Hermitian $2\times2$ generator \citep{Heiss12}. Own-rate leakage into an
empty branch under $\lvert\theta'\rvert\le c\,\Delta\lambda/2$ with $c>0$ is at most $\tfrac c2$ of the initial amplitude for
constant coefficients (compare the two-level dissipative adiabatic theorem of \citealp{NenciuRasche92}). Since
$\lvert\theta(T)\rvert\le\int_0^T\lvert\theta'\rvert$, a completed swap $\theta(T)=\pi/2$ contributes at least
$\pi/2$ to $\mathfrak E_{\mathrm{rot}}$, the crossing quantum. A crossing that stays below $\omega_\ast$ (an
avoided crossing) preserves the order whenever its defect total satisfies hypothesis (i) of
Theorem~\ref{thm:identification}. After a completed swap, the frozen generator of the next segment is
$\operatorname{diag}(\lambda_2,\lambda_1)$ in the original frame, the swapped order. Exchange the two energies at the junction and keep the rates $(\lambda_1,\lambda_2)$. The learned
filtration of the next segment is the learned filtration of these data with the names of the two modes exchanged.%
\evidence{EV4}
\end{lemma}
\proofinappendix

\begin{lemma}[the rotation band (pathwise)]
\label{lem:rotation-band}\leantag{lem:rotation-band}
Let two branches of rates $\lambda_1\ge\lambda_2\ge0$, with $\Delta\lambda:=\lambda_1-\lambda_2$, rotate by the angle $\Theta_t=\bar\theta't+\sigma W_t$, the solution
of $d\Theta=\bar\theta'\,dt+\sigma\circ dW$ from $\Theta_0=0$. Write $R(\theta)$ for the rotation by the angle $\theta$, and
let $y$ solve the law $\dot y=-R(\Theta_t)\operatorname{diag}(\lambda_1,\lambda_2)R(-\Theta_t)y$ in the fixed
frame. Along almost every path, each moving-branch amplitude $\lvert(R(-\Theta_t)y(t))_j\rvert$ deviates from the exponential
$e^{-\Lambda_j(t)}\lvert y_j(0)\rvert$ of its fixed-frame rate, $\Lambda_j(t):=\int_0^t(\lambda_j\mp\Delta\lambda\sin^2\Theta_s)\,ds$
with the minus sign for $j=1$, by at most
\[
\Bigl(2\lvert\sin(\Theta_t/2)\rvert+\int_0^t\tfrac{\Delta\lambda}2\lvert\sin2\Theta_s\rvert\,ds\Bigr)\|y(0)\| .
\]
The fixed-frame rates keep the order of $\lambda_1>\lambda_2$ while $\lvert\Theta\rvert<\pi/4$. Fix a budget $B$ with $0<B<2\sin\tfrac\pi8+\tfrac{\Delta\lambda t}2$, the end-point value of the left side below.
The budget equation
$2\sin\tfrac\beta2+\tfrac{\Delta\lambda t}2\sin2\beta=B$
has a unique root $\beta^\ast\in(0,\pi/4)$.
Along every path confined to the band $\lvert\Theta\rvert\le\beta^\ast$ the bracket is at most $B$.
This band is the rotation band.
\evidence{EV4}
\end{lemma}
\proofinappendix

Co-rotating by the angle preserves the norm, so the flow is a contraction in the rotating frame along every
path. The probability of the band event for Brownian noise with drift is the two-sided noncrossing
law of \citet{Anderson60}. The eigenvector SDEs of \citet{AllezBouchaud12} are the closest related result.

\begin{lemma}[concatenation and interlacing]
\label{lem:concatenation}\leantag{lem:concatenation}
\emph{(i)} For a generator that is constant on each of finitely many segments and diagonal in one frame throughout
(curricula, staged data), the factor energies at the end of a segment are the weights of the next, and the
learned filtration is the concatenation of the segment filtrations. If instead the frame of the next segment is turned by
the angle $\theta$ in a plane, the squared distance between a vector of that plane and its rotated copy is exactly
$(2\lvert\sin(\theta/2)\rvert)^2$ times its squared norm, the junction defect.
\emph{(ii)} A rank-$k$ symmetric surgery of the generator moves each sorted eigenvalue past at most $k$ others and cannot
invert two sorted eigenvalues $2k$ or more positions apart (Cauchy interlacing). The order changes that enter the
flag therefore number at most $k$ times the dimension of the space.
\evidence{EV9}
\end{lemma}
\proofinappendix

\begin{lemma}[spectral clusters along the flow]
\label{lem:spectral-cluster}\leantag{lem:spectral-cluster}
Let $G_t$, $t\in\mathbb R$, be continuously differentiable on a finite-dimensional space, and let its spectrum split into spectral clusters
$\sigma_1(t),\sigma_2(t),\dots$ that stay in fixed windows $[\sigma_a^-,\sigma_a^+]$ with $\sigma_a^->0$, separated by
gaps $\sigma_{a+1}^+<\sigma_a^-$. Then the spectral projections of the clusters are a continuously differentiable
moving grading \citep{Kato}, and Lemma~\ref{lem:kato} applies at cluster
resolution with the cluster rotation defect and the rate separation replaced by the separation of the cluster
edges, $r\mapsto\min_a(\sigma_a^-/\sigma_{a+1}^+)$.
Inside a cluster, let $B'$ and $B$ be a fast and a slow sub-band of positive weights $\nu(B')$ and $\nu(B)$. Let
$\lambda_{B'}$ be the slowest rate of $B'$ and $\lambda_B$ the fastest rate of $B$, with
$\lambda_{B'}-\lambda_B\ge\delta_w>0$.
Let $0\le c_K<1$ bound the relative deviation of the sub-band energies from their Kato-frame envelopes,
$e_{B'}\le(1+c_K)\bar e_{B'}$ and $e_B\ge(1-c_K)\bar e_B$, where $\bar e_{B'}(t)\le\nu(B')e^{-2\lambda_{B'}t}$ and
$\bar e_B(t)\ge\nu(B)e^{-2\lambda_Bt}$.
Then $e_{B'}(t)<e_B(t)$ for every
$t>t^\ast=\tfrac1{2\delta_w}\log\bigl[\tfrac{\nu(B')}{\nu(B)}\tfrac{1+c_K}{1-c_K}\bigr]$. The sub-flag is resolved after the time
$t^\ast$.
\end{lemma}
\proofinappendix

The same holds for a generator given on $[0,T]$ only, continuously differentiable there with one-sided
derivatives at the two ends, whose spectrum stays in the windows on $[0,T]$.

\begin{lemma}[momentum]
\label{lem:momentum}\leantag{lem:momentum}
For heavy ball $\mu\ddot w+\gamma\dot w=-G_0(w-w^\ast)$ with mass $\mu$ and friction $\gamma$, each mode is the
damped oscillator of \citet{Polyak64}. The per-mode critical friction is
$\gamma_\ast(\rho)=2\sqrt{\mu\lambda_\rho}$, the level crossing of the two characteristic roots. Overdamped modes
keep the rate order with effective rates $(\gamma-\sqrt{\gamma^2-4\mu\lambda_\rho})/(2\mu)$. The underdamped
set merges into one top factor at $\gamma/(2\mu)$. For a mode of rate $\lambda$ with displacement $p$ from its
minimizer and velocity $\dot p$, the Lyapunov functional $(\lambda/\mu+a^2)p^2+2a\,p\dot p+\dot p^2$ with
$a=\min(\gamma/2\mu,\,2\lambda/\gamma)$ decays at the explicit per-block rate $2\varrho_\lambda$ for every positive rate, mass
and friction. Here $\varrho_\lambda=\tfrac14\bigl(T_a-\sqrt{T_a^2-4D_a}\bigr)$, where $T_a=2\gamma/\mu$ is the trace
and $D_a$ the determinant of $Q_a^{-1}S_a$, with $Q_a$ the matrix of the functional and $S_a$ the matrix of its
dissipation rate.
\evidence{EV4}
\end{lemma}
\proofinappendix

\citet{LRP16} certify the convergence rates of first-order methods, including heavy ball, in discrete time.
A noncommuting perturbation $G_0+E_t$ contributes, by Proposition~\ref{prop:duhamel} in the norm of the
Lyapunov functional summed over the modes, the defect
$\mathfrak d:=\kappa_{Q_a}^{1/2}\mathfrak E_{\mathrm{off}}/\mu$, a multiple of the off-block defect
$\mathfrak E_{\mathrm{off}}=\int_0^T\|E_t\|\,dt$. Here $\kappa_{Q_a}$ bounds the condition number of the summed functional:
it is the largest trace $\operatorname{tr}Q_a$ over the smallest ratio $\det Q_a/\operatorname{tr}Q_a$. In that norm the
state $(w-w^\ast,\dot w)$ of the perturbed flow deviates from the state of the unperturbed one by at most
$e^{\mathfrak d}-1$ times the norm of the initial state.

\begin{proposition}[invariant splitting]
\label{prop:invariant-splitting}\leantag{prop:invariant-splitting}
Let $\mathfrak A$ be the unital $*$-algebra generated by $\{G_t\}_{t\in[0,T]}$ on a finite-dimensional space, with
$\sup_{t\in[0,T]}\|G_t\|<\infty$. Then
the space is the orthogonal sum of minimal $\mathfrak A$-invariant subspaces. Every trajectory of $\dot x=-G_tx$
starting in an $\mathfrak A$-invariant subspace stays in it. Every nonzero invariant subspace contains a minimal
one.
\end{proposition}
\proofinappendix

Grouping the minimal invariant subspaces by type gives the isotypic components of $\mathfrak A$
(Schur's lemma). Theorem~\ref{thm:threshold}
applies blockwise, with the stability function restricted to each component, whenever a component satisfies
the solvable-model hypothesis internally.

\subsection{Time-Varying Spectra}\label{sec:budget-twoscale}
The empirical generator perturbs the rates.

\begin{theorem}[rate perturbation within the margin]
\label{thm:two-scale-flow}\leantag{thm:two-scale-flow}
Let the rates $\lambda$ of a finite set of modes be perturbed to $\lambda'$ with $\lvert\lambda'_\rho-\lambda_\rho\rvert\le w$
for every $\rho$, and let a threshold $\vartheta$ clear the \defterm{population block} $U:=\{\rho:\lambda_\rho\ge\vartheta\}$
by the margin $w$ on both sides: $\lambda_\rho\ge\vartheta+w$ on $U$ and $\lambda_\rho<\vartheta-w$ off $U$. Then
$\{\rho:\lambda'_\rho\ge\vartheta\}=U$. That is, the finite-sample learned block, the set of modes whose perturbed
rate is at least the threshold, equals the population block at every threshold whose margin the measured
deviations do not exceed. If the modes are grouped into clusters and the threshold clears the cluster edges by the margin, with every rate of
a cluster of $U$ at least $\vartheta+w$ and every other rate below $\vartheta-w$, then the learned block is the
union of the clusters of $U$.
\end{theorem}
\begin{proof}
A rate at least $\vartheta+w$ remains at least $\vartheta$ after the perturbation, and one below $\vartheta-w$
remains below. At cluster resolution the same two inequalities apply to the rates of each cluster.
\end{proof}
\noindent For a spectrum that splits into spectral clusters in the sense of Lemma~\ref{lem:spectral-cluster} that
lemma transports the cluster edges along the run, and edge collisions are the level crossings of
Lemma~\ref{lem:two-level-core}.

\section{The Risk Geometry}\label{sec:risk}\label{unit:risk}
Let $F$ be the conjugate potential of the loss
($F=\Omega^\ast$ of Definition~\ref{def:fenchel-young-loss}, strictly convex and $C^2$), $D_F$ its Bregman divergence and $f_\star$ the risk minimizer over the model class (an affine flat of predictors). The excess risk of a predictor $f$ of the class is $D_F(f,f_\star)$ (by
Definition~\ref{def:fenchel-young-loss}(i) and the first-order condition of $f_\star$ on the flat). Let $S_j$ be
the span of the modes of the factors
beyond $j$. The flats $\mathcal A_j:=f_\star+S_j$ are nested along the flag,
$\mathcal A_0\supset\mathcal A_1\supset\cdots\supset\mathcal A_k=\{f_\star\}$. The third tolerance convention of Definition~\ref{def:learned-filtration} is now precise: a
factor is learned in the excess-risk sense when its term in the decomposition below is at most $\varepsilon$.

\begin{trunktheorem}{thm:excess-risk-decomposition}
\label{thm:excess-risk-decomposition}\leantag{thm:excess-risk-decomposition}
Let $F$, $f_\star$, $S_j$ and $\mathcal A_j$ be as above.
\emph{(i) The decomposition.} For $j=0,\dots,k$, with $\hat p_0=f$ and $\hat p_k=f_\star$,
let $\hat p_j$ be a point with $f_\star-\hat p_j\in S_j$ that satisfies the first-order condition
$\langle\nabla F(\hat p_j)-\nabla F(f),v\rangle=0$ for every $v\in S_j$, the condition of the Bregman projection of the anchor $f$
onto the flat $\mathcal A_j$. On a finite-dimensional space with $D_F(x,y)\ge\tfrac m2\|x-y\|^2$ for all $x,y$
and some $m>0$, this point exists, is unique and minimizes $D_F(\cdot,f)$ over the flat. The identity below uses neither
convexity nor smoothness.
Then, in the natural orientation, the excess-risk decomposition along the flag is exact:
\[
D_F(f_\star,f)=\sum_{j=1}^{k}D_F(\hat p_j,\hat p_{j-1}).
\]
\emph{(ii) The orientation bound.} Within the constants $(m,M)$ on a convex region,
$D_F(b,a)\le\tfrac Mm D_F(a,b)$ for $a,b$ in it, so for $f,f_\star$ in it the excess risk $D_F(f,f_\star)$ is within the
factor $\kappa$ of the sum in (i). \emph{(iii) The kernel-invariance criterion.} Exactness in the risk orientation through the projection $\hat h$ of $f$ on a
flat $h+S$, the identity $D_F(f,h)=D_F(f,\hat h)+D_F(\hat h,h)$, holds if and only if $\langle\nabla F(\hat h)-\nabla F(h),f-\hat h\rangle=0$ (the equivalence holds for any three
points). On a finite-dimensional space it holds whenever the projected
kernel $C(x):=\ker(\Pi_S\nabla^2F(x))$ is constant along the segment $[h,\hat h]$ of the flat and along the anchor segment
$[\hat h,f]$, and $\Pi_S\nabla^2F\Pi_S\succ0$ on $S$ along $[\hat h,f]$. There, if $\Pi_S\nabla^2F\Pi_S\succ0$ on $S$ at every point of the flat, exactness against
every anchor $f$ and every point $h$ of the flat forces the flat-wise constancy of $C$.
\evidence{EV7}
\end{trunktheorem}

The decomposition is Amari's orthogonal decomposition of a divergence along a flat hierarchy
\citep{Amari01}, in the Bregman-affine form of \citet{AmariNagaoka00}, with the hierarchy indexed by
the learning order. Bias--variance is its length-two case. The affine step is the Bregman projection onto an affine
subspace \citep{AmariNagaoka00,Csiszar75,BauschkeBorwein97}.
The orientation bound is standard. The flat-wise constancy of $C$ is double autoparallelism of the flat, flatness for both dual
connections \citep{UohashiOhara04}, written in Bregman coordinates.
Alone it does not suffice. On $\R^2$, the example $F=\mathrm{softplus}(x_2+x_1^2/2)+x_1^2/2$
with $S=\mathrm{span}((0,1))$, the $x_2$-axis, has $C(x)=\mathrm{span}((1,-x_1))$ constant on every flat and a nonzero cross term.
The indexing by the flag, the anchor-segment sufficiency clause and the worked cells are new.

\begin{lemma}[the affine Bregman Pythagorean identity and nested consistency]
\label{lem:bregman-pythagoras}\leantag{lem:bregman-pythagoras}
For a flat $a+S$ and anchor $f$, a minimizer $\hat g$ of $D_F(\cdot,f)$ over the flat, the projection, satisfies
$\Pi_S(\nabla F(\hat g)-\nabla F(f))=0$ and
$D_F(g,f)=D_F(g,\hat g)+D_F(\hat g,f)$ for every $g$ in the flat. For nested $S_1\subseteq S_2$ and $p_2$ the
projection of $f$ onto the larger flat, the first-order conditions of the smaller flat against $f$ and against $p_2$ are
equivalent, so projecting onto the smaller flat factors through the larger.
\end{lemma}
\begin{proof}
At a minimizer the derivative of $D_F(\cdot,f)$ along the flat vanishes, which is the
first-order condition. The three-point identity of the Bregman divergence and the first-order condition eliminate the
cross term. For the nested clause, let $q$ be a point of the smaller flat. Then $\nabla F(q)-\nabla F(f)=(\nabla F(q)-\nabla F(p_2))+(\nabla F(p_2)-\nabla F(f))$, and the last
summand is orthogonal to $S_2\supseteq S_1$. By strict convexity a flat has one point with a given first-order
condition, which gives the factorization.
\end{proof}
\begin{proof}[Proof of Theorem~\ref{thm:excess-risk-decomposition}]
The display is Lemma~\ref{lem:bregman-pythagoras} applied along the nested flats and telescoped, $\hat p_k=f_\star$ closing
the sum. For the existence clause, under the bound $D_F(x,y)\ge\tfrac m2\|x-y\|^2$ the continuous function
$D_F(\cdot,f)$ tends to infinity along the finite-dimensional flat, so it has a minimizer there. The minimizer satisfies the
first-order condition and is the only point of the flat that does (Lemma~\ref{lem:bregman-pythagoras}). For the orientation bound, the constants give $\tfrac m2\|a-b\|^2\le D_F(a,b)\le\tfrac M2\|a-b\|^2$ for
all $a,b$ of a convex region on which they hold (the Hessian bounds integrated twice along the segment), hence
$D_F(b,a)\le\tfrac M2\|a-b\|^2\le\tfrac MmD_F(a,b)$. The kernel-invariance clauses are proved in
Appendix~\ref{app:proofs}.
\end{proof}

\noindent For the quadratic potential a factor's term is half the residual energy of its modes. Validation
thresholds and calibration targets are instances of the excess-risk convention, converted to the absolute convention at the cost
of a factor $\kappa$ (Theorem~\ref{thm:excess-risk-decomposition}(ii)).

\begin{remark}[worked cells]
\label{rem:cells}\leantag{rem:cells}
Square loss and the multi-label product-sigmoid potential in the label grading have globally constant kernels,
so exactness holds in both orientations. Softmax's kernels rotate with $p$. The sufficiency clause of Theorem~\ref{thm:excess-risk-decomposition}(iii) then gives nothing, and the risk orientation is covered by the bound of its clause (ii) alone. Sparsemax \citepx{MartinsAstudillo16}{BMN20} has a piecewise affine mean map, hence piecewise constant
kernels. Within a face the sufficiency clause applies where its definiteness hypothesis holds, and the kernel jumps at face boundaries. On inactive faces the constant $m$ is
zero, which the standing assumption $0<m$ excludes. For hinge-type surrogates the mean map is set-valued, so the residual law holds only in the monotone sense of
Proposition~\ref{prop:ladder}(iv). Test error is then reached only through the one-way $\psi$-transform of
surrogate against $0$--$1$ risk \citepx{BJM06}{Zhang04}.
\end{remark}

\subsection{Support Complementarity and the Projection Commutator}\label{sec:risk-complementarity}
This subsection concerns a finite sample: the generator is now empirical, and the observations carry noise.

\begin{definition}[learned block and coupling data]
\label{def:coupling}\leantag{def:coupling}
Fix an empirical generator $\widehat G$ with eigenvalues $\widehat\lambda_\rho$ in an empirical eigenframe
$\widehat\Pi_\rho$, a learned-block threshold $\vartheta>0$ and a noise level $\sigma^2>0$.
\begin{enumerate}[label=(\roman*),leftmargin=2em,itemsep=1pt]
\item The \defterm{learned block} is $K:=\{\rho:\widehat\lambda_\rho\ge\vartheta\}$ and the \defterm{variance-singular
set} is $K^c$. On the modes of $K^c$ with $\widehat\lambda_\rho>0$ the noise response $\sigma^2/\widehat\lambda_\rho$ exceeds
$\sigma^2/\vartheta$.
\item The \defterm{coupling data} are the threshold $\vartheta$, the learned block $K$ and the condition (A1): every population mode of the support lies in $K$ and the empirical frame $\{\widehat\Pi_\rho\}$ agrees with the population frame $\{\Pi_\rho\}$
there.
\end{enumerate}
\end{definition}
\noindent The frame clause of (A1) holds exactly when the empirical generator is computed in the population frame.
When the inputs are sampled at random, the empirical eigenvectors differ from the population ones.
Both clauses of (A1) are then expected to hold only approximately, with high probability. That expectation is not proved here.

\begin{proposition}[support complementarity]
\label{prop:support-complementarity}\leantag{prop:support-complementarity}
Under (A1) the support and the variance-singular set are disjoint. The task-energy operator
$\widetilde B:=\sum_{\rho\in\Sigma_b}b_\rho\Pi_\rho$ and the singular noise response
$\widetilde V:=\sigma^2\sum_{\rho\in K^c,\,\widehat\lambda_\rho>0}\widehat\lambda_\rho^{-1}\,\widehat\Pi_\rho$ annihilate each other,
$\widetilde B\widetilde V=\widetilde V\widetilde B=0$. Both conclusions persist when the eigenvalues $\widehat\lambda_\rho$ are perturbed inside the two-sided margin of
Theorem~\ref{thm:two-scale-flow} in a fixed eigenframe: the learned block does not change.
\end{proposition}
\begin{proof}
By (A1) the support lies in $K$, so it is disjoint from $K^c$. On $K$ the two frames agree, so the
projections in $\widetilde B$ and in $\widetilde V$ belong to one orthogonal family indexed by disjoint sets, and
the products vanish termwise. For the persistence clause, Theorem~\ref{thm:two-scale-flow} gives the same learned block for the perturbed
eigenvalues. The frames are fixed, so (A1) holds for them and the first part applies.
\end{proof}

\begin{proposition}[the alignment chain and the projection commutator]
\label{prop:projection-commutator}\leantag{prop:projection-commutator}
For orthogonal projections $P_1,\dots,P_k$ and the chain $f_j:=P_jf_{j-1}$ started at $f_0:=f$, the norm satisfies
$\|P_k\cdots P_1f\|=\prod_j(\|f_j\|/\|f_{j-1}\|)\,\|f\|$ with each factor, an \emph{alignment}, at most one (a factor with
$f_{j-1}=0$ is read as $0$). For two projections with $\beta:=P_2P_1-P_1P_2$ the following are equivalent:
(a) $\beta=0$, (b) $P_2P_1$ is an orthogonal projection (onto the intersection of the images), (c) $\|P_2P_1f\|=\|P_1P_2f\|$
for every $f$. For the projections of the plane onto a line and onto a line at angle $\theta$ to it, the commutator
scales every squared norm by exactly $(\tfrac12\sin2\theta)^2$.
\end{proposition}
\proofinappendix

On a finite-dimensional space the eigenvalues $\mu_i$ of $P_1P_2P_1$ lie in $[0,1]$, and
$\|\beta\|^2=\max_i\mu_i(1-\mu_i)$. The nonzero $\mu_i$ are the squared cosines of the principal angles
$\theta_i<\tfrac\pi2$ between the two images \citep{BG73}, so $\|\beta\|=\tfrac12\max_i\sin2\theta_i$ over the principal
angles. The formalization proves this value from the spectrum of $P_1P_2P_1$. The
two-subspace theorem of \citet{Hal69} gives it as well: the space is an orthogonal sum of invariant subspaces of dimension one
or two on which the two projections reduce to the plane case of Proposition~\ref{prop:projection-commutator} (for an
exposition see \citealp{BottcherSpitkovsky10}). The commutator is a diagnostic computed from the two projections before
training: the transported energies $\|P_2P_1f\|^2$ and $\|P_1P_2f\|^2$ differ by at most $2\|\beta\|\|f\|^2$.

\subsection{The Clean-Decomposition Boundary}\label{sec:risk-boundary}

This subsection determines which losses admit a decomposition of the risk into one term per factor. A loss $L$ has a
\emph{clean} bias--variance decomposition when every finitely supported target law has a central prediction
$y^\star$ with $\E L(y,a)=\E L(y,y^\star)+L(y^\star,a)$ for every prediction $a$: the expected loss is exactly a
variance plus a bias, each measured in the loss itself. This is the decomposition of \citet[Def.~1]{Heskes25} at a
fixed prediction, where its first term is his intrinsic noise and his variance over the predictions vanishes.

\begin{proposition}[the clean-decomposition boundary and the coarsening lemma]
\label{prop:clean-decomposition-boundary}\leantag{prop:clean-decomposition-boundary}
Say that a loss $L$ admits a per-factor risk telescoping if there are coordinates $g$, a generator $\varphi$ and a derivative
selection $\varphi'$ with $L(y,a)=\varphi(g(y))-\varphi(g(a))-\varphi'(g(a))(g(y)-g(a))$ and the following property. For every
finitely supported law of targets in $\mathbb R^d$, with the loss summed over the coordinates, there is a center $y^\star$
as follows. Along every flag of flats through $y^\star$ in the coordinates, with the points $\hat p_0,\dots,\hat p_k=y^\star$ of
Theorem~\ref{thm:excess-risk-decomposition}(i), $\E L(y,\hat p_0)=\E L(y,y^\star)+\sum_jL(\hat p_j,\hat p_{j-1})$. No regularity of $g$,
$\varphi$ or $\varphi'$ is required. Then the following hold. \emph{(i)} A per-factor risk
telescoping implies a clean bias--variance decomposition (the coarsening lemma: coarsen the flag to length
two). \emph{(ii)} Hence a loss without the clean decomposition admits no per-factor telescoping in any coordinates.
\emph{(iii)} A loss admits the telescoping if and only if it has such a representation and the clean decomposition. The
same holds with $g$ strictly increasing, $\varphi$ convex and $\varphi'$ a subgradient of $\varphi$ on both sides, where the
representation is the $g$-Bregman form (a Bregman divergence up to a monotone reparametrization $g$ of the outputs).
\end{proposition}
\proofinappendix

\citet{Heskes25} characterized the continuous nonnegative losses that vanish only at equal arguments and
have the full decomposition of his Definition~1 as exactly the $g$-Bregman ones. The coarsening lemma is new and uses neither direction of Heskes's
characterization. The easy direction is a separate statement: a loss with such a representation whose link range is an
interval admits the clean decomposition at the quasi-arithmetic mean $g^{-1}(\E g(y))$ of the target law. With clause
(iii) it shows that such a loss admits the telescoping. The dual-mean identity of
\citet{Pfau13} transports the clean-decomposition boundary to ensembles: over independent random targets and predictions,
with $y^\star$ the quasi-arithmetic mean of the targets and $a^\star$ the dual mean of the predictions,
$\E L(y,a)=\E L(y,y^\star)+L(y^\star,a^\star)+\E L(a^\star,a)$.

\begin{remark}[matching losses inside the boundary]
\label{rem:matching}\leantag{rem:matching}
The $g$-Bregman class contains the matching losses of the online-learning and GLM lineage
\citepx{AHW95}{KW01}. The matching loss of a strictly increasing link with convex primitive $G$ is the
Bregman divergence $D_G$ on pre-activations. Its post-link form is the reparametrized shape the boundary
quantifies over. The proper composite losses of \citet{RW10} with the canonical link are the same correspondence. The
cube-reparametrized square loss is an example with $g\ne\mathrm{id}$. The mean map of Theorem~\ref{thm:residual-law}
is the link $g^{-1}$, so $H_t=(g^{-1})'$. The ratio $\sup(g^{-1})'/\inf(g^{-1})'$, equal to $\sup g'/\inf g'$, is the condition number $\kappa$ of the loss, the counterpart in loss space of the
$\kappa_\omega$ of Proposition~\ref{prop:potential-invariance}.
\end{remark}

\begin{remark}[robust losses outside the boundary]
\label{rem:robust}\leantag{rem:robust}
The absolute loss admits no clean bias--variance decomposition, hence no per-factor telescoping in any
coordinates. On the uniform two-point law over $\{0,1\}$ the clean split would force
$\lvert y^\star\rvert+\lvert1-y^\star\rvert=\tfrac12$, against the triangle inequality (the negative result is stated in
\citealp{Heskes25}). The median-pinball loss \citep{KoenkerBassett78} inherits the negative result by scaling, and the
Huber family \citep{Huber64} inherits it by the same two-point mechanism on well-separated pairs. These robust
losses are thus incompatible with an exact per-factor risk geometry in any coordinates. The incompatibility is
continuous rather than abrupt, since the three-point identity behind the criterion of Theorem~\ref{thm:excess-risk-decomposition}(iii) holds for arbitrary potentials and
the orientation comparison degrades continuously as $m\to0$ in the tails.
\end{remark}

\rfpart{Phenomena}
Part III identifies the objects of the theorems in the phenomena of the learning-dynamics literature, each claim with its type.
The ledger of \secref{sec:order} indexes the phenomena by the statements that treat them and by the experiments that test those statements. \secref{sec:phenomena} adds the instances, discrete time and the one prediction.
\section{Order Phenomena}\label{sec:order}\label{unit:order}
Each claim of the ledger below has one of four types.
A \emph{corollary} follows from a theorem of Sections~\ref{sec:atomic}--\ref{sec:risk}, in the solvable model or
within the budget. An \emph{interpretation} identifies a theorem's object in a phenomenon without claiming the
phenomenon's mechanism. An \emph{instance} is a problem of Definition~\ref{def:spectral-data} that the literature
already solves explicitly. A \emph{prediction} is a claim that no theorem derives, stated with the experiment
that tests it.

\subsection{The Ledger}\label{sec:order-ledger}
The ledger lists each phenomenon with the sources that document it, the statement that treats it, the type of
the claim, the experiments that test that statement and the subsection that discusses it. For an interpretation, a
passed test of the statement does not establish the interpretation.

{\footnotesize\setlength{\tabcolsep}{3pt}
\begin{longtable}{@{}>{\raggedright\arraybackslash}p{0.16\linewidth}>{\raggedright\arraybackslash}p{0.14\linewidth}>{\raggedright\arraybackslash}p{0.29\linewidth}>{\raggedright\arraybackslash}p{0.14\linewidth}>{\raggedright\arraybackslash}p{0.09\linewidth}>{\raggedright\arraybackslash}p{0.10\linewidth}@{}}
\toprule
phenomenon & literature & statement & claim type & tested by & subsection\\
\midrule
\endfirsthead
\toprule
phenomenon & literature & statement & claim type & tested by & subsection\\
\midrule
\endhead
\bottomrule
\endfoot
spectral bias, simplicity bias & \citetx{Rahaman19}{XuFP19,Arpit17} & the rate flag (Thm.~\ref{thm:threshold}), flag selection by the optimizer (Cor.~\ref{cor:weight-flag}) & interpretation & \expref{EV1}, \expref{EV5b} & \ref{sec:order-bias}\\
sequential mode learning & \citetx{Saxe14}{Jacot21} & the threshold theorem (Thm.~\ref{thm:threshold}), modulation on a fixed grading (Prop.~\ref{prop:modulation}) & corollary & \expref{EV1} & \ref{sec:order-bias}\\
learning order shared across seeds and architectures & \citetx{Hacohen20}{Toneva19} & the order is a property of the spectral data (Props.~\ref{prop:potential-invariance}, \ref{prop:functoriality}), the example-level order (Rem.~\ref{rem:example-level-order}) & interpretation & \expref{EV1b}, \expref{ET7} & \ref{sec:order-bias}\\
feature learning & \citet{Abbe22} & the defect total of the budget (Thm.~\ref{thm:defect-budget}), the Duhamel deviation (Prop.~\ref{prop:duhamel}) & interpretation & \expref{EV4}, \expref{ET3}, \expref{ET6} & \ref{sec:order-bias}\\
breakthrough vs.\ smooth scaling & \citetx{Michaud23}{Nam24} & atoms vs.\ bulk (Rem.~\ref{rem:learned-weight}), the learned weight of the superlevel flag (Thm.~\ref{thm:superlevel-flag}) & interpretation & \expref{EV6} & \ref{sec:order-plateaus}, \ref{sec:order-scaling}\\
emergence vs.\ mirage & \citetx{WeiEmerg22}{Schaeffer23} & atoms vs.\ readout (Rem.~\ref{rem:learned-weight}) & interpretation & --- & \ref{sec:order-plateaus}\\
saddle-to-saddle dynamics & \citetx{Jacot21}{Saxe14} & selection under modulation (Prop.~\ref{prop:modulated-selection}) & interpretation & \expref{ET3} & \ref{sec:order-plateaus}\\
scaling laws in time & \citetx{Kaplan20}{Hutter21,Bahri21} & the bottom weight exponent (Cor.~\ref{cor:scaling}), the finite-window bound (Prop.~\ref{prop:finite-window-abelian-bound}) & corollary & \expref{EV6}, \expref{ET5} & \ref{sec:order-scaling}\\
delayed generalization (grokking) & \citetx{Power22}{LBB24} & the two-step flag (Cor.~\ref{cor:two-step-flag}), its plateau as the counterpart of the delay & interpretation & --- & \ref{sec:generalization-twostep}\\
epoch-wise double descent, early stopping & \citetx{Nakkiran19}{AS20,YRC07} & prefix localization (Cor.~\ref{cor:double-descent}) & corollary & \expref{EV8}, \expref{EG1c} & \ref{sec:generalization-dd}\\
model-wise double descent, benign overfitting & \citetx{Belkin19}{HMRT22,BLLT20} & support complementarity (Prop.~\ref{prop:support-complementarity}) & interpretation & --- & \ref{sec:generalization-modelwise}\\
clean labels before noisy ones, early stopping as a spectral filter & \citetx{Arpit17}{Liu20ELR,AKT19} & noise on the slow modes is fitted last (Cor.~\ref{cor:double-descent}), the filters $e^{-2\lambda t}$ and $\alpha^2/(\lambda+\alpha)^2$ compared as in \citet[\S3.1]{YRC07} & corollary & \expref{EV8} & \ref{sec:generalization-examplelevel}\\
forgetting and interference & \citetx{McCloskey89}{Evron22} & the restart of the spectral data at a junction (Lemma~\ref{lem:concatenation}), the phase sort (Cor.~\ref{cor:interference}) & corollary & \expref{EV9} & \ref{sec:multitask-interference}\\
transfer & \citet{LampinenGanguli19} & transfer as restriction (Cor.~\ref{cor:transfer}) & corollary & \expref{EV9} & \ref{sec:multitask-transfer}\\
curricula & \citetx{Bengio09}{WDN21} & makespan order-free, anytime risk order-sensitive (Prop.~\ref{prop:curriculum-control}) & corollary & \expref{EV10} & \ref{sec:multitask-curricula}\\
weight decay accelerates delayed generalization & \citetx{Power22}{LBB24} vs.\ \citet{Prieto25}, \citet{Kosson24} & a uniform shift shortens the two-step plateau while it is nonnegative (Cor.~\ref{cor:plateau-shortening}), decoupled weight decay keeps the HN flag of the preconditioned rates (Cor.~\ref{cor:weight-decay}) & interpretation & \expref{EV3}, \expref{ET1} & \ref{sec:optimizer-decay}\\
warmup and schedules & \citet{Goyal17} & a scalar schedule reparametrizes the learning times and does not reorder (Rem.~\ref{rem:reach}), modulation on a fixed grading (Prop.~\ref{prop:modulation}) & corollary & \expref{EV4}, \expref{ET3} & \ref{sec:optimizer-schedules}\\
label smoothing, distillation & \citetx{Szegedy16}{Hinton15} & the constants are monotone in the target floor (Lemma~\ref{lem:cross-entropy-constants}) & interpretation & \expref{EV2}, \expref{EV2b} & \ref{sec:optimizer-schedules}\\
Fourier features & \citet{Tancik20} & a change of the rates, which can reorder (Rem.~\ref{rem:reach}) & interpretation & --- & \ref{sec:optimizer-schedules}\\
adaptive-optimizer degeneracy, adaptive edge of stability & \citetx{Kunstner23}{CohenAEoS22} & the frozen-preconditioner regimes (Prop.~\ref{prop:adaptive-preconditioner}) & instance & \expref{EV5} & \ref{sec:optimizer-adaptive}\\
sign descent and Lion & \citetx{Bernstein18}{Lion23,Kunstner24} & sign descent (Lemma~\ref{lem:sign}), sign descent reaches the weight flag (Cor.~\ref{cor:weight-flag}) & corollary & \expref{EV5b} & \ref{sec:optimizer-sign}\\
the spread of advantageous mutations (selective sweeps) & \citet{Fisher30} & the replicator dynamics, in which sweeps complete in rate order below the threshold (Rem.~\ref{rem:instances}) & instance & --- & \ref{sec:instances-instances}\\
the precursor & \citetx{Nanda23}{Barak22} & the precursor (Pred.~\ref{pred:precursor}) & prediction & \expref{ET1} & \ref{sec:instances-precursor}\\
\end{longtable}}

\subsection{Spectral Bias, Simplicity Bias, Sequential Mode Learning, Feature Learning}\label{sec:order-bias}
The interpretation of spectral bias is the rate flag: below the threshold of
Theorem~\ref{thm:threshold} the modes of larger
rate are learned first. Where the rates decrease with the frequency, as for dot-product kernels on the sphere with decaying spectra
\citep{BCP20}, the rate order puts the low frequencies first, which is the frequency form of spectral bias \citep{Rahaman19}.
Simplicity bias is interpreted
in its temporal form alone, the simple patterns learned first \citep{Arpit17}. Its limiting form, the reliance of the
trained network on its simplest features \citep{Shah20}, is not treated here. Which flag is reached is the optimizer's selection: sign descent reaches the weight flag
(Corollary~\ref{cor:weight-flag}).

Sequential mode learning in the solvable model is a corollary of the threshold theorem
(Theorem~\ref{thm:threshold}): below the threshold the slices complete one at a time in rate order. Under a
modulation on a fixed grading they complete in the order of the averaged spectral data
(Propositions~\ref{prop:modulation} and~\ref{prop:modulated-selection}). The incremental learning of
\citet{Gissin20} orders the modes of the network's own dynamics, and no theorem here derives that order.

In the solvable model below the threshold the learned order is a property of the
spectral data (Propositions~\ref{prop:potential-invariance} and~\ref{prop:functoriality}), so two such models share it
when their spectral data agree. The learning order shared across seeds and architectures
\citep{Hacohen20} is interpreted as this property. \expref{ET7} measures the agreement of the examples' learning steps on
CIFAR-10. The agreement fails its check across the seeds of each network. It passes across the two architectures at a
lower criterion, with the examples that a network never learns sharing the last rank. The order computed from the
frozen spectral data by a threshold crossing fails its check on the MLP, and the check is vacuous on the convolutional
network. The order by the remaining fraction of the frozen residual meets its criterion on both.

Feature learning enters only through the path of the tangent kernel. What the frozen model leaves out is the defect
operator of \secref{sec:budget-theorem}. Its size is measured along the run by the defect integrals of
Theorem~\ref{thm:defect-budget}, and Proposition~\ref{prop:duhamel} bounds the deviation that it produces.
No theorem predicts the size of the defect from the architecture and the data.

\subsection{Plateaus, Saddle-to-Saddle Dynamics, Emergence and the Mirage}\label{sec:order-plateaus}
\begin{remark}[plateaus are gaps, steps are atoms]
\label{rem:learned-weight}\leantag{rem:learned-weight}
The learned weight $Q_\nu(t)=\nu(\{\lambda\ge s(t)\})$ of \secref{sec:spectral} is, for a tolerance $0<\varepsilon<1$, constant on $[t_1,t_2]$, $0<t_1\le t_2$, if and only if the swept band
$[s(t_2),s(t_1))$ is $\nu$-null. It is right-continuous with left limit $\nu(\{\lambda>s(t)\})$, so it jumps by
$\nu(\{c\})=\nu(\{\lambda\ge c\})-\nu(\{\lambda>c\})$ when the cutoff rate crosses a rate $c>0$, which
happens at exactly one time, $t=\log(1/\varepsilon)/(2c)$. Hence the plateaus of the learned filtration are the
spectral gaps and its steps are the atoms, with a continuous rise of $Q_\nu$ through a bulk
(Figure~\ref{fig:spectral}). For an ability observable
$A(t)=g(Q_\nu(t))$ with a continuous strictly increasing readout $g$, the observable jumps if and only if $Q_\nu$ does, that is,
if and only if the cutoff rate crosses an atom (the interpretation of emergence). For a thresholded readout $g=\mathbf 1\{Q\ge q\}$ with $0<q<\nu((0,\infty))$
the observable jumps exactly once for every $\nu$, atomless ones included: the jump is produced by the threshold
and not by an atom. \end{remark}
\noindent The thresholded case recovers
the metric half of the ``mirage'' of \citet{Schaeffer23}: a jump produced by a thresholded metric is an artifact of the
readout. In the model of
\citet{Nam24}, itself solvable, skills are atoms with sigmoidal emergence. The assignment of a benchmark
ability to a spectral set is an empirical identification rather than a theorem.

The interpretation of saddle-to-saddle dynamics is selection under modulation. When the
modulation exceeds the separation, $\kappa_{\mathrm{dyn}}\ge r$, Proposition~\ref{prop:modulation} certifies no
tolerance, and the integrated-ratio criterion of Proposition~\ref{prop:modulated-selection} still determines the order
of every pair. The initialization sweep of \expref{ET3} is of this kind throughout, with $r=2$
(Figure~\ref{fig:saddle}).

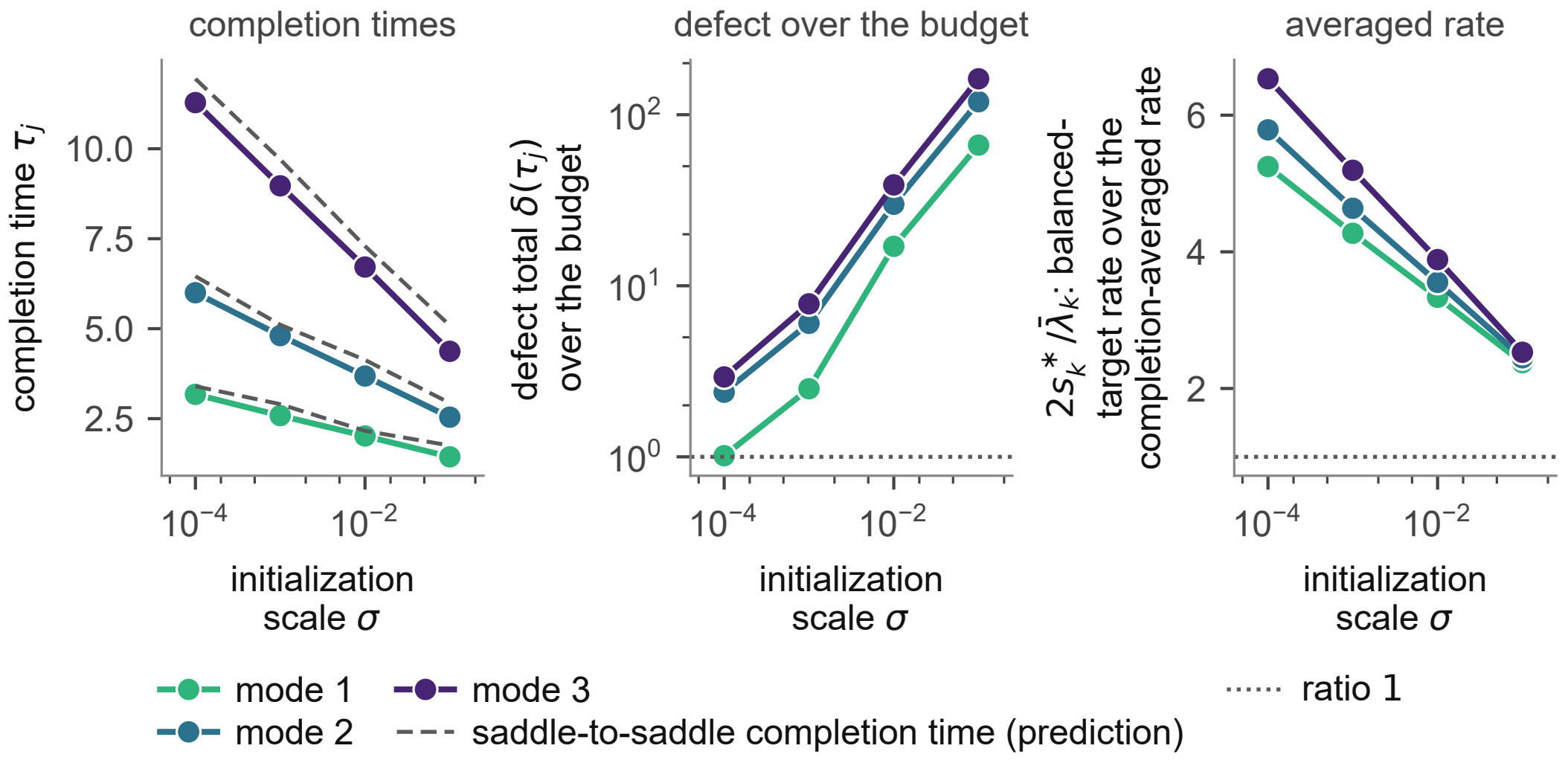
\rfigure{fig-saddle}{saddle}{The seed-mean completion time of each mode against the initialization scale (left), the defect total at
completion over the budget (middle), and the ratio of the balanced-target rate to the completion-averaged rate
(right), from \expref{ET3}. The panels share the initialization scale $\sigma$, logarithmic from $10^{-4}$ to
$10^{-1}$, and the mode colors. Left: the dashed gray curves are the saddle-to-saddle completion times of the
two-layer model of \citet{Saxe14} and \citet{Jacot21}, linear in $\log(1/\sigma)$, whose slope the seed means match.
Middle: the seed mean of the ratio. The line at 1 marks a defect total equal to the budget of
Proposition~\ref{prop:order-preservation}. No swept scale brings the seed mean below it, and
6 of the 120 single-seed values are below it. Right: the
balanced-target rate $2s^\ast_k$, the rate of mode $k$ at the balanced factorization of the target, whose singular
values are the $s^\ast_k$, over the completion-averaged rate $\bar\lambda_k$ of Proposition~\ref{prop:modulated-selection}.}

\subsection{Scaling Laws in Time}\label{sec:order-scaling}
The scaling-law literature measures or models the loss against data, model size and compute \citep{Kaplan20,Hutter21}.
Against the training time of the solvable model, $Q_\nu$ scales by breakthroughs at atoms and smoothly through a
bulk (Remark~\ref{rem:learned-weight}). The two kinds of scaling are interpreted by this distinction: the ``quanta''
of \citet{Michaud23} correspond to atoms, and their rank-frequency ansatz to a
choice of $\nu$.

The scaling exponent of Corollary~\ref{cor:scaling}, the bottom weight exponent of $\nu$, is a limit
of long times, and a finite curve can test only the finite-window form,
Proposition~\ref{prop:finite-window-abelian-bound}. On the optdigits learning curve the two exponents disagree: the
late-time exponent of the curve is $1.05$, and the bottom weight exponent of the estimated
spectrum is $1.83$, with disjoint intervals (\expref{ET5}).%

\section{Generalization Phenomena}\label{sec:generalization}\label{unit:generalization}

\subsection{Delayed Generalization: The Two-Step Flag}\label{sec:generalization-twostep}
\begin{corollary}[the two-step flag]
\label{cor:two-step-flag}\leantag{cor:two-step-flag}
If $\Sigma_b$ meets exactly two rates $\lambda_{\mathrm f}>\lambda_{\mathrm s}$, the HN flag is the
two-step flag. For every tolerance below the threshold of Theorem~\ref{thm:threshold} it is reached at
$\tau_1=(2\lambda_{\mathrm f})^{-1}\log(b^{\mathrm f}_{\max}/\varepsilon)$ and
$\tau_2=(2\lambda_{\mathrm s})^{-1}\log(b^{\mathrm s}_{\max}/\varepsilon)$ with plateau $\tau_2-\tau_1$. By the
plateau bound of Proposition~\ref{prop:energy-identity},
$\tau_2\ge(1-\varepsilon/b^{\mathrm s}_{\max})/(2\lambda_{\mathrm s})$. The flag is unique as a chain of sets. The
order and the two-step shape do not depend on the tolerance below the threshold. They are the same under every
per-mode mirror potential that satisfies the hypotheses of Proposition~\ref{prop:potential-invariance}, at the
tolerances below that proposition's threshold $\varepsilon_0(r/\kappa_\omega)$.
\end{corollary}
\proofinappendix

The corollary is the two-rate counterpart of the delayed generalization of linear estimators in \citet{LBB24},
with the invariance clause added. There the delay is not between two rates. The generalization loss lags the
training loss at one rate, through a metric mismatch on the Marchenko--Pastur bulk. The plateau $\tau_2-\tau_1$ is the
counterpart of the grokking time of that model. The prediction of this part takes the plateau as the lead of the
precursor over the test loss. \expref{ET1} tests that lead on a transformer, and the lead fails its criterion.
The defect total exceeds the budget on every \exppart{ET1a} run whose
budget is defined, so the two-step flag is an interpretation on those runs.

\subsection{Epoch-Wise Double Descent and Early Stopping}\label{sec:generalization-dd}
\begin{corollary}[epoch-wise double descent, prefix localization and the shape dichotomy]
\label{cor:double-descent}\leantag{cor:double-descent}
Under (A1) of Definition~\ref{def:coupling} with observations $y=f^\ast+\xi$, the noise centered with per-mode noise energies $\sigma_\rho^2$ on the fitted directions,
gradient flow on the empirical square loss of a linear predictor from $w(0)=0$ has, in expectation over the noise, on each mode, with $\lambda_\rho$ its empirical rate $\widehat\lambda_\rho$, the per-mode risk
$R_\rho(t)=b_\rho e^{-2\lambda_\rho t}+\sigma_\rho^2(1-e^{-\lambda_\rho t})^2$. \emph{(i) The optimal stop.} The per-mode optimal
stop is $t^\ast_\rho=\lambda_\rho^{-1}\log(1+b_\rho/\sigma_\rho^2)$, equivalently $e^{-\lambda_\rho t^\ast_\rho}=\sigma_\rho^2/(b_\rho+\sigma_\rho^2)$.
\emph{(ii) Prefix localization.} For every partition of the modes into completed, active and unstarted sets
$P,A,U$, the total risk equals the completed modes' noise floors plus the active modes' risks plus the unstarted
modes' energies, within the explicit tails $\sum_P(b_\rho+2\sigma_\rho^2)e^{-\lambda_\rho t}+\sum_U(2b_\rho\lambda_\rho t+\sigma_\rho^2(\lambda_\rho t)^2)$.
For positive noise energies the total risk has a minimizer, and every minimizer lies between the extreme per-mode
optimal stops. If every faster mode has the earlier optimal stop, then at a minimizer $t$ the modes of the support at or past
their own optimal stop form a prefix of
the flag up to one factor: $V_{j-1}\subseteq\{\rho\in\Sigma_b:t^\ast_\rho\le t\}\subseteq V_j$ for one $j$. The stops are so ordered when the rates are separated by a ratio $r$ and
$\log(1+s_{\max})<r\log(1+s_{\min})$ for the signal-to-noise ratios $s_\rho=b_\rho/\sigma_\rho^2$. The optimal stop of the
active modes alone is optimal for the total risk up to the tails at the two times. \emph{(iii) The shape dichotomy.} For a noise-only fast mode and a signal-only slow mode with
$\lambda_{\mathrm f}\sigma_{\mathrm f}^2>4\lambda_{\mathrm s}b_{\mathrm s}$ the total risk first falls, rises at
$t=\log2/\lambda_{\mathrm f}$, and falls again eventually if and only if $\lambda_{\mathrm f}>2\lambda_{\mathrm s}$. Otherwise
the tail rises monotonically to its limit.
\evidence{EG1, EV8}%
\end{corollary}
\begin{proof}
Solve the per-mode affine flow and take the expectation over the noise, where the cross term
vanishes because the noise is centered. This gives the
per-mode risk. Its derivative $2\lambda_\rho e^{-\lambda_\rho t}\bigl(\sigma_\rho^2-(b_\rho+\sigma_\rho^2)e^{-\lambda_\rho t}\bigr)$
is negative before $t^\ast_\rho$ and positive after it, which is clause (i). Clauses (ii) and (iii) are proved in Appendix~\ref{app:proofs}.
\end{proof}

\noindent The per-mode risk is Lemma~5 of \citet{AKT19} and the risk expression of Theorem~1 of \citet{HeckelYilmaz21}.
Clause (i) is equation~16 of \citet{AS20} and the stopping relation of Proposition~1 of \citet{HeckelYilmaz21}.
The superposition of a decreasing bias and an increasing variance staircase is the mechanism of
\citet{HeckelYilmaz21} and \citet{Pezeshki22} for the epoch-wise double
descent observed by \citet{Nakkiran19}. \citet{YRC07} derived an early-stopping rule for gradient descent in a reproducing kernel Hilbert space from the same
trade-off, after the early-stopping regularization of boosting and of ill-posed problems. Clauses (ii) and (iii),
the calculus on the per-mode risk under rate-separation asymptotics, are new.\ Under the hypotheses of (iii) the late shape
decides whether the rate ratio exceeds $2$. Figure~\ref{fig:plateau} draws the two-step flag and the optimal stop of Corollary~\ref{cor:double-descent} on
two-rate data.

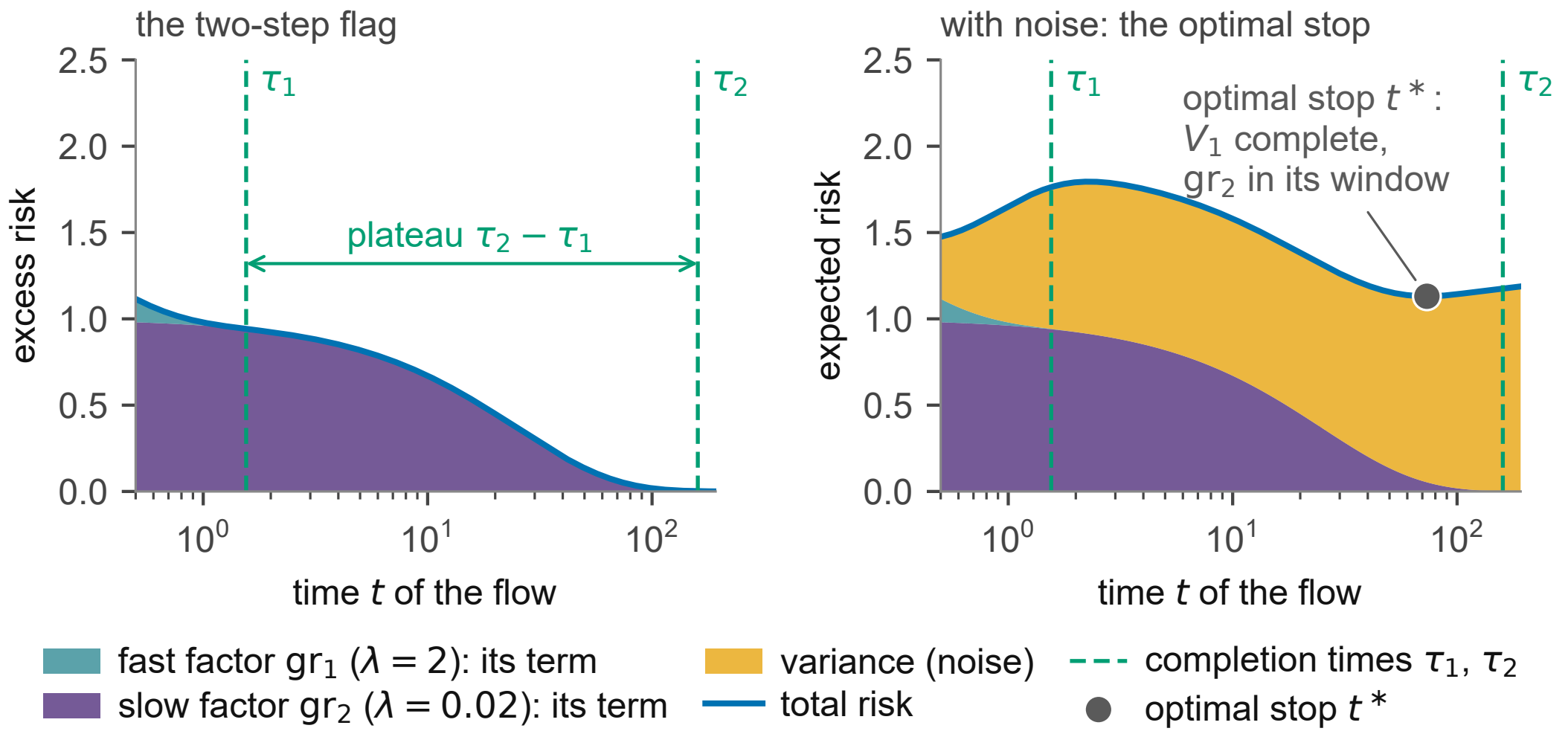
\rfigure{fig-plateau}{plateau}{The excess risk of the square loss on two-rate spectral data, stacked by
HN factor (left), and the expected risk with observation noise, stacked as two
bias terms and the variance, with the optimal stop (right). The shared time axis is logarithmic, from
$t=1/\lambda_{\max}=0.5$ to $1.2\,\tau_2$. The data (rates $2$ and $0.02$, weights $0.5,0.3,0.2$ and $0.6,0.4$,
tolerance $\varepsilon=10^{-3}$) give the two-step flag of Corollary~\ref{cor:two-step-flag}, reached at $\tau_1=1.55$ and
$\tau_2=160$. Left: the decomposition of Theorem~\ref{thm:excess-risk-decomposition}, the fast modes learned by $\tau_1$ and
the slow modes by $\tau_2$. Right: with noise
energies $0.3$ (fast) and $0.15$ (slow), the summed expected risk $b_\rho e^{-2\lambda_\rho
t}+\sigma_\rho^2(1-e^{-\lambda_\rho t})^2$ rises, falls to its minimum and rises again, its first fall ending before the axis
starts. At the minimum, the optimal stop, every mode of $V_1$ is past its own stop, and the minimum lies
between the stops of the two slow modes (Corollary~\ref{cor:double-descent}(ii)).}

\subsection{Model-Wise Double Descent and Benign Overfitting}\label{sec:generalization-modelwise}
Under (A1) the support of the target and the variance-singular set are
disjoint (Proposition~\ref{prop:support-complementarity}). This disjointness is the analog, at the level of supports, of the head--tail split of benign overfitting
\citep{BLLT20}: the target lies in the head, and the noise response is singular in the tail. Whether the overfitting
is benign is decided there by the effective ranks of the tail, which the proposition does not use. A typical-case
per-mode noise term of kernel regression is derived by \citet{CBP21}. The proposition involves neither the interpolation threshold nor the capacity,
so it derives no part of the model-wise risk curve.

\subsection{The Example-Level Order and Label Noise}\label{sec:generalization-examplelevel}
\begin{remark}[the example-level order]
\label{rem:example-level-order}\leantag{rem:example-level-order}
Under the frozen flow the residual of example $i$ is
$r_i(t)=\sum_\rho u_{\rho i}\,a_\rho e^{-\lambda_\rho t}$, with $u_\rho$ the eigenvectors of the frozen generator and
$a_\rho=\pm\sqrt{b_\rho}$ the signed frozen amplitudes. An example's residual therefore decays as the signed mixture of the
modes it weights. The
example-level interpretation is an order at a fixed time: the order of the remaining fractions
$r_i(T)^2/r_i(0)^2$, computable from the frozen eigenvectors, amplitudes and rates and compared with the order of the run's
measured learning steps. It is a function of these frozen data, so runs that share them, across seeds or
architectures, share it. This order interprets the
learning order of \citet{Hacohen20} (see also the forgetting events of \citealp{Toneva19}). By contrast, a threshold crossing, the time at which an example's
residual falls below a fixed fraction, is void whenever every example keeps a component on the near-zero rates,
as on a classification task whose labels' energy sits in the unresolved remainder of the spectrum.
\evidence{ET7}
\end{remark}
\noindent In the linear model of Corollary~\ref{cor:double-descent}, clean labels are learned before noisy
ones when the label noise sits in the slow factors. The per-mode risk carries the signal energy $b_\rho$ in its decaying term and the
noise energy $\sigma_\rho^2$ in its rising one. An example whose residual lies on the fast modes (Remark~\ref{rem:example-level-order}) is therefore fitted, whatever
its label,
while the noise on the slow modes is still unfitted. Early stopping at $t$ is a spectral
filter, the factor $e^{-2\lambda t}$ on the energy of the mode of rate $\lambda$. Ridge regression at the
penalty $\alpha$ leaves the factor $\alpha^2/(\lambda+\alpha)^2$ on the same energy. Both decrease in the rate, so both
pass the same steps of the flag and differ only in the shape of the cutoff. This is the low-pass comparison of
\citet[\S3.1]{YRC07}, written for the residual energy.%

\section{Multi-Task Phenomena}\label{sec:multitask}\label{unit:multitask}
This section treats problems that share parameters or follow one another.

\subsection{Interference and Forgetting}\label{sec:multitask-interference}
\begin{corollary}[the union of two semistable blocks]
\label{cor:interference}\leantag{cor:interference}
\emph{(i)} Let $V$ and $W$ be nonempty semistable blocks with $\phi(V)\ne\phi(W)$. Each has a single rate, so the two are
disjoint. Their union $V\sqcup W$ is not semistable, and its maximal destabilizing block, the first step of its HN flag,
is the one of $V$ and $W$ with the larger phase. Below the threshold of the composite its learned filtration is the phase sort,
the same for $V\sqcup W$ and $W\sqcup V$. \emph{(ii)} A block is semistable if and only if its top-rate slice is the whole block, a
criterion computable from $(b,\lambda)$ before any run.
\end{corollary}
\begin{proof}
Each block is single-rate at its slope by the dichotomy so that a semistable union would have one rate and the two
slopes would be equal. The composite has the two rate values $\mu(V)$ and $\mu(W)$, say $\mu(V)>\mu(W)$, so its HN
flag is the two-step flag with first step $V$, and a block whose slope reaches $\mu(V)$ lies in $V$ by the strict
seesaw of Remark~\ref{rem:slope}. Below its threshold the learned filtration of the composite is that flag
(Corollary~\ref{cor:two-step-flag}). $V\sqcup W$ and $W\sqcup V$ are the same block. Part (ii) is the dichotomy.
\end{proof}
\noindent The corollary is the mode-lattice case of the HN filtration of a direct sum of semistable objects of distinct
slopes \citep[Lemma~1.4.17]{Andre09}. No experiment tests its phase sort.

Forgetting enters at the junction of Lemma~\ref{lem:concatenation}(i), where a second task follows a first. The lemma
restarts the spectral data at the junction and measures a mismatch of the two frames. It states no forgetting curve.
In the solvable model a first task whose modes are orthogonal to
the second's keeps its residuals frozen, whereas overlapping supports lose what the junction transfers.
\expref{EV9} tests both cases with the two tasks in one frame. The mismatch angle is zero there, so the junction
defect of the lemma is not exercised.

Interference between tasks trained together is the signed cross-task flux of Proposition~\ref{prop:stacked}.

\subsection{Transfer}\label{sec:multitask-transfer}
\noindent A warm start $w(0)=\Pi_Sf^\ast$ transferred from a solved sub-problem sharing the block $S$ starts the modes
of $S$ at zero residual energy, and they stay there by \eqref{eq:solvable-model}.
\begin{corollary}[transfer as restriction]
\label{cor:transfer}\leantag{cor:transfer}
If the initialization contains a learned block $S\subseteq\Sigma_b$, a union of slices, then below the threshold
computed on $\Sigma_b\setminus S$ the learned filtration reaches the HN flag of the
restriction to $\Sigma_b\setminus S$, and every remaining mode keeps its learning
time. The learned sets of the restriction are the traces of the ambient ones, and the summed residual energy loses
exactly the terms of the removed modes, the transfer discount. A partial head
start $e_\rho(0)=q\,b_\rho$ shifts the learning time of $\rho$ by exactly $\log q/(2\lambda_\rho)$, for a tolerance
$\varepsilon\le q\,b_\rho$.\ The
transfer discount is thus computable from the spectral data of the shared block alone, before training.%
\evidence{EV9}
\end{corollary}
\begin{proof}
The first claim follows by restricting the diagonal ODE to $\Sigma_b\setminus S$, which the per-mode equations never
re-excite. Theorem~\ref{thm:threshold} applies to the restricted spectral data. The head-start clause follows by solving $q\,b_\rho e^{-2\lambda_\rho t}\le\varepsilon$.
\end{proof}
\noindent Transfer in deep linear networks is analyzed explicitly by \citet{LampinenGanguli19}. The corollary
accounts for the structural saving alone and says nothing about representations.

\subsection{Curricula}\label{sec:multitask-curricula}
\begin{proposition}[curriculum control: the sampler as an argument]
\label{prop:curriculum-control}\leantag{prop:curriculum-control}
Let the sampler choose the rates under a budget $B>0$. A schedule on $[0,T]$ consists of rates
$\lambda_\rho(t)\ge0$ with $\sum_\rho\lambda_\rho(t)\le B$, cumulative profiles $X_\rho$ with $X_\rho(0)=0$ and
energies $e_\rho$ with $e_\rho(0)=b_\rho$. The functions $X_\rho$ and $e_\rho$ are continuous on $[0,T]$ and have on
$[0,T)$ the right derivatives $\dot X_\rho=\lambda_\rho(t)$ and $\dot e_\rho=-2\lambda_\rho(t)e_\rho$, so a schedule
may switch. Fix $0<\varepsilon<b_{\min}$. \emph{(i) The makespan.} A schedule that has learned every mode to
tolerance $\varepsilon$ by the time $T$ has $T\ge T_{\min}=(2B)^{-1}\sum_\rho\log(b_\rho/\varepsilon)$. Equality
holds for every such schedule that, at every $t<T$, saturates the budget, $\sum_\rho\lambda_\rho(t)=B$, and serves
no completed mode, $\lambda_\rho(t)=0$ when $e_\rho(t)\le\varepsilon$. The proportional schedule
$\lambda_\rho\equiv BL_\rho/\sum_\sigma L_\sigma$, with $L_\rho=\tfrac12\log(b_\rho/\varepsilon)$, and the serial
schedule in every order, the whole budget on one mode until its $L_\rho$ is met, are of this kind. For these schedules the makespan is independent of the order of
the curriculum. \emph{(ii) Anytime optimality.} The water-filling comparator shares the whole
budget equally among the modes of currently largest residual energy, which keeps them equal. It is a schedule, and it
minimizes $\sum_\rho e_\rho(t)$ at every $t$ simultaneously among the schedules of budget $B$, so every schedule is
compared with it. Its entry order, the order in which the modes first receive
budget, is decreasing weight, independent of the rates. It completes every mode
together at $T_{\min}$. \emph{(iii) Free versus controlled.} The free flow learns in rate order
(Theorem~\ref{thm:threshold}), and the comparator serves in weight order. The two orders disagree on every inverted
pair below the threshold: if $\lambda_\rho\ge r\lambda_\sigma$, with $r>1$ the rate-separation ratio, and
$b_\rho<b_\sigma$, the free flow learns $\rho$ before $\sigma$ and the comparator serves $\sigma$ before $\rho$. The
anytime regret of the free flow against the comparator of a budget $B\ge\sum_\rho\lambda_\rho$, the excess of its
summed residual energy over the comparator's at each $t$, is
$\sum_\rho b_\rho e^{-2\lambda_\rho t}-\sum_\rho\min(b_\rho,\ell(t))\ge0$, where the level $\ell(t)\in(0,b_{\max}]$
solves $\sum_\rho\max(0,\log(b_\rho/\ell))=2Bt$.
\evidence{EV10}
\end{proposition}
\proofinappendix

Clause (i) is work conservation in the sense of scheduling theory: every budget-saturating schedule that
serves no completed mode does the same total work $\sum_\rho\tfrac12\log(b_\rho/\varepsilon)$, so the makespan, the
completion time of the last mode, is the same for all of them. In the solvable model the proposition makes exact the finding of
curriculum theory for convex losses, where the minimizer is fixed, that the order changes the speed of learning
\citepx{Weinshall18}{HacohenWeinshall19,Saglietti22}. The order changes the risk before the makespan and not the makespan. Clause (ii) is a continuous analog of the ratio rule of
\citet{Smith56}, the $c\mu$ rule of queueing, with the current residual energy as the index. Its allocation is the reverse water-filling of
rate--distortion theory. Clause (iii) is new.

\section{Optimizer Phenomena}\label{sec:optimizer}\label{unit:optimizer}
\subsection{Weight Decay}\label{sec:optimizer-decay}
\begin{corollary}[weight decay as a uniform shift]
\label{cor:weight-decay}\leantag{cor:weight-decay}
Adding decoupled decay $-\lambda_{\mathrm{wd}}w$ to a diagonal preconditioned flow
$\dot w=-D^{-1}G_0(w-w^\ast)-\lambda_{\mathrm{wd}}w$ with $D=\operatorname{diag}(d_\rho)$ moves the fixed point to the ridge target
$(G_0+\lambda_{\mathrm{wd}}D)^{-1}G_0w^\ast$. The decay shifts every residual rate uniformly,
$\lambda_\rho/d_\rho\mapsto\lambda_\rho/d_\rho+\lambda_{\mathrm{wd}}$. Consecutive rate ratios therefore compress
strictly toward $1$, so decay does not raise the threshold $\varepsilon_0(r)$ at fixed weights and lowers it when
$b_{\min}<b_{\max}$. It leaves every step of the HN flag of the data $(b,\lambda_\rho/d_\rho)$ unchanged.
\evidence{EV3, ET1}
\end{corollary}
\proofinappendix

The ridge fixed point and the uniform shift
on a linear network are due to \citet{KroghHertz92}. The monotone compression is new. The decay keeps the flag and
can lower the threshold, so a tolerance below the threshold without decay need not be below it with decay.

\begin{corollary}[plateau shortening under decay]
\label{cor:plateau-shortening}\leantag{cor:plateau-shortening}
In the two-step setting with the shifted data $(b,\lambda+\lambda_{\mathrm{wd}})$ the plateau is
$\Delta(\lambda_{\mathrm{wd}})=A/(\lambda_{\mathrm s}+\lambda_{\mathrm{wd}})-B/(\lambda_{\mathrm f}+\lambda_{\mathrm{wd}})$
with $A=\tfrac12\log(b^{\mathrm s}_{\max}/\varepsilon)$ and $B=\tfrac12\log(b^{\mathrm f}_{\max}/\varepsilon)$.
The plateau $\Delta$ is strictly decreasing in $\lambda_{\mathrm{wd}}$ on the whole region where it is nonnegative. On
that region increasing the decay thus shortens the plateau, and the fast slice completes no later than the slow one.
\evidence{ET1}
\end{corollary}
\begin{proof}
Write $w$ for $\lambda_{\mathrm{wd}}$. The slices of the shifted data and their largest weights are those of the data, which gives the two completion
times $A/(\lambda_{\mathrm s}+w)$ and $B/(\lambda_{\mathrm f}+w)$, and $B>0$ because
$\varepsilon<b^{\mathrm f}_{\max}$ below the threshold. Let $0\le w<w'$ with $\Delta(w')\ge0$. Then
$A(\lambda_{\mathrm f}+w')\ge B(\lambda_{\mathrm s}+w')$, so the bracket in
\[
\Delta(w)-\Delta(w')=(w'-w)\bigl[A/((\lambda_{\mathrm s}+w)(\lambda_{\mathrm s}+w'))-B/((\lambda_{\mathrm f}+w)(\lambda_{\mathrm f}+w'))\bigr]
\]
is positive.
\end{proof}
\noindent Together with the ridge fixed point, the corollary is the solvable-model counterpart of the acceleration of
delayed generalization by weight decay \citepx{Power22}{LBB24}. The decay sweep of \expref{ET1} tests both corollaries on a transformer. Where the sweep can compare, it agrees with them.
No pair of slices reverses its order (Corollary~\ref{cor:weight-decay}), and the plateau shortens as the decay grows
(Corollary~\ref{cor:plateau-shortening}). The baseline runs order 48 pairs of slices.
Only 2 of these pairs have a completion inside a decay run, so only 2 can be checked for a reversal.
The plateaus can be compared at 2 pairs of consecutive decay values. The defect total also exceeds the budget on every run
of the sweep whose budget is defined. The agreement is therefore an observation that no theorem certifies.

\subsection{Schedules, Warmup, Soft Targets and Feature Encodings}\label{sec:optimizer-schedules}
\begin{remark}[reach: schedules, soft targets, encodings]
\label{rem:reach}\leantag{rem:reach}
A scalar schedule $\eta(t)$ multiplies the generator of the solvable model. It is a modulation on a fixed grading
with the rates $\eta(t)\lambda_\rho$. At every tolerance the $\varepsilon$-learned set of the scheduled flow at time $t$ is
that of the unscheduled flow at time $\int_0^t\eta$. The schedule therefore reparametrizes every learning time by
$\int\eta$ and does not reorder, with no hypothesis on the rate separation. In this model a warmup \citep{Goyal17}
does not change the flag that the flow reaches. A reordering under a schedule shows that the run is not a flow of
this model. It does not identify the cause. The
nontrivial form of schedule as reparametrization is due to \citet{LiArora20}. At a fixed bound $\mathcal K$, a larger label-smoothing level does not
lower the floor $p_\star$ of Lemma~\ref{lem:cross-entropy-constants}, so it does not raise the bound $1/(2p_\star)$ on
$\kappa$. The floor uses only $y_c\ge q/C$, so the same holds for every target bounded below by $q/C$.
A random Fourier feature map re-spaces the spectrum frequency by frequency. It changes the rates themselves and is
not a modulation in time. It shifts every learning time and can reorder them.
\end{remark}
\noindent The schedule cells of \expref{ET1}, a linear warmup and a cosine schedule, do not test the remark on a
network. Their check is restricted to the runs whose measured rate modulation $\kappa_{\mathrm{dyn}}$ does not exceed the
separation $r$, the regime of Proposition~\ref{prop:modulation}. On every run the modulation exceeds the separation, so
the check is vacuous. Of the
5 pairs of slices that the baseline run and the schedule run
both order with a completion inside the run, 1 is reversed. The defect
total exceeds the budget on every such run whose budget is defined.

\subsection{Adaptive Methods and the Adaptive Edge of Stability}\label{sec:optimizer-adaptive}
Adam's infinite-width kernel is nonlinear in the loss derivatives \citep{YangLittwin23}, so $K^\Phi_t$ is a
finite-width object measured at a reference time. The stability threshold of
Proposition~\ref{prop:adaptive-preconditioner}(iv) is the value at which the preconditioned sharpness equilibrates in the adaptive edge of stability of
\citet{CohenAEoS22}.\footnote{Sharpness here is the largest eigenvalue of the preconditioned Hessian, the
edge-of-stability sense. It is not the sharpness of the threshold of Theorem~\ref{thm:threshold}.} \expref{EV5} tests clauses (iii)--(iv) on the solvable model
with Adam itself and with the recurrence of clause (iv) (Figure~\ref{fig:adaptive-preconditioner}).
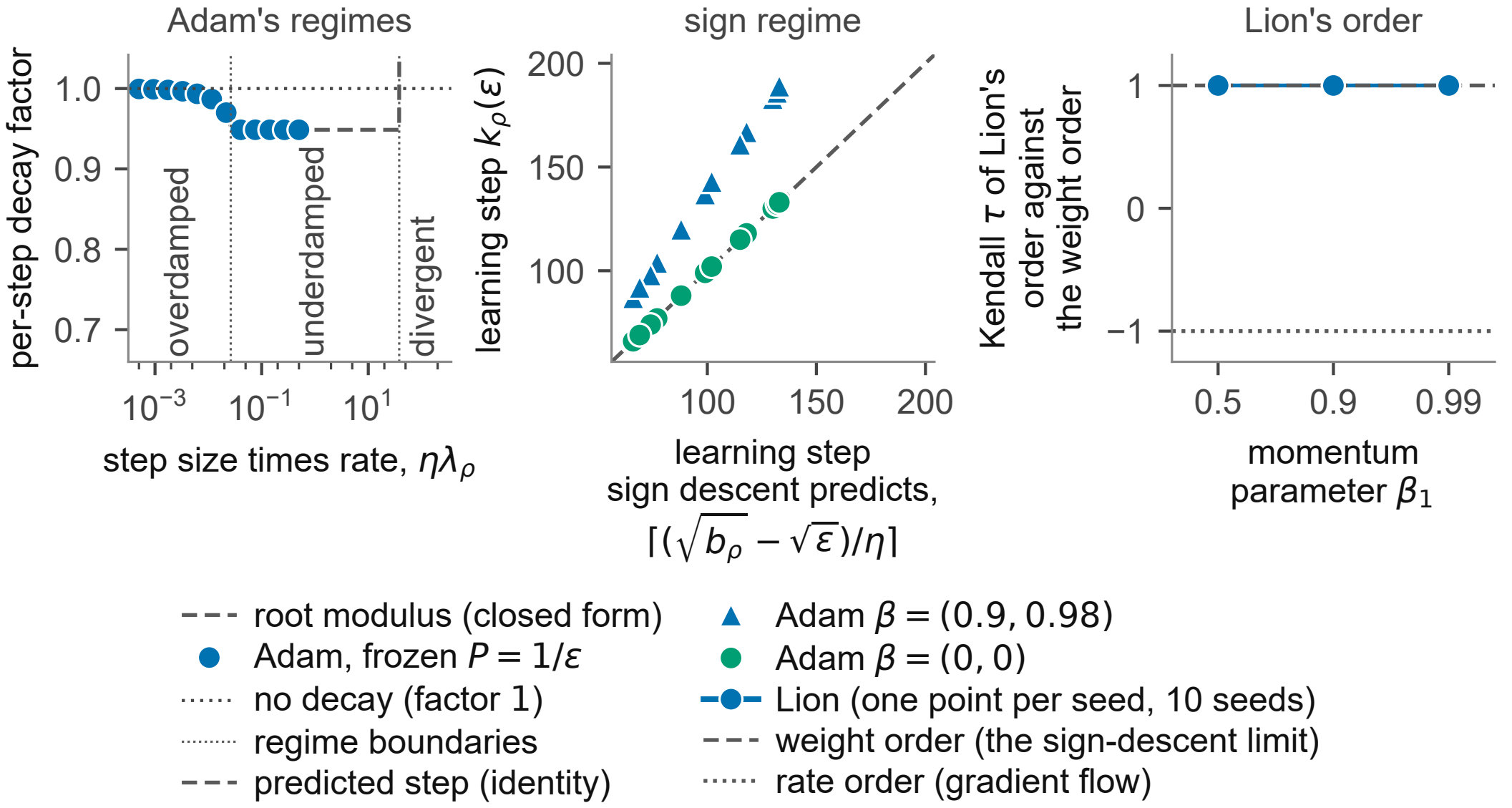
\rfigure{fig-adaptive}{adaptive-preconditioner}{The per-step decay factor of Adam's modes at the frozen preconditioner against the step size times the rate,
with the root modulus and the three regimes (left). The learning step $k$ of each mode in the sign
regime against the learning step sign descent predicts (middle). Lion's learned order, as its
Kendall-$\tau$ position between the weight order and the rate order, against the momentum $\beta_1$
(right). The right panel is from \expref{EV5b}, the others from \expref{EV5}. Left: the
horizontal axis is logarithmic. The dashed gray curve is the root modulus of $x^2-ax+\beta_1$ with $a=1+\beta_1-\lambda_\eta$
for $\lambda_\eta=\eta(1-\beta_1)\lambda$ (Proposition~\ref{prop:adaptive-preconditioner}(iv)), every mode
degenerate at $\sqrt{\beta_1}$ between the boundaries. Middle: the dashed line is the identity, the memoryless cell on
it, the cell with momentum above it. Right: all 10 seeds sit at $\tau=1$, the weight order of sign descent.
Gradient flow's rate order is at $\tau=-1$ (dotted).}

\subsection{Sign Descent and Lion}\label{sec:optimizer-sign}
Sign descent reaches the weight flag (Corollary~\ref{cor:weight-flag}). Normalized methods could
interpolate between the rate flag and the weight flag. On a coordinate-aligned diagonal quadratic Lion does not. It is
rate-blind at every swept momentum constant (\expref{EV5b},
Figure~\ref{fig:adaptive-preconditioner}, right).%

\section{Instances, Discrete Time and the Precursor}\label{sec:phenomena}\label{unit:instances}

\subsection{Instances}\label{sec:instances-instances}
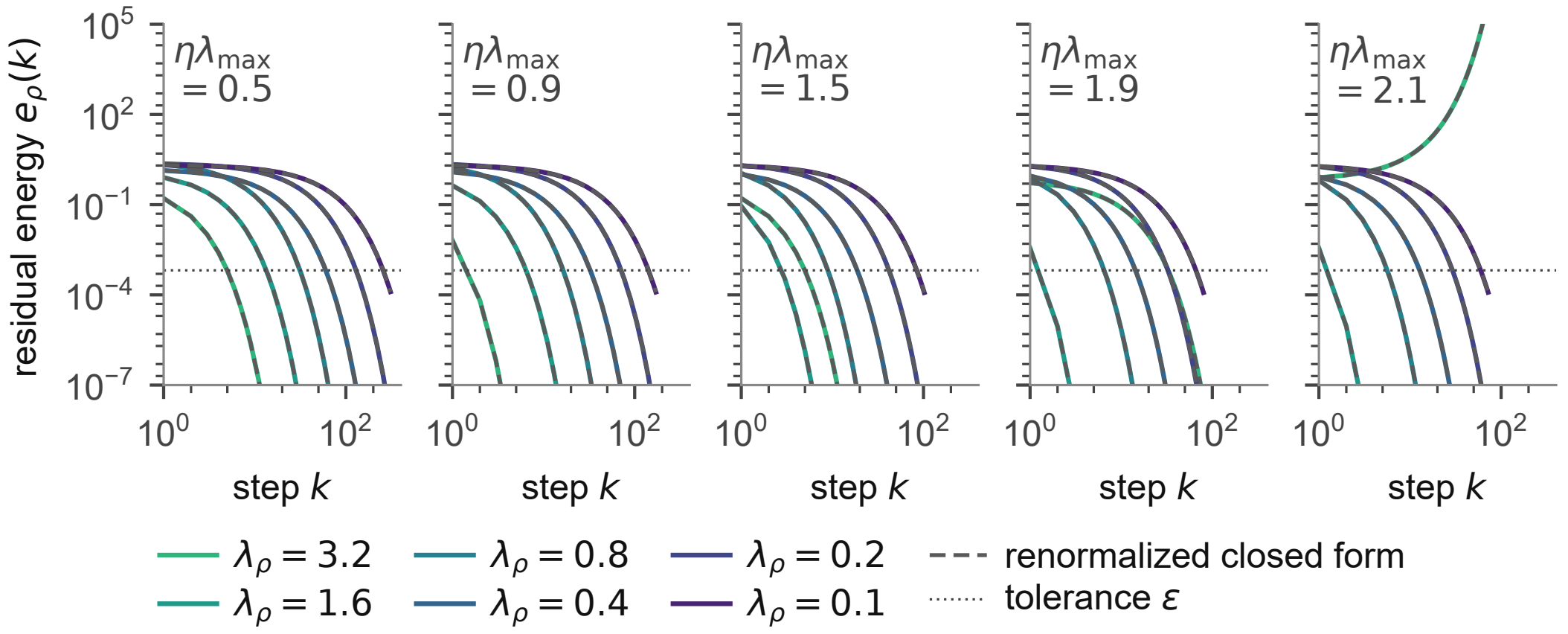
\rfigure{fig-edge}{edge}{The residual energy of each mode of discrete gradient descent against the step $k$ at five values of
$\eta\lambda_{\max}$ across the stability threshold, with the renormalized closed form (\expref{EV12}). The five
panels share the step axis, logarithmic from $k=1$, the energy axis and the mode colors, the fastest mode the
lightest. The dashed gray curves are the closed form $b_\rho(1-\eta\lambda_\rho)^{2k}$ of
Proposition~\ref{prop:discrete-time}, and the dotted line is the tolerance
$\varepsilon$ at which a mode is complete. Up to $\eta\lambda_{\max}=0.9$ the modes complete in the HN order. At
$1.5$ and $1.9$ the fastest mode, the only one with $\eta\lambda_\rho$ above 1, completes after slower modes, whose factors $|1-\eta\lambda_\rho|$ are smaller. At
$2.1$ the fastest mode grows and leaves the panel, past the stability threshold $\eta\lambda_\rho=2$.}
\begin{remark}[instances]
\label{rem:instances}
The instances are those listed after Definition~\ref{def:spectral-data}. Their finite-sample statements are Theorem~\ref{thm:weyl} (\secref{sec:atomic}) and
Theorem~\ref{thm:two-scale-flow}. Outside learning, where no experiment of this paper runs, the class contains
replicator dynamics, in which sweeps complete in rate order below the threshold of Theorem~\ref{thm:threshold}
(Appendix~\ref{app:dictionary}).
\end{remark}

\begin{table}[t]
\footnotesize
\caption{The instance grid as two lists, the losses and the optimizers. An entry of the grid is one loss--optimizer pair. The experiments exercise the first three losses, each with some of the optimizers (\secref{sec:experiments}). The last two losses are not worked on in this paper.
}
\label{tab:grid}
\begin{tabular}{@{}p{0.34\linewidth}p{0.62\linewidth}@{}}
\toprule
\multicolumn{2}{@{}l}{the loss with its $(H,m,M)$}\\
\midrule
square & $H=I$\\
smoothed cross-entropy & $m\ge p_\star$, $M\le\tfrac12$ (Lemma~\ref{lem:cross-entropy-constants})\\
multi-label product-sigmoid & blockwise separable, Theorem~\ref{thm:excess-risk-decomposition} exact\\
Poisson, Itakura--Saito & constants on compact domains (not worked here)\\
InfoNCE & batch-coupled $H$ (not worked here)\\
\midrule
\multicolumn{2}{@{}l}{the optimizer and the statement that treats it}\\
\midrule
gradient & ---\\
mirror & Proposition~\ref{prop:potential-invariance}\\
online mirror descent and dual averaging, with adaptive preconditioners & Definition~\ref{def:mirror-flow}, Proposition~\ref{prop:adaptive-preconditioner}(i)\\
AdamW at a fixed diagonal preconditioner & Corollary~\ref{cor:weight-decay}\\
momentum & Lemma~\ref{lem:momentum}\\
sign & Lemma~\ref{lem:sign}, Corollary~\ref{cor:weight-flag}\\
\bottomrule
\end{tabular}
\end{table}

\noindent Three comments on Table~\ref{tab:grid} follow, on two optimizers and one loss. \emph{AdamW with a Fenchel--Young loss and a moving preconditioner.} Without momentum, the generator
is $H_tK^\Phi_t$ with diagonal $P_t$. The defects are $\mathfrak E_{\mathrm{drift}}$ from the loss curvature, $\mathfrak E_{\mathrm{off}}$ from feature
learning and $\mathfrak E_{\mathrm{rot}}$ from preconditioner-induced frame rotation, all measurable (\expref{ET1}).
\emph{Smoothed cross-entropy.} Its constants and their effect on the thresholds are stated in
\secref{sec:law-persample} (\expref{EV2b}). \emph{Sign.} The weight flag is reached in finite time, and modes of equal
weight $b_\rho=b_\sigma$ complete together. Lion adds momentum smoothing (\secref{sec:optimizer-sign}).

\begin{remark}[depth, symmetry and population versus training set]
\label{rem:depth}
In the online-mirror-descent convention, architecture and depth enter the residual law through the initial outputs
and the path of $K^\Phi_t$ (Theorem~\ref{thm:residual-law}). The kernel and the residual at initialization give the
frozen spectral data. The later motion of the kernel enters the defect total. The kernel $K_t=\sum_lK^{(l)}_t$ decomposes over layers, so the energy identity acquires a layer
index and $J^{(l)}_\rho$ records which layer moves energy into which mode. On group-structured tasks symmetry
forces $K_t$ to commute with the group action (exactly for equivariant models, in expectation otherwise). The
isotypic components of the group action are then invariant subspaces in the sense of
Proposition~\ref{prop:invariant-splitting}, one for each irreducible representation, and degenerate
rates within a component are symmetry-forced. When each component carries one rate, the flag is an order on these components. The residual law is exact on the training set.
Statements about the population need the kernel between test and training inputs, which
\citet{JGH18} and \citet{Lee19} control in the lazy regime. Outside it they rest on experiment alone.
\end{remark}

\begin{remark}[oblique gradings]
\label{rem:oblique}\leantag{rem:oblique}
If the grading is a direct sum with non-orthogonal idempotents $Q_j$, the inner product $\langle x,y\rangle_M:=\sum_j\langle Q_jx,Q_jy\rangle$
makes the summands orthogonal, with $\tfrac1k\|x\|^2\le\|x\|_M^2\le(\sum_j\|Q_j\|^2)\|x\|^2$. Every theorem applies
verbatim in that inner product. A squared norm of the original inner product is recovered within the two constants.
Their ratio $k\sum_j\|Q_j\|^2$ bounds the condition number $\kappa_M$ of the change of metric.
\end{remark}

\subsection{Discrete Time}\label{sec:instances-discrete}
\begin{proposition}[discrete time: the exact renormalization]
\label{prop:discrete-time}\leantag{prop:discrete-time}
Gradient descent with step size $\eta$ replaces the energy $b_\rho e^{-2\lambda_\rho t}$ by $b_\rho(1-\eta\lambda_\rho)^{2k}$.
For $\eta\lambda_\rho<1$, this is the solvable model run at the renormalized rate
$\tilde\lambda_\rho=-\log(1-\eta\lambda_\rho)/\eta\ge\lambda_\rho$ on the training time $t=\eta k$, with
$\tilde\lambda_\rho\to\lambda_\rho$ as $\eta\downarrow0$. The map $\lambda\mapsto\tilde\lambda$ is strictly
increasing. When $\eta\lambda_\rho<1$ on every mode, the discrete $\varepsilon$-learned set at step $k$ is
that of the solvable model on $(b,\tilde\lambda)$ at the time $\eta k$, with the same HN flag and
learning times rescaled by the factors $\lambda_\rho/\tilde\lambda_\rho\le1$. In particular, assume the hypotheses of
the threshold theorem (Theorem~\ref{thm:threshold}) on $(b,\lambda)$. At every step $k$ whose training time $\eta k$ is at
or past the completion time of the $j$-th factor of the renormalized flow and before the learning time of every slower
mode, the discrete $\varepsilon$-learned set is $V_j$. For $\eta\lambda_{\max}\le1$ the per-step factors
$(1-\eta\lambda_\rho)^2$ are ordered as the rates, the faster mode with the smaller factor. Beyond
$\eta\lambda_\rho=2$ a mode of positive weight diverges. This is the stability threshold of gradient descent, the value at which the sharpness hovers in the
edge-of-stability regime of \citet{CohenEoS21}.
\evidence{EV12}
\end{proposition}
\proofinappendix

Figure~\ref{fig:edge} draws the proposition on the
record of \expref{EV12} across the stability threshold. Large-step phenomena at and beyond the stability threshold, the edge of stability among them, are
outside the theorems. Minibatch noise is outside them as well: no theorem here bounds the sampling term in general.

\subsection{The Precursor}\label{sec:instances-precursor}
The prediction below concerns delayed generalization (\secref{sec:generalization-twostep}). \expref{ET1} tests clauses
(a), (b) and (e). Clauses (a) and (e) fail, and clause (b) is vacuous.
\begin{prediction}[the precursor]
\label{pred:precursor}\leantag{pred:precursor}
Let $Q(t):=1-\sum_\rho e_\rho(t)/\sum_\rho b_\rho$ be the learned energy fraction of the target, the
precursor, a candidate progress measure in the sense of \citet{Barak22} and \citet{Nanda23}.
Here $e_\rho$ is measured by projecting the residual on a fixed reference basis (the Fourier basis
for modular arithmetic, the initial tangent-kernel eigenbasis otherwise). The precursor's loss-general form is
$Q_\Omega:=1-\mathcal E_\Omega(t)/\mathcal E_\Omega(0)$, with $\mathcal E_\Omega$ the Fenchel--Young excess risk.
\emph{(a)} The fraction $Q$ rises strictly before the test loss moves, with lead time about $\tau_2-\tau_1$.
\emph{(b)} The
learned order matches the HN order of the measured spectral data. \emph{(c)} Both are unchanged under a swap of the
per-mode mirror potential that Proposition~\ref{prop:potential-invariance} covers, with task and data fixed.
\emph{(d)} For two successive projections ($k=2$ in Proposition~\ref{prop:projection-commutator}) the squared alignments
measured on a trained network depart from the product formula by the amount the commutator $\beta$ there predicts, computed
before training, with the per-block factor $(\tfrac12\sin2\theta)^2$. \emph{(e)} The deviation of the learned order from the HN order (Kendall correlation)
grows with the measured off-block defect. The frozen model fails to predict the order at $\mathfrak E_{\mathrm{off}}$ of order one.
\evidence{ET1}
\end{prediction}

\rfpart{Experiments}
Part IV tests the theory numerically, against criteria and tolerances stated in code. With one exception, the closed forms hold wherever the
frozen model applies: in the solvable model, under engineered defects and on classical estimators with no network
present. The certificate of the identification theorem is met on networks trained by gradient descent in the lazy regime, at early completion
times. On networks trained at their natural scale the defect total exceeds the budget from the first measurement on,
and there the identification is an interpretation. Three experiments fail. The first is the asymptotic scaling fit on a public learning curve.
The second is the experiment on modular arithmetic, which fails 4 checks, the precursor's lead
over the test loss among them. The third fails on the per-seed slopes of the decomposition's necessity argument and is the exception among the closed forms. The two experiments on CIFAR-10 record failed checks in their parts. We report every outcome for success and failure.
\section{Experiments}\label{sec:experiments}\label{unit:experiments}
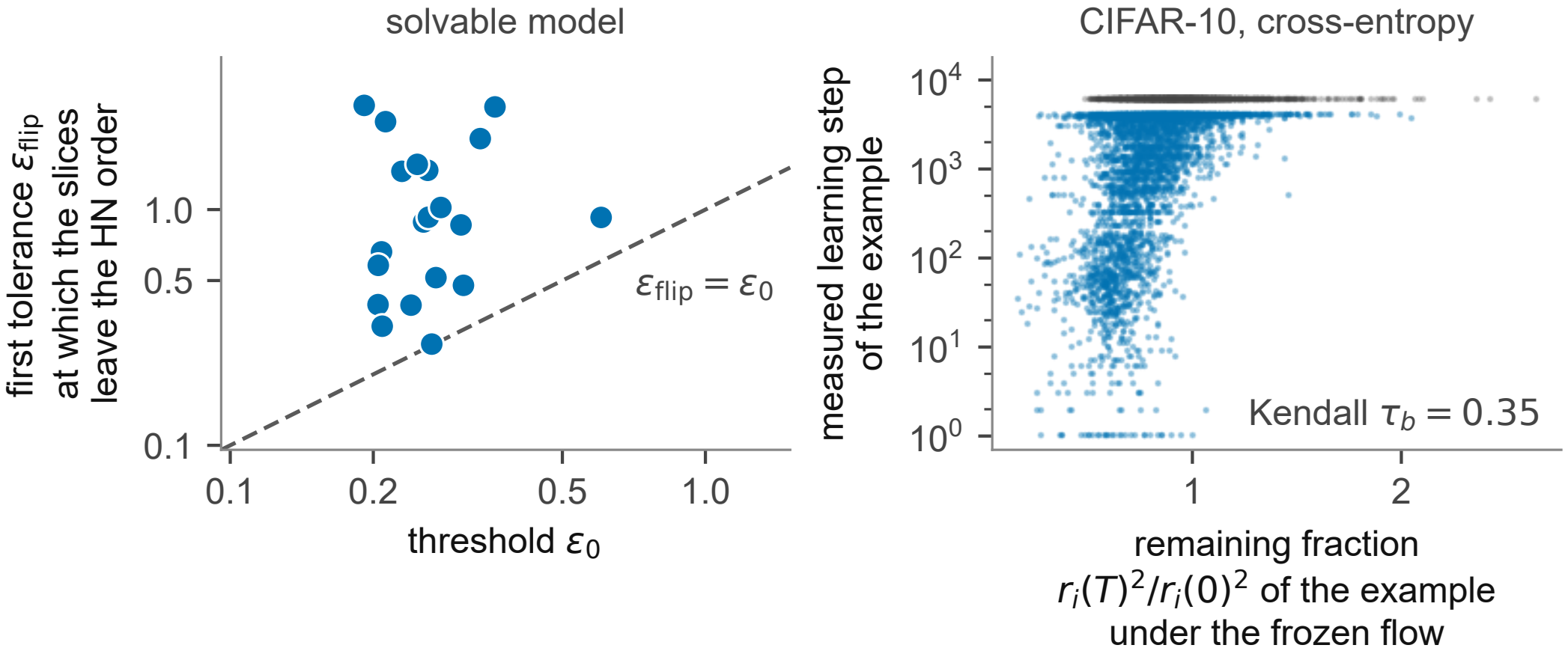
\newcommand{\thresholdfigure}{\rfigure{fig-threshold}{threshold}{The measurement against the prediction from the spectral data in two settings: for each of the 20 draws of
\expref{EV1}, the tolerance $\varepsilon_{\mathrm{flip}}$ at which the slice completion times first leave the HN order against the
draw's threshold $\varepsilon_0$ (left), and for each training example of one CIFAR-10 run of \expref{ET7}, its
measured learning step $k$ against the remaining fraction $r_i(T)^2/r_i(0)^2$ of its residual under the frozen flow at the horizon $T$ (right,
Remark~\ref{rem:example-level-order}).
Left: no draw lies below the dashed gray diagonal $\varepsilon_{\mathrm{flip}}=\varepsilon_0$, as
Theorem~\ref{thm:threshold} states. Right: the cross-entropy convolutional cell, seed 0.
The printed $\tau_b$ is that run's. The examples never learned within the run form the gray band above the run's last step.}}

\subsection{Design}\label{sec:experiments-design}

The experiments test the falsifiable claims of the theory in three suites. The
\emph{verification suite} (EV) checks the closed forms on the systems defined in this paper, by integration or by
evaluation. The \emph{test suite} (ET) tests the theorems' claims
on instances from the solvable model to CIFAR-10. The \emph{generality suite} (EG) instantiates the same
mode-space checks on classical estimators with no network present: ridge and random-features regression after
\citet{Ridge26}, and logistic regression. A \emph{cell} of an experiment is one configuration of its
sweep. A lettered identifier names a part of its experiment.

\runinhead{Time coordinates.} The time
$t$ is that of the flow of \secref{sec:setting}, in the unit of the rates. For a
discrete run with step sizes $\eta_i$, $t$ is the run's training time $t=\sum_{i<k}\eta_i$ after $k$ steps, $\eta k$
at a constant step size (Proposition~\ref{prop:discrete-time}).
The horizon of the run is $T=\sum_i\eta_i$. Training is full batch in every experiment, except in two cells of \expref{ET1}, which train on minibatches. The
\emph{learning step} of a mode is the step $k$ at which its residual energy crosses the tolerance, the analog in
step count of the learning time $t_\rho(\varepsilon)$. The learning step of an example is the first logged step at which it is classified correctly
and remains so at every subsequent logged step. A \emph{probe} is a logged step at which the defect
integrals are read. A run is in the \emph{flow regime} while the step size times the top eigenvalue of its generator is at most one half.

\runinhead{Statistical protocol.}
A check has a criterion and a tolerance and, where it can be judged, a negative control built to fail and a positive control built to pass.
Closed-form checks report the maximal relative error. Order claims report exact-match proportions with
Wilson 95\% intervals. Continuous quantities report means with 95\% $t$-intervals over the seeds. Every
interval printed or drawn is one of these two, except the two bootstrap intervals of \expref{ET5} and the chi-square band of \expref{EV8}. A check is \emph{vacuous}, neither passed nor failed, when no run meets its premise, too few runs give its statistic, it compares a quantity with itself, or it and its negative control both pass. Two statuses are set by an experiment's own rule, whatever its checks give. The note under the results table states the two rules.

\subsection{Results}\label{sec:experiments-results}

The results table of Appendix~\ref{app:record} lists every experiment.
Of the 20 experiments, 15 pass and 3 fail: \expref{EV7} on 2 of its 13 checks, \expref{ET1} on 4 of its 18 and \expref{ET5} on 1 of its 23. \expref{ET6} is uncertified by its own rule. It fails 4 of its 21 checks, 2 in \exppart{ET6} itself and 2 in \exppart{ET6b}. Of its parts, \exppart{ET6b} is uncertified and \exppart{ET6c} passes. \expref{ET7} is vacuous by its own rule. It fails 13 of its 39 checks, 5 in \exppart{ET7} itself, 7 in \exppart{ET7b} and 1 in \exppart{ET7c}. Of its parts, \exppart{ET7b} and \exppart{ET7c} fail and \exppart{ET7d} passes.

\runinhead{The verification suite.} \expref{EV7} fails and is reported with the failures below. Every other experiment of this suite and of the generality suite passes.
\expref{EV1} evaluates the closed-form learning times of the solvable model on 20 draws of
spectral data with 4 slices. The slice completion times are in the HN order at every swept tolerance below the threshold of
Theorem~\ref{thm:threshold} (Wilson lower bound $0.839$, Figure~\ref{fig:threshold}, left),
and the learned sets are the steps of the HN flag there in every draw. At and above the threshold the learned sets stop being the steps, at
1 to $2.66$ times the threshold, and the slice
completion times leave the HN order at $1.01$ to $14.5$ times it.
\expref{EV1b} swaps the
quadratic potential for the entropic one on the same instance. Every mode's measured learning time equals the
learning time $\lambda_\rho^{-1}F_\rho(b_\rho,\varepsilon)$ of Proposition~\ref{prop:potential-invariance} to
$1.27\cdot10^{-5}$ over 10 seeds. \expref{EV5b} runs sign descent
and Lion on the solvable model. Sign descent completes each amplitude at $\sqrt{b_\rho}$ with the closed form of Lemma~\ref{lem:sign} to
$0.0002$. Gradient flow reaches the rate order and sign descent the weight order in
every seed. Lion's order is the weight order at every swept $\beta_1$ in every seed, and its completion steps do not change when every rate is set to one: there is no interpolation toward the rate order
(Figure~\ref{fig:adaptive-preconditioner}, right).
\expref{EV5} runs Adam itself on the solvable model, in the regime where its preconditioner stays frozen. The overdamped modes'
per-step factors are the larger root of $x^2-(1+\beta_1-\lambda_\eta)x+\beta_1$ and their completion order is the rate order. The
underdamped modes are degenerate at $\sqrt{\beta_1}$ to $2.34\cdot10^{-5}$. The case
$\beta_1=0$ reduces to gradient descent. The mode beyond the stability threshold of the recurrence diverges.
Figure~\ref{fig:adaptive-preconditioner}, left, draws the factors of the overdamped and underdamped modes. The optimizer applies a bias correction to its first moment, which
Proposition~\ref{prop:adaptive-preconditioner}(iv) leaves out, so its factors are read on a late window. The recurrence of the
clause, run from step $0$, has the same roots, order and threshold, and the optimizer's late-window factors match it to
$5.99\cdot10^{-5}$. \expref{EV3} runs a fixed diagonal preconditioner with decoupled decay. It
reproduces the fixed point, the uniform rate shift and the ratio compression of Corollary~\ref{cor:weight-decay} to
$1.62\cdot10^{-6}$ with no reordering in every seed. AdamW with its measured late-phase
preconditioner is run for comparison. It deviates from the fixed-preconditioner prediction at each of the 3
decay values. \expref{EV12} runs discrete gradient descent. It reproduces $b_\rho(1-\eta\lambda_\rho)^{2k}$ to
$1.71\cdot10^{-14}$. In the cells with $\eta\lambda_{\max}<1$ the learned order is the HN order,
and each learning step is the one the renormalized rate of Proposition~\ref{prop:discrete-time} gives. The energy grows past the stability threshold $\eta\lambda=2$ and not before
(Figure~\ref{fig:edge}).
\thresholdfigure

\expref{EV4} adds an engineered off-block coupling to the modulated model of
Proposition~\ref{prop:modulation}. The measured amplitude deviation never exceeds the bound of
Theorem~\ref{thm:defect-budget} (at most $0.722$ of it). The learned
order is preserved in every cell where the budget holds and is broken at the largest coupling, where the budget fails (Wilson lower bounds
$0.722$ on each side, at the threshold
$0.72$, Figure~\ref{fig:budget}, left). On the
two-level core the co-rotating eigenvalues follow Lemma~\ref{lem:two-level-core}, and the tracking--merged dichotomy
switches where the lemma places it. The measured frame-rotation integral is the swept angle to
$0.000417$, the bias of the estimator at its largest step.
Every completed swap adds at least $\pi/2$ to it, up to the same bias, and a monotone swap adds $\pi/2$ to $1.73\cdot10^{-5}$.
\expref{EV4c} samples the drift--noise grid. In every cell the empirical frequency of an order flip over 200 paths is
at most one minus the drifted noncrossing probability at $\beta^\ast$ of Lemma~\ref{lem:rotation-band}, a bound below one in
2 of the 16 cells (Figure~\ref{fig:EV4-defect_calculus}). On every path the amplitude deviation stays inside the bracket of the lemma,
and on the 340 paths confined to the band the bracket stays inside the budget. \expref{EV4d} sweeps the momentum. Across the sweep the decay rates and envelope learning times of the integrated oscillator
match Lemma~\ref{lem:momentum} to $2.26\cdot10^{-10}$. The Lyapunov envelope holds pointwise.
The learned filtration is the HN flag of the effective rates in every cell (Figure~\ref{fig:EV4-defect_calculus}).
\expref{EV11} tests the Weyl radius on 20 draws. Every cluster keeps its rank inside the
radius. The bounds on the eigenvalues, cluster projections and cluster weights stated with Theorem~\ref{thm:weyl} hold. The learned order is unchanged on
every cell whose tolerance is below the threshold at the separation ratio of the perturbed clusters (Figure~\ref{fig:EV11-weyl}).
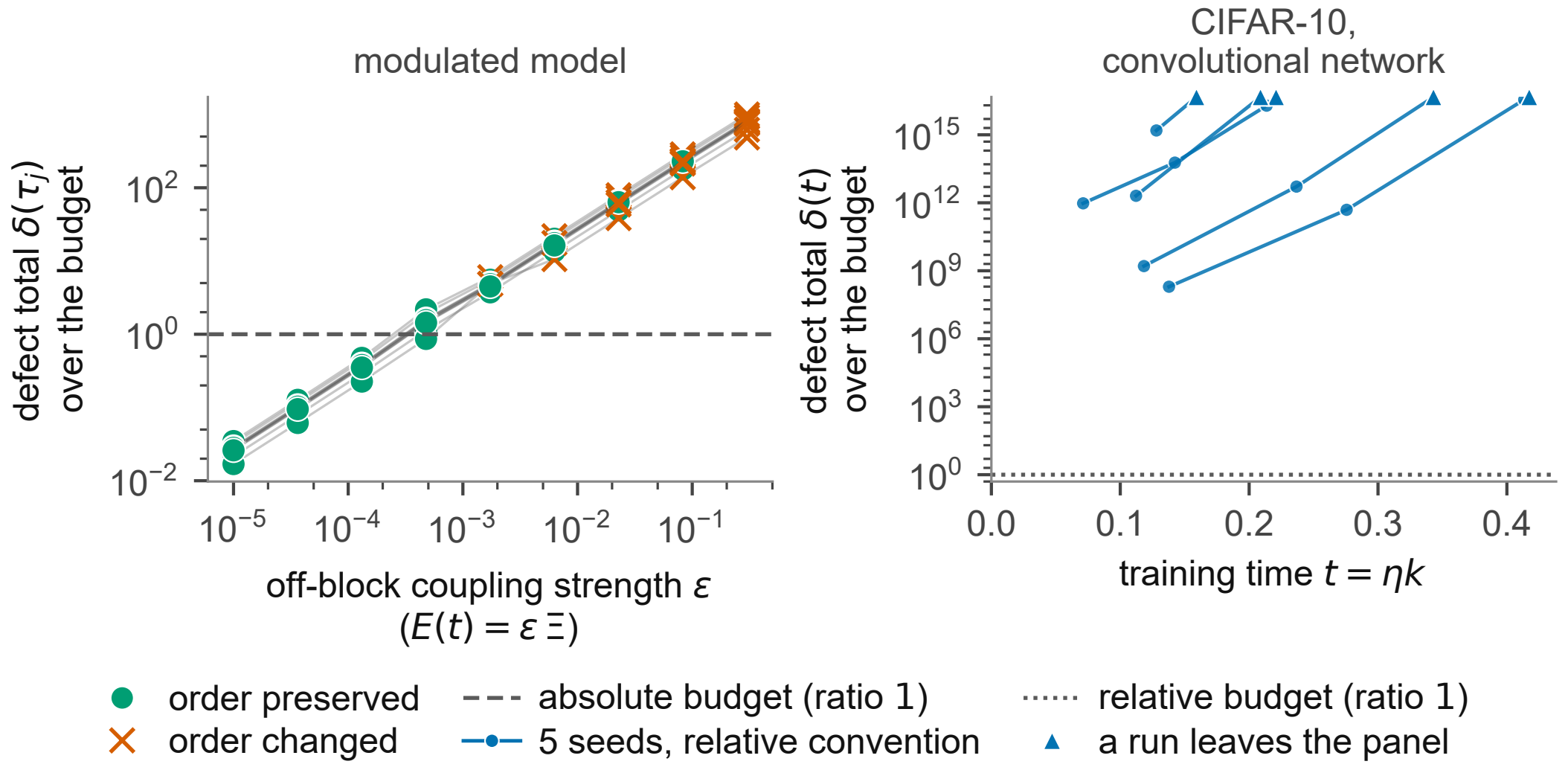
\rfigure{fig-budget}{budget}{The defect total over the budget against the strength of the engineered off-block coupling on the modulated
model of \expref{EV4}, per seed (left), and against the training time $t=\eta k$ on the CIFAR-10 convolutional runs of \expref{ET7} (right).
Both panels draw the ratio of the defect total to the budget on a logarithmic axis, with a line at 1, the
absolute budget (dashed, left) and the relative budget (dotted, right). The coupling axis, whose $\varepsilon$ is the coupling strength and not the tolerance, is logarithmic and the time
axis linear. Left: below the line the order is preserved (filled circles), and every change (crosses) lies above
it. Right: 5 seeds under the relative convention, one point per probe. The first
probe already exceeds the budget by $8.3$ to $15.2$ orders of magnitude, and the curves leave the panel at the triangles.}

\expref{EV6} integrates the flow on three designed
spectral measures. The loss matches its quadrature to
$0.000124$. The learned weight is flat inside every gap and jumps at every
atom, and the late-time exponent matches the measure's (Figure~\ref{fig:learned-weight}, left). The two levels of
Remark~\ref{rem:tolerance-regimes} differ by the stated amount.
\expref{EV6b} tests the band witness. The band fails relative learning while every superlevel subset clear of it is learned. Under
the atomic measure the single superlevel set becomes relatively learned exactly past the analytic scale
(bisection returns that scale, and the budget equality holds there to $2.02\cdot10^{-16}$) while the band stays unlearned
at every scale. The statement for the single set fails and the hereditary statement holds, as
Theorem~\ref{thm:superlevel-flag}(i) and the paragraph after it state. \expref{EV7} tests the per-slice
Bregman telescoping of Theorem~\ref{thm:excess-risk-decomposition}. It is exact for the product-sigmoid loss. The
softmax defect in the risk orientation is nonzero and lies inside its $\kappa_F$ two-sided bound. Under imbalance,
the residual energies at large times are in the order that the target Hessian
$A_\ast=\nabla^2F(f_\star)$ gives, the potential $F$ of the loss serving as the mirror potential (Remark~\ref{rem:potential-scope}). The linear flow of Proposition~\ref{prop:quadratic-criterion} has the
order of its criterion on each of 26 cells. \expref{EV8} runs the four
cells of the double-descent factorial. Its shape checks read the exact expected risk, which has the down--up--down
shape and the rising tail in the cells whose sign pattern predicts them. The remaining cells are
reported without a shape claim. No check compares the mean over the 20 noise draws with the
expectation. The mean squared noise amplitude over its variance is
$0.316$, $1.08$,
$1.33$ and $0.496$ in the cells
(no, no), (no, yes), (yes, no) and (yes, yes) of Figure~\ref{fig:double-descent}, and
3 of them lie inside its 95\% band of $0.48$ to
$1.71$, the quantiles of a chi-square variable over its 20 degrees of freedom. The per-mode optimal stops of Corollary~\ref{cor:double-descent} and the risks at them match to
$2.6\cdot10^{-8}$, and the prefix bound of its clause (ii) holds (Figure~\ref{fig:double-descent}).

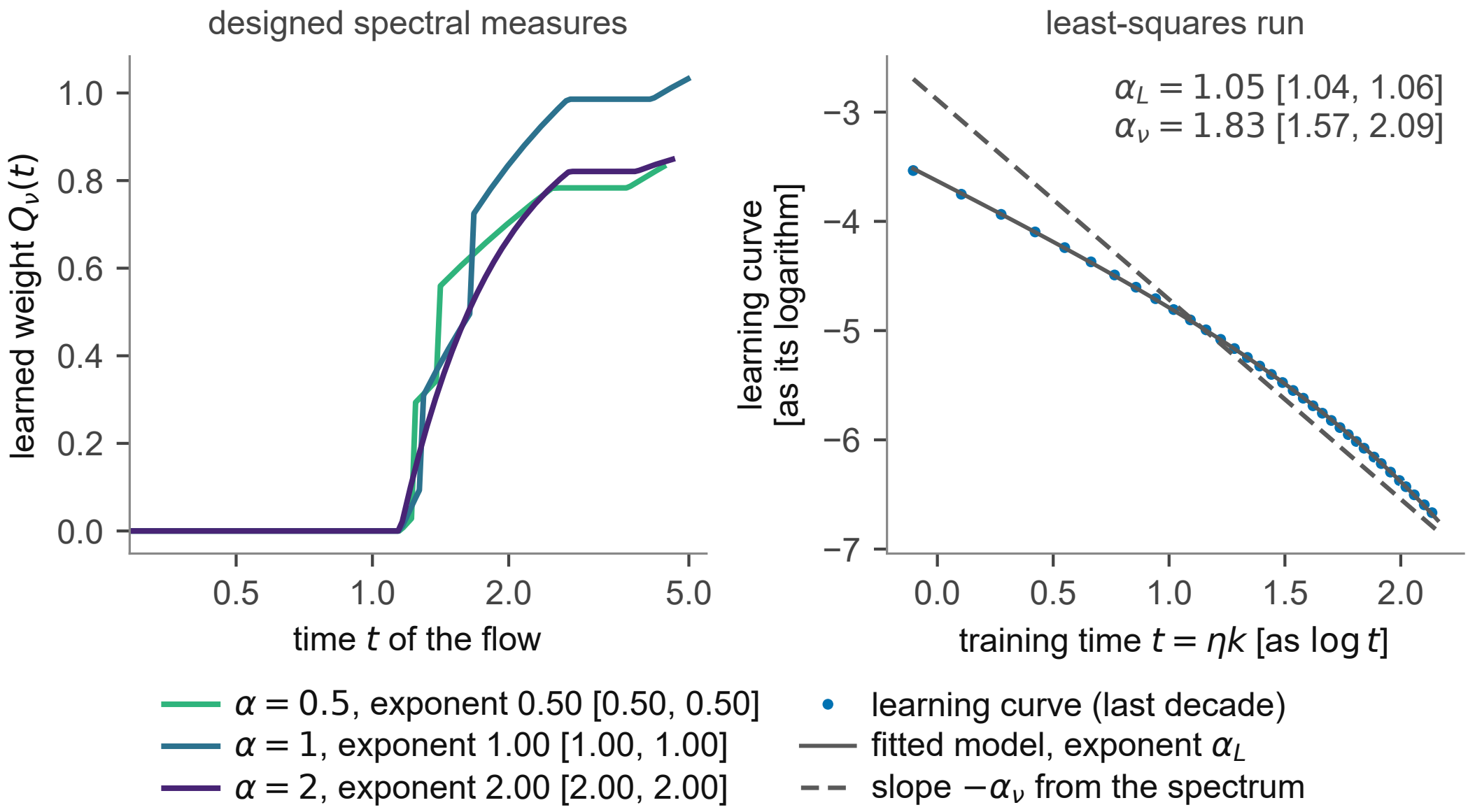
\rfigure{fig-continuum}{learned-weight}{The learned weight $Q_\nu(t)=\nu(\{\lambda\ge s(t)\})$ against the time $t$ of the flow, on a logarithmic axis,
for the three designed spectral measures of \expref{EV6}, each at its own total weight, with their fitted late-time exponents and 95\% intervals
over 20 draws (left), and the learning curve of \expref{ET5} against the training time $t=\eta k$ over the last decade
of its window, both as natural logarithms (right). Right: the solid gray line is the fitted model of
exponent $\alpha_L$, and the dashed line through the same centroid has the slope $-\alpha_\nu$ the spectrum
predicts. The two printed 95\% intervals do not overlap.}
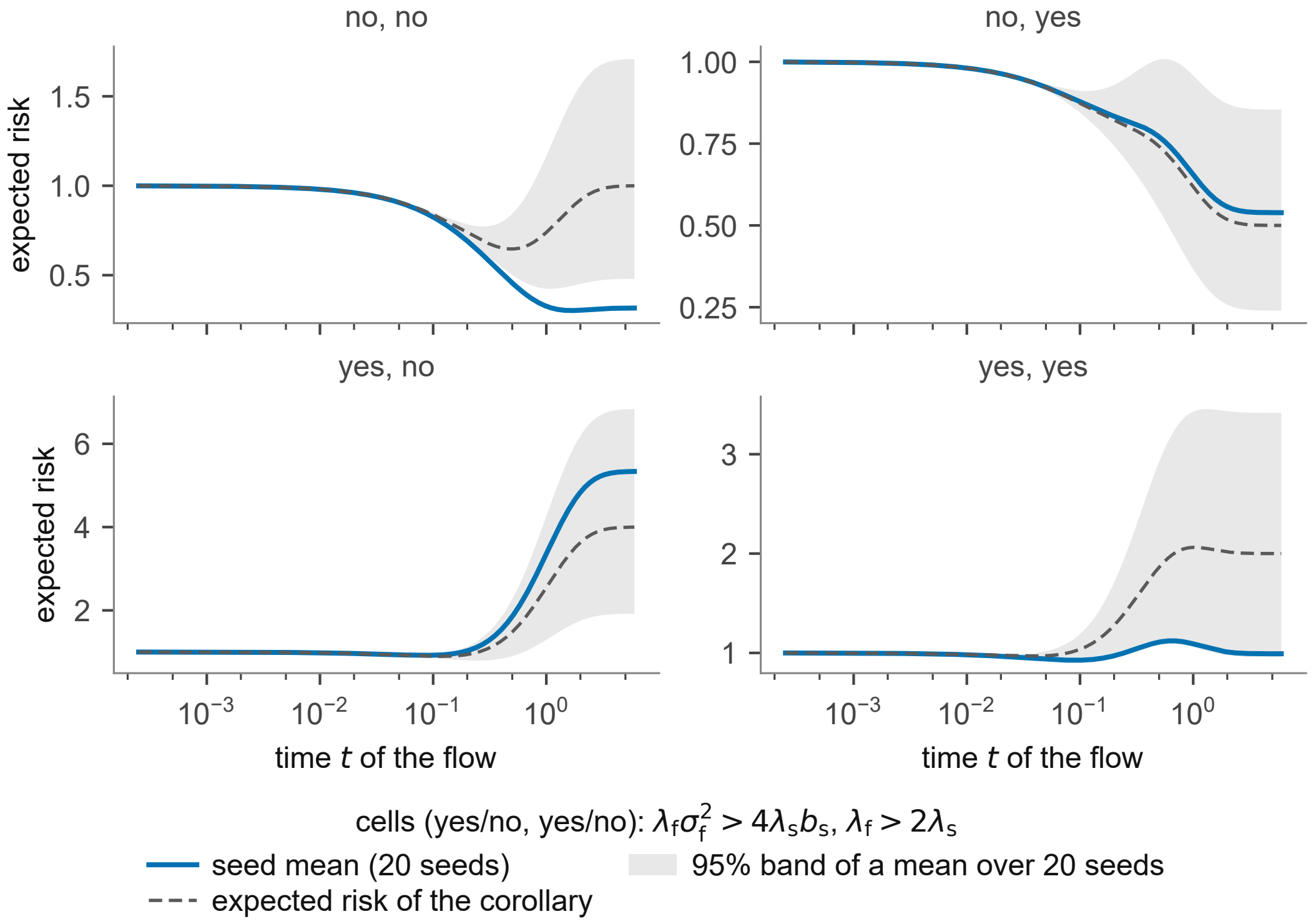
\rfigure{fig-risk}{double-descent}{The expected risk of the double-descent corollary against the time $t$ of the flow in the four cells of the
factorial of \expref{EV8}, the seed mean against the exact expectation. The four panels share
the logarithmic time axis, each cell at its own risk scale. The seed mean is the solid
curve and the expectation the dashed gray curve. The shaded band is the 95\% chi-square band of a mean over
20 seeds. The seed mean lies inside the band in
3 of the 4 cells and below it in the (no, no) cell. No check judges the seed mean. A cell is named by whether the fast
slice's noise term dominates, $\lambda_{\mathrm f}\sigma_{\mathrm f}^2>4\lambda_{\mathrm s}b_{\mathrm s}$, and
whether the rates are separated, $\lambda_{\mathrm f}>2\lambda_{\mathrm s}$. The expectation of the (yes, yes)
cell falls, rises and falls again. That of the (yes, no) cell rises to its limit.}
\expref{EV10} runs the schedules of
Proposition~\ref{prop:curriculum-control}. Every budget-saturating schedule that serves no completed mode completes at the makespan of
the proposition. Water-filling's risk is at most every other schedule's at every logged
time, and its entry order is decreasing weight. The free flow reaches the rate order and disagrees with the
comparator's entry order on every inverted pair. The level dichotomy and the simultaneous completion hold. Every
closed form of the experiment matches to $9.55\cdot10^{-15}$
(Figure~\ref{fig:EV10-curriculum}). \expref{EV9} trains two tasks in sequence. With orthogonal supports the first task's errors stay frozen
during the second task's training. With overlapping supports the forgetting curve and its onset follow their
closed forms (Figure~\ref{fig:EV9-forgetting}). The warm-started learned filtration is the HN filtration of the
restriction in every seed, its learning times and the discount of Corollary~\ref{cor:transfer} matching to
$2.42\cdot10^{-6}$. The two tasks share one eigenframe, so the junction defect of
Lemma~\ref{lem:concatenation} is not exercised there.

\runinhead{The generality suite.} \expref{EG1a} runs ridge regression with no network. It matches
both risk curves and the train--population completion delay to their closed forms within
$8.96\cdot10^{-5}$, and it reaches the HN order of the estimated spectral data in every
draw (Figure~\ref{fig:EG1-ridge}). \expref{EG1c} runs random
Fourier features at three widths and a polynomial cell. It matches the energy curves, the learning times and the
per-mode optimal stops of Corollary~\ref{cor:double-descent}, with the risks at them, to $8.05\cdot10^{-7}$, and it
reaches the closed form's learned filtration in every cell (Figure~\ref{fig:EG1-random_features} draws the population excess risk of one seed).

\runinhead{Two experiments of the test suite.} \expref{ET4} tests the hypothesis
of Theorem~\ref{thm:weyl} (every population rate gap above twice the sampling perturbation). The hypothesis is met only at
the largest of the 3 sample sizes, in 10 cells, where the empirical learned order is the HN order of the estimated spectral data in every cell.
\expref{ET2} reads the residual law of Theorem~\ref{thm:residual-law} one step at a time on gradient-descent runs of \expref{ET1}.
It admits the runs in the flow regime at their first probe and judges each on its probes at which the step size
times the top eigenvalue of the compressed generator is at most one, a gate twice as wide as the flow regime. There the
median relative residual of a run is at most $0.0543$
against $0.5$. On the linearized
square-loss cell the commutator term of Lemma~\ref{lem:compressed-law} is at least
$0.9$ of the frame residual at every probe.

\runinhead{The experiments that fail.} \expref{ET5} tests Corollary~\ref{cor:scaling} on the public optdigits learning curve
\citep{OptDigits98} and fails. The late-time exponent of the curve over the last decade of its
time window is $1.05$ ($1.04$ to $1.06$, a block-bootstrap 95\% interval).
The bottom weight exponent of the estimated spectrum over its bottom decade is $1.83$
($1.57$ to $2.09$, likewise). The two intervals are
$0.50$ apart (Figure~\ref{fig:learned-weight}, right). On that curve
the scaling law is a fitted model rather than a consequence of the corollary. \expref{ET5b} reads the
finite-window bound of Proposition~\ref{prop:finite-window-abelian-bound}
(Remark~\ref{rem:abelian-converse}) on 11 random-feature and kernel lifts of the same data, and the bound holds on the
8 that meet its hypothesis.

\expref{EV7} fails on the necessity argument of Theorem~\ref{thm:excess-risk-decomposition}: in a displacement $\epsilon$ the projection moves
at order $o(\epsilon)$ along a kernel direction, here $\epsilon^2$, and at first order along a direction outside the kernel. Per seed, the smallest log-log slope along the kernel is $1.97$ against
$1.99$, and the largest slope outside it is
$1.08$ against
$1.01$: both checks fail
(5 and 4 of
10 seeds outside the bounds). The seed means,
$1.998$ and $0.967$, meet the same bounds. Refitted decade by decade, the slopes of
10 of the 10 seeds meet both bounds on the smallest of the
3 decades of $\epsilon$
($1.999$ to $2.001$ along the kernel,
$0.994$ to $1.003$ outside it), of
5 seeds on the middle one and of
0 seeds on the largest
($1.91$ to
$2.11$ and $0.491$ to
$1.28$).

\expref{ET1} trains a transformer on modular arithmetic, with MLP runs as controls. Clause (a) of
Prediction~\ref{pred:precursor} fails. Against the onset of the test loss, 8 of
91 runs have no positive lead, and 26 have a lead
within a factor of two of the frozen plateau $\tau_2-\tau_1$. The precursor's onset precedes the held-out accuracy's
threshold on each of the 69 runs that memorize and then generalize,
and the training accuracy's as well.
Clause (e) fails: over the cells that rescale the network's output, the agreement with the HN order rises once as the off-block defect grows, by more than two standard errors. The
measured defect total exceeds the budget at the first probe on every \exppart{ET1a} run whose budget is defined, by a factor of at least
$162$, so
Theorem~\ref{thm:identification} does not apply there. The two-step flag is an interpretation on these runs. The frozen data of the run of Figure~\ref{fig:two-step-flag}, read on the inputs on which the kernel is evaluated, have 4 slices, not two.
On the full input set (\expref{ET1b}) the task's symmetry forces blocks of equal rate (Remark~\ref{rem:degenerate-rates}), as
for any token-relabeling-invariant kernel. Consecutive sorted rates within a ratio of
$1.25$ form one slice per block on every run. Within a block
the largest rate is up to $3.1$ times the smallest, and that check fails.
The residual law is read in two ways on 9
gradient-descent runs. Over every resolved probe the relative
residual reaches $130$ against $0.5$, and the check fails.
A second check judges each run on its probes where the step size times the top eigenvalue of the compressed
generator is at most one, a gate twice as wide as the flow regime. \expref{ET1}'s MLP runs stay inside this gate up to step
225. There the residual is at most
$0.117$ and the check passes (the MLP runs have
8 such probes each), as does the one-step reading of \expref{ET2} under the same gate. The law is a
statement about the flow, so the reading under the gate is its test. With the top eigenvalue iterated to convergence, the product at the probe that admits a run exceeds one half on
4 of these runs, at most
$0.503$.

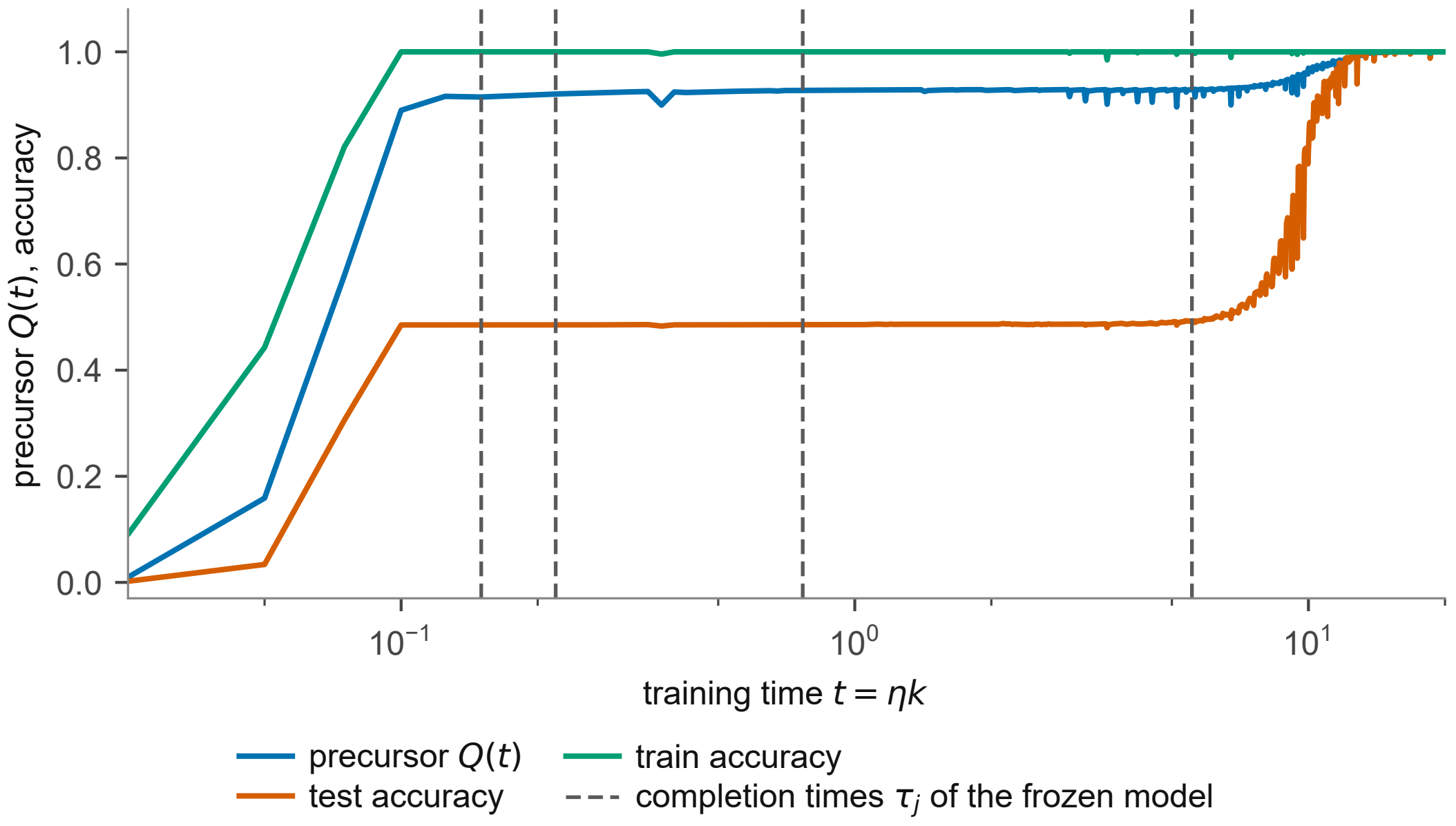
\rfigure{fig-twostep}{two-step-flag}{On modular arithmetic (\expref{ET1}, seed 0), the precursor $Q(t)$ with the train and test accuracies against
the training time $t=\eta k$. The time axis is logarithmic, from the first logged step. The dashed gray lines are
the completion times $\tau_j$ of the 4 frozen slices at the tolerance $\varepsilon$, read on the inputs on which the kernel is evaluated, the last at $5.54$. The test accuracy leaves its plateau near $7.63$. Clause (a) of Prediction~\ref{pred:precursor} fails. Its lead runs from the precursor's onset to the onset of the test loss, which is not drawn. On this run that onset comes before the test accuracy leaves its plateau. The plateau $\tau_2-\tau_1$ of the clause is the gap between the first two dashed lines. The lead is not positive on 8 of the 91 runs, and it is within a factor of two of the plateau on 26 of them only.}

\runinhead{Untested clauses.} No experiment tests clauses (c) and (d) of Prediction~\ref{pred:precursor}, and (b)
is vacuous on \expref{ET1}: the off-block defect is measured there in the scale of the probe kernel, and no cell falls under the clause's threshold. The instance of \expref{EV2} resolves no learned filtration, so its clause on
the sharpness of the staircase under label smoothing is untested there. The designed instance of \expref{EV2b} passes that
clause (Figure~\ref{fig:EV2-sharpness_kappa}).
The order clause of \expref{EG1b} is not triggered because the measured rate separation is below the condition number on
that task. Its identity residual stays below the gate of its criterion (Figure~\ref{fig:EG1-logistic}, right). The frozen-learning-time clause of \expref{ET3}, a sweep of the
initialization scale, is vacuous because no scale reaches the frozen regime: the measured $\delta(\tau_j)$ exceeds the
budget on all but 6 of the 120 (seed, scale, mode) slices. The
whole sweep lies where the rate modulation exceeds the separation ($\kappa_{\mathrm{dyn}}>r$, where
Proposition~\ref{prop:modulation} certifies no tolerance). There the integrated-ratio criterion of
Proposition~\ref{prop:modulated-selection} is exact, and it gives the measured order on every pair. On the slices
inside the budget, the two-sided bound of Theorem~\ref{thm:defect-budget} holds at the measured completion, the deviation at most
$7.66\cdot10^{-6}$ of the defect total (Figure~\ref{fig:saddle}, middle, draws the seed means of the ratio).

\runinhead{The two experiments on CIFAR-10.} \expref{ET6} computes the certificate of Theorem~\ref{thm:identification}
on a two-layer network trained on CIFAR-10 by gradient descent (3 seeds, He initialization). It is uncertified. On every seed the frozen spectral data of the softmax
network resolve 2 clusters of the symmetrized generator beside the bulk, the unresolved part of its spectrum. The labels'
residual energy sits in the bulk. The $99\%$ energy rule, which keeps modes in decreasing spectral weight until they carry
$99\%$ of the labels' energy, keeps the bulk alone, at a rate of $0.00157$ to
$0.00259$ of $\lambda_{\max}$. The defect total of Theorem~\ref{thm:defect-budget} at the bulk's frozen completion time exceeds
$\sqrt{\varepsilon}$ itself, so the lower tolerance of the two-sided bound is undefined. The ratio of
$\delta(\tau_j)$ to the budget is thus infinite under the absolute and the relative
conventions (Figure~\ref{fig:ET6-certificate} draws the defect totals against the two budgets). No (run, slice) qualifies, that is, has its defect total within the budget at its completion time.
The check that a pair qualifies fails, also when the certificate is iterated to its fixed point, and the clauses that need a qualifying slice are vacuous. \exppart{ET6b} sweeps the centered lazy scaling
$\alpha(f_w-f_{w_0})$ of the same softmax network over 5 values of $\alpha$, a decade apart from $\alpha=1$, on 2 seeds. The scaling leaves
what the frozen data resolve unchanged: on one seed two multiplets of the vector-output kernel carrying a small
share of the labels' energy beside the bulk, on the other the bulk alone. The spread of the bulk's rates enters the
defect total at the scale of the bulk's own width, which no scaling touches. The total therefore exceeds
$\sqrt{\varepsilon}$ at the bulk's frozen completion time at every $\alpha$, no pair qualifies at any scaling, and the same two checks fail.
At the largest scaling the training accuracy drops to
$0.592$. Of these runs, 9 leave the flow regime, the product reaching
$0.705$. The spread of the bulk's rates is the obstruction that the prefix
certificate of Proposition~\ref{prop:prefix} removes, and \expref{ET7} reads that certificate on its own runs. \exppart{ET6c}
is a scalar-output member of the same network family. It is trained on the half squared error, whose mean map is the identity,
under the same lazy sweep, in float64 over 3 seeds. The targets are placed on the
singleton slices of the frozen tangent kernel at equal weights.
Every seed resolves 4 singleton slices. At the largest scaling all
12 (run, slice) pairs qualify, and at the one before it
7 of the
12, the fastest slices first. At the smaller scalings none do. The smallest ratio
falls in $\alpha$ faster than the lazy limit's $\alpha^{-1}$ (a slope of $-1.44$ in logarithms). \exppart{ET6c} reads the frozen prediction on the discrete map,
since at $\eta\lambda_{\max}=1/2$ the flow's exponential differs from the discrete map's by a large factor. On every qualifying pair the learned set at the slice's completion time $\tau_j^-$ equals the HN step
exactly, also when the certificate is iterated to its fixed point. The measured amplitude differs from the frozen discrete-map prediction $(1-\eta\lambda_j)^k$ after $k$ steps by at most the
fraction $0.0469$ of the defect total. The measured mode
order is the HN order in every one of the 15 runs, including the rich ones where the certificate does not
hold. At the completion times of the qualifying pairs the off-block defect carries $0.155$ to
$0.803$ of the defect total, the frame rotation $0.196$ to
$0.844$, and the in-block term of the singleton slices at most $0.361$.
Of its runs, 3 are outside the flow regime, at a product of at most
$0.504$. \exppart{ET6c}
passes (Figure~\ref{fig:ET6-lazy_sweep}).

\expref{ET7} tests the identification theorem on CIFAR-10 from the task's own spectral data. It trains a four-block
convolutional network and a three-layer MLP on cross-entropy by full-batch
gradient descent, 5 seeds each, for 4000 steps. The frozen spectral data are read at step $0$ by 400 Lanczos iterations of
the symmetrized generator.
The mode-level clause compares the learned order of the kept modes with their HN order by Kendall's $\tau$. It is
vacuous on the MLP: every MLP run keeps the bulk alone under the
$99\%$ energy rule, so the clause has no order to compare. On the convolutional network the order is read in two ways. The
statistic over all kept modes meets its criterion under the
absolute convention (seed-mean Kendall $\tau$ of $0.78$ over 2 to 5 kept
modes, the interval excluding $0$) and fails it under the relative one
($0.387$, the interval including $0$, above the refutation line,
the seed-mean $\tau$ below which the criterion counts the clause as refuted). The statistic over all kept modes ranks a mode not learned within the run by
its remaining energy, and 5 of the 16
kept modes are not learned under the absolute convention, 15 under the relative one.
Under the absolute convention the modes not learned are the bulks. Of the 11 kept clusters,
5 are never above the tolerance, 3
fall below it within two steps, and the others complete later.
The statistic over the pairs of modes that both complete inside the run fails under the absolute convention
($0.5$ against
$0.6$, on 2 pairs) and is
vacuous under the relative one, which has no such pair. The theorem concludes on completions, so the second reading is the one that matches it.
Neither reading tests the theorem on these runs, because its budget hypothesis fails on every run.
The convolutional runs leave the flow regime: the product of the step size and the top eigenvalue,
$0.5$ at step $0$, reaches $2.98$ to
$3.4$. On the MLP it stays at $0.495$ to
$0.5$. The
certified clause is vacuous: the defect total read at the first probe, 25 steps in, exceeds the relative budget by
$4.0$ to $4.4$ orders of magnitude on the MLP and by
$8.3$ to $15.2$ on the convolutional network (Figure~\ref{fig:budget}, right), the off-block,
metric-drift and frame-rotation defects of
Theorem~\ref{thm:defect-budget} each of order one there. The agreement of the examples' learning steps across seeds fails on both networks, at
a Kendall $\tau_b$ (the rank correlation with ties corrected) of
$0.435$ (convolutional) and
$0.413$ (MLP) against the
$0.5$ required. Across the two architectures the learning steps agree at
$0.336$ against $0.3$, and the check
passes, with the examples never learned sharing the last rank. On the examples that both networks learn, the agreement is
$0.236$. The frozen prediction puts the learning of an example at the step $k$ at which its
frozen residual falls below the fraction $0.1$ of its initial value. That step is infinite for every example of the convolutional
network, where the check is vacuous. On the MLP it gives a $\tau_b$ of $0.0173$ against
$0.3$, and the check fails.

\exppart{ET7b} reads the mode order among the resolved clusters alone. The seed-mean $\tau$ is below
its criterion of $0.6$ on the convolutional network under both conventions
($0.351$ and
$0.2$, the second below the
refutation line) and on the MLP under the absolute convention ($0.556$). The MLP under the relative
convention passes at $0.917$. \exppart{ET7b} also reads the frozen prediction on a grid
of up to 128 times the horizon. On the convolutional network 1 of
the 40960 (seed, example) pairs crosses the threshold there, and the check is vacuous. On the MLP the prediction gives a $\tau_b$ of
$0.0327$ against
$0.3$ and fails. The same reading restricted to the seeds
with at least 100 finite predictions fails at the same value. The agreement across seeds restricted to
the examples learned within the horizon is $0.352$ on
the convolutional network and $0.341$ on the MLP, against
$0.5$, and both checks fail.

\exppart{ET7c} trains the same networks in the lazy regime, under the centered lazy
scaling $\alpha=100$ on the half squared error, as in \exppart{ET6c}. At the first
probe the comparison total $\delta^\flat$, the defect total without its in-block term, is $0.000189$ to $0.000955$ of
its cross-entropy value on the convolutional network. \exppart{ET7c} also reads the threshold-free form of Remark~\ref{rem:example-level-order}, the
remaining fraction $r_i(T)^2/r_i(0)^2$ of each example under the frozen flow. Under the relative convention the mode order among the resolved clusters is the HN
order on every run with two or more clusters (a seed-mean $\tau$ of 1 on both
architectures). Under the absolute convention it is not: Kendall's $\tau$ is zero on every MLP seed.
Each convolutional run resolves 1 to 4 clusters, multiplets of the vector-output kernel of size
10 among them.
The certified clause of Proposition~\ref{prop:order-preservation} is vacuous on the lazy cells: the ratio is infinite on every
pair, through the spread of the bulk's rates as in \expref{ET6}. The ranking of the examples by the fraction agrees with the measured order
at a seed-mean $\tau_b$ of $0.616$ (convolutional) and
$0.553$ (MLP), and on the cross-entropy cells
of $0.318$ and
$0.419$ (Figure~\ref{fig:threshold}, right, draws one run), each against
$0.3$. The failing check of \exppart{ET7c} is the
agreement across seeds of the convolutional network's lazy runs on the examples learned within the horizon,
$0.186$ against
$0.5$. The MLP's is
$0.637$. The lazy convolutional network reaches a
training accuracy of $0.408$ to $0.429$, so most of its examples are not learned within the horizon.
Of the lazy MLP runs, 3 are outside the flow regime from step $0$, at a product of at most
$0.512$.

\exppart{ET7d} passes. It reads the prefix certificate of
Proposition~\ref{prop:prefix} beside the global one on the lazy cells. The bulk's fast edge is measured in two ways. With the edge read by power
iteration at every probe, which approaches it from below, the certificate holds on 16 (run, clause) pairs within the horizon, one
clause on each of the 10 runs under the absolute convention and 6 pairs on
5 runs under the relative one, at completion times $\tau_j^-$ of
$2.22$ to $23.9$ steps. With the edge estimated from above at every step before the first probe, the certificate holds on
13 pairs on 8 runs. On every certified pair of either reading the learned set at the
completion time equals the HN step. The certificate needs the edge from above, so the second reading is its test.
Both readings take the frozen amplitudes and the completion times from the discrete map of gradient descent, as
\exppart{ET6c} does. Proposition~\ref{prop:prefix} is stated for the flow, and no statement of this paper carries it to
that map. Read on the flow, the certificate with the edge from above holds on fewer pairs, on runs of both networks,
and the learned set equals the HN step on each of them.

\rfpart{Positioning and Discussion}
Part V separates what the paper takes from what it adds, lineage by lineage. The discussion then states where the
certificate stops on the networks of Part~IV, the defects that are commutators, what is classical, what remains open
and what is not claimed.
\section{Related Work}\label{sec:related}\label{unit:related}
Appendix~\ref{app:dictionary} relates the objects of the paper to those of other fields, one field per paragraph.

\runinhead{Sequential mode learning and saddle-to-saddle dynamics.} \citet{Saxe14} derived the sigmoidal per-mode
dynamics of deep linear networks from small initialization. \citet{AS20} derived the exponential per-mode dynamics
behind the learning time $(2\lambda)^{-1}\log(b/\varepsilon)$ of Definition~\ref{def:solvable-model}.
The rate order and its learning times are theirs. The threshold with its sharpness, the tolerance
conventions and the reachability criterion are not stated there.
\citet{BPV26} proved incremental learning for mirror flows started near the boundary of their
domain. \citet{Gidel19} proved the sequential learning of the singular modes of a
two-layer linear network from vanishing initialization. \citet{Gissin20} extended it to small finite initialization
and to depth. \citet{Jacot21} conjectured the saddle-to-saddle dynamics of
deep linear networks and proved its first transition. \citet{Pesme23} proved the full sequence for diagonal linear
networks. Stepwise learning from small initialization was also described for depth-two matrix factorization, for a
linearized model of self-supervised learning and for two-layer networks\extracite{LiLuoLyu21,Simon23,KuninAGF25}. \citet{Abbe22} proved the merged-staircase property necessary and nearly sufficient for two-layer networks to learn sparse Boolean
targets by stochastic gradient descent in linear sample size. \citet{Abbe23} introduced the leap
complexity, conjectured that it sets the learning time and proved a case of the conjecture. Those results concern the network's own
dynamics. Theorem~\ref{thm:defect-budget} bounds the departure of such dynamics from the frozen model and proves no order in
them. In feature-learning regimes only the uniqueness of the HN flag of given spectral data is claimed here. The statistical mechanics of on-line
learning \citepx{SaadSolla95}{BiehlSchwarze95} explains plateaus by symmetric fixed points. Singular learning theory
\citep{Watanabe09} treats the models whose parametrization is degenerate. Here a plateau is a spectral gap
(Remark~\ref{rem:learned-weight}).

\runinhead{Spectral learning curves, scaling laws, Karamata's theorem.} \citetx{BCP20}{CBP21} derived the
per-mode learning curves of kernel regression against the sample size in the eigenbasis of the kernel. The energy law
is their time-domain counterpart. \citet[\S5]{JGH18} derived the per-mode convergence of that instance
in the training time. \citet{VY21} proved the Abelian half of
Corollary~\ref{cor:scaling} with its constant for discrete power-law spectra, and \citet{Wang26} stated it, as a classical relation, for a
fixed kernel whose spectral mass varies regularly near zero.
The corollary's two-sided $O$-form is a converse result of regularization
theory \citepx{Albani16}{HohageWeidling17,EnglHankeNeubauer96}. \citetx{CaponnettoDeVito07}{Cui21} stated the source condition, the condition on $\nu$ near zero. The
finite-window bound of Proposition~\ref{prop:finite-window-abelian-bound} with its explicit constants
and the hereditary flag statement of Theorem~\ref{thm:superlevel-flag} are not in those sources. The scaling literature
\citepx{Kaplan20}{Hutter21,Michaud23,Bahri21,MRS22,BAP24,Wang26,Nam24,SpectralReach26} fits or
derives its exponents in model size, sample size and training time. Under the energy law the corollary gives the
late-time exponent of the learning curve exactly, as the bottom weight exponent of $\nu$. The dynamical-mean-field theory of
\citet{BAP24} computes the exponents in training time, model size and sample size jointly, in a random-feature model
of the lazy regime, and treats feature learning by experiment. \citet{Korzeniowska23} observed, in a different
setting, that exponent estimates are biased toward $1$ below four decades of scale invariance. Multi-exponential
relaxation analysis \citep{IstratovVyvenko99} faces the same ill-posed inverse Laplace problem from the transform
side. Diffusion maps \citep{CoifmanLafon06} truncate the spectrum of a diffusion operator at a tolerance and keep the
slow modes.

\runinhead{Conservation laws for learning dynamics.} \citeauthor{MGP23} (\citeyear{MGP23}, \citeyear{MGP24}) classified the parameter-space conserved
quantities of network flows, continuing \citetx{Kunin21}{DuHuLee18,Zhao23}. \citet{ZhangShell25} coupled the
energies of spectral shells by dissipation and inter-shell flux under a closure, after
writing the square-loss law mode by mode in the instantaneous eigenbasis by Kato's perturbation theory. The budget
measures in a frozen frame what that closure assumes. \citet{Ziyin25}
read staged learning through the breaking of parameter symmetries. The energy identity of gradient flows
\citep{AGS08}, taken mode by mode in \secref{sec:law-bookkeeping}, describes what moves along the trajectory rather
than what is invariant on it. The plateau bound of
Proposition~\ref{prop:energy-identity} is not stated in those works.
\citetx{Yu20}{Fifty21,Desideri12,SenerKoltun18,WuZhangRe20} managed the conflict of gradients or the
interference of tasks in multi-objective and multi-task training. The stacked law of Proposition~\ref{prop:stacked} names the block that the
conflict occupies and gives its flux with its sign.

\runinhead{Delayed generalization and its solvable models.} \citetx{Power22}{Nanda23,LBB24,Ridge26,Liu22,Barak22,Lyu24,Mohamadi24}
documented delayed generalization on algorithmic tasks and modeled it.
\citetx{Varma23}{Omnigrok23,Prieto25,KBPC24} accounted for it by circuit efficiency, initialization norm, softmax
collapse and the lazy-to-rich transition. \citet{Davies23} hypothesized a common account of it and double descent.
\citet{XuMulti26} and \citet{Gromov23} gave further instances. \citet{LBB24} derived the phenomenon in linear
estimators. \citet{Ridge26} proved when the phenomenon occurs in the
ridge model. The claims here concern the HN flag over those dynamics, not the dynamics themselves. They are a
corollary in the solvable model (Corollary~\ref{cor:two-step-flag}) and a prediction that fails its test
(\expref{ET1}).

\runinhead{Mirror descent, implicit bias, adaptive methods.} \citet{NY83}
introduced mirror descent. \citet{BT03} recast it as a projected subgradient method in a Bregman distance.
\citetx{XiaoRDA}{OrabonaCrammer14} gave its regularized dual-averaging form. \citet{McMahan17} compared dual
averaging with mirror descent. The two conventions of
Definition~\ref{def:mirror-flow} are its online and dual-averaging forms, with information geometry as the
ambient frame \citepx{AmariNagaoka00}{RaskuttiMukherjee15}. \citetx{Gunasekar18}{AzizanHassibi19} characterized
the limit of mirror descent, the second through an identity that holds along its path. \citet{LiWangLeeArora22} characterized the parametrizations
equivalent to a mirror flow. The
invariance of the learned order under per-mode potentials of condition number below the rate separation
(Proposition~\ref{prop:potential-invariance}, with its threshold at the separation $r/\kappa_\omega$) and the selection of the weight flag by sign descent
(Corollary~\ref{cor:weight-flag}) are not stated there. The adaptive class is that of
\citetx{BdSG20}{AdamFTRL26,Malladi22,YangLittwin23}. Its
edge of stability is that of \citeauthor{CohenAEoS22} (\citeyear{CohenEoS21}, \citeyear{CohenAEoS22}).
Adam's own training time is that of
\citet{Malladi22}, in the stochastic-modified-equation framework of \citet{LiTaiE17}. With its averaging constants and its stabilizer set to zero, Adam is sign descent \citep{Kunstner23}. Beyond the sources cited after Corollary~\ref{cor:weight-decay}, weight decay
acts on scale-invariant blocks through the effective learning rate, which it can balance across layers \citep{Kosson24}. Its modern function is
optimization-dynamical \citep{DAngelo24}. Delayed generalization occurs at zero decay under a stabilized softmax
\citep{Prieto25}.

\runinhead{Energy filtrations, geometric invariant theory, dynamics.} The mode lattice is the face lattice of
the moment polytope of a torus action \citep{Atiyah82}, and its charge is a moment-map value. The HN flag of
Proposition~\ref{prop:hn-flag} is the flag of closures of the cells of \citet{BialynickiBirula73} and indexes
the
stratification of
\citetx{Kirwan84}{Ness84} for the one-parameter group of the rates, whose Hamiltonian is a Morse--Bott
function \citep{Frankel59}. The logarithm of the residual energy along the flow is the Kempf--Ness function
\citepx{KempfNess79}{GRS21}. The identification of such a stratification with the HN
stratification is in \citet{BruasseTeleman05}, \citet{HaradaWilkin11} and \citet[Thm.~5.5]{Hoskins14}.
\citet{Kempf78} proved the maximizer theorem for unstable points, which \citet{RamananRamanathan84} reproved. Its form for
the HN filtration is stated, with its sources, as Theorem~1.6 of \citet{HalpernLeistner18}. The lower bound in the mass inequality is that of
\citet[\S5]{Br07} (see also \citealp{DHKK14,Ikeda21}). \citet{Andre09} proved
the functoriality of slope filtrations, which
Proposition~\ref{prop:functoriality} restricts to the mode lattice. The same work defined the polygon of a flag, whose
comparison with the HN polygon \citep{Shatz77,Yu18} the polygon of the learned filtration inherits.
\citet{Daskalopoulos92} and \citet{Sibley15} proved the gauge-theoretic flow theorems. \citet{HKKP23}
analyzed the metric flows whose split counterpart is the solvable flow. The Oseledets filtration
\citep{Oseledets68} of the solvable flow coincides with its HN flag. For flat bundles on curves the Lyapunov polygon only
dominates the HN polygon \citep{EKMZ18,DanielDeroin19}, a comparison that starts from the formula of
\citet{Kontsevich97} for the sum of the positive exponents.
On the learning side,
\citet{LindseyMenon25} read deep linear networks through geometric
invariant theory, where the flow moves in the gauge direction and balances the factors.
\citetx{Menon25}{BRTW22} gave the Riemannian geometry of that network. \citet{JeffreysLau21} formulated neural
networks on quotients of quiver representations in the sense of geometric invariant theory.
The solvable flow corresponds to a moment-map gradient flow in function space and orders the modes.
\citet{FJNT23} defined the HN invariants of persistence modules, with the perturbation bound of
\citet{Fersztand24}.

\runinhead{Dichotomies and adiabatic theory.}
\citetx{NenciuRasche92}{AFGG12} proved dissipative adiabatic theorems, whose gap gives a slow-limit rate the budget lacks.
\citet{Coppel78} proved
the roughness of exponential dichotomies, of
which the persistence of the order under the budget is the finite-time, explicit analog. The measured defects, the in-block defect, the crossing quantum, the
averaged spectral data of Proposition~\ref{prop:modulated-selection} and the budget's coupling to the
threshold, with the concatenation calculus and the rotation band, are not in those sources.
That the margins of Theorem~\ref{thm:two-scale-flow} are eventually satisfied along a nested
sampling path is the content of the almost-sure results of random-matrix theory. These are: no eigenvalues
outside the support \citep{BaiSilverstein98}, exact separation \citep{BaiSilverstein99}, spike limits
\citep{BaikSilverstein06} and overlaps \citep{BGN11}. They are cited as the guarantee and used in no proof.
Finite-$n$ deviations are at the CLT and Tracy--Widom scales \citep{BaiYao08,BBP05}. In the proportional regime the
two blocks coincide only above the BBP threshold \citep{BBP05}.

\runinhead{Information geometry, Bregman projections, bias--variance.} The display of Theorem~\ref{thm:excess-risk-decomposition} iterates the Pythagorean theorem of
\citet{AmariNagaoka00} along a flat hierarchy.
The commutator of two projections is the two-subspace theory of
\citetx{Hal69}{BG73}.
\citet{Heskes25} characterized the losses with a clean bias--variance
decomposition, after \citet{Pfau13} and \citet{BGW05}. \citetx{AS20}{HeckelYilmaz21} derived the per-mode risk and its optimal stop, and \citet{AKT19} the per-mode risk of gradient flow.
\citetx{HeckelYilmaz21}{Pezeshki22} derived the superposed curves behind the epoch-wise double descent of
\citet{Nakkiran19}. \citet{BLLT20} characterized benign overfitting by a split of the spectrum into large
and small eigenvalues. \citet{HMRT22} computed the ridgeless risk across the interpolation threshold. The shape dichotomy of Corollary~\ref{cor:double-descent}, the prefix localization of the
stop, the coarsening lemma with its robust-loss contrapositive and the anchor clause with its worked cells
are not stated there.

\runinhead{Curricula, emergence, forgetting, symmetry, categories.} \citetx{Bengio09}{Weinshall18,Saglietti22,WDN21,HacohenWeinshall19}
introduced and analyzed curriculum learning, which Proposition~\ref{prop:curriculum-control} treats in the solvable
model.
\citetx{WeiEmerg22}{Schaeffer23} documented emergence and its dependence on the metric, which
Remark~\ref{rem:learned-weight} places as atoms against the bulk. \citetx{McCloskey89}{Evron22,Doan21}
described forgetting, which enters at the junction of Lemma~\ref{lem:concatenation}. \citet{Thilak22}
described the slingshot, an instability of adaptive optimizers that they did not observe under momentum alone, outside
the regimes of Lemma~\ref{lem:momentum}. \citet{GDL21} organized
architectures by their symmetries, of which Proposition~\ref{prop:invariant-splitting} uses the invariant splitting
alone. The flag as an order on components is the connection to geometric deep learning. \citetx{FST19}{CGGWZ22} gave
categorical accounts of learning, whose composition of learners is not used here.

\runinhead{Machine-checked mathematics for learning theory.} \citetx{Sonoda26}{ZhangSLT26} formalized generalization
bounds and empirical-process theory. \citet{Optlib25} formalized the convergence rates of first-order
methods. \citet{Murphy17} formalized the perceptron convergence theorem. \citet{BagnallStewart19} certified
generalization guarantees. \citet{Tassarotti21} formalized the PAC learnability of decision stumps.
\citet{Bentkamp19} formalized the expressive power of deep networks. \citet{ZhangRL25} formalized the
almost-sure convergence of Q-learning and of linear temporal-difference learning through the Robbins--Siegmund theorem. \citet{Certigrad17} built a verified stochastic-gradient
system.
Each formalizes a known result or verifies a system. The
development of Appendix~\ref{app:formalization} checks the theorems stated here.

\runinhead{Summary.} We did not find in the literature the identification of the learning order of a training
trajectory with the HN flag of its frozen spectral data, under a budget on a measured defect total, over
architectures, losses, mirror potentials and tolerances below a threshold (the nearest results are those of
\citealpx{HKKP23,LindseyMenon25}{FJNT23}).

\section{Discussion}\label{sec:discussion}\label{unit:discussion}
\runinhead{The boundary of the lazy regime.} The three questions of the introduction have one answer. The order is that of the HN flag of the frozen
spectral data. The identification is exact in the solvable model below the threshold. Beyond that model it holds at
finite width, and under every change of architecture, loss and mirror potential that preserves those data, wherever
the defect total stays within the budget (Theorem~\ref{thm:identification}). On the transformer runs of \exppart{ET1a} the budget
fails at the first probe on every run whose budget is defined (\secref{sec:experiments-results}).

With cross-entropy the metric moves as the outputs are learned. On the CIFAR-10 networks
of \expref{ET7} the metric-drift defect is of order one at the first probe, with the off-block and frame-rotation
defects beside it. The runs therefore leave the frozen frame within the first probe interval,
and the certificate is vacuous in every regime they reach. The labels' residual energy lies in
the bulk on every cell, against the comparable weights that the threshold in Proposition~\ref{prop:order-preservation} requires. The
symmetry multiplets of the vector-output kernel are one slice each, their spread counted as an in-block defect.

The softmax network of \expref{ET6} is uncertified at every lazy scaling. No scaling brings the defect total within
the budget: the spread of the bulk's rates enters it at the scale of the bulk's own width and keeps it above
$\sqrt\varepsilon$. The prefix certificate of
Proposition~\ref{prop:prefix} covers the steps before the bulk.

On these tasks the identification is an early-time statement of the lazy regime. It is certified by the prefix certificate on the lazy
cells at completion times of a few steps. On the cross-entropy cells it is an interpretation. There the mode order
fails its criterion on the pairs that complete inside the run, on the convolutional network under the absolute
convention. Under the relative convention and on the MLP no pair completes inside the run (\expref{ET7}). The sequential learning inside coupled dynamics is
proved in the work cited in \secref{sec:related}. The scaling law of Corollary~\ref{cor:scaling} is claimed only where its finite-window transfer holds.
It is not claimed on the optdigits learning curve of \expref{ET5}, where the fit fails.

\runinhead{The defects as commutators.} Three defect terms of the paper are commutators of a projection with the operator that
moves the residual. The first is the invariance defect $[\Pi,G_t]$ of an arbitrary projection with the moving generator
(Lemma~\ref{lem:compressed-law}). The second is the off-block defect, its case at the frozen grading,
$[\Pi_\rho,G]$. The third is the cross-sample flux of Lemma~\ref{lem:per-sample-confinement}, the commutator of the kernel
with the projection on one sample's outputs. The frame-rotation defect is not such a commutator. It measures the rotation of the grading itself.
A decomposition that commutes with the generator, and on whose blocks the generator is scalar, contributes no defect.
The HN partition is the coarsest such decomposition (Proposition~\ref{prop:energy}(i)), and in this respect the HN
flag is the canonical one.

\runinhead{What is classical.} The per-mode dynamics \eqref{eq:solvable-model} is classical, and
Lemma~\ref{lem:solvable-model} reduces to it. The following, in the order of the paper, are cited theorems, follow from cited
theorems by fixing their objects, or are their analogs on the mode lattice: the HN flag of the mode lattice (Proposition~\ref{prop:hn-flag}), the
functoriality, the persistence statements, the energy characterization, the energy law, Karamata's theorem, the
square-loss law, the Duhamel step, the adaptive regimes, the Kato step, the two-level exceptional point, the
momentum regimes, Amari's decomposition, the projection commutator, the clean-decomposition characterization and
the per-mode stop.

\runinhead{Open problems.} No converse of Proposition~\ref{prop:finite-window-abelian-bound} with explicit
constants is known, that is, a bound on the departure of the spectral weight from a power law over a window by that of
the learning curve over the matched window. By Remark~\ref{rem:abelian-converse} such a bound loses at least the damping
factor computed there, by which the map from the weight to the curve reduces a log-periodic departure.
Corollary~\ref{cor:scaling} is a limit statement and gives no such bound. No certificate of Theorem~\ref{thm:identification} is known against the
frame the network builds during training, where the off-block defect is of order one or larger (\expref{ET1},
\expref{ET6}, \expref{ET7}). The off-block and frame-rotation defects measure the motion of the tangent kernel, and no theorem here derives it.
Whether the representational convergence across models and modalities of \citet{Huh24} can be stated through that
motion is open. On
vector-output networks the spread of the bulk's rates within a block enters Theorem~\ref{thm:defect-budget} as an
in-block defect at every lazy scaling (\expref{ET6}, \expref{ET7}). The prefix certificate of Proposition~\ref{prop:prefix} is free of that spread on the steps before the bulk.
No certificate that tolerates it on the later steps is known. No form of Theorem~\ref{thm:residual-law} or of the certificate is known that absorbs the
metric-drift defect of Theorem~\ref{thm:defect-budget} on cross-entropy
(\expref{ET7}). For a state-dependent potential in the rich regime, the osculation conjecture of
Remark~\ref{rem:potential-scope} is tested on the two modes of \expref{EV7} alone, and its multi-mode form is untested.
Proposition~\ref{prop:adaptive-preconditioner}(iv) treats Adam at a frozen preconditioner and
Proposition~\ref{prop:discrete-time} gradient descent without momentum. The full AdamW update, renormalization,
moving diagonal metric and momentum with bias correction together, has no statement here with an explicit per-step
remainder. The martingale term of minibatch sampling is a source outside the defect decomposition of
Theorem~\ref{thm:defect-budget}. The rotation band of
Lemma~\ref{lem:rotation-band} bounds one angle pathwise. A bound on the sampling noise as a term of the defect total is
not known. The atomic statements are proved for spectral data of finite support, and on each finite truncation of a countable
support (Remark~\ref{rem:countable-support}). Without finite length the existence of an HN filtration needs chain
conditions, as in \citet{Ru97} for an abelian category, and no atomic statement is proved there.
Inside a slice every run with pairwise distinct learning times selects a Jordan--H\"older representative. The solvable
model determines it for gradient flow under a split of the rates and for sign descent
(Remark~\ref{rem:jordan-holder}). No statement determines it for a training run.
Theorem~\ref{thm:weyl} excludes level crossings of the generator's clusters inside the Weyl radius, and
Lemma~\ref{lem:two-level-core} resolves one crossing of two clusters. Level crossings of the generator's clusters at
the Weyl radius, two clusters meeting under an abrupt change of the data, are not treated. The equivariant
instantiation of the invariant splitting (Proposition~\ref{prop:invariant-splitting}) is also future work.

\runinhead{Directions.} The paper measures the defects and derives none of them. Three directions would make them part of
the dynamics.

The first is a gauge theory of the frame. By Remark~\ref{rem:gauge} the diagonalizing frame is a gauge, and its rotation is
the adiabatic connection. The frames adapted to a grading form a principal bundle over the space of gradings, and a
training run lifts to a path in that bundle. Rotation inside a block is a gauge motion and contributes no defect. A
covariant form of the residual law would carry the connection in the derivative. The frame-rotation defect would then
enter through the holonomy and the rate gaps, and not through the total angle that the frame turns.

The second is thermodynamic. The replicator equation is the mirror flow of the entropic potential
(Appendix~\ref{app:dictionary}), and minibatch sampling makes that flow a stochastic process. Whether the
nonequilibrium thermodynamics of such a process bounds the sampling noise as a term of the defect total is open.

The third is an effective field theory. The rates order the modes by scale, and the flag orders their completion. An
effective theory would integrate out the completed modes step by step. It would state the law of the remaining modes with
corrected spectral data, and it would carry the defects and the certificate along the trajectory.

\runinhead{What is not claimed.} No theorem here derives feature learning, the motion of the tangent kernel or the
formation of circuits. Nothing is claimed about hidden representations or about the implicit bias among
interpolating solutions. Unsmoothed logistic losses past interpolation ($q=0$) lie outside the cross-entropy
constants of Lemma~\ref{lem:cross-entropy-constants}. Their late-time scale is the implicit-bias time scale of
\citet{Soudry18}. Outside the budget the identification is an interpretation, not a theorem.

\acks{%

This work received no funding. The author declares no competing interests.

\runinhead{Use of AI tools.} A language-model assistant (Claude, Anthropic) was used in drafting and editing the prose and the code, in the literature search and in the Lean development.
Every statement, proof, experiment and citation was checked by the author, and the Lean compiler checks the formal
proofs. The author alone is responsible for the content.
}%

\appendix
\section{Dictionary: The Objects under Their Other Names}\label{app:dictionary}\label{unit:dictionary}
Each paragraph relates the paper's objects to those of one field. Where a paragraph says counterpart or analog,
the relation is an analogy. Everywhere else the two are the same object under another name, with the
specialization map stated.
Nothing here is used by a proof.

\runinhead{The spectral family.} The modes of a rate superlevel set $\{\rho\in\Sigma_b:\lambda_\rho\ge c\}$ span the
range of the spectral projection $E([c,\infty))$ of the frozen generator, cut down to the support of the target, and
the weight of the set is $\nu([c,\infty))$. The rate flag is therefore the spectral family (the resolution of the
identity) of the generator \citep{ReedSimon}, read from the top of the spectrum and weighted by the target. The
stability function adds what the generator alone does not carry, the weights: the slopes of the blocks, the polygon
and the threshold depend on $\nu$.

\runinhead{The moment map and geometric invariant theory.} Let $T=U(1)^{\Sigma_b}$ act on $\mathbb C^{\Sigma_b}$, one
coordinate per mode, by rotating the coordinates independently. A block $S$ stands for the coordinate subspace
$\mathbb C^S$ and the target for a vector $x$ with $\lvert x_\rho\rvert^2=b_\rho$. The $T$-invariant subspaces are exactly
the coordinate subspaces, so the mode lattice of
Definition~\ref{def:stability-function} is the lattice of $T$-subrepresentations. The unnormalized moment map $\mathfrak m$ of $T$ at a
vector $x$ is $(\lvert x_\rho\rvert^2)_\rho$, the vector of spectral weights at the target \citep{Atiyah82}. Its image on the
projectivized space is a simplex whose face lattice is again the Boolean lattice of blocks.

\runinhead{The slope and the Hamiltonian.} The rate vector $\lambda$ is an element of the Lie algebra of $T$. The
charge of a block $S$ is the moment map of the two one-parameter groups generated by $1$ and $\lambda$, evaluated at the block's part
$\Pi_Sf^\ast:=\sum_{\rho\in S}\Pi_\rho f^\ast$ of the target: the
weight is $\langle\mathfrak m(\Pi_Sf^\ast),1\rangle$ and the degree $\langle\mathfrak m(\Pi_Sf^\ast),\lambda\rangle$. Hence the
slope is the normalized Hamiltonian $H_\lambda$ of the one-parameter group generated by $\lambda$. Its value at a point is a convex
combination of its values at the fixed points. The angle lemma (Lemma~\ref{lem:angle}) is this pointwise half of the
convexity theorem of \citet{Atiyah82}.

\runinhead{The flow and the Bia{\l}ynicki-Birula flag.} The solvable-model residual flow $v(t)=e^{-\Lambda t}v(0)$, with $\Lambda:=\operatorname{diag}(\lambda)$ the frozen generator, is
the real one-parameter subgroup of the complexified torus in the direction $-\lambda$. After projectivization it is
the downward gradient flow of $H_\lambda$ in the Fubini--Study metric. The Hamiltonian $H_\lambda$ is Morse--Bott with critical set
the union of the rate-isotypic projective subspaces \citepx{Frankel59}{Atiyah82}. A block is semistable exactly when it lies in one critical manifold. The HN flag
$V_1\subset\cdots\subset V_k$ is the flag of closures of the Bia{\l}ynicki-Birula cells \citep{BialynickiBirula73}.
The cell of the fixed component of rate $\lambda^{(j)}$ consists of the residuals whose slowest nonzero component
has rate $\lambda^{(j)}$, and its closure is $\mathbb P(V_j)$. As $t\to\infty$ the normalized residual
converges to the slowest slice of its support.
The HN flag is also the iterated torsion part of the phase torsion pairs. The torsion pair of a phase $\phi$ consists of the
blocks whose modes all have phase above $\phi$ and the blocks whose modes all have phase at most $\phi$.

\runinhead{The Kirwan and Ness strata.} In the language of \citet{Kirwan84} the norm-square of the moment map is
$H_\lambda^2$, and its strata are indexed by the minimal rate among the nonzero components of the vector. The residual lies in the null cone of
the rate one-parameter group: its orbit closure contains $0$, which expresses the decay of the residual. The
stratification of the null cone by \citet{Ness84}, with its Kempf--Hesselink identification
\citepx{Kempf78}{Hesselink78}, specializes for this one-parameter group to the HN flag.

\runinhead{The Kempf--Ness function.} The Kempf--Ness function \citepx{KempfNess79}{GRS21} of $f^\ast$ along
$-\lambda$ is $t\mapsto\log\sum_\rho b_\rho e^{-2\lambda_\rho t}$. Its derivative is minus twice the slope of the
flowed data, the energy identity. Its convexity is the monotone decay of the instantaneous rate. Its asymptotic
slopes are the Hilbert--Mumford weights, $-2$ times the extreme rates of the support. In the torus case this function is a
log-partition function and the moment map is its gradient \citepx{BFGOWW19}{DSW26}. The moment map is then a mean map
in the sense of Definition~\ref{def:fenchel-young-loss}(ii), with the log-partition function as the conjugate potential.

\runinhead{The maximizer theorem.} Proposition~\ref{prop:energy}(i) is the analog on the mode lattice of the maximizer
theorem cited after it, with weight in place of rank. Its energy $E(\mathcal P)$ has the form of the square of the
normalized numerical invariant of that theorem, up to a positive factor and an additive constant, maximized
over the weights of the filtrations whose factors are the blocks of $\mathcal P$.

\runinhead{The Yang--Mills and metric flows.} On a Riemann surface the Yang--Mills functional is the norm-square of the
moment map of the gauge action, and the holomorphic structures are stratified by HN type, with energy
$\sum_j\deg_j^2/\operatorname{rk}_j$ \citep{AtiyahBott83}. The Kirwan--Ness energy of Proposition~\ref{prop:energy} has
the same form, with weight in place of rank. That these strata are the Morse strata of the functional was
conjectured there and proved by \citet{Daskalopoulos92}. The flow converges to the graded object of the
Harder--Narasimhan--Seshadri filtration \citep{Seshadri67,Daskalopoulos92,Sibley15}.
On the mode lattice, the energy $b_\rho e^{-2\lambda_\rho t}$ is the squared norm of the fixed vector $\Pi_\rho f^\ast$ in
the moving metric $e^{-2\Lambda t}$. That metric path is the geodesic ray of metrics in the direction of the HN
grading operator. The metric flows of \citet{HKKP23}, gradient flows on the metrics of a semistable quiver
representation, have iterated-logarithm time scales. Their limiting filtration is the iterated weight filtration. Its
first level, the weight filtration, is defined in any finite-length modular lattice. On the Boolean lattice every
semistable block is polystable, the weight filtration is trivial, and no iterated logarithms occur. The flow of the
solvable model is the counterpart of these flows for a split object that is not semistable, and its time scales are
the exponential ones of the HN grading. The weight filtration is not the weight flag of sign descent.

\runinhead{The stability conditions.} Bridgeland's mass \citep[\S5]{Br07}, the sum of the moduli of the charges of the HN factors, is a different quantity
from the weight $\operatorname{Re}Z$. Its inequality is the lower bound of Proposition~\ref{prop:energy}(ii). The
HN polygon is the upper boundary of the convex hull of the charge set $\{Z(S):S\subseteq\Sigma_b\}$. The length of a
flag polygon is the mass $m(\mathcal P)$ of its factor partition (Proposition~\ref{prop:energy}). It is at most the
length of the HN polygon, which is Bridgeland's mass. The order of polygons behind this comparison has its quiver form in Definition~3.6 of \citet{Reineke03}, used in its Proposition~3.7. The stability of \citet{King94} is
the quiver form of the same GIT. On a lattice the stability function of Definition~\ref{def:stability-function} is a
polarization in the sense of \citet[\S4.2]{HKKP23}. Its phase order is a stability structure in the sense of
\citet{Ru97}.

\runinhead{The Oseledets filtration.} For the cocycle $e^{-\Lambda t}$ the Oseledets filtration
\citep{Oseledets68} by growth exponent is $\{v:\limsup t^{-1}\log\|e^{-\Lambda t}v\|\le-\lambda^{(j)}\}=V_j$.

\runinhead{The dichotomies, the adiabatic theorems and the a posteriori estimates.} The lineage of the defect budget theorem
is given after Theorem~\ref{thm:defect-budget}. One result completes it: the adiabatic theorem
of \citet{AvronElgart99} needs no gap condition and gives no rate.

\runinhead{Amari's hierarchy.} The flat hierarchy of the excess-risk decomposition is one of nested autoparallel
submanifolds. The decomposition, its affine step and the
kernel-invariance criterion are identified after Theorem~\ref{thm:excess-risk-decomposition}.

\runinhead{The asymptotic regularization and the source condition.} The solvable flow is Showalter's method of asymptotic regularization
\citep{EnglHankeNeubauer96}, and the energy law is its error formula for exact data. The scaling exponent, the two-sided $O$-form and the source condition are identified in
\secref{sec:related}. The $O$-form is stated for the distribution function $\lambda\mapsto\nu([0,\lambda])$, on the closed interval.

\runinhead{The Mori--Zwanzig projection.} The compressed law is the projection split $\Pi G=\Pi G\Pi+\Pi G(I-\Pi)$
\citepx{Zwanzig61}{Mori65,CHK00}. Its instantaneous term is the compressed generator. Its leak term is what the
defects bound along the trajectory. The memory kernel is the Volterra convolution an exact closure would need.

\runinhead{The replicator dynamics.} The replicator equation is the mirror flow of the entropic potential on the
simplex. Its cross-entropy
Lyapunov function \citep{Bomze91} is the Bregman divergence. Alleles are modes and selection coefficients are rates.
Fisher's fundamental theorem \citepx{Fisher30}{Ewens04} is the convexity of the Kempf--Ness function: twice the variance of
the rates under the normalized residual energies is the speed at which the mean rate decays. The Price covariance \citep{Price70} is the same statement for
a general observable of the modes.

\runinhead{The learning-dynamics vocabulary.} The term spectral mode is that of \citet{BCP20}. \citet{Saxe14}
write input--output mode. The spectral weight is their strength squared. The $\varepsilon$-learning time is their
timescale of learning. The rate flag is also called the rate filtration. Tolerance is
the term of the numerical codes for differential equations. The spectral weight is also the target power of
\citet{CBP21}, and the learned weight is their cumulative power distribution, not normalized, read at the cutoff rate.
The cutoff rate is the early-stopping cutoff frequency, read as a low-pass filter \citep{YRC07}. The completion time
and the makespan are scheduling's terms (see \citealp{Smith56}). The staircase is informal and distinct from the staircase
property of \citet{Abbe21} and from the merged-staircase property of \citet{Abbe22}.

\section{Proofs}\label{app:proofs}\label{unit:proofs}
Each theorem, proposition, lemma and corollary of Sections~\ref{sec:filtration}--\ref{sec:phenomena} is proved in place or here.\ The first subsection states and proves two results that Section~\ref{sec:setting} cites.

\subsection{Proofs for Section~\ref{sec:setting}}

\begin{lemma}[angle lemma]
\label{lem:angle}\leantag{lem:angle}
Let $z_1,\dots,z_k\in\mathbb C$ have positive real parts. Then $\arg\bigl(\sum_jz_j\bigr)\in[\min_j\arg z_j,\
\max_j\arg z_j]$, with both inequalities strict as soon as two summands have distinct arguments.
\end{lemma}
\begin{proof}
The proof bounds the arctangent of a ratio of sums by the extreme ratios. For $\operatorname{Re}z>0$,
$\arg z=\arctan(\operatorname{Im}z/\operatorname{Re}z)$. The sum has positive real part,
so $\arg\sum_jz_j$ is the arctangent of $\sum_j\operatorname{Im}z_j$ over $\sum_j\operatorname{Re}z_j$. Put
$W:=\max_j\operatorname{Im}z_j/\operatorname{Re}z_j$. Summing $\operatorname{Im}z_j\le W\operatorname{Re}z_j$
over $j$ gives $\sum_j\operatorname{Im}z_j\le W\sum_j\operatorname{Re}z_j$. The inequality is strict as soon as one
ratio is below $W$, that is, as soon as two arguments differ. Since $\arctan$ is increasing, this is the upper bound.
The minimum gives the lower one.
\end{proof}

The following proposition, cited in Sections~\ref{sec:setting}, \ref{sec:budget} and \ref{sec:risk}, orders by strength the
hypotheses on a generalized mean map.
\begin{proposition}[the hypothesis ladder for generalized couplings]
\label{prop:ladder}\leantag{prop:ladder}
For generalized Fenchel--Young losses with a $C^2$ coupling $\Phi(v,p)$ and a $C^2$ regularizer $\Omega$ \citep{BLDHG22}: \emph{(i)} If
$\nabla^2_{vv}[\Phi-\Omega]\preceq-cI$ near the maximizer, the mean map is single-valued and $C^1$ with
$\nabla_p\hat v=-(\nabla^2_{vv}[\Phi-\Omega])^{-1}\nabla^2_{vp}\Phi$. \emph{(ii)} For couplings affine in the outputs, $\Phi=\langle g(v),p\rangle+\varphi(v)$,
$H^\Phi=\nabla g\,(-\nabla^2_{vv}[\Phi-\Omega])^{-1}\nabla g^{\top}\succeq0$ and the residual law holds with the
positive semidefinite $H^\Phi$ in place of $H_t$. \emph{(iii)} If the mean map is continuous and cyclically monotone, it is the gradient of a convex function (Rockafellar's
representation, \citealp{Rockafellar70}). For a map defined everywhere, continuity takes the place of maximality. Then $H^\Phi$ is symmetric positive semidefinite, the
case of the Fenchel--Young losses and of the Fitzpatrick losses, which have the same link \citep{Fitz24}, and Theorem~\ref{thm:defect-budget} applies with $\mathfrak E_{\mathrm{mono}}=0$.
\emph{(iv)} If the mean map is merely monotone, then $H^\Phi=S+A$ with $S\succeq0$ symmetric and $A$ skew. The residual law holds. For a frozen kernel the unforced flow never expands the
kernel energy $\langle v,K^\Phi v\rangle$. When $mI\preceq S\preceq MI$ with $m>0$ and $\kappa_S=M/m$, the skew part contributes the monotonicity defect
$\mathfrak E_{\mathrm{mono}}=\int\kappa_S^{1/2}\|A\|\|K^\Phi\|$ to Theorem~\ref{thm:defect-budget}, in the envelope and in the bracket.
\end{proposition}
\begin{proof}
Clause (i) is the implicit function theorem on the first-order condition $\nabla_v\Phi=\nabla\Omega$, whose
differentiation along any differentiable selection gives the formula.
Clause (ii) is the sandwich of a positive definite inverse by $\nabla g$. Clause (iii) is Rockafellar's theorem, which gives a convex function with the mean map as a subgradient selection. A
continuous subgradient selection of a convex function is its gradient, and the derivative of the gradient of a convex
function is symmetric positive semidefinite. Clause (iv) applies the
symmetrization of Lemma~\ref{lem:symmetrization} to $S$, giving $\dot z=-S^{1/2}K^\Phi S^{1/2}z-M_tz+N_tz+\tilde r_t$ with
$M_t=S^{-1/2}AK^\Phi S^{1/2}$, of norm at most $\kappa_S^{1/2}\|A\|\|K^\Phi\|$. The term $M_t$ is not skew in general, so it
enters Theorem~\ref{thm:defect-budget} in the exponent of the envelope and in the bracket, as the metric drift does. For
a frozen kernel the kernel energy is nonincreasing along the unforced flow,
$\tfrac d{dt}\langle v,K^\Phi v\rangle=-2\langle K^\Phi v,SK^\Phi v\rangle\le0$, the skew part dropping out.
\end{proof}
\noindent Below the ladder, a nonmonotone mean map admits transient expansion of the kernel energy. Its symmetric part has a negative direction,
along which $\tfrac d{dt}\langle v,K^\Phi v\rangle=-2\langle K^\Phi v,SK^\Phi v\rangle$ is positive.

\subsection{Proofs for Section~\ref{sec:atomic}}

\begin{proof}[Proof of Proposition~\ref{prop:quadratic-criterion}]
Write $\mu=\mu_{\min}$. The eigen-equations $\lambda_1z_1=\mu(az_1+dz_2)$ and
$\lambda_2z_2=\mu(dz_1+cz_2)$ give $\mu>0$, because multiplied by $z_1$ and $z_2$ and added they read
$\lambda_1z_1^2+\lambda_2z_2^2=\mu\,z^{\top}Az$. They force $z_1,z_2\ne0$, since a vanishing component forces
$z=0$. The rearranged equations $z_1(\lambda_1-\mu a)=\mu dz_2$ and $z_2(\lambda_2-\mu c)=\mu dz_1$, multiplied by
$z_1$ and $z_2$, give the identity. Multiplied together they give $(\lambda_1-\mu a)(\lambda_2-\mu c)=\mu^2d^2>0$,
so the two denominators have one sign. Were both negative, the characteristic polynomial
$(\lambda_1-xa)(\lambda_2-xc)-x^2d^2$, positive at $0$ and negative at $\min(\lambda_1/a,\lambda_2/c)<\mu$, would
have a root $x$ below $\mu$ with the eigenvector $(xd,\lambda_1-xa)$, a smaller generalized
eigenvalue.

For the flow, $z'=(\lambda_2z_2,-\lambda_1z_1)$ is an eigenvector of the second eigenvalue $\mu'>\mu$.
The trace gives $\mu'\det A=c\lambda_1+a\lambda_2-\mu\det A$, the characteristic equation at $\mu$ gives
$\mu\mu'\det A=\lambda_1\lambda_2$, and
$(\mu'-\mu)\det A=c(\lambda_1-\mu a)+a(\lambda_2-\mu c)+2d^2\mu>0$. The target is $w^\ast=\alpha z+\beta z'$ with
$\alpha=\langle z,G_0w^\ast\rangle/\langle z,G_0z\rangle\ne0$. The residual $u=w^\ast-w$ solves $A\dot u=-G_0u$
with $u(0)=w^\ast$, a linear equation whose unique solution is $u(t)=\alpha e^{-\mu t}z+\beta e^{-\mu't}z'$. Hence
$e_i(t)e^{2\mu t}\to\alpha^2z_i^2$. With positive
denominators the identity gives $z_1^2<z_2^2$ if and only if $\mu(a-c)<\lambda_1-\lambda_2$, and $z_2^2<z_1^2$ if and
only if the reverse strict inequality holds. If $a\le c$, the first inequality is automatic. If $a>c$,
then $\mu(a-c)<(\lambda_2/c)(a-c)<\lambda_2(\lambda_1/\lambda_2-1)$ under $a/c<\lambda_1/\lambda_2$. Finally
$a/c\le\operatorname{cond}(A)$ for $a\ge c$, by the closed form $\tfrac12\bigl(a+c\pm\sqrt{(a-c)^2+4d^2}\bigr)$ of the
eigenvalues of $A$, and $a/c<1<\lambda_1/\lambda_2$ otherwise. For the learning times, let $e_1<e_2$ from a time
$T_0$ on, the other case being symmetric. The energies are continuous and tend to $0$. If the second amplitude has
no zero, $e_2$ has a positive minimum on $[0,T_0]$. For $\varepsilon$ below it the infimum $t_2(\varepsilon)$ is
a minimum and exceeds $T_0$. Hence $e_1(t_2(\varepsilon))<e_2(t_2(\varepsilon))\le\varepsilon$, and by continuity
$e_1\le\varepsilon$ at an earlier time, so $t_1(\varepsilon)<t_2(\varepsilon)$.
\end{proof}

\begin{proof}[Proof of Proposition~\ref{prop:energy}]
The proof is the weighted-variance identity, block by block. \emph{(i)} For a block $S$,
$\operatorname{Re}Z(S)\sum_Sb_\rho\lambda_\rho^2-\bigl(\sum_Sb_\rho\lambda_\rho\bigr)^2=\tfrac12\sum_{\rho,\sigma\in S}b_\rho b_\sigma(\lambda_\rho-\lambda_\sigma)^2\ge0$.
Hence $\mu(S)^2\operatorname{Re}Z(S)=(\sum_Sb_\rho\lambda_\rho)^2/\sum_Sb_\rho\le\sum_Sb_\rho\lambda_\rho^2$, with
equality if and only if every term of the double sum vanishes. The weights being positive, this holds exactly when
$\lambda$ is constant on $S$, that is, when $S$ is semistable (Proposition~\ref{prop:hn-flag}(i)). Summing over the blocks of $\mathcal P$ gives the
bound, with equality if and only if every block is semistable. A semistable block lies in one slice, so every maximizer refines
the slice partition, which is itself a maximizer. \emph{(ii)} The triangle
inequality gives $\lvert Z(\Sigma_b)\rvert\le m(\mathcal P)\le\sum_\rho\lvert Z(\{\rho\})\rvert$. The second
is an equality if and only if every block is semistable. On a semistable block the rate is a constant $c$
(Proposition~\ref{prop:hn-flag}(i)), so every summand $Z(\{\rho\})=b_\rho(1+ic)$ is a positive multiple of $1+ic$ and
$\lvert Z(S)\rvert=\sum_{\rho\in S}\lvert Z(\{\rho\})\rvert$. On a block $S$ that is not semistable let $\sigma\in S$ have the
largest rate. Some mode of $S$ has a smaller rate, since otherwise the rate is constant on $S$. Write
$Z(S)=Z(\{\sigma\})+Z(S\setminus\{\sigma\})$. Both charges have positive real part, and
$\mu(S\setminus\{\sigma\})<\lambda_\sigma=\mu(\{\sigma\})$ by the strict seesaw of Remark~\ref{rem:slope}, so their arguments
differ. The triangle inequality for the two charges is then strict, and
$\lvert Z(S)\rvert<\lvert Z(\{\sigma\})\rvert+\lvert Z(S\setminus\{\sigma\})\rvert\le\sum_{\rho\in S}\lvert Z(\{\rho\})\rvert$.
One strict block makes the sum over the blocks strict.
\emph{(iii)} Under \eqref{eq:solvable-model}, $-\log e_\rho(t)/(2t)=\lambda_\rho-\log b_\rho/(2t)\to\lambda_\rho$,
and the superlevel sets of $\lambda$ are the steps.
\end{proof}

\subsection{Proofs for Section~\ref{sec:spectral}}

\begin{proof}[Proof of Corollary~\ref{cor:scaling}]
The proof applies Karamata's theorem to the Laplace--Stieltjes transform, $\mathcal E(t)$ being the transform of
$\nu$ at the point $2t$. \emph{Abelian direction.} With $N(s):=\nu([0,s))$, the layer-cake formula with the substitution $u=e^{-2st}$ gives
$\mathcal E(t)=2t\int_0^\infty e^{-2st}N(s)\,ds$. The substitution $x=2ts$ then gives
$(2t)^{\alpha}\mathcal E(t)=\int_0^\infty e^{-x}x^{\alpha}\varphi_t(x)\,dx$ with $\varphi_t(x):=N(x/2t)/(x/2t)^{\alpha}$.
For each $x$, $\varphi_t(x)\to C$ as $t\to\infty$ by hypothesis. Also $\varphi_t$ is bounded uniformly in $t$, by
$C+1$ below some $s_0$ and by $\nu(\mathbb R)/s_0^{\alpha}$ beyond. Dominated convergence then gives the limit
$C\int_0^\infty e^{-x}x^{\alpha}\,dx=C\,\Gamma(1+\alpha)$. \emph{Tauberian direction.} Since $N$ is nondecreasing,
the limit of $(2t)^{\alpha}\mathcal E(t)$ determines that of $N(s)/s^{\alpha}$, with the same constant, by
Karamata's Tauberian theorem \citep[Ch.~IV]{Korevaar04}, in the form of \citet{FellerII}.
\end{proof}

\begin{proof}[Proof of Proposition~\ref{prop:finite-window-abelian-bound}]
With $N(s):=\nu([0,s))$,
\[
\mathcal E(t)=2t\int_0^\infty e^{-2st}N(s)\,ds .
\]
Split the integral at $s_1$ and $s_2$ and substitute $x=2ts$, with $x_i:=2ts_i$. On the
window the hypothesis traps the integrand between $(1\mp\eta)Cx^{\alpha}e^{-x}/(2t)^{\alpha}$. The integral of
$x^{\alpha}e^{-x}$ over $[x_1,x_2]$ is at most $\Gamma(1+\alpha)$ and at least
$\Gamma(1+\alpha)-x_1^{1+\alpha}/(1+\alpha)-2x_2^{\alpha}e^{-x_2}$. The tail bound uses that $x^{\alpha}e^{-x/2}$
decreases past $2\alpha\le x_2$, the hypothesis $ts_2\ge\alpha$. On $[0,s_1)$ monotonicity gives $0\le N\le(1+\eta)Cs_1^{\alpha}$, contributing at most
$(1+\eta)Cx_1^{1+\alpha}/(2t)^{\alpha}$. On $[s_2,\infty)$, $0\le N\le(1+\eta)Cs_2^{\alpha}+\nu([s_2,\infty))$,
and $2t\int_{s_2}^\infty e^{-2st}ds=e^{-x_2}$. The lower bound keeps the window alone. Collecting
terms gives the display. For the logarithmic form, $\log u\le u-1$ at $u=\mathcal E(t)/K(t)$ gives
$\log(\mathcal E(t)/K(t))\le R(t)/K(t)$. At $u=K(t)/\mathcal E(t)$ it gives
$-\log(\mathcal E(t)/K(t))\le R(t)/\mathcal E(t)$.%
\end{proof}

\subsection{Proofs for Section~\ref{sec:law}}

\begin{proof}[Proof of Proposition~\ref{prop:duhamel}]
Along $\dot w=-D_tw$,
$\tfrac d{dt}\|w\|^2=-2\langle D_tw,w\rangle\le0$, so $\|w(T)\|\le\|w(0)\|$. The difference $x:=z-w$ solves
$\dot x=-D_tx+F_t$ with $x(0)=0$. For $\varsigma>0$ put $n_\varsigma:=\sqrt{\|x\|^2+\varsigma^2}$. Then
$\dot n_\varsigma=\bigl(-\langle D_tx,x\rangle+\langle F_t,x\rangle\bigr)/n_\varsigma\le\|F_t\|\,\|x\|/n_\varsigma\le\|F_t\|$, so
$\|x(T)\|\le n_\varsigma(T)\le\varsigma+\int_0^T\|F_t\|\,dt$. Letting $\varsigma\to0$ gives the deviation bound. If $\Pi D_t=\lambda(t)\Pi$,
then $\tfrac d{dt}\bigl(e^{\Lambda(t)}\Pi w\bigr)=0$, so $\Pi w(T)=e^{-\Lambda(T)}\Pi z(0)$.
The reverse triangle inequality with $\|\Pi\|\le1$ then gives
$\bigl|\|\Pi z(T)\|-e^{-\Lambda(T)}\|\Pi z(0)\|\bigr|\le\|\Pi(z(T)-w(T))\|\le\|z(T)-w(T)\|$.
\end{proof}

\begin{proof}[Proof of Lemma~\ref{lem:per-sample-confinement}]
By the Fenchel--Young gradient identity,
$\nabla_{f_i}L_\Omega(f_i;y_i)=\nabla\Omega^\ast(f_i)-y_i=v_i$, so $\dot\ell_i=\langle v_i,\dot f_i\rangle$. In the
online-mirror-descent convention $\dot f=J_t\dot w=-\tfrac1NJ_tP_tJ_t^{\top}v$. Its $i$-th block is
$\dot f_i=-\sum_jK_{ij}v_j$ with $K^\Phi_t=\tfrac1NJ_tP_tJ_t^{\top}$. This is the stated identity. The diagonal block $K_{ii}$ is
positive semidefinite as a principal block of the Gram form. Hence
$\tfrac d{dt}(\ell_i+D_i)=-\langle v_i,K_{ii}v_i\rangle\le0$ and $\ell_i(T)\le\ell_i(0)-D_i(T)$. With $D_i\equiv0$, $\ell_i$ is
nonincreasing. For smoothed cross-entropy $\ell_i=\mathrm{KL}(y_i\Vert p_i)$, the cross-entropy $\sum_cy_{ic}\log(1/p_{ic})$ minus the
entropy $H(y_i)$, which is constant in $t$. The confinement therefore reads
$\mathrm{KL}(y_i\Vert p_i(T))\le\mathrm{KL}(y_i\Vert p_i(0))+\lvert D_i(T)\rvert$, and the floor of
Lemma~\ref{lem:cross-entropy-constants} with $\mathcal K$ the right side gives the bound.
\end{proof}

\begin{proof}[Proof of Proposition~\ref{prop:adaptive-preconditioner}]
\emph{(i)} The online-mirror-descent derivation of Theorem~\ref{thm:residual-law} uses the flow
$\dot w=-P_t\nabla\mathcal L$ at each time and no other property of $P_t$, so it gives the equation with $r_t=0$.
The Gram form is positive semidefinite when $P_t$ is. The dual-averaging case is the
theorem itself, whose forcing term carries the time derivative of the potential. \emph{(ii)} Write the run as
$\dot v=-K_{\mathrm{ref}}v+F_t$ with $F_t=-(G_t-K_{\mathrm{ref}})v$ and compare it with the reference flow
$\dot w=-K_{\mathrm{ref}}w$, $w(0)=v(0)$. Proposition~\ref{prop:duhamel} with $D_t=K_{\mathrm{ref}}$ gives
$\|v(T)-w(T)\|\le\int_0^T\|F_t\|\,dt\le\int_0^T\|G_t-K_{\mathrm{ref}}\|\,\|v_t\|\,dt$. \emph{(iii)} The
bias-corrected second moment $\hat v_k$ is a convex combination of $g_j^2$, $j\le k$, so $\min g^2\le\hat v_k\le\max g^2$
over the averaged gradients. Also $g_k^2$ lies in the same interval. Hence $1/(\sqrt{\hat v_k}+\epsilon)$ and
$1/(\lvert g_k\rvert+\epsilon)$ both lie in $[1/(\sqrt{\max g^2}+\epsilon),\,1/(\sqrt{\min g^2}+\epsilon)]$, whose
end-points differ by the stated factor. \emph{(iv)} With the preconditioner frozen, on a mode of preconditioned rate
$\lambda$, Adam reads $z_{k+1}=z_k-\eta m_k$ with $m_k=\beta_1m_{k-1}+(1-\beta_1)\lambda z_k$. The bias correction, which tends
to one, is left out. Eliminating $m$ gives the displayed recurrence. Its characteristic
polynomial $x^2-(1+\beta_1-\lambda_\eta)x+\beta_1$ has discriminant $(1+\beta_1-\lambda_\eta)^2-4\beta_1$, negative exactly for
$(1-\sqrt{\beta_1})^2<\lambda_\eta<(1+\sqrt{\beta_1})^2$. There both roots have modulus $\sqrt{\beta_1}$, so every mode decays
at that rate per step. For $\lambda_\eta<(1-\sqrt{\beta_1})^2$ the roots are real and positive. The larger one,
$\tfrac12\bigl((1+\beta_1-\lambda_\eta)+\sqrt{(1+\beta_1-\lambda_\eta)^2-4\beta_1}\bigr)$, is strictly decreasing in $\lambda_\eta$, hence in $\lambda$, so the per-step factors are ordered as the rates. A real quadratic
$x^2-\sigma x+\beta_1$ with $0<\beta_1<1$ has both roots in the open unit disc if and only if $\lvert\sigma\rvert<1+\beta_1$.
Complex roots have modulus $\sqrt{\beta_1}<1$, and then $\lvert\sigma\rvert<2\sqrt{\beta_1}\le1+\beta_1$. Real roots $x_1,x_2$ have
product $\beta_1<1$, so both lie in $(-1,1)$ exactly when $(1\mp x_1)(1\mp x_2)=1\mp\sigma+\beta_1>0$.
Here $\sigma=1+\beta_1-\lambda_\eta<1+\beta_1$ if and only if $\eta\lambda>0$. The other side, $\sigma>-(1+\beta_1)$, holds if and only if $\lambda_\eta<2(1+\beta_1)$,
that is, exactly when $\eta\lambda<2(1+\beta_1)/(1-\beta_1)$.
\end{proof}

\subsection{Proofs for Section~\ref{sec:budget}}

\begin{proof}[Proof of Lemma~\ref{lem:kato}]
Differentiating $P_i^2=P_i$
gives $\dot P_iP_i+P_i\dot P_i=\dot P_i$, hence $P_i\dot P_iP_i=0$. Differentiating $P_iP_j=0$ ($i\ne j$) gives
$P_i\dot P_j=-\dot P_iP_j$. Differentiating $\sum_jP_j=1$ gives $\sum_j\dot P_j=0$. Then
$P_iA_KP_i=\sum_jP_i\dot P_jP_jP_i=0$, the $j=i$ term by the first identity and the others by $P_jP_i=0$. Also
$[A_K,P_i]=\dot P_iP_i+\sum_{j\ne i}(\dot P_jP_jP_i-P_i\dot P_jP_j)=\dot P_iP_i+\sum_{j\ne i}\dot P_iP_j=\dot P_i$.
The family $A_K$ is continuous, so the linear equations $\dot W=A_KW$ and $\dot Y=-YA_K$ with $W(0)=Y(0)=I$ have
solutions for all $t$, the sums of their Dyson series, and the solution $W$ is unique by Gr\"onwall's inequality. The product $YW$
has derivative zero, so $YW=I$. The product $WY$ solves $\dot Z=A_KZ-ZA_K$, as does $I$, so $WY=I$ by uniqueness. The identity
$A_K^{\top}=\sum_jP_j\dot P_j=\sum_j(\dot P_j-\dot P_jP_j)=-A_K$ gives $\tfrac d{dt}\|Wx\|^2=2\langle Wx,A_KWx\rangle=0$, so $W$ is
orthogonal. Along the two equations $\tfrac d{dt}(W^{-1}P_iW)=W^{-1}(\dot P_i-[A_K,P_i])W=0$, so $W^{-1}P_i(t)W=P_i(0)$, and
$P_i(t)y=WP_i(0)x$ then gives the norm identity. For the two-branch formula of \secref{sec:budget-calculus}, with two
branches at the angle $\theta(t)$ and $J$ the rotation generator, $A_K=\dot P_1(2P_1-I)$.
In the instantaneous basis $\dot P_1=\theta'[J,P_1]$ with $[J,P_1](2P_1-I)=J$, so $A_K=\theta'J$.
\end{proof}

\begin{proof}[Proof of Lemma~\ref{lem:defect-decomposition}]
The maps $X\mapsto X_{\mathrm{sym}}$ and $\mathcal C$
are linear idempotents. The pinching $\mathcal C$ commutes with the
adjoint because each $\Pi_j$ is symmetric, so it preserves symmetric and skew operators. Hence
$X=X_{\mathrm{sym}}+X_{\mathrm{sk}}$ and $X_{\mathrm{sym}}=\mathcal C(X_{\mathrm{sym}})+\bigl(X_{\mathrm{sym}}-\mathcal C(X_{\mathrm{sym}})\bigr)$,
with $\mathcal C$ of the second summand zero. On the block-diagonal operators,
$\operatorname{tr}\bigl(\Pi_i\sum_jc_j\Pi_j\bigr)=c_id_i$ by $\Pi_i\Pi_j=\delta_{ij}\Pi_i$, and $d_i>0$ because $\Pi_i\ne0$, so a decomposition
$D=\sum_jc_j\Pi_j+T$ with $\operatorname{tr}(\Pi_jT)=0$ forces $c_j=d_j^{-1}\operatorname{tr}(\Pi_jD)$, and
$\operatorname{tr}(\Pi_j\mathcal C(X))=\operatorname{tr}(\Pi_jX)$ by cyclicity. This gives
existence with the stated summands. For uniqueness, take any decomposition with the stated properties. The skew
part of $X$ is the skew summand, since the other three are symmetric. The pinching of the symmetric part is the sum of
the block-scalar and the in-block summands, since the off-block summand has zero pinching. The block traces then
determine the block-scalar coefficients. \emph{Orthogonality.} For $S$ symmetric and $A$ skew,
$\operatorname{tr}(SA)=\operatorname{tr}\bigl((SA)^{\top}\bigr)=-\operatorname{tr}(AS)=-\operatorname{tr}(SA)$. For any $X,Y$,
$\operatorname{tr}(\mathcal C(X)^{\top}Y)=\sum_j\operatorname{tr}(\Pi_jX^{\top}\Pi_jY)=\operatorname{tr}(X^{\top}\mathcal C(Y))$ by
cyclicity, so a block-diagonal and an off-block operator are orthogonal. Finally
$\operatorname{tr}\bigl((\sum_jc_j\Pi_j)^{\top}T\bigr)=\sum_jc_j\operatorname{tr}(\Pi_jT)=0$. \emph{Contractions.}
First $\|X_{\mathrm{sym}}\|\le\tfrac12(\|X\|+\|X^{\top}\|)=\|X\|$. Since the ranges of the $\Pi_j$ are orthogonal,
$\|\mathcal C(X)x\|^2=\sum_j\|\Pi_jX\Pi_jx\|^2\le\|X\|^2\sum_j\|\Pi_jx\|^2=\|X\|^2\|x\|^2$, which is the pinching
inequality. Finally $\operatorname{tr}(\Pi_jX)=\operatorname{tr}(\Pi_jX\Pi_j)=\sum_k\langle X\Pi_je_k,\Pi_je_k\rangle$ over an
orthonormal basis $(e_k)$ of the space, at most $d_j\|X\|$ in absolute value because $\sum_k\|\Pi_je_k\|^2=d_j$. Hence
$\|X_{\mathrm{sc}}x\|^2=\sum_jd_j^{-2}\operatorname{tr}(\Pi_jX)^2\|\Pi_jx\|^2\le\|X\|^2\|x\|^2$.
\end{proof}

\begin{proof}[Proof of Theorem~\ref{thm:defect-budget}]
In the Kato frame the grading is constant and $\|\Pi_jz\|$ is the amplitude of the moving factor (Lemma~\ref{lem:kato}).
With $G_t=D_t+E_t$ the block-diagonal and off-block parts of the symmetrized generator (Lemma~\ref{lem:defect-decomposition}),
$\dot z=-D_tz+F_t$ with $F_t=-E_tz-A_Kz+N_tz-M_tz+\tilde r_t$. \emph{Growth.} Since $G_t\succeq0$ and $A_K$ is skew,
$\langle\dot z,z\rangle\le(\|N_t\|+\|M_t\|)\|z\|^2+\|\tilde r_t\|\,\|z\|$, and $\|M_t\|\le\kappa_S^{1/2}\|A_t\|\,\|K^\Phi_t\|$. Gr\"onwall's inequality on $\sqrt{\|z\|^2+\varsigma^2}$,
with $\varsigma\to0$, gives $\|z(t)\|\le e^{(\mathfrak E_{\mathrm{drift}}+\mathfrak E_{\mathrm{mono}})(t)}(\|z(0)\|+\mathcal R(t))\le\mathcal Z(T)$ on $[0,T]$.
\emph{Deviation.} On the factor $\Pi_j$, let $\lambda_j(t)\ge0$ be its rate profile and $\Delta_j:=\Pi_jD_t\Pi_j-\lambda_j\Pi_j=\Pi_jD_t-\lambda_j\Pi_j$
its in-block defect operator. The deviation $\xi:=\Pi_jz-e^{-\Lambda_j}\Pi_jz(0)$ has $\xi(0)=0$ and $\dot\xi=-\lambda_j\xi-\Delta_jz+\Pi_jF_t$. Hence
$\langle\dot\xi,\xi\rangle\le(\|\Delta_j\|\,\mathcal Z(T)+\|F_t\|)\|\xi\|$ by $\lambda_j\ge0$ and $\|\Pi_j\|\le1$, with $\|F_t\|\le(\|E_t\|+\|A_K\|+\|N_t\|+\|M_t\|)\mathcal Z(T)+\|\tilde r_t\|$.
Gr\"onwall's inequality at zero growth rate integrates the right side to at most $\delta_j(T)$. The reverse triangle inequality
bounds $\bigl|\|\Pi_jz(T)\|-e^{-\Lambda_j(T)}\|\Pi_jz(0)\|\bigr|$ by $\|\xi(T)\|$.
\end{proof}

\begin{proof}[Proof of Proposition~\ref{prop:order-preservation}]
With $\varepsilon_\pm=(\sqrt\varepsilon\pm\delta)^2$, the frozen
$\varepsilon_-$-learned set is contained in the true $\varepsilon$-learned set, which is contained in the frozen
$\varepsilon_+$-learned set, by the bound $\delta$ on the profile. Frozen amplitudes are strictly decreasing, so both sides are
filtrations $\bar L_{\varepsilon_\mp}$ with learning times $\bar t_\rho(\varepsilon_\mp)=(2\lambda_\rho)^{-1}\log(b_\rho/\varepsilon_\mp)$.
Since $\varepsilon_-\le\varepsilon_+$, the pair inequality $(\star)$ gives
$\log(b_{\max}/\varepsilon_-)<r\log(b_{\min}/\varepsilon_-)$, that is, $\varepsilon_-<\varepsilon_0$.
Theorem~\ref{thm:threshold} at tolerance $\varepsilon_-$ gives $\bar L_{\varepsilon_-}(\tau_j)=V_j$ at
the completion times $\tau_j$ of that tolerance.
Under $(\star)$ and the sign condition $\varepsilon_+<b_{\min}$, $\lambda^{(j)}\ge r\lambda^{(j+1)}$ gives
$\tau_j\le(2\lambda^{(j)})^{-1}\log(b_{\max}/\varepsilon_-)<(2\lambda^{(j+1)})^{-1}\log(b_{\min}/\varepsilon_+)$,
a lower bound for the first $\varepsilon_+$-crossing time outside $V_j$. Hence $\bar L_{\varepsilon_+}(\tau_j)\subseteq V_j$, which completes the
sandwich. The budget inequality gives the sign condition, since $\delta<\sqrt{\varepsilon_0}-\sqrt\varepsilon$ forces
$\sqrt{\varepsilon_+}<\sqrt{\varepsilon_0}\le\sqrt{b_{\min}}$. For the constant put $x:=\delta/\sqrt\varepsilon$. By
$(r-1)\log\varepsilon_0=r\log b_{\min}-\log b_{\max}$, the inequality $(\star)$ reads
$2r\log(1+x)-2\log(1-x)<(r-1)\log(\varepsilon_0/\varepsilon)$. By $\log(1+x)\le x$ and
$-\log(1-x)\le2x$ on $[0,\tfrac12]$ the left side is at most $(2r+4)x$. By
$\log u>1-1/u$ at $u=\sqrt{\varepsilon_0/\varepsilon}\ne1$ the right side exceeds
$2(r-1)(\sqrt{\varepsilon_0}-\sqrt\varepsilon)/\sqrt{\varepsilon_0}$, which is at least $(2r+4)x$ by the budget inequality. For the exact form, the inequality above divided by $2$ is
$r\log(1+x)-\log(1-x)<c$ with $c:=\tfrac{r-1}2\log(\varepsilon_0/\varepsilon)>0$. The left side vanishes at $0$,
increases strictly on $[0,1)$ and exceeds $c$ at $x=1-e^{-c}$. Hence a root $x^\ast\in(0,1)$ exists by the
intermediate value theorem. It is unique by the monotonicity, and $(\star)$ holds exactly for $x<x^\ast$.%
\end{proof}

\begin{proof}[Proof of Proposition~\ref{prop:modulation}]
The proof reruns the learning-time comparison of Theorem~\ref{thm:threshold} with cumulative rates. On a fixed grading
the modes decouple, $\dot u_\rho=-\lambda_\rho(t)u_\rho$, so $e_\rho(t)=b_\rho e^{-2\Lambda_\rho(t)}$. The
learning time $t_\rho$ solves $\Lambda_\rho(t_\rho)=\tfrac12\log(b_\rho/\varepsilon)$, uniquely because
$\Lambda_\rho$ is strictly increasing. The bounds $c\lambda^{(j)}t\le\Lambda_\rho(t)\le C\lambda^{(j)}t$ place
$t_\rho$ in the stated interval. The interval of the $j$-th slice ends at most at
$\log(b_{\max}/\varepsilon)/(2c\lambda^{(j)})$, and that of the $(j+1)$-st begins at least at
$\log(b_{\min}/\varepsilon)/(2C\lambda^{(j+1)})$. Under $\lambda^{(j)}\ge r\lambda^{(j+1)}$ the first precedes
the second as soon as $\log(b_{\max}/\varepsilon)<(rc/C)\log(b_{\min}/\varepsilon)$, which is
$\varepsilon<\varepsilon_0(rc/C)$. This is the comparison of Proposition~\ref{prop:potential-invariance} with
$(m,M)=(1/C,1/c)$: the rate bounds give the envelopes $b_\rho e^{-2C\lambda t}\le e_\rho(t)\le b_\rho e^{-2c\lambda t}$. The
slices then complete in rate order, and the learned filtration reaches the rate flag.
\end{proof}

\begin{proof}[Proof of Proposition~\ref{prop:modulated-selection}]
Each $\Lambda_\rho$ is strictly increasing and
unbounded ($\lambda_\rho\ge c_\rho>0$), so $t_\rho$ exists and is unique. Under the hypothesis
$\Lambda_{\mathrm f}(t_{\mathrm s})\ge r\Lambda_{\mathrm s}(t_{\mathrm s})$, the chain
$r\Lambda_{\mathrm s}(t_{\mathrm s})=\tfrac r2\log(b_{\mathrm s}/\varepsilon)>\tfrac12\log(b_{\mathrm f}/\varepsilon)=\Lambda_{\mathrm f}(t_{\mathrm f})$
and the monotonicity of $\Lambda_{\mathrm f}$ give $t_{\mathrm f}<t_{\mathrm s}$. A pointwise ratio
$\lambda_{\mathrm f}\ge r\lambda_{\mathrm s}$ on $[0,t_{\mathrm s}]$ integrates to the hypothesis, which
constrains only the integral, so the rates may cross transiently: for $\lambda_{\mathrm s}\equiv1$,
$\lambda_{\mathrm f}(t)=2-\tfrac32\cos t$, $b_{\mathrm f}=b_{\mathrm s}=e^4$, $\varepsilon=1$ and $r=\tfrac65$ both conditions hold
with $t_{\mathrm s}=2$, while $\lambda_{\mathrm f}(0)<\lambda_{\mathrm s}(0)$. With
$\bar\lambda_\rho=\Lambda_\rho(t_\rho)/t_\rho$ the frozen learning time is
$(2\bar\lambda_\rho)^{-1}\log(b_\rho/\varepsilon)=t_\rho\,\tfrac12\log(b_\rho/\varepsilon)/\Lambda_\rho(t_\rho)=t_\rho$.
Since every $e_\rho$ is strictly decreasing, the $\varepsilon$-learned set at time $t$ is $\{\rho:t_\rho\le t\}$
for the modulated model and for the frozen averaged model alike. Hence the two learned filtrations coincide.
Theorem~\ref{thm:threshold} applied to $(b,\bar\lambda)$ gives the last clause.
\end{proof}

\begin{proof}[Proof of Lemma~\ref{lem:two-level-core}]
The characteristic polynomial of
$\bigl(\begin{smallmatrix}\lambda_1&\omega\\-\omega&\lambda_2\end{smallmatrix}\bigr)$ is
$s^2-(\lambda_1+\lambda_2)s+\lambda_1\lambda_2+\omega^2$, with the displayed roots, real exactly when $\omega^2\le(\Delta\lambda/2)^2$.
For the leakage under $\lvert\theta'\rvert\le c\,\Delta\lambda/2$, pass from the co-rotating amplitudes $y_i$ to the weighted variables $x_i=y_ie^{\int\lambda_2}$. The system reads $\dot x_1=-\Delta\lambda\,x_1+\theta'x_2$,
$\dot x_2=-\theta'x_1$, $x(0)=(y_1(0),0)$. For constant coefficients $x_2=-\theta'h\,y_1(0)$ with
$\ddot h+\Delta\lambda\dot h+\theta'^2h=0$, $h(0)=0$, $\dot h(0)=1$. For $\lvert\theta'\rvert\le\Delta\lambda/2$ the
characteristic roots $r_-\le r_+$ are real, $\dot h-r_-h=e^{r_+t}$, and $(he^{-r_-t})^{\cdot}=e^{(r_+-r_-)t}>0$, so $h\ge0$.
Integrating once,
$\dot h+\Delta\lambda h=1-\theta'^2\int_0^th\le1$, so $h\le(1-e^{-\Delta\lambda t})/\Delta\lambda$. For
$\lvert\theta'\rvert>\Delta\lambda/2$ the kernel oscillates. Then $(\dot h+\tfrac{\Delta\lambda}2h)^2+\nu^2h^2$ with
$\nu^2=\theta'^2-\Delta\lambda^2/4$ equals $e^{-\Delta\lambda t}$, so $\lvert(he^{\Delta\lambda t/2})^{\cdot}\rvert\le1$ and
$\lvert h\rvert\le te^{-\Delta\lambda t/2}\le1/\Delta\lambda$. Hence
$\lvert x_2\rvert\le(\lvert\theta'\rvert/\Delta\lambda)\lvert y_1(0)\rvert\le\tfrac c2\lvert y_1(0)\rvert$. For the quantum, $\theta(T)=\int_0^T\theta'$ gives $\lvert\theta(T)\rvert\le\int_0^T\lvert\theta'\rvert$. A swap
$\theta(T)=\pi/2$ needs $\int\lvert\theta'\rvert\ge\pi/2$. The order clause is Theorem~\ref{thm:identification}(i) with
$\delta=\mathfrak E_{\mathrm{rot}}\|z(0)\|$, $\mathfrak E_{\mathrm{rot}}=\int\lvert\theta'\rvert$. For the swap,
the rotation by $\pi/2$ conjugates $\operatorname{diag}(\lambda_1,\lambda_2)$ into
$\operatorname{diag}(\lambda_2,\lambda_1)$. The
learned filtration of the next segment is that of the data restarted at the junction with the two rates exchanged
(Lemma~\ref{lem:concatenation}). By Proposition~\ref{prop:functoriality} the exchange of the two modes is an isomorphism onto this data from the data whose
two energies at the junction are exchanged.%
\end{proof}

\begin{proof}[Proof of Lemma~\ref{lem:rotation-band}]
The proof is a comparison in the fixed frame, followed by the monotonicity of the budget equation and of the deviation
in the band. Let $D=\operatorname{diag}(\lambda_1,\lambda_2)$
be the two-branch generator of Lemma~\ref{lem:two-level-core} and $y$ the residual in the fixed frame,
$\dot y=-G_sy$ with $G_s=R(\Theta_s)DR(-\Theta_s)\succeq0$. Almost every path of the angle is continuous, so along it this is
an ordinary linear equation, it has a solution, and $\|y\|$ does not increase. The diagonal entries of $G_s$ are
$g_{1,2}=\lambda_{1,2}\mp\Delta\lambda\sin^2\Theta_s$, with $g_1-g_2=\Delta\lambda\cos2\Theta_s$, and its off-diagonal entry is
$\tfrac{\Delta\lambda}2\sin2\Theta_s$. The deviation $d_j:=y_j-e^{-\Lambda_j}y_j(0)$ satisfies
$\dot d_j=-g_jd_j-\tfrac{\Delta\lambda}2\sin2\Theta_s\,y_{j'}$ with $g_j\ge0$, so the deviation bound of
Proposition~\ref{prop:duhamel} gives $\lvert d_j(t)\rvert\le\int_0^t\tfrac{\Delta\lambda}2\lvert\sin2\Theta_s\rvert\,ds\,\|y(0)\|$.
The amplitude of a moving branch is a coordinate of $R(-\Theta_t)y(t)$, and the frame mismatch is
$\|(R(-\Theta_t)-I)y\|=2\lvert\sin(\Theta_t/2)\rvert\|y\|$. Together these give
the pathwise bound. The left side of the budget equation is strictly increasing on $(0,\pi/4]$ and below the budget at
$0$, so the root is unique. A path confined to the band keeps both terms of the pathwise bound below their values
at $\beta^\ast$, with equality on constant-angle paths.
\end{proof}

\begin{proof}[Proof of Lemma~\ref{lem:concatenation}]
Clause (i) is the identity $\|(R(\theta)-I)x\|^2=(2\sin(\theta/2))^2\|x\|^2$ and the transport of the factor
energies at the junction time $T_1$: the energies $b_\rho e^{-2\lambda_\rho T_1}$ are the weights of the next segment, so
the learned sets of the run are those of the next segment's spectral data. Clause (ii) is Cauchy interlacing. Let
$T'=T+\Delta$ be symmetric on a space of dimension $n$ with $\operatorname{rank}\Delta\le k$, and write
$\lambda_1\le\dots\le\lambda_n$ for ascending eigenvalues. The two quadratic forms agree on $\ker\Delta$. The span of
the eigenvectors of $T'$ for $\lambda_i(T'),\dots,\lambda_n(T')$, the span of those of $T$ for
$\lambda_1(T),\dots,\lambda_{i+k}(T)$ and $\ker\Delta$ have dimensions $n-i+1$, $i+k$ and at least $n-k$, which sum
to more than $2n$. They share a nonzero vector $x$ (the argument of the Courant--Fischer theorem), and
$\lambda_i(T')\le\langle T'x,x\rangle/\|x\|^2=\langle Tx,x\rangle/\|x\|^2\le\lambda_{i+k}(T)$. Exchanging $T$ and
$T'$ gives $\lambda_i(T)\le\lambda_{i+k}(T')$. Hence $\lambda_i(T')\le\lambda_{i+k}(T)\le\lambda_{i+2k}(T')$: each
sorted eigenvalue moves by at most $k$ positions, and positions $2k$ or more apart keep their order across the
surgery. Each sorted eigenvalue then passes at most $k$ others, which gives the count of
order changes.
\end{proof}

\begin{proof}[Proof of Lemma~\ref{lem:spectral-cluster}]
The proof is Kato's transformation at cluster resolution. For a number $\alpha$ in a gap, $G_t-\alpha$ is invertible with
bounds uniform in $t$, and the spectral projection of the part of the spectrum above $\alpha$ is
$\tfrac12\bigl(1+\operatorname{sgn}(G_t-\alpha)\bigr)$ with $\operatorname{sgn}(A):=A(A^2)^{-1/2}$. The positive square root
of $(G_t-\alpha)^2$ is differentiable in $t$, and its derivative solves a Sylvester equation with a continuous right side,
so the derivative is continuous. Hence the sign is continuously differentiable, and so are the spectral projections of
the clusters, which are differences of these projections at consecutive gaps. This is the classical differentiability
of the cluster projections \citep{Kato}, so Lemma~\ref{lem:kato} applies with them. The transformation $W$ maps
the range of $P_a(0)$ isometrically onto the range of $P_a(t)$, on which the quadratic form of $G_t$ lies in
$[\sigma_a^-,\sigma_a^+]$. Hence in the Kato frame the block generator on cluster $a$ has
its quadratic form in $[\sigma_a^-,\sigma_a^+]$. This gives the two-sided energy envelopes with the separation of the cluster edges. For the
within-cluster comparison, the envelopes $\bar e_{B'}\le\nu(B')e^{-2\lambda_{B'}t}$ and $\bar e_B\ge\nu(B)e^{-2\lambda_Bt}$, with $\lambda_{B'}$ the
slowest rate of $B'$ and $\lambda_B$ the fastest rate of $B$, so that $\lambda_{B'}-\lambda_B\ge\delta_w$, and the frame bounds of the statement give
$e_{B'}/e_B\le\tfrac{\nu(B')}{\nu(B)}e^{-2\delta_wt}\tfrac{1+c_K}{1-c_K}$. The time $t^\ast$ is the moment at which this
ratio drops below one.
\end{proof}

\begin{proof}[Proof of Lemma~\ref{lem:momentum}]
The proof is Polyak's per-mode analysis together with a Lyapunov identity. The characteristic roots of $\mu s^2+\gamma s+\lambda=0$ are
real if and only if $\gamma^2\ge4\mu\lambda$, with the level crossing at $\gamma_\ast=2\sqrt{\mu\lambda}$. The overdamped rate is
the smaller root, strictly increasing in $\lambda$. Underdamped modes share the envelope $\gamma/(2\mu)$.\ Consider
the functional $V=(\lambda/\mu+a^2)p^2+2a\,p\dot p+\dot p^2=\langle(p,\dot p),Q_a(p,\dot p)\rangle$ with
$Q_a:=\bigl(\begin{smallmatrix}\lambda/\mu+a^2&a\\a&1\end{smallmatrix}\bigr)$ and $a=\min(\gamma/2\mu,2\lambda/\gamma)$. The
state equation is $\ddot p=-(\lambda/\mu)p-(\gamma/\mu)\dot p$, with state $(p,\dot p)$ and state matrix
$A:=\bigl(\begin{smallmatrix}0&1\\-\lambda/\mu&-\gamma/\mu\end{smallmatrix}\bigr)$. A direct computation gives
$\dot V=-\langle(p,\dot p),S_a(p,\dot p)\rangle$ with $S_a:=-(A^{\top}Q_a+Q_aA)$. The matrix $S_a$ is positive definite for every positive rate, mass and friction, because
$4\lambda/\mu>a(\gamma/\mu-a)$ always holds ($a\le2\lambda/\gamma$ gives $a(\gamma/\mu-a)\le2\lambda/\mu$). The
rate is $\varrho_\lambda=\tfrac14(T_a-\sqrt{T_a^2-4D_a})$ with $T_a:=\operatorname{tr}(Q_a^{-1}S_a)=2\gamma/\mu$ and
$D_a:=\det S_a/\det Q_a$,
half the smaller root of the symmetric-definite pencil $(S_a,Q_a)$. Since $S_a-2\varrho_\lambda Q_a$ has determinant zero
and nonnegative diagonal, $S_a\succeq2\varrho_\lambda Q_a$. Hence $\dot V\le-2\varrho_\lambda V$ and
$V(t)\le e^{-2\varrho_\lambda t}V(0)$ for $t\ge0$, with $\varrho_\lambda>0$ because $D_a>0$.
Summed over the modes of an orthonormal eigenbasis of $G_0$, the functional is the quadratic form of a symmetric
operator on the state space. Its values lie between the smallest ratio $\det Q_a/\operatorname{tr}Q_a$ and the largest
trace $\operatorname{tr}Q_a$ times the squared norm of the state, and the unperturbed flow is dissipative in it, mode by
mode. A noncommuting perturbation $E$ of the generator enters by Duhamel in the $Q_a$-norm through its lift
$B(p,\dot p)=(0,-Ep/\mu)$ to the state space. Here $\|B\|\le\|E\|/\mu$, so $\|B\|_{Q_a}\le\kappa_{Q_a}^{1/2}\|E\|/\mu$, with
$\kappa_{Q_a}$ the ratio of these two bounds. Along the perturbed state $z$ the dissipativity gives
$\tfrac{d}{dt}\|z\|_{Q_a}^2\le2\|Bz\|_{Q_a}\|z\|_{Q_a}$, hence $\|z(t)\|_{Q_a}\le e^{\mathfrak d(t)}\|z(0)\|_{Q_a}$ with
$\mathfrak d(t):=\kappa_{Q_a}^{1/2}\int_0^t\|E\|/\mu$. The deviation bound of Proposition~\ref{prop:duhamel} in the
$Q_a$-norm, with the forcing $Bz$, then gives $\|z(T)-w(T)\|_{Q_a}\le(e^{\mathfrak d(T)}-1)\|z(0)\|_{Q_a}$ for the
unperturbed state $w$ with $w(0)=z(0)$.%
\end{proof}

\begin{proof}[Proof of Proposition~\ref{prop:invariant-splitting}]
The algebra $\mathfrak A$ is $*$-closed, so the orthogonal
complement of an invariant subspace is invariant. Every nonzero invariant subspace contains a minimal one, by finite
dimension. Iterating the two steps on the successive complements decomposes the space into the orthogonal sum of
minimal $\mathfrak A$-invariant subspaces. For the flow, the component of $x$ orthogonal to an invariant subspace $U$
satisfies a Gr\"onwall inequality from zero data with the bound $\|G_s\|\le C$, hence vanishes.
\end{proof}

\subsection{Proofs for Section~\ref{sec:risk}}

\begin{proof}[Proof of the kernel-invariance clauses of Theorem~\ref{thm:excess-risk-decomposition}]
The three-point identity
$D_F(f,h)-D_F(f,\hat h)-D_F(\hat h,h)=\langle\nabla F(\hat h)-\nabla F(h),f-\hat h\rangle$ is algebraic, so exactness
is the vanishing of the pairing. For necessity, take $f=\hat h_0+\epsilon n$ with $\hat h_0$ in the flat and $n\in C(\hat h_0)$. The first-order condition
$\Pi_S(\nabla F(\hat h_0+s)-\nabla F(f))=0$ in $s\in S$ has the derivative $\Pi_S\nabla^2F(\hat h_0)$ in $s$, invertible on $S$
by $\Pi_S\nabla^2F\Pi_S\succ0$. The implicit function theorem therefore gives projections $\hat h(\epsilon)$, differentiable
at $0$ with $\hat h(0)=\hat h_0$. The derivative
$\delta\in S$ at $0$ solves $\Pi_S\nabla^2F(\hat h_0)(n-\delta)=0$, forcing $\delta=0$ by
$\Pi_S\nabla^2F\Pi_S\succ0$, so $\hat h=\hat h_0+o(\epsilon)$. First-order exactness then makes
$h\mapsto\langle\nabla F(h),n\rangle$ constant on the flat, that is, $n\in C(h)$ for every $h$ there, by the symmetry of the
Hessian. Write $\mathcal X$ for the space. Rank--nullity,
$\dim C(h)+\dim S=\dim\mathcal X$ under flat-definiteness, upgrades the inclusion to equality. For sufficiency, $C:=C(\hat h)$
meets $S$ in $0$ by definiteness, so $\mathcal X=C\oplus S$ by the same count. Write $f-\hat h=c+s$ and
$x_\tau:=\hat h+\tau(f-\hat h)$. By the first-order condition $\langle\nabla F(x_\tau),s\rangle$ takes equal values at
$\tau=0$ and $\tau=1$, so its derivative $\langle\nabla^2F(x_\tau)(f-\hat h),s\rangle$
vanishes at some $\tau$ by the mean value theorem. The part in $c$ vanishes by the constancy of $C$ along the segment,
hence $\langle\nabla^2F(x_\tau)s,s\rangle=0$, $s=0$ by $\Pi_S\nabla^2F\Pi_S\succ0$, and $f-\hat h\in C$. For $h$ in the flat
and $y_\tau:=h+\tau(\hat h-h)$, the derivative $\langle\nabla^2F(y_\tau)(\hat h-h),f-\hat h\rangle$ of
$\langle\nabla F(y_\tau),f-\hat h\rangle$ in $\tau$ vanishes, since $\hat h-h\in S$, $f-\hat h\in C(y_\tau)$ and the Hessian is
symmetric. The pairing
$\langle\nabla F(\hat h)-\nabla F(h),f-\hat h\rangle$ is therefore zero.
\end{proof}

\begin{proof}[Proof of Proposition~\ref{prop:projection-commutator}]
The proof is polarization and a contraction argument. The product formula is the telescoping identity
$\|f_k\|=\prod_j(\|f_j\|/\|f_{j-1}\|)\,\|f_0\|$, each factor at most one because a projection contracts. For two
projections, $\|P_2P_1f\|^2=\langle P_1P_2P_1f,f\rangle$ and $\|P_1P_2f\|^2=\langle P_2P_1P_2f,f\rangle$. If $\beta=0$
then $P_2P_1$ is idempotent and self-adjoint, hence the orthogonal projection onto
$\operatorname{im}P_1\cap\operatorname{im}P_2$. Conversely, if $P_2P_1$ is an orthogonal projection it is self-adjoint, so
$P_2P_1=P_1P_2$ and the two norms agree. If the norms agree for every $f$, the self-adjoint operators $P_1P_2P_1$
and $P_2P_1P_2$ have equal quadratic forms, hence are equal by polarization. Call them $A$. Then
$AP_2P_1=P_1(P_2P_1P_2)P_1=P_1AP_1=A$. Then $X:=P_2P_1-A$ satisfies
$\|Xf\|^2=\|P_2P_1f\|^2-2\langle Af,P_2P_1f\rangle+\|Af\|^2=\|Af\|^2-\langle Af,f\rangle=\|P_1(P_2P_1f)\|^2-\|P_2P_1f\|^2\le0$,
since $P_1$ contracts. Therefore $P_2P_1=A$ is self-adjoint, and $P_2P_1=(P_2P_1)^{\top}=P_1P_2$. On the plane with
$P_1=\operatorname{diag}(1,0)$ and $P_2=\bigl(\begin{smallmatrix}c^2&cs\\cs&s^2\end{smallmatrix}\bigr)$,
$c=\cos\theta$, $s=\sin\theta$, the commutator is $\beta=\bigl(\begin{smallmatrix}0&-cs\\cs&0\end{smallmatrix}\bigr)$.
This $\beta$ scales every squared norm by $(cs)^2=(\tfrac12\sin2\theta)^2$.
\end{proof}

\begin{proof}[Proof of Proposition~\ref{prop:clean-decomposition-boundary}]
The proof coarsens the flag to length two. For clause (i) fix a finitely supported law of scalar targets. Take $d=1$ and the
flag $S_0=\mathbb R$, $S_1=0$ with $\hat p_0=a$ and $\hat p_1=y^\star$. The membership and first-order conditions hold, and the
telescoping reads $\E L(y,a)=\E L(y,y^\star)+L(y^\star,a)$. This is the clean bias--variance decomposition. Clause (ii) is the
contrapositive of clause (i). For clause (iii), a telescoping supplies the representation by definition and the clean
decomposition by clause (i). Conversely, let $L$ have a representation and the clean decomposition. For a law on
$\mathbb R^d$ take the centers coordinate by coordinate. Summing the clean decomposition over the coordinates gives
$\E L(y,\hat p_0)=\E L(y,y^\star)+L(y^\star,\hat p_0)$. The term $L(y^\star,\hat p_0)$ is the divergence of the representation, and it
telescopes along the flag by the induction of Theorem~\ref{thm:excess-risk-decomposition}(i) in the coordinates $g$. The
form with $g$ strictly increasing and $\varphi$ convex keeps the same coordinates in both directions.
\end{proof}

\subsection{Proofs for Section~\ref{sec:generalization}}

\begin{proof}[Proof of Corollary~\ref{cor:two-step-flag}]
The proof specializes Theorem~\ref{thm:threshold} to two rate values. With $k=2$ and $\varepsilon<\varepsilon_0$, the theorem gives the
steps $V_1=\Sigma_{\lambda_{\mathrm f}}$ and $V_2=\Sigma_b$ at the displayed completion times $\tau_1<\tau_2$. For
the plateau bound, apply Proposition~\ref{prop:energy-identity} to the block $A=\{\rho\}$ of the slow mode of largest weight.
In the solvable model $J_{\partial A}=0$ and $D_A(t)=2\lambda_{\mathrm s}e_\rho(t)\le2\lambda_{\mathrm s}b^{\mathrm s}_{\max}$.
Hence $\tau_2\ge(e_\rho(0)-e_\rho(\tau_2))/(2\lambda_{\mathrm s}b^{\mathrm s}_{\max})=(1-\varepsilon/b^{\mathrm s}_{\max})/(2\lambda_{\mathrm s})$,
since $e_\rho(\tau_2)=\varepsilon$. The last clause is the uniqueness of the HN flag as a chain of sets and the tolerance independence
below the threshold, Proposition~\ref{prop:hn-flag}(i) and Theorem~\ref{thm:threshold}, together with Proposition~\ref{prop:potential-invariance} for the
mirror potential.
\end{proof}

\begin{proof}[Proof of Corollary~\ref{cor:double-descent}(ii)--(iii)]
\emph{(ii)} For a completed mode, $R_\rho(t)-\sigma_\rho^2=b_\rho e^{-2\lambda_\rho t}-2\sigma_\rho^2e^{-\lambda_\rho t}+\sigma_\rho^2e^{-2\lambda_\rho t}$
is bounded in absolute value by $(b_\rho+2\sigma_\rho^2)e^{-\lambda_\rho t}$. For an unstarted mode,
$\lvert R_\rho(t)-b_\rho\rvert\le2b_\rho\lambda_\rho t+\sigma_\rho^2(\lambda_\rho t)^2$ from $1-e^{-2x}\le2x$ and
$(1-e^{-x})^2\le x^2$. Summing over the partition gives the stated tails. Each per-mode risk falls strictly before its optimal stop and rises strictly after it, so every minimizer lies in the
interval of the stops, where the continuous total risk has one. At a
minimizer $t$ the set $\{\rho:t^\ast_\rho\le t\}$ is thus nonempty. When every faster mode has the earlier stop it
contains, with each mode, every faster mode, so it lies between $V_{j-1}$ and $V_j$ for $\lambda^{(j)}$ its least
rate. For $\lambda_\rho\ge r\lambda_\sigma$ the condition on the signal-to-noise ratios gives
$t^\ast_\rho\le\log(1+s_{\max})/(r\lambda_\sigma)<\log(1+s_{\min})/\lambda_\sigma\le t^\ast_\sigma$, the order of the stops. For the
last sentence, apply the tails at the optimal stop of the active modes and at any other time, and use its optimality on the
active modes. \emph{(iii)} For $R=R_{\mathrm f}+R_{\mathrm s}$ with $b_{\mathrm f}=0$ and
$\sigma_{\mathrm s}=0$, the sign of $R'$ is read at three times. At $0$, $R'(0)=-2\lambda_{\mathrm s}b_{\mathrm s}<0$. At $e^{-\lambda_{\mathrm f}t}=\tfrac12$,
$R'\ge\lambda_{\mathrm f}\sigma_{\mathrm f}^2/2-2\lambda_{\mathrm s}b_{\mathrm s}>0$ under the first condition.
For every $t$, $R'\le2\lambda_{\mathrm f}\sigma_{\mathrm f}^2e^{-\lambda_{\mathrm f}t}-2\lambda_{\mathrm s}b_{\mathrm s}e^{-2\lambda_{\mathrm s}t}$,
which is negative for large $t$ when $\lambda_{\mathrm f}>2\lambda_{\mathrm s}$. When
$\lambda_{\mathrm f}\le2\lambda_{\mathrm s}$ and $e^{-\lambda_{\mathrm f}t}\le\tfrac12$,
$R'\ge(\lambda_{\mathrm f}\sigma_{\mathrm f}^2-2\lambda_{\mathrm s}b_{\mathrm s})e^{-\lambda_{\mathrm f}t}$,
positive by the first condition.
\end{proof}

\subsection{Proofs for Section~\ref{sec:multitask}}

\begin{proof}[Proof of Proposition~\ref{prop:curriculum-control}]
Clause (i) is work conservation and clause (ii) is a convexity argument with the level as multiplier. \emph{(i)} Along a schedule the product
$e_\rho e^{2X_\rho}$ is continuous with right derivative zero, hence constant, so
$e_\rho(t)=b_\rho e^{-2X_\rho(t)}$. Learning $\rho$ by $T$ therefore requires
$X_\rho(T)\ge\tfrac12\log(b_\rho/\varepsilon)=:L_\rho$. The sum $\sum_\rho X_\rho$ starts at zero and has right
derivative at most $B$, so $\sum_\rho L_\rho\le\sum_\rho X_\rho(T)\le BT$, which is the lower bound. If the schedule
serves no completed mode before $T$, the clipped energy $\min(e_\rho,\varepsilon)$ has right derivative zero and
keeps its initial value $\varepsilon$, so $e_\rho(T)=\varepsilon$ and $X_\rho(T)=L_\rho$ for every mode. If it also
saturates the budget before $T$, then $\sum_\rho X_\rho(T)=BT$ and $T=T_{\min}$. The proportional schedule has
$X_\rho(t)=BL_\rho t/\sum_\sigma L_\sigma$, so every energy is above $\varepsilon$ before $T_{\min}$ and equals
$\varepsilon$ at $T_{\min}$. In a serial schedule the service intervals, of lengths $L_\rho/B$, partition
$[0,T_{\min})$, a mode in service is above $\varepsilon$, and each mode ends its service at $\varepsilon$.
\emph{(ii)} The total $\sum_\rho\max(0,\log(b_\rho/\ell))$ is continuous and strictly decreasing in
$\ell\in(0,b_{\max}]$. For $w\ge0$ it vanishes at $b_{\max}$ and is at least $w$ at $b_{\max}e^{-w}$. The
intermediate value theorem therefore gives a level with total $w$, which is unique and strictly decreasing in $w$.
Let $\ell(t)$ be the level of the total $2Bt$ and $X^\ast_\rho(t)=\max(0,\tfrac12\log(b_\rho/\ell(t)))$, so that
$b_\rho e^{-2X^\ast_\rho(t)}=\min(b_\rho,\ell(t))$ and $\sum_\rho X^\ast_\rho(t)=Bt$. This profile minimizes
$\sum_\rho b_\rho e^{-2X_\rho}$ over the profiles with $X_\rho\ge0$ and $\sum_\rho X_\rho\le Bt$. Indeed $e^x\ge1+x$
gives $b_\rho e^{-2X_\rho}\ge b_\rho e^{-2X^\ast_\rho}\bigl(1-2(X_\rho-X^\ast_\rho)\bigr)$, and
$b_\rho e^{-2X^\ast_\rho}(X_\rho-X^\ast_\rho)\le\ell(t)(X_\rho-X^\ast_\rho)$, with equality for a mode at or above the
level and because $X^\ast_\rho=0$, $b_\rho\le\ell(t)$ and $X_\rho\ge0$ for the others. Summing over the modes and
using $\sum_\rho X_\rho\le Bt=\sum_\rho X^\ast_\rho(t)$ gives the claim. Since $\ell$ is decreasing, each
$X^\ast_\rho$ is nondecreasing, and since their sum is $Bt$, each grows by at most $B(t'-t)$ between $t$ and $t'$. The $X^\ast_\rho$ are therefore continuous. To the right of $t$, with $k$
modes at or above the level, the level is $\ell(t)e^{-2B(t'-t)/k}$ until it reaches the next weight. On that
interval $X^\ast_\rho$ is affine with slope $B/k$ for these $k$ modes and constant for the others. The right
derivatives are thus nonnegative with sum $B$, and the $X^\ast_\rho$ are the cumulative profiles of one schedule. It
serves the modes with $b_\rho\ge\ell(t)$, at equal rates, and these are the modes of largest residual energy
$\ell(t)$. The mode $\rho$ is served at $t$ if and only if $\ell(t)\le b_\rho$, that is, if and only if $2Bt$ is at
least the total of the level $b_\rho$. Its entry time is therefore
$(2B)^{-1}\sum_\sigma\max(0,\log(b_\sigma/b_\rho))$, which is strictly decreasing in $b_\rho$. The total of the level
$\varepsilon$ is $\sum_\rho\log(b_\rho/\varepsilon)=2BT_{\min}$, so $\ell(T_{\min})=\varepsilon$ and
$\ell(t)>\varepsilon$ before $T_{\min}$. A schedule has $X_\rho(t)\ge0$, because its rates are nonnegative, and
$\sum_\rho X_\rho(t)\le Bt$, so its summed residual energy at $t$ is at least $\sum_\rho\min(b_\rho,\ell(t))$.
\emph{(iii)} Below the threshold, Theorem~\ref{thm:threshold} orders the learning times of the free flow by rate,
and clause (ii) orders the entry times by weight. The free flow has the cumulative profiles $\lambda_\rho t$, of sum
at most $Bt$ when $B\ge\sum_\rho\lambda_\rho$, so the minimality of $X^\ast(t)$ applies to it and the regret is
nonnegative.
\end{proof}

\subsection{Proofs for Section~\ref{sec:optimizer}}

\begin{proof}[Proof of Corollary~\ref{cor:weight-decay}]
The proof is the ratio algebra of a uniform rate shift. A stationary point satisfies
$D^{-1}G_0(w-w^\ast)+\lambda_{\mathrm{wd}}w=0$, that is, $(G_0+\lambda_{\mathrm{wd}}D)w=G_0w^\ast$, the ridge target.
With $D$ and $G_0$ diagonal in the frozen frame, the residual $u=w-w_\infty$ obeys
$\dot u_\rho=-(\lambda_\rho/d_\rho+\lambda_{\mathrm{wd}})u_\rho$, the uniform shift. For $a>b>0$ the map
$x\mapsto(a+x)/(b+x)$ is strictly decreasing on $[0,\infty)$, since $(a+x')(b+x)-(a+x)(b+x')=(b-a)(x'-x)<0$ for
$x<x'$. It stays above $1$ and tends to $1$, because $(a+x)/(b+x)=1+(a-b)/(b+x)$. Hence every consecutive rate ratio
compresses strictly toward $1$. The shift keeps the order of the rates, hence the ranks of the rate values and every
step of the HN flag. A ratio $r'\ge1$ that separates the shifted rate values separates the rate values, because
$r'(u+x)\le v+x$ gives $r'u\le v$. Further,
$\log\varepsilon_0(r)=\log b_{\min}-\log(b_{\max}/b_{\min})/(r-1)$ is nondecreasing in $r$, strictly when
$b_{\min}<b_{\max}$, so a smaller separation gives a smaller threshold at fixed weights.
\end{proof}

\subsection{Proofs for Section~\ref{sec:phenomena}}

\begin{proof}[Proof of Proposition~\ref{prop:discrete-time}]
The proof is the closed form of the gradient-descent recursion. On a mode, gradient descent with step $\eta$ is
$u_{k+1}=(1-\eta\lambda_\rho)u_k$, so $e_\rho(k)=b_\rho(1-\eta\lambda_\rho)^{2k}$. For $\eta\lambda_\rho<1$ the
factor is positive and $(1-\eta\lambda_\rho)^{2k}=e^{-2\tilde\lambda_\rho\eta k}$ with
$\tilde\lambda_\rho=-\log(1-\eta\lambda_\rho)/\eta$. This $\tilde\lambda_\rho$ is at least $\lambda_\rho$ because $-\log(1-x)\ge x$,
tends to $\lambda_\rho$ as $\eta\downarrow0$, and is strictly increasing in $\lambda_\rho$ because $-\log(1-x)$ is. Since the steps of the HN flag are rate superlevel sets (Proposition~\ref{prop:hn-flag}(i)),
an increasing reparametrization of the rates leaves the flag unchanged and rescales the learning times, each by its
factor $\lambda_\rho/\tilde\lambda_\rho\le1$. The renormalized rates keep the separation: by Bernoulli's inequality $(1-x)^r\ge1-rx$ for $r\ge1$ and $0\le x<1$,
$\lambda_\rho\ge r\lambda_\sigma$ gives $1-\eta\lambda_\rho\le(1-\eta\lambda_\sigma)^r$, that is,
$\tilde\lambda_\rho\ge r\tilde\lambda_\sigma$. The threshold theorem
therefore applies to $(b,\tilde\lambda)$ at the threshold of $(b,\lambda)$. Its learned set, from the completion time of the
$j$-th factor until a slower mode is learned, is $V_j$. For
$\eta\lambda_{\max}\le1$ every factor lies in $[0,1)$, so the order is that of the rates. For
$1<\eta\lambda_\rho<2$ the factor $\lvert1-\eta\lambda_\rho\rvert$ increases with $\lambda_\rho$, so the transported
order can differ from the rate order. For $\eta\lambda_\rho>2$ it exceeds one, and the mode diverges.
\end{proof}

\section{Formalization}\label{app:formalization}\label{unit:formalization}

\runinhead{What is formalized.} Every theorem, proposition, lemma and corollary of
Sections~\ref{sec:setting}--\ref{sec:phenomena} and of Appendix~\ref{app:proofs} is a theorem of the Lean~4 library \texttt{RateFiltration}, built over Mathlib and the
vendored Harder--Narasimhan library of \citet{Yuan25}. That library formalizes the order-theoretic HN theory of
\citet{CJ23} and is included unmodified as its own package. The statements file \texttt{Paper.lean} restates each
labeled statement in the paper's order with the paper's hypotheses and proves it by unfolding to the library. The correspondence table below names the declaration
of every statement. Every checked proof follows the printed one.
Remarks left as prose have no row. The row of Prediction~\ref{pred:precursor} names side identities only. Its clauses
are empirical, and the library proves none of them. The phenomena ledger of \secref{sec:order} and the instance grid of
\secref{sec:phenomena} carry no rows of their own. Their cells name statements that have rows, except
Remark~\ref{rem:instances}, which is left as prose. The experiments are
outside the library.

\begin{sloppypar}
\runinhead{Axioms.} Every declaration of the library uses only the three axioms \leanaxiomset{}. The
library contains no \texttt{sorry}, no \texttt{axiom}, no \texttt{native\_decide} and no \texttt{unsafe} block. The
same checks are run on the vendored library. After the build, Lean's kernel checked every declaration of the
compiled library a second time, together with the vendored library and everything of Mathlib that they import. Every
hypothesis is a defining assumption of Sections~\ref{sec:setting}--\ref{sec:spectral}, a quantity read from the run or an earlier statement of the
paper.
The implicit-function selections, of a generalized
mean map and of the Bregman projections of a perturbed anchor, are derived from Mathlib's implicit function theorem. The global solution of a linear differential equation, which gives
Kato's transformation family, is proved in the library by the Dyson series. Cauchy interlacing, Weyl's inequality, Karamata's Tauberian converse,
Rockafellar's representation of cyclically monotone maps, the continuous differentiability of the cluster projections
and the positive square root of the Hessian metric with its derivative are proved in the library. The bound on the
damping factor of Remark~\ref{rem:abelian-converse} is certified from Euler's product for the Gamma function in exact
rational arithmetic. The scalar spectral measure of a vector for a bounded self-adjoint operator is
constructed there from Mathlib's continuous functional calculus. Every other classical result that a checked proof uses is
Mathlib's. The versions are
pinned: Lean \texttt{v4.33.1}, Mathlib at its release \texttt{v4.33.1} and the vendored library at its recorded
revision.

\runinhead{What is not checked.} One identity is checked in less generality than the paper uses it. The energy law of
\secref{sec:spectral} is proved in three cases, listed under the superlevel-flag theorem below. For an unbounded generator
it rests on the spectral theorem \citep{ReedSimon}, which Mathlib does not contain. No declaration of the library assumes
that theorem. Results that are cited and enter no proof are not checked either. Among them are the almost-sure spectral
suite of random-matrix theory, the drifted noncrossing law, Heskes's characterization in its hard direction and the bound
on the cluster projections after Theorem~\ref{thm:weyl}.
\end{sloppypar}

\runinhead{Non-vacuity.} The hypotheses of Theorem~\ref{thm:identification} are
satisfied at zero deviation, $\delta=0$, on two toy instances of the library, one with two modes and one with three
modes and a degenerate factor. The hypotheses on the spectral data and the budget are therefore satisfiable. The predicates of the clean-decomposition boundary have witnesses with the identity link (the square loss) and
with a nonidentity link (the cube-reparametrized square loss).

\subsection{Correspondence Table}

\providecommand{\leanfmtplain}[1]{\texttt{\detokenize{#1}}}
\providecommand{\phantomsection}{}
\begingroup\footnotesize\setlength{\tabcolsep}{3pt}
\begin{longtable}{@{}>{\raggedright\arraybackslash}p{0.47\linewidth}>{\raggedright\arraybackslash}p{0.51\linewidth}@{}}
\textbf{statement} & \textbf{declaration(s) in Paper.lean}\\\hline
\endfirsthead
\textbf{statement} & \textbf{declaration(s) in Paper.lean}\\\hline
\endhead
\ref{def:spectral-data}\phantomsection\label{lean:def:spectral-data} graded learning problem and spectral data & \leanfmtplain{spectral_data}\newline \leanfmtplain{spectral_data_finite}\\
\ref{def:fenchel-young-loss}\phantomsection\label{lean:def:fenchel-young-loss} Fenchel--Young loss, mean map, residual, Hessian metric and constants & \leanfmtplain{fenchel_young_loss}\newline \leanfmtplain{fenchel_young_loss_bregman}\newline \leanfmtplain{fenchel_young_loss_mean_map}\newline \leanfmtplain{fenchel_young_loss_zero_iff}\newline \leanfmtplain{fenchel_young_loss_residual}\newline \leanfmtplain{fenchel_young_loss_hessian}\\
\ref{def:mirror-flow}\phantomsection\label{lean:def:mirror-flow} mirror flow, preconditioner and the two conventions & \leanfmtplain{mirror_flow_preconditioner}\newline \leanfmtplain{mirror_flow_online_mirror_descent}\newline \leanfmtplain{mirror_flow_dual_averaging}\\
\ref{def:per-mode-mirror-potential}\phantomsection\label{lean:def:per-mode-mirror-potential} per-mode mirror potential and its constants & \leanfmtplain{per_mode_mirror_potential}\\
\ref{def:stability-function}\phantomsection\label{lean:def:stability-function} stability function, charge, weight, slope, phase and semistability & \leanfmtplain{stability_function_sum}\newline \leanfmtplain{stability_function_charge}\newline \leanfmtplain{stability_function_semistability}\\
\ref{rem:slope}\phantomsection\label{lean:rem:slope} slope order is rate order, and $Z$ is additive & \leanfmtplain{slope_between}\newline \leanfmtplain{slope_union_mediant}\\
\ref{def:hn}\phantomsection\label{lean:def:hn} Harder--Narasimhan filtration, its steps, factors and slices & \leanfmtplain{hn}\newline \leanfmtplain{hn_slice}\newline \leanfmtplain{hn_wall}\\
\ref{thm:hn}\phantomsection\label{lean:thm:hn} existence and uniqueness of the HN filtration, \citealpx{HN75,CJ23,HKKP23}{Ru97} & \leanfmtplain{hn_exists_unique}\newline \leanfmtplain{hn_mode_lattice}\newline \leanfmtplain{hn_general}\newline \leanfmtplain{hn_vendored_construction}\newline \leanfmtplain{hn_vendored_filtrations}\\
\ref{def:learned-filtration}\phantomsection\label{lean:def:learned-filtration} residual energies, the $\varepsilon$-learned filtration and the tolerance conventions & \leanfmtplain{learned_filtration_graded}\newline \leanfmtplain{learned_filtration_finite_support}\newline \leanfmtplain{learned_filtration_spectral}\newline \leanfmtplain{learned_filtration_spectral_projections}\newline \leanfmtplain{learned_filtration_spectral_finite_dimensional}\newline \leanfmtplain{learned_filtration_spectral_multiplication}\newline \leanfmtplain{learned_filtration_spectral_bounded}\newline \leanfmtplain{learned_filtration_spectral_total_weight}\\
\ref{def:solvable-model}\phantomsection\label{lean:def:solvable-model} the solvable model & \leanfmtplain{solvable_model}\newline \leanfmtplain{solvable_model_learned_sets}\\
\eqref{eq:solvable-model}\phantomsection\label{lean:eq:solvable-model} the display & \leanfmtplain{solvable_model_energy}\\
\ref{lem:solvable-model}\phantomsection\label{lean:lem:solvable-model} derivation of the solvable model & \leanfmtplain{solvable_model_derivation}\newline \leanfmtplain{solvable_model_derivation_graded}\\
\ref{rem:tolerance-regimes}\phantomsection\label{lean:rem:tolerance-regimes} the absolute convention against the cutoff rate & \leanfmtplain{tolerance_regimes}\\
\ref{prop:hn-flag}\phantomsection\label{lean:prop:hn-flag} the HN flag of the mode lattice & \leanfmtplain{hn_flag_i}\newline \leanfmtplain{hn_flag_i_flag}\newline \leanfmtplain{hn_flag_i_unique}\newline \leanfmtplain{hn_flag_ii}\\
\ref{def:polygon}\phantomsection\label{lean:def:polygon} flags of blocks, the polygon of a flag and the HN polygon & \leanfmtplain{polygon_flags}\newline \leanfmtplain{polygon_reached_flag}\newline \leanfmtplain{polygon_reached_flag_solvable}\newline \leanfmtplain{polygon_flag_polygon}\newline \leanfmtplain{polygon_hn_polygon}\\
\ref{prop:polygon}\phantomsection\label{lean:prop:polygon} the HN polygon dominates every flag polygon & \leanfmtplain{polygon_cut_inequality}\newline \leanfmtplain{polygon_cut_equality}\newline \leanfmtplain{polygon_charge_domination}\newline \leanfmtplain{polygon_hn_polygon_formula}\newline \leanfmtplain{polygon_flag_domination}\newline \leanfmtplain{polygon_on_iff}\newline \leanfmtplain{polygon_eq_iff_refines}\newline \leanfmtplain{polygon_breakpoints}\\
\ref{rem:countable-support}\phantomsection\label{lean:rem:countable-support} countable support & \leanfmtplain{countable_support}\newline \leanfmtplain{countable_support_truncation}\\
\ref{thm:threshold}\phantomsection\label{lean:thm:threshold} the threshold theorem & \leanfmtplain{threshold}\newline \leanfmtplain{threshold_sharp}\\
\ref{prop:reachability}\phantomsection\label{lean:prop:reachability} reachability criterion & \leanfmtplain{reachability_if}\newline \leanfmtplain{reachability_only_if}\newline \leanfmtplain{reachability_uniform_iff}\newline \leanfmtplain{reachability_uniform_range}\newline \leanfmtplain{reachability_uniform_if}\newline \leanfmtplain{reachability_slice_lighter_first}\newline \leanfmtplain{reachability_slice_split}\newline \leanfmtplain{reachability_fixed_profile}\newline \leanfmtplain{reachability_some_profile}\newline \leanfmtplain{reachability_finest}\newline \leanfmtplain{reachability_no_common_tolerance}\\
\ref{prop:potential-invariance}\phantomsection\label{lean:prop:potential-invariance} the rate flag under per-mode potentials & \leanfmtplain{potential_invariance}\newline \leanfmtplain{potential_invariance_threshold}\newline \leanfmtplain{potential_invariance_factorization}\\
\ref{prop:commuting}\phantomsection\label{lean:prop:commuting} nonseparable potentials with commuting Hessian & \leanfmtplain{commuting}\newline \leanfmtplain{commuting_envelopes}\newline \leanfmtplain{commuting_radial}\newline \leanfmtplain{commuting_blockwise_radial}\newline \leanfmtplain{commuting_sharp}\newline \leanfmtplain{commuting_sharp_instance}\\
\ref{prop:quadratic-criterion}\phantomsection\label{lean:prop:quadratic-criterion} the two-mode quadratic criterion & \leanfmtplain{quadratic_criterion}\newline \leanfmtplain{quadratic_criterion_learning_times}\newline \leanfmtplain{quadratic_criterion_vanishing_amplitude}\\
\ref{lem:sign}\phantomsection\label{lean:lem:sign} sign descent & \leanfmtplain{sign_descent}\\
\ref{cor:weight-flag}\phantomsection\label{lean:cor:weight-flag} sign descent reaches the weight flag & \leanfmtplain{weight_flag}\newline \leanfmtplain{weight_flag_sharp_condition}\\
\ref{rem:sign-data}\phantomsection\label{lean:rem:sign-data} sign descent as a flow of its own data & \leanfmtplain{sign_data}\\
\ref{rem:polygon}\phantomsection\label{lean:rem:polygon} the polygon of the learned filtration & \leanfmtplain{polygon_reached_below_threshold}\newline \leanfmtplain{polygon_reached_any_tolerance}\newline \leanfmtplain{polygon_weight_flag_gap}\newline \leanfmtplain{polygon_weight_flag_gap_sign_descent}\newline \leanfmtplain{polygon_weight_flag_refines}\newline \leanfmtplain{polygon_weight_flag_refines_sign_descent}\\
\ref{def:morphism}\phantomsection\label{lean:def:morphism} morphisms & \leanfmtplain{morphism}\\
\ref{prop:functoriality}\phantomsection\label{lean:prop:functoriality} functoriality & \leanfmtplain{functoriality}\\
\ref{thm:weyl}\phantomsection\label{lean:thm:weyl} persistence within the Weyl radius & \leanfmtplain{weyl_clusters}\newline \leanfmtplain{weyl_order}\newline \leanfmtplain{weyl_same_steps}\newline \leanfmtplain{weyl_threshold_continuous}\newline \leanfmtplain{weyl_threshold_ratio}\newline \leanfmtplain{weyl_positivity_needed}\newline \leanfmtplain{weyl_split_cluster}\newline \leanfmtplain{weyl_split_cluster_weights}\newline \leanfmtplain{weyl_split_cluster_threshold}\newline \leanfmtplain{weyl_vanishing_weight}\newline \leanfmtplain{weyl_vanishing_weight_threshold}\\
\ref{prop:eigenvector-bound}\phantomsection\label{lean:prop:eigenvector-bound} the eigenvector bound & \leanfmtplain{eigenvector_bound}\\
\ref{rem:degenerate-rates}\phantomsection\label{lean:rem:degenerate-rates} degenerate rates and the conserved in-block ratios & \leanfmtplain{degenerate_rates_near_degenerate_limit}\newline \leanfmtplain{degenerate_rates_semistable}\newline \leanfmtplain{degenerate_rates_conserved_ratio}\newline \leanfmtplain{degenerate_rates_toy}\newline \leanfmtplain{degenerate_rates_slice_weight}\newline \leanfmtplain{degenerate_rates_rotation_toy}\newline \leanfmtplain{degenerate_rates_threshold_toy}\\
\ref{rem:jordan-holder}\phantomsection\label{lean:rem:jordan-holder} what refines a degenerate factor is Jordan--H\"older & \leanfmtplain{jordan_holder_refinement}\newline \leanfmtplain{jordan_holder_length}\newline \leanfmtplain{jordan_holder_toy}\newline \leanfmtplain{jordan_holder_covers}\newline \leanfmtplain{jordan_holder_factors}\newline \leanfmtplain{jordan_holder_optimizer}\newline \leanfmtplain{jordan_holder_sign_descent}\newline \leanfmtplain{jordan_holder_gradient_flow_split}\\
\ref{prop:energy}\phantomsection\label{lean:prop:energy} the HN partition is the coarsest energy maximizer, and the Oseledets characterization & \leanfmtplain{energy_maximizer}\newline \leanfmtplain{energy_bridgeland_mass}\newline \leanfmtplain{energy_oseledets}\\
\ref{thm:superlevel-flag}\phantomsection\label{lean:thm:superlevel-flag} the superlevel-flag theorem & \leanfmtplain{superlevel_flag}\newline \leanfmtplain{superlevel_flag_finite_dimensional}\newline \leanfmtplain{superlevel_flag_multiplication}\newline \leanfmtplain{superlevel_flag_bounded}\newline \leanfmtplain{superlevel_flag_atomic_limit}\newline \leanfmtplain{superlevel_flag_hereditary_necessary}\\
\ref{rem:spectral-naturality}\phantomsection\label{lean:rem:spectral-naturality} naturality of the spectral energy & \leanfmtplain{spectral_naturality}\newline \leanfmtplain{spectral_naturality_morphism}\\
\ref{cor:scaling}\phantomsection\label{lean:cor:scaling} the scaling exponent is the bottom weight exponent & \leanfmtplain{scaling}\\
\ref{prop:finite-window-abelian-bound}\phantomsection\label{lean:prop:finite-window-abelian-bound} the finite-window Abelian bound & \leanfmtplain{finite_window_abelian_bound}\newline \leanfmtplain{finite_window_abelian_bound_log}\\
\ref{rem:abelian-converse}\phantomsection\label{lean:rem:abelian-converse} the converse cannot be finite-window & \leanfmtplain{abelian_converse_damping}\newline \leanfmtplain{abelian_converse}\\
\ref{thm:residual-law}\phantomsection\label{lean:thm:residual-law} the residual law & \leanfmtplain{residual_law}\newline \leanfmtplain{residual_law_dual_averaging}\newline \leanfmtplain{residual_law_gram_psd}\newline \leanfmtplain{residual_law_fenchel_young_loss}\\
\ref{prop:square-loss-instance}\phantomsection\label{lean:prop:square-loss-instance} the square-loss instance & \leanfmtplain{square_loss_instance}\\
\ref{prop:duhamel}\phantomsection\label{lean:prop:duhamel} contraction and the Duhamel deviation & \leanfmtplain{duhamel_contraction_and_deviation}\newline \leanfmtplain{duhamel_block_tracking}\newline \leanfmtplain{duhamel_formula}\newline \leanfmtplain{duhamel_propagator_comparison}\\
\ref{prop:energy-identity}\phantomsection\label{lean:prop:energy-identity} the energy identity & \leanfmtplain{energy_identity}\newline \leanfmtplain{energy_identity_dissipation_and_plateau}\\
\ref{prop:stacked}\phantomsection\label{lean:prop:stacked} the stacked multi-task law & \leanfmtplain{stacked_multitask_law}\newline \leanfmtplain{stacked_multitask_rescaling}\\
\ref{lem:compressed-law}\phantomsection\label{lean:lem:compressed-law} the compressed law & \leanfmtplain{compressed_law}\\
\ref{lem:per-sample-confinement}\phantomsection\label{lean:lem:per-sample-confinement} per-sample confinement & \leanfmtplain{per_sample_confinement_law}\newline \leanfmtplain{per_sample_confinement_block_diagonal}\newline \leanfmtplain{per_sample_confinement_probability_floor}\newline \leanfmtplain{per_sample_confinement_probability_floor_of_law}\newline \leanfmtplain{per_sample_confinement_smoothed_target}\\
\ref{lem:cross-entropy-constants}\phantomsection\label{lean:lem:cross-entropy-constants} the cross-entropy constants & \leanfmtplain{cross_entropy_constants_smoothness}\newline \leanfmtplain{cross_entropy_constants_smoothing_floor}\newline \leanfmtplain{cross_entropy_constants}\\
\ref{prop:adaptive-preconditioner}\phantomsection\label{lean:prop:adaptive-preconditioner} adaptive preconditioners & \leanfmtplain{adaptive_preconditioner_time_varying}\newline \leanfmtplain{adaptive_preconditioner_time_varying_dual_averaging}\newline \leanfmtplain{adaptive_preconditioner_drift_defect}\newline \leanfmtplain{adaptive_preconditioner_condition_number}\newline \leanfmtplain{adaptive_preconditioner_regimes}\newline \leanfmtplain{adaptive_preconditioner_edge_of_stability}\newline \leanfmtplain{adaptive_preconditioner_square_loss}\\
\ref{lem:symmetrization}\phantomsection\label{lean:lem:symmetrization} symmetrization & \leanfmtplain{symmetrization}\newline \leanfmtplain{symmetrization_energy_transfer}\newline \leanfmtplain{symmetrization_with_defect}\newline \leanfmtplain{symmetrization_monotonicity_term_bound}\newline \leanfmtplain{symmetrization_sqrt_unique}\\
\ref{rem:metric-drift}\phantomsection\label{lean:rem:metric-drift} the metric-drift bound & \leanfmtplain{metric_drift_bound}\newline \leanfmtplain{metric_drift_sqrt_derivative}\\
\ref{lem:kato}\phantomsection\label{lean:lem:kato} Kato's transformation function & \leanfmtplain{kato}\newline \leanfmtplain{kato_frame_law}\newline \leanfmtplain{kato_frame_conjugation}\newline \leanfmtplain{kato_two_branch_formula}\newline \leanfmtplain{kato_two_branch_generator}\newline \leanfmtplain{kato_grading_extension}\newline \leanfmtplain{kato_on_run}\\
\ref{lem:defect-decomposition}\phantomsection\label{lean:lem:defect-decomposition} the defect decomposition & \leanfmtplain{defect_decomposition}\newline \leanfmtplain{defect_decomposition_unique}\newline \leanfmtplain{defect_decomposition_orthogonal_summands}\newline \leanfmtplain{defect_decomposition_orthogonal}\newline \leanfmtplain{defect_decomposition_contractions}\\
\ref{thm:defect-budget}\phantomsection\label{lean:thm:defect-budget} the defect budget theorem & \leanfmtplain{defect_budget}\newline \leanfmtplain{defect_budget_profile}\newline \leanfmtplain{defect_budget_integral}\newline \leanfmtplain{defect_budget_of_run}\newline \leanfmtplain{defect_budget_grading_on_run}\\
\ref{prop:order-preservation}\phantomsection\label{lean:prop:order-preservation} budget implies order & \leanfmtplain{order_preservation_budget}\newline \leanfmtplain{order_preservation}\newline \leanfmtplain{order_preservation_constant}\newline \leanfmtplain{order_preservation_sharp}\newline \leanfmtplain{order_preservation_sharp_root}\\
\ref{lem:one-sided-budget}\phantomsection\label{lean:lem:one-sided-budget} the one-sided bounds & \leanfmtplain{one_sided_budget}\newline \leanfmtplain{one_sided_budget_slips}\newline \leanfmtplain{one_sided_budget_point_window}\newline \leanfmtplain{one_sided_budget_edges_extreme_eigenvalues}\newline \leanfmtplain{one_sided_budget_edges_weyl}\newline \leanfmtplain{one_sided_budget_slips_le_motion}\newline \leanfmtplain{one_sided_budget_slips_point_window}\newline \leanfmtplain{one_sided_budget_edges}\\
\ref{prop:prefix}\phantomsection\label{lean:prop:prefix} the prefix certificate & \leanfmtplain{prefix_certificate}\newline \leanfmtplain{prefix_certificate_last}\newline \leanfmtplain{prefix_certificate_constant}\newline \leanfmtplain{prefix_certificate_constant_symmetric}\newline \leanfmtplain{prefix_certificate_ray_form}\newline \leanfmtplain{prefix_certificate_ray_root}\newline \leanfmtplain{prefix_certified_clause}\newline \leanfmtplain{prefix_certified_clause_of_star}\newline \leanfmtplain{prefix_certified_clause_of_budget}\newline \leanfmtplain{prefix_certified_clause_point}\newline \leanfmtplain{prefix_certified_clause_point_windows}\newline \leanfmtplain{prefix_local_threshold_first_entry}\\
\ref{thm:identification}\phantomsection\label{lean:thm:identification} the identification theorem & \leanfmtplain{identification}\newline \leanfmtplain{identification_of_deviation_bound}\newline \leanfmtplain{identification_symmetrized_law}\newline \leanfmtplain{identification_prefix_case}\newline \leanfmtplain{identification_prefix_symmetrized_law}\newline \leanfmtplain{identification_reaches_hn_flag}\newline \leanfmtplain{identification_toy_run_learned}\newline \leanfmtplain{identification_toy_two_modes}\newline \leanfmtplain{identification_toy_degenerate}\newline \leanfmtplain{identification_toy_run}\\
\ref{rem:prefix}\phantomsection\label{lean:rem:prefix} relation to Proposition~\ref{prop:order-preservation} and Theorem~\ref{thm:identification} & \leanfmtplain{prefix_printed_certificate}\newline \leanfmtplain{prefix_star_local}\newline \leanfmtplain{prefix_local_data}\newline \leanfmtplain{prefix_local_threshold_remainder}\newline \leanfmtplain{prefix_inside_deviation}\newline \leanfmtplain{prefix_inblock_half_spread}\newline \leanfmtplain{prefix_inblock_spread_edge}\newline \leanfmtplain{prefix_of_global_budget}\\
\ref{prop:modulation}\phantomsection\label{lean:prop:modulation} modulation on a fixed grading reparametrizes the learning times & \leanfmtplain{modulation}\newline \leanfmtplain{modulation_energy}\newline \leanfmtplain{modulation_root_unique}\newline \leanfmtplain{modulation_order_survives}\newline \leanfmtplain{modulation_learnedFiltration_reaches}\newline \leanfmtplain{modulation_decoupling}\\
\ref{prop:modulated-selection}\phantomsection\label{lean:prop:modulated-selection} selection under modulation & \leanfmtplain{modulated_selection_root}\newline \leanfmtplain{modulated_selection_order}\newline \leanfmtplain{modulated_selection_pointwise_ratio}\newline \leanfmtplain{modulated_selection_transient_inversion}\newline \leanfmtplain{modulated_selection_averaged_time}\newline \leanfmtplain{modulated_selection_filtration}\newline \leanfmtplain{modulated_selection_reaches}\\
\ref{lem:two-level-core}\phantomsection\label{lean:lem:two-level-core} the two-level core and the crossing quantum & \leanfmtplain{two_level_core_roots}\newline \leanfmtplain{two_level_core_weighted}\newline \leanfmtplain{two_level_core_leakage}\newline \leanfmtplain{two_level_core_quantum}\newline \leanfmtplain{two_level_core_order_preserved}\newline \leanfmtplain{two_level_core_completed_swap}\\
\ref{lem:rotation-band}\phantomsection\label{lean:lem:rotation-band} the rotation band (pathwise) & \leanfmtplain{rotation_band_deviation}\newline \leanfmtplain{rotation_band_fixed_frame}\newline \leanfmtplain{rotation_band}\newline \leanfmtplain{rotation_band_sharp}\newline \leanfmtplain{rotation_band_almost_sure}\\
\ref{lem:concatenation}\phantomsection\label{lean:lem:concatenation} concatenation and interlacing & \leanfmtplain{concatenation_mismatch}\newline \leanfmtplain{concatenation_learnedSet}\newline \leanfmtplain{concatenation_interlacing}\newline \leanfmtplain{concatenation_order_changes}\\
\ref{lem:spectral-cluster}\phantomsection\label{lean:lem:spectral-cluster} spectral clusters along the flow & \leanfmtplain{spectral_cluster_kato}\newline \leanfmtplain{spectral_cluster}\newline \leanfmtplain{spectral_cluster_of_flow}\newline \leanfmtplain{spectral_cluster_kato_on_run}\\
\ref{lem:momentum}\phantomsection\label{lean:lem:momentum} momentum & \leanfmtplain{momentum_mode_reduction}\newline \leanfmtplain{momentum_critical_damping}\newline \leanfmtplain{momentum_underdamped_envelope}\newline \leanfmtplain{momentum_pencil}\newline \leanfmtplain{momentum_lyapunov_rate}\newline \leanfmtplain{momentum_lift_norm}\newline \leanfmtplain{momentum_lyapunov_form}\newline \leanfmtplain{momentum_perturbation_defect}\newline \leanfmtplain{momentum_form_dissipative}\\
\ref{prop:invariant-splitting}\phantomsection\label{lean:prop:invariant-splitting} invariant splitting & \leanfmtplain{invariant_splitting}\newline \leanfmtplain{invariant_splitting_algebra}\\
\ref{thm:two-scale-flow}\phantomsection\label{lean:thm:two-scale-flow} rate perturbation within the margin & \leanfmtplain{two_scale_flow}\newline \leanfmtplain{two_scale_flow_cluster}\\
\ref{thm:excess-risk-decomposition}\phantomsection\label{lean:thm:excess-risk-decomposition} the excess-risk decomposition & \leanfmtplain{excess_risk_decomposition}\newline \leanfmtplain{excess_risk_decomposition_exists}\newline \leanfmtplain{excess_risk_decomposition_flag}\newline \leanfmtplain{excess_risk_decomposition_is_divergence}\newline \leanfmtplain{excess_risk_decomposition_orientation}\newline \leanfmtplain{excess_risk_decomposition_within_kappa}\newline \leanfmtplain{excess_risk_decomposition_kernel_defect_identity}\newline \leanfmtplain{excess_risk_decomposition_kernel_invariance}\newline \leanfmtplain{excess_risk_decomposition_kernel_necessity}\newline \leanfmtplain{excess_risk_decomposition_stationary_curve}\newline \leanfmtplain{excess_risk_decomposition_kernel_square_loss}\\
\ref{lem:bregman-pythagoras}\phantomsection\label{lean:lem:bregman-pythagoras} the affine Bregman Pythagorean identity and nested consistency & \leanfmtplain{bregman_pythagoras}\newline \leanfmtplain{bregman_pythagoras_projection}\\
\ref{rem:cells}\phantomsection\label{lean:rem:cells} worked cells & \leanfmtplain{cells_separable}\\
\ref{def:coupling}\phantomsection\label{lean:def:coupling} learned block and coupling data & \leanfmtplain{coupling_data}\newline \leanfmtplain{coupling_noise_response}\newline \leanfmtplain{coupling_population_frame}\newline \leanfmtplain{coupling_toy}\\
\ref{prop:support-complementarity}\phantomsection\label{lean:prop:support-complementarity} support complementarity & \leanfmtplain{support_complementarity}\\
\ref{prop:projection-commutator}\phantomsection\label{lean:prop:projection-commutator} the alignment chain and the projection commutator & \leanfmtplain{projection_commutator_chain}\newline \leanfmtplain{projection_commutator_obstruction}\newline \leanfmtplain{projection_commutator_constant}\newline \leanfmtplain{projection_commutator_norm}\newline \leanfmtplain{projection_commutator_order_defect}\\
\ref{prop:clean-decomposition-boundary}\phantomsection\label{lean:prop:clean-decomposition-boundary} the clean-decomposition boundary and the coarsening lemma & \leanfmtplain{clean_decomposition_boundary}\newline \leanfmtplain{clean_decomposition_boundary_square_loss}\newline \leanfmtplain{clean_decomposition_boundary_easy_direction}\newline \leanfmtplain{clean_decomposition_boundary_ensembles}\newline \leanfmtplain{clean_decomposition_boundary_telescoping}\\
\ref{rem:matching}\phantomsection\label{lean:rem:matching} matching losses inside the boundary & \leanfmtplain{matching_g_bregman}\newline \leanfmtplain{matching_loss_post_link}\newline \leanfmtplain{matching_cube_witness}\newline \leanfmtplain{matching_mean_map}\\
\ref{rem:robust}\phantomsection\label{lean:rem:robust} robust losses outside the boundary & \leanfmtplain{robust}\\
\ref{rem:learned-weight}\phantomsection\label{lean:rem:learned-weight} plateaus are gaps, steps are atoms & \leanfmtplain{learned_weight}\newline \leanfmtplain{learned_weight_readouts}\\
\ref{cor:two-step-flag}\phantomsection\label{lean:cor:two-step-flag} the two-step flag & \leanfmtplain{two_step_flag}\newline \leanfmtplain{two_step_flag_mirror}\newline \leanfmtplain{two_step_flag_plateau_bound}\\
\ref{cor:double-descent}\phantomsection\label{lean:cor:double-descent} epoch-wise double descent, prefix localization and the shape dichotomy & \leanfmtplain{double_descent_mode_risk}\newline \leanfmtplain{double_descent_stop}\newline \leanfmtplain{double_descent_prefix_localization}\newline \leanfmtplain{double_descent_optimal_stop}\newline \leanfmtplain{double_descent_window}\newline \leanfmtplain{double_descent_shape}\newline \leanfmtplain{double_descent_mode_risk_expectation}\\
\ref{rem:example-level-order}\phantomsection\label{lean:rem:example-level-order} the example-level order & \leanfmtplain{example_level_order}\\
\ref{cor:interference}\phantomsection\label{lean:cor:interference} the union of two semistable blocks & \leanfmtplain{interference}\\
\ref{cor:transfer}\phantomsection\label{lean:cor:transfer} transfer as restriction & \leanfmtplain{transfer_restriction}\newline \leanfmtplain{transfer_head_start}\\
\ref{prop:curriculum-control}\phantomsection\label{lean:prop:curriculum-control} curriculum control: the sampler as an argument & \leanfmtplain{curriculum_control_makespan}\newline \leanfmtplain{curriculum_control_makespan_reached}\newline \leanfmtplain{curriculum_control_water_filling}\newline \leanfmtplain{curriculum_control_free_versus_controlled}\\
\ref{cor:weight-decay}\phantomsection\label{lean:cor:weight-decay} weight decay as a uniform shift & \leanfmtplain{weight_decay}\\
\ref{cor:plateau-shortening}\phantomsection\label{lean:cor:plateau-shortening} plateau shortening under decay & \leanfmtplain{plateau_shortening}\\
\ref{rem:reach}\phantomsection\label{lean:rem:reach} reach: schedules, soft targets, encodings & \leanfmtplain{reach_scalar_schedule}\newline \leanfmtplain{reach_soft_targets}\\
\ref{rem:oblique}\phantomsection\label{lean:rem:oblique} oblique gradings & \leanfmtplain{oblique}\newline \leanfmtplain{oblique_inner_product}\\
\ref{prop:discrete-time}\phantomsection\label{lean:prop:discrete-time} discrete time: the exact renormalization & \leanfmtplain{discrete_time_renormalization}\newline \leanfmtplain{discrete_time_order_preserved}\newline \leanfmtplain{discrete_time_order_reversed}\newline \leanfmtplain{discrete_time_hn_transport}\newline \leanfmtplain{discrete_time_reaches_hnStep}\newline \leanfmtplain{discrete_time_plateau_step}\\
\ref{pred:precursor}\phantomsection\label{lean:pred:precursor} the precursor (side identities only) & \leanfmtplain{precursor_constant}\newline \leanfmtplain{precursor_principal_angles}\newline \leanfmtplain{precursor_rate_estimator}\newline \leanfmtplain{precursor_solvable_model}\\
\ref{lem:angle}\phantomsection\label{lean:lem:angle} angle lemma & \leanfmtplain{angle}\\
\ref{prop:ladder}\phantomsection\label{lean:prop:ladder} the hypothesis ladder for generalized couplings & \leanfmtplain{ladder_mean_map}\newline \leanfmtplain{ladder_affine_generator}\newline \leanfmtplain{ladder_rockafellar}\newline \leanfmtplain{ladder_monotone_split}\newline \leanfmtplain{ladder_monotone_class}\newline \leanfmtplain{ladder_monotonicity_term}\newline \leanfmtplain{ladder_transient_expansion}\\
\end{longtable}
\endgroup

\subsection{The Main Results}

\runinhead{The superlevel-flag theorem (\leanid{thm:superlevel-flag}).} Relative learnedness is defined through the energy integral
$\int_Be^{-2\lambda t}\,d\nu$. The identity $\|E(B)u(t)\|^2=\int_Be^{-2\lambda t}\,d\nu$ is proved in three cases: a
symmetric generator on a finite-dimensional space, with its spectral projections, a multiplication operator on
$L^2(\mu)$, and a bounded self-adjoint generator on a complex Hilbert space, where $\|E(B)x\|^2$ is the scalar
spectral measure of the vector $x$. The identity is not proved for an unbounded generator. There the energy law is the cited spectral theorem in
multiplication form \citep{ReedSimon}, which the library does not contain. The atomic limit and the two-atom example for the hereditary quantifier are
separate declarations of the row.

\runinhead{The residual law (\leanid{thm:residual-law}).} The formal statement starts from the training rule: the mirror-flow relation on the empirical risk
$\tfrac1N\sum_iL_\Omega(f_w(x_i);y_i)$, with the Hessian of the mirror potential at the current parameters. The
Fenchel--Young gradient identity $\nabla_fL_\Omega=v$, the chain rule through the risk and the inversion of the
metric are steps of the checked proof. The conjugate $\Omega^\ast$ enters as a differentiable function whose
gradient is the mean map. The online-mirror-descent convention is the statement. The forcing term of the
dual-averaging convention and the positive semidefiniteness of the preconditioned kernel are separate declarations
of the row.

\runinhead{The defect budget theorem (\leanid{thm:defect-budget}).} The formal statement starts from the symmetrized law and is the printed display. The five printed defect integrals,
the forcing integral and the integrated rate are primitives of bounds on the operator norms. The operator with no
sign structure, the metric drift plus the monotonicity term of a monotone mean map, is bounded by the sum of the two
integrands. Both integrals therefore appear in the exponent of
the envelope. The envelope $\mathcal Z$ is a conclusion, and no trajectory bound is assumed. Kato's transformation
family (Lemma~\ref{lem:kato}) is constructed in the checked proof, and the law is written in its frame. The forms with
the defect total, with the integrals written out for continuous data, along a run of the mirror flow, and for a
grading given on $[0,T]$ alone, extended to the line, are separate declarations of the row.

\runinhead{The identification theorem (\leanid{thm:identification}).} The formal statement starts from a run of the mirror flow
under the hypotheses of the residual law. The residual law, the symmetrization, Kato's frame and the defect budget theorem are
steps of the checked proof, and the trajectory envelope is derived. The forms that start from the symmetrized law are
separate declarations of the row. The two budgets are separate declarations of the row. The
declaration of the global budget proves both conclusions at every rate value. The declaration of the prefix budget
proves the conclusion on the run's amplitudes at the completion time $\tau_j^-$. The two toy instances are
declarations of the row as well.

\runinhead{The excess-risk decomposition (\leanid{thm:excess-risk-decomposition}).} The formal statement quantifies over all points satisfying the
first-order conditions, as the printed one does. The existence and the uniqueness of the Bregman projections, on a
finite-dimensional space under the quadratic lower bound, are a separate declaration of the row. The potential and its gradient are abstract (no convexity is needed for the identity).
The orientation bound and the kernel-invariance criterion are separate declarations of the row.

\section{Experiment Record}\label{app:record}\label{unit:record}
Table~\ref{tab:experiments} lists each experiment with the statements it tests, its criterion, seeds,
outcome, checks and slack.

{\footnotesize\setlength{\tabcolsep}{3pt}\setlength{\LTcapwidth}{\textwidth}
\begin{longtable}{@{}>{\raggedright\arraybackslash}p{0.053\textwidth}>{\raggedright\arraybackslash}p{0.125\textwidth}>{\raggedright\arraybackslash}p{0.304\textwidth}>{\raggedright\arraybackslash}p{0.08\textwidth}>{\raggedright\arraybackslash}p{0.155\textwidth}>{\raggedright\arraybackslash}p{0.108\textwidth}>{\raggedright\arraybackslash}p{0.091\textwidth}@{}}
\caption{The experiments: the statements tested, the criterion, the seeds, the outcome, the counts of checks and the slack.}\label{tab:experiments}\\
\toprule
ID & Tests & Criterion & Seeds & Outcome & Checks & Slack\\
\midrule
\endfirsthead
\toprule
ID & Tests & Criterion & Seeds & Outcome & Checks & Slack\\
\midrule
\endhead
\bottomrule
\endfoot
EV1\label{exp:EV1} & Thm.~\ref{thm:threshold}\newline Prop.~\ref{prop:reachability}\newline Prop.~\ref{prop:potential-invariance} & EV1: the slice completion times are in the HN order in 20/20 draws at every swept tolerance below the threshold (Thm.~\ref{thm:threshold}, Wilson lower bound $>0.83$). EV1b: the learning times under the quadratic and the entropic potential match Prop.~\ref{prop:potential-invariance} to $10^{-3}$. & 1\newline 20~draws\newline b:~10 & \mbox{PASS} & 7/0/0 & \mbox{$\times1.01$}\\\addlinespace[3pt]
EV2\label{exp:EV2} & Thm.~\ref{thm:residual-law}\newline Lemma~\ref{lem:cross-entropy-constants}\newline Lemma~\ref{lem:per-sample-confinement}\newline Def.~\ref{def:fenchel-young-loss} & EV2: the identity residual of Thm.~\ref{thm:residual-law} is below $10^{-3}$, and $\min_c p_c\ge p_\star(q)$ for $q\in\{0.02,0.05,0.1,0.2\}$ (Lemma~\ref{lem:cross-entropy-constants}) and stays above the per-sample floor of Lemma~\ref{lem:per-sample-confinement}. EV2b: the sharpness does not rise with the condition number $\kappa(q)$. & 10\newline b:~5 & \mbox{PASS} & 16/0/9 & \mbox{$\times1.31$}\\\addlinespace[3pt]
EV3\label{exp:EV3} & Cor.~\ref{cor:weight-decay}\newline Prop.~\ref{prop:potential-invariance} & The fixed-$D$ flow matches the fixed point $(G_0+\lambda_{\mathrm{wd}}D)^{-1}G_0w^\ast$, the uniform rate shift $+\lambda_{\mathrm{wd}}$ and the compression of the rate ratios with no reordering, all to $10^{-3}$ (Cor.~\ref{cor:weight-decay}), and the two swap checks of Prop.~\ref{prop:potential-invariance} hold on the data of EV1. & 10 & \mbox{PASS} & 8/0/0 & \mbox{$\times6.2\cdot10^{2}$}\\\addlinespace[3pt]
EV4\label{exp:EV4} & Thm.~\ref{thm:defect-budget}\newline Prop.~\ref{prop:order-preservation}\newline Prop.~\ref{prop:modulation}\newline Lemma~\ref{lem:two-level-core}\newline Lemma~\ref{lem:rotation-band}\newline Lemma~\ref{lem:momentum} & EV4a: each amplitude stays within $\delta(t)$ of its frozen exponential (Thm.~\ref{thm:defect-budget}), and the learned filtration is preserved where the budget holds (Prop.~\ref{prop:order-preservation}, Prop.~\ref{prop:modulation}). EV4b: the co-rotating eigenvalues follow Lemma~\ref{lem:two-level-core} to $10^{-3}$, and a completed swap adds $\pi/2$. EV4c: on a randomly rotating frame the order flips no more often than the closed-form bound on the rotation angle allows. EV4d: under momentum the decay rates match their closed form to $10^{-3}$. & a:~10\newline b:~20\newline c:~1\newline d:~10 & \mbox{PASS} & 20/0/0 & \mbox{$\times1.00$}\\\addlinespace[3pt]
EV5\label{exp:EV5} & Prop.~\ref{prop:adaptive-preconditioner}\newline Cor.~\ref{cor:weight-flag}\newline Lemma~\ref{lem:sign} & EV5: Adam's overdamped modes decay at the larger root of $x^2-\sigma x+\beta_1$, with $\sigma$ the coefficient of $z_k$ in the recurrence of Prop.~\ref{prop:adaptive-preconditioner}, the underdamped at $\sqrt{\beta_1}$. EV5b: sign descent follows $(\sqrt{b_\rho}-t)_+$ to $10^{-3}$ (Lemma~\ref{lem:sign}, Cor.~\ref{cor:weight-flag}), and sign descent with momentum reaches the weight order at every $\beta_1$, blind to the rates. & 5\newline b:~10 & \mbox{PASS} & 22/0/1 & \mbox{$\times5$}\\\addlinespace[3pt]
EV6\label{exp:EV6} & Thm.~\ref{thm:superlevel-flag}\newline Cor.~\ref{cor:scaling}\newline Rem.~\ref{rem:tolerance-regimes} & EV6: $\mathcal E(t)$ matches its quadrature to $10^{-3}$, $Q_\nu$ jumps at atoms (Thm.~\ref{thm:superlevel-flag}), the exponent is $\alpha$ (Cor.~\ref{cor:scaling}), the levels differ as in Rem.~\ref{rem:tolerance-regimes} to $10^{-2}$. EV6b: the band is not relatively learned, and in the two-atom example after Thm.~\ref{thm:superlevel-flag} the enlarged set is relatively learned exactly when the weight of the atom above the cutoff exceeds its closed-form value, to $10^{-6}$. & 20\newline b:~1 & \mbox{PASS} & 37/0/0 & \mbox{$\times1.02$}\\\addlinespace[3pt]
EV7\label{exp:EV7} & Thm.~\ref{thm:excess-risk-decomposition}\newline Rem.~\ref{rem:potential-scope}\newline Prop.~\ref{prop:quadratic-criterion} & The telescoping is exact to $10^{-3}$ for product-sigmoid, the softmax defect in the risk orientation is nonzero within its two-sided bound, the slope along the kernel is $\ge2-10^{-2}$ and the slope outside it $\le1+10^{-2}$ (Thm.~\ref{thm:excess-risk-decomposition}), imbalance reorders per the target Hessian (Rem.~\ref{rem:potential-scope}), and the linear two-mode flows have the order of Prop.~\ref{prop:quadratic-criterion}. & 10 & \mbox{FAIL} & 11/2/0 & \mbox{$\times1.00$}\\\addlinespace[3pt]
EV8\label{exp:EV8} & Cor.~\ref{cor:double-descent} & The expected risk falls, rises and falls again in the cell where both inequalities of Cor.~\ref{cor:double-descent}(iii) hold and rises in its tail in the cell where only the first holds, and in every cell the per-mode stops and the risks at them match $\log(1+b_\rho/\sigma_\rho^2)/\lambda_\rho$ and $b_\rho\sigma_\rho^2/(b_\rho+\sigma_\rho^2)$ to $10^{-3}$. & 20 & \mbox{PASS} & 7/0/0 & \mbox{$\times3.8\cdot10^{4}$}\\\addlinespace[3pt]
EV9\label{exp:EV9} & Cor.~\ref{cor:transfer}\newline Lemma~\ref{lem:concatenation} & With orthogonal supports task A's errors stay frozen to $10^{-6}$ (Lemma~\ref{lem:concatenation} at mismatch angle 0), with overlapping supports the forgetting curve and its onset match their closed forms to $10^{-3}$, and the warm start is the restriction of Cor.~\ref{cor:transfer} in order, learning times and discount to $10^{-3}$. & 10 & \mbox{PASS} & 7/0/0 & \mbox{$\times4.1\cdot10^{2}$}\\\addlinespace[3pt]
EV10\label{exp:EV10} & Prop.~\ref{prop:curriculum-control} & Every budget-saturating schedule that serves no completed mode completes within $10^{-3}$ of $T_{\min}$, water-filling's risk is at most every other schedule's at every logged time with entry order decreasing $b_\rho$, and the free flow disagrees with it on every inverted pair (Prop.~\ref{prop:curriculum-control}). & 10 & \mbox{PASS} & 7/0/0 & \mbox{$\times10^{11}$}\\\addlinespace[3pt]
EV11\label{exp:EV11} & Thm.~\ref{thm:weyl}\newline Prop.~\ref{prop:eigenvector-bound} & Below the Weyl radius every cluster keeps its rank, the cluster projections move by at most $|s|/(g-|s|)$, the cluster weights by at most $2\|f^\ast\|^2|s|/(g-|s|)$, and the learned order is unchanged on the cells whose tolerance is below the threshold at the perturbed separation ratio (Thm.~\ref{thm:weyl}). & 20 & \mbox{PASS} & 9/0/0 & --\\\addlinespace[3pt]
EV12\label{exp:EV12} & Prop.~\ref{prop:discrete-time} & The energies of discrete gradient descent equal $b_\rho(1-\eta\lambda_\rho)^{2k}$ to $10^{-6}$, the learned order is the HN order and the learning steps are those of the renormalized rates $\tilde\lambda_\rho$ for $\eta\lambda_{\max}$ below 1, and a mode diverges exactly past $\eta\lambda=2$ (Prop.~\ref{prop:discrete-time}). & 1 & \mbox{PASS} & 5/0/0 & \mbox{$\times5.8\cdot10^{7}$}\\\addlinespace[3pt]
ET1\label{exp:ET1} & Pred.~\ref{pred:precursor}\newline Thm.~\ref{thm:residual-law}\newline Rem.~\ref{rem:degenerate-rates}\newline Cor.~\ref{cor:weight-decay}\newline Cor.~\ref{cor:plateau-shortening} & ET1a: the slices are learned in the HN order at a small off-block defect, and the precursor leads the test loss by the frozen plateau (Pred.~\ref{pred:precursor}, Thm.~\ref{thm:identification}). Across the decay sweep no pair of slices is reversed and the plateau shortens (Cor.~\ref{cor:weight-decay}, Cor.~\ref{cor:plateau-shortening}). ET1b: the frozen rates form one slice per block of equal rate (Rem.~\ref{rem:degenerate-rates}), and the residual law holds in the flow regime (Thm.~\ref{thm:residual-law}). & a:~5\newline b:~5 & \mbox{FAIL} & 6/4/8 & \mbox{$\times4.3$}\\\addlinespace[3pt]
ET2\label{exp:ET2} & Thm.~\ref{thm:residual-law}\newline Lemma~\ref{lem:compressed-law}\newline Prop.~\ref{prop:square-loss-instance} & The median one-step residual of the law (Thm.~\ref{thm:residual-law}) over the flow-regime probes is at most $0.5$, and on the linearized square-loss cell the commutator term of Lemma~\ref{lem:compressed-law} is at least 90\% of the frame residual. & 3 & \mbox{PASS} & 6/0/1 & \mbox{$\times1.11$}\\\addlinespace[3pt]
ET3\label{exp:ET3} & Thm.~\ref{thm:defect-budget}\newline Prop.~\ref{prop:modulation}\newline Prop.~\ref{prop:modulated-selection} & In the frozen regime the completion times match the frozen learning times to $10^{-2}$, at small scale they follow the saddle-to-saddle slope $1/s^\ast_k$, with $s^\ast_k$ the singular values of the target, to $5\cdot10^{-2}$ (Prop.~\ref{prop:modulation}), and on every slice within the budget the two-sided bound of Thm.~\ref{thm:defect-budget} holds. & 10 & \mbox{PASS} & 4/0/1 & \mbox{$\times1.48$}\\\addlinespace[3pt]
ET4\label{exp:ET4} & Thm.~\ref{thm:weyl} & On every cell whose population rate gaps exceed twice the measured perturbation of the generator, the hypothesis of Thm.~\ref{thm:weyl}, the rate clusters are learned in the HN order of the estimated spectral data, and at least one cell meets the hypothesis. & 10 & \mbox{PASS} & 4/0/0 & --\\\addlinespace[3pt]
ET5\label{exp:ET5} & Cor.~\ref{cor:scaling}\newline Prop.~\ref{prop:finite-window-abelian-bound} & ET5a: the late-time exponent of the learning curve and the bottom weight exponent of the spectrum agree within their 95\% intervals (Cor.~\ref{cor:scaling}). ET5b: on every admissible lift the curve lies inside the bound of Prop.~\ref{prop:finite-window-abelian-bound}, widened by $0.02$, and the exponents agree to $0.05$. & a:~1\newline b:~10 & \mbox{FAIL} & 21/1/1 & \mbox{$\times8.5$}\\\addlinespace[3pt]
ET6\label{exp:ET6} & Thm.~\ref{thm:defect-budget}\newline Prop.~\ref{prop:order-preservation}\newline Thm.~\ref{thm:identification} & ET6: on every (run, slice) whose defect total at the slice's frozen completion time is within the budget of Prop.~\ref{prop:order-preservation}, the learned set is the HN step under both conventions, the amplitude bound of Thm.~\ref{thm:defect-budget} holds and Kendall's $\tau$ of the mode order is at least $0.8$. ET6b: the same on the softmax network under the lazy scaling. ET6c: the same on a scalar-output network under the lazy scaling. & 3\newline b:~2\newline c:~3 & ET6: \mbox{UNCERTIFIED}\newline ET6b: \mbox{UNCERTIFIED}\newline ET6c: \mbox{PASS} & 7/4/10 & \mbox{$\times1.25$}\\\addlinespace[3pt]
ET7\label{exp:ET7} & Thm.~\ref{thm:identification}\newline Prop.~\ref{prop:prefix}\newline Rem.~\ref{rem:example-level-order} & ET7: the seed-mean Kendall $\tau$ of the learned against the HN mode order is at least $0.6$ with a 95\% interval excluding 0 (Thm.~\ref{thm:identification}), the certified clause of Prop.~\ref{prop:order-preservation} holds, and the examples' learning steps agree with a Kendall $\tau_b$ of at least $0.5$ across seeds and of at least $0.3$ across networks and against the frozen order. ET7b: the same on the resolved clusters alone and with the frozen prediction read past the horizon. ET7c: the same under the lazy scaling, the examples ranked by the fraction of Rem.~\ref{rem:example-level-order}. ET7d: under the lazy scaling the learned set at the frozen completion time is the HN step on every step that Prop.~\ref{prop:prefix} certifies. & 5 & ET7: \mbox{VACUOUS}\newline ET7b: \mbox{FAIL}\newline ET7c: \mbox{FAIL}\newline ET7d: \mbox{PASS} & 14/13/12 & \mbox{$\times1.06$}\\\addlinespace[3pt]
EG1\label{exp:EG1} & Thm.~\ref{thm:threshold}\newline Thm.~\ref{thm:residual-law}\newline Prop.~\ref{prop:commuting}\newline Cor.~\ref{cor:double-descent} & EG1a: On ridge regression the risk curves and the completion delay match their closed forms ($10^{-3}$, $10^{-2}$), and the closed-form learning times are in the HN order below the threshold (Thm.~\ref{thm:threshold}). EG1b: On logistic regression the residual law of Thm.~\ref{thm:residual-law} holds to a relative $10^{-3}$, and on a designed commuting dataset the residual energies stay inside the envelopes of Prop.~\ref{prop:commuting}. EG1c: On random features the energy curves, learning times and learned filtration match the closed forms of Thm.~\ref{thm:threshold} to $10^{-3}$, and the per-mode stops and the risks at them match Cor.~\ref{cor:double-descent} to $10^{-3}$. & a:~10\newline b:~10\newline c:~10 & \mbox{PASS} & 15/0/1 & \mbox{$\times1.49$}\\\addlinespace[3pt]
\end{longtable}}
\noindent{\small The outcome column gives the status of the experiment. Where lettered parts have a status of their own, the first line is the status of the unlettered part and each part follows under its label. Two statuses are set by an experiment's own rule. VACUOUS: a comparison that the criterion requires had nothing to compare. UNCERTIFIED: no slice had its defect total within the budget, so the clauses of the certificate could not be evaluated. A row carries such a status whatever its other checks read. The failed checks of an UNCERTIFIED row are the checks that a slice qualifies. In every other case the status is FAIL when a check failed and PASS when no check failed and at least one passed. The checks column counts the checks passed/failed/vacuous, so a row shows its failed checks beside any status. A vacuous check is defined in Section~\ref{sec:experiments-design}. It does not count as passed. The slack is the smallest ratio between a bound and its measured value, both positive, over the row's own passed checks (``--'' when a row has none). Yes-or-no checks and identities that hold by construction are left out. The seeds column gives the seeds of the experiment and of each lettered part, and the draws where its runs outside the lettered parts are draws under one seed. The tests column names the statements of which the experiment has a check that passed or failed and that can fail.\par}
\par
\begin{figure}[tbp]
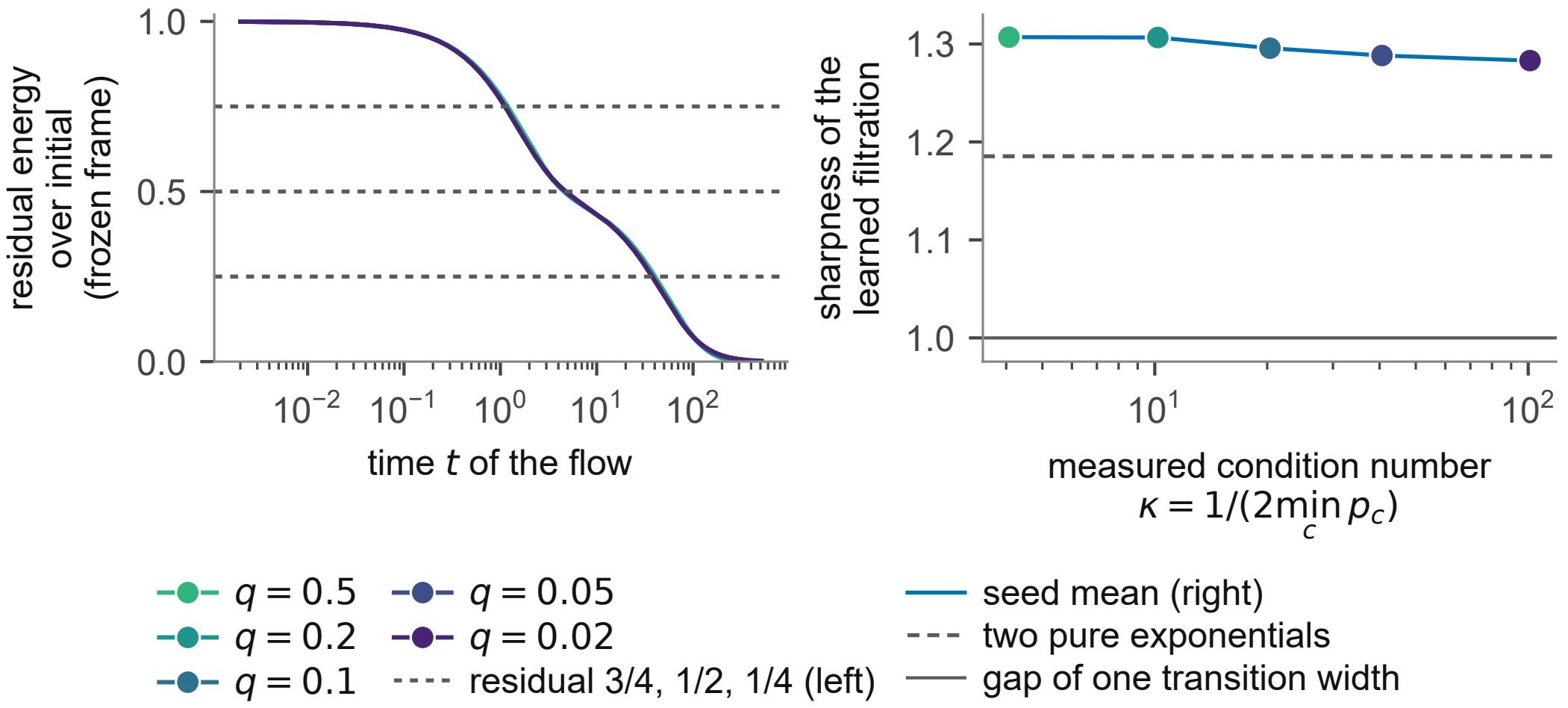
\centering
\sharedfigure{EV2_sharpness_kappa_\venuefrontmattername.pdf}
\caption{The total residual energy in the frozen frame against the time $t$ of the flow for each smoothing $q$ (left), and the sharpness of the learned filtration against the measured condition number $\kappa=1/(2\min_cp_c)$ (right) (\expref{EV2b}). Each smoothing has one color, from light to dark as $q$ decreases. Both horizontal axes are logarithmic. Left: seed 0, relative to the initial value, the levels $3/4$, $1/2$ and $1/4$ dashed in gray. The five curves lie within $0.015$ and print as one. Right: the seed mean, its 95\% interval narrower than the point. The sharpness is the smallest gap between the half-energy times of consecutive slices over the mean of their widths, a width being the time from $3/4$ to $1/4$ of a slice's energy. The solid gray line at $1$ is a gap of one width. The dashed gray line is that of two pure exponentials at the designed rate ratio.}\label{fig:EV2-sharpness_kappa}
\end{figure}

\begin{figure}[tbp]
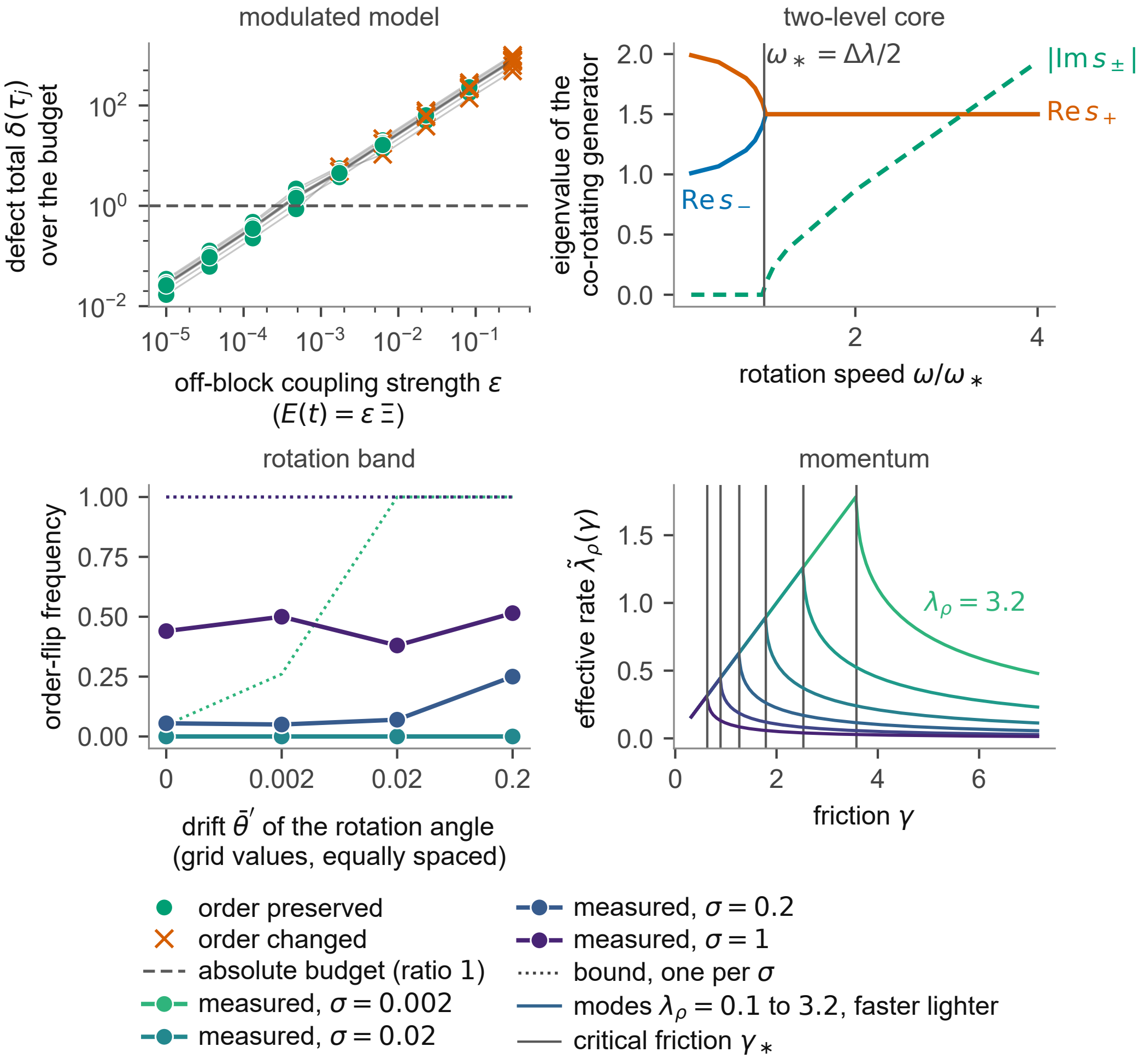
\centering
\sharedfigure{EV4_defect_calculus_\venuefrontmattername.pdf}
\caption{The four cells of \expref{EV4}. Top left: the defect total over the budget on the modulated model against the off-block coupling on logarithmic axes, circles where the learned order is preserved, crosses where it changes, a gray line joining each seed's points, the budget at ratio one dashed (Theorem~\ref{thm:defect-budget}, Proposition~\ref{prop:order-preservation}). Top right: the eigenvalues of the co-rotating generator against the rotation speed over the exceptional point $\omega_\ast=\Delta\lambda/2$, the tracking--merged dichotomy at $\omega_\ast$ (Lemma~\ref{lem:two-level-core}). Bottom left: the frequency of an order flip over 200 paths against the drift of the rotation angle at four noise levels, each against one minus the probability that the angle stays in the rotation band of Lemma~\ref{lem:rotation-band} (dotted, in its level's color). That bound equals one outside the cells of smallest noise and drift. Bottom right: the effective rate of each heavy-ball mode against the friction, the critical frictions as vertical lines (Lemma~\ref{lem:momentum}).}\label{fig:EV4-defect_calculus}
\end{figure}

\begin{figure}[tbp]
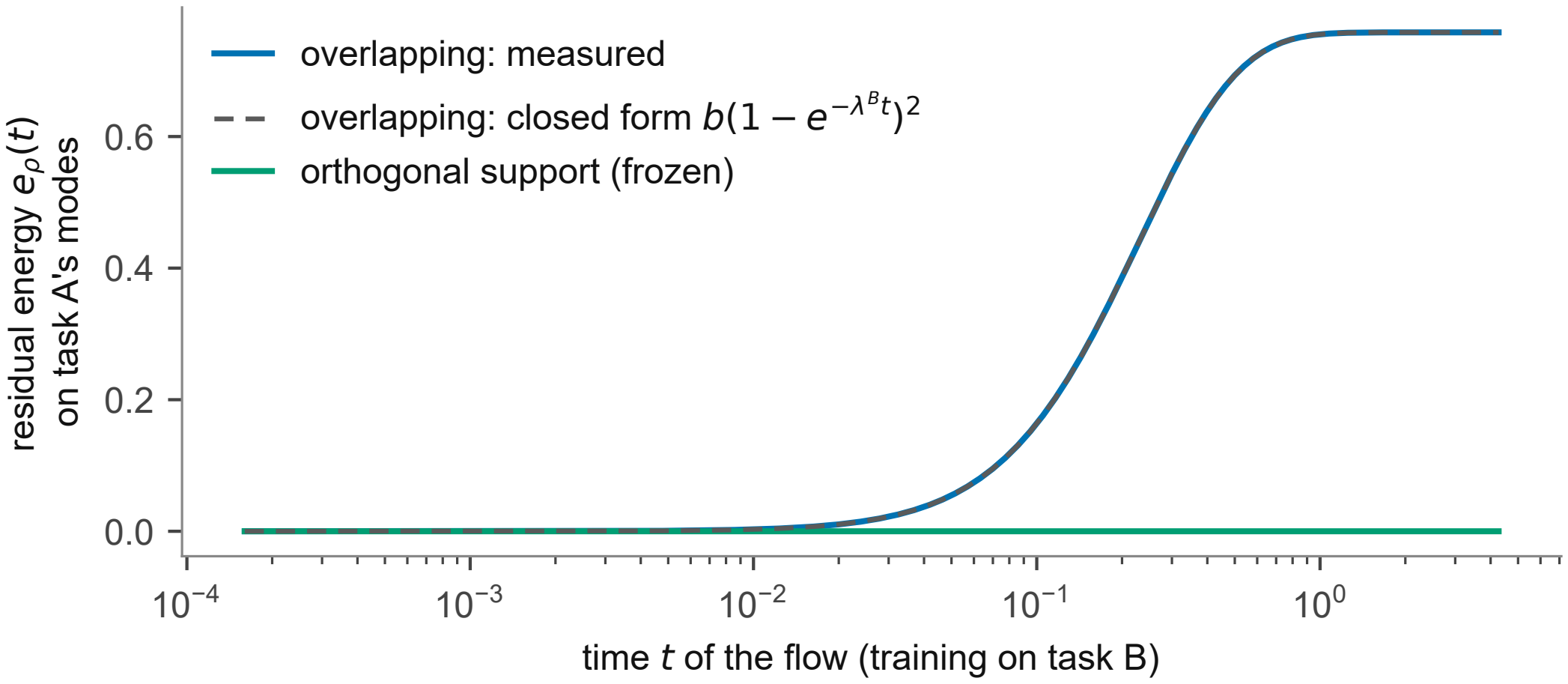
\centering
\sharedfigure{EV9_forgetting_\venuefrontmattername.pdf}
\caption{The residual energy on task A's modes against the time $t$ of the flow training task B, for orthogonal and overlapping supports, with the closed form (\expref{EV9}). The time of the flow on the horizontal axis is logarithmic from the first grid time. The residual energy on the vertical axis is linear: the shared mode's for overlapping supports, the largest over task A's modes for orthogonal supports. The overlapping run is the solid blue curve, with the closed form $b(1-e^{-\lambda^Bt})^2$ dashed in gray over it, where $b$ is the spectral weight of the shared mode in task A and $\lambda^B$ its rate under task B, whose target vanishes on that mode. The orthogonal run is the green curve, which stays at its initial value.}\label{fig:EV9-forgetting}
\end{figure}

\begin{figure}[tbp]
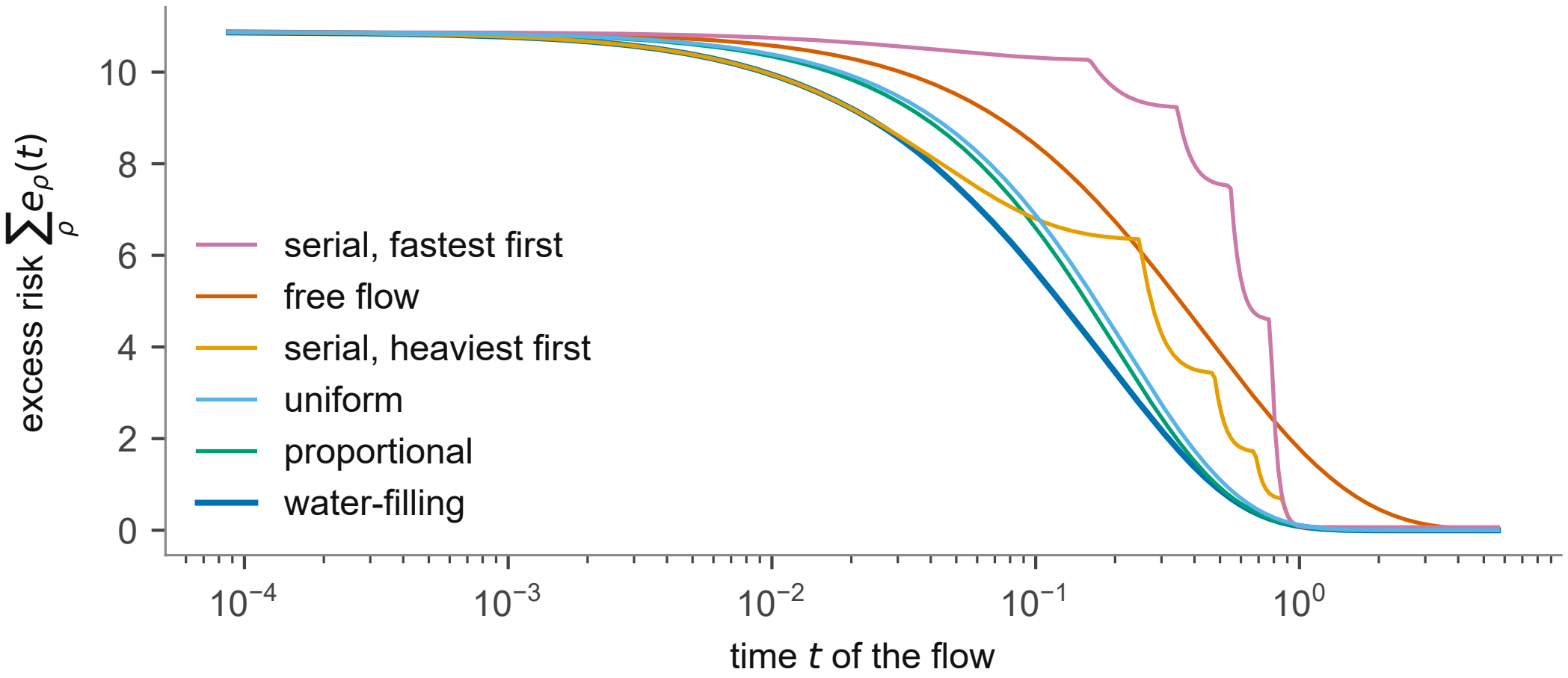
\centering
\sharedfigure{EV10_curriculum_\venuefrontmattername.pdf}
\caption{The excess risk of each schedule and of the free flow against the time $t$ of the controlled flow (\expref{EV10}, seed 0). The time of the controlled flow on the horizontal axis is logarithmic from the first grid time. The excess risk $\sum_\rho e_\rho(t)$ on the vertical axis is linear from $0$. One curve per schedule of Proposition~\ref{prop:curriculum-control} and one for the free flow. The other curves cross one another. No curve is below the water-filling schedule's at any logged time.}\label{fig:EV10-curriculum}
\end{figure}

\begin{figure}[tbp]
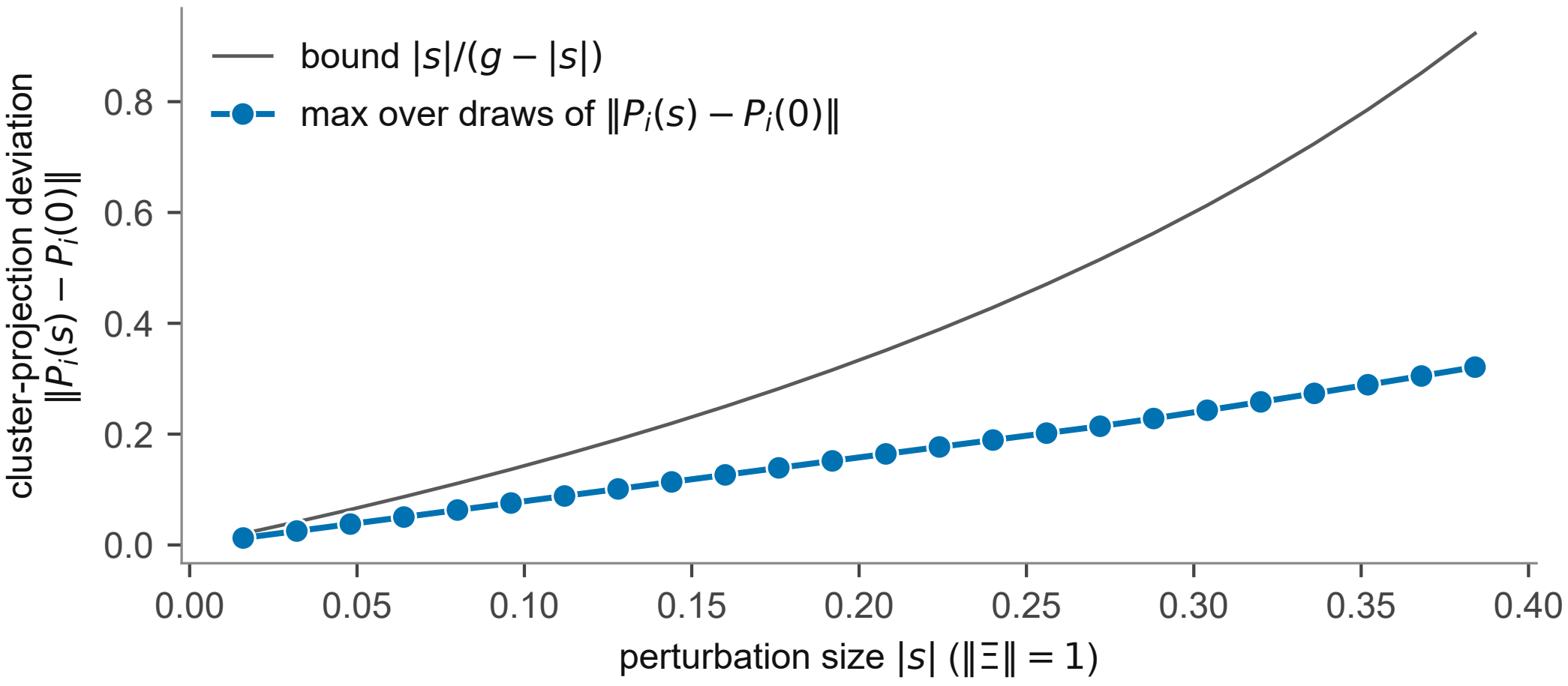
\centering
\sharedfigure{EV11_weyl_\venuefrontmattername.pdf}
\caption{The largest cluster-projection deviation over 20 draws against the size of the perturbation, with its bound (\expref{EV11}). Both axes are linear: the deviation $\|P_i(s)-P_i(0)\|$ of the cluster projection, at its largest over the draws, on the vertical axis from $0$, and the size $|s|$ of the perturbation $s\,\Xi$ with $\|\Xi\|=1$ on the horizontal axis from $0$. The measured deviations are the blue circles joined by a line. The gray curve is the bound $|s|/(g-|s|)$ stated after Theorem~\ref{thm:weyl}, drawn inside the Weyl radius. The measurements are read against it.}\label{fig:EV11-weyl}
\end{figure}

\begin{figure}[tbp]
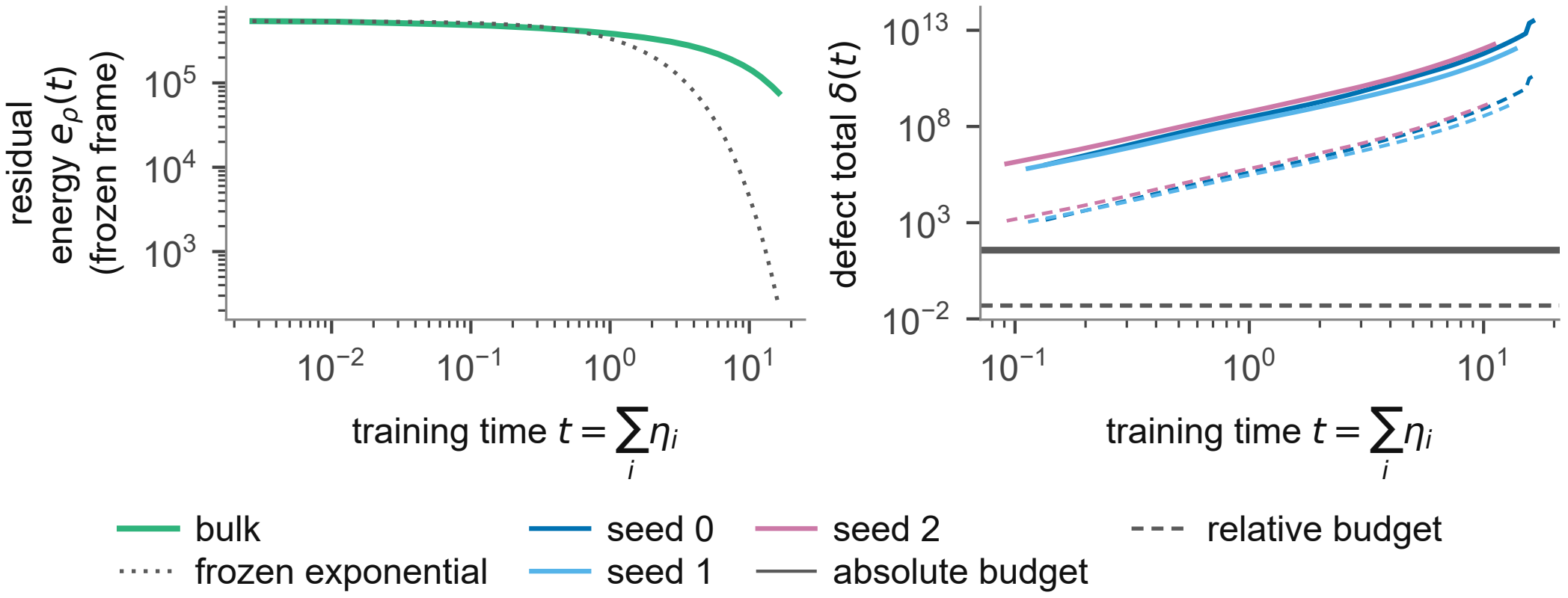
\centering
\sharedfigure{ET6_certificate_\venuefrontmattername.pdf}
\caption{The residual energy of the bulk, the one kept slice of seed 0, in the frozen frame against the training time $t=\sum_i\eta_i$ with its frozen exponential $b_\rho e^{-2\lambda_\rho t}$, dotted in gray (left), and the defect total of each seed against the training time with the absolute and relative budgets (right) (\expref{ET6}). Every axis is logarithmic. Right: the defect total $\delta(t)$ of Theorem~\ref{thm:defect-budget} for each seed, in the absolute convention (solid) and in the relative convention (dashed), each with the budget of its convention as a gray line of the same dash. The defect total exceeds its budget at every probe on every seed, so the certificate has no slice to evaluate.}\label{fig:ET6-certificate}
\end{figure}

\begin{figure}[tbp]
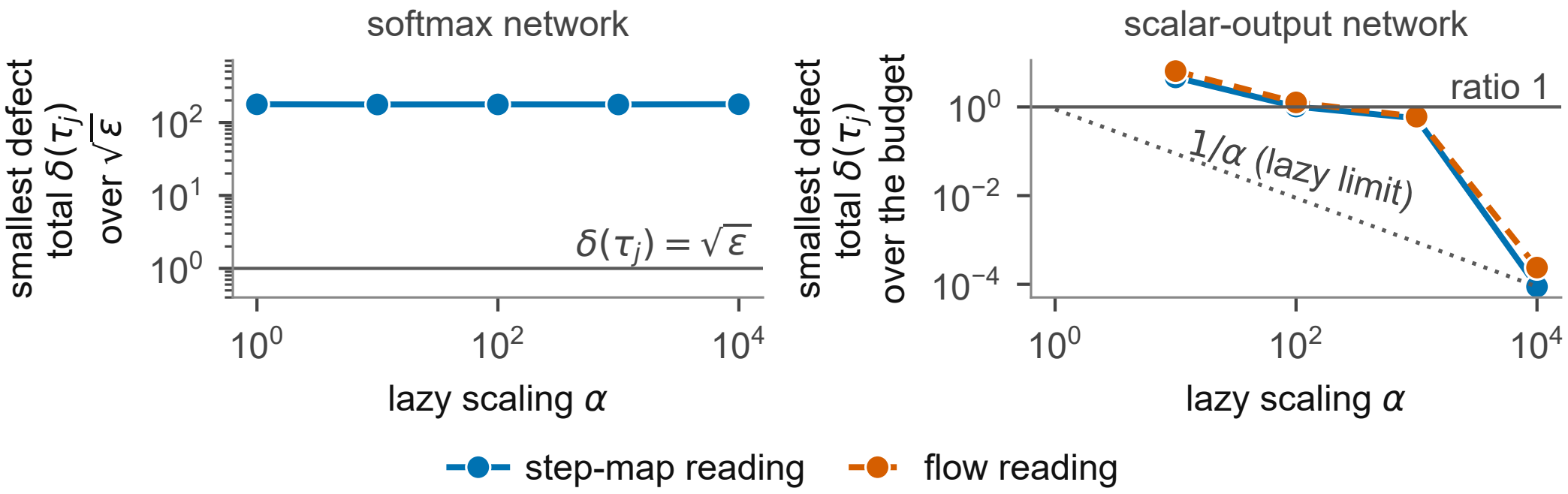
\centering
\sharedfigure{ET6_lazy_sweep_\venuefrontmattername.pdf}
\caption{The smallest defect ratio against the lazy scaling $\alpha$ of the centered network $\alpha(f_w - f_{w_0})$, for the softmax network (\exppart{ET6b}, left) and the scalar-output network (\exppart{ET6c}, right), on logarithmic axes. Left: the smallest over the (run, mode) pairs of the defect total $\delta(\tau_j)$ at the frozen completion time over $\sqrt{\varepsilon}$, on the step map, with the line at $1$ below which the certificate's completion time exists. Every point lies above the line, so no pair qualifies. Right: the smallest, over the (run, slice) pairs, of $\delta(\tau_j)$ at the slice completion time over the budget, on the step map (solid) and on the flow (dashed), with the line at $1$ below which the certificate is decisive and the lazy limit's $1/\alpha$ dotted in gray through the largest scaling. The step-map ratio is below the line at $\alpha=10^{3}$ and $10^{4}$. At $\alpha=1$ every ratio is infinite and no point is drawn.}\label{fig:ET6-lazy_sweep}
\end{figure}

\begin{figure}[tbp]
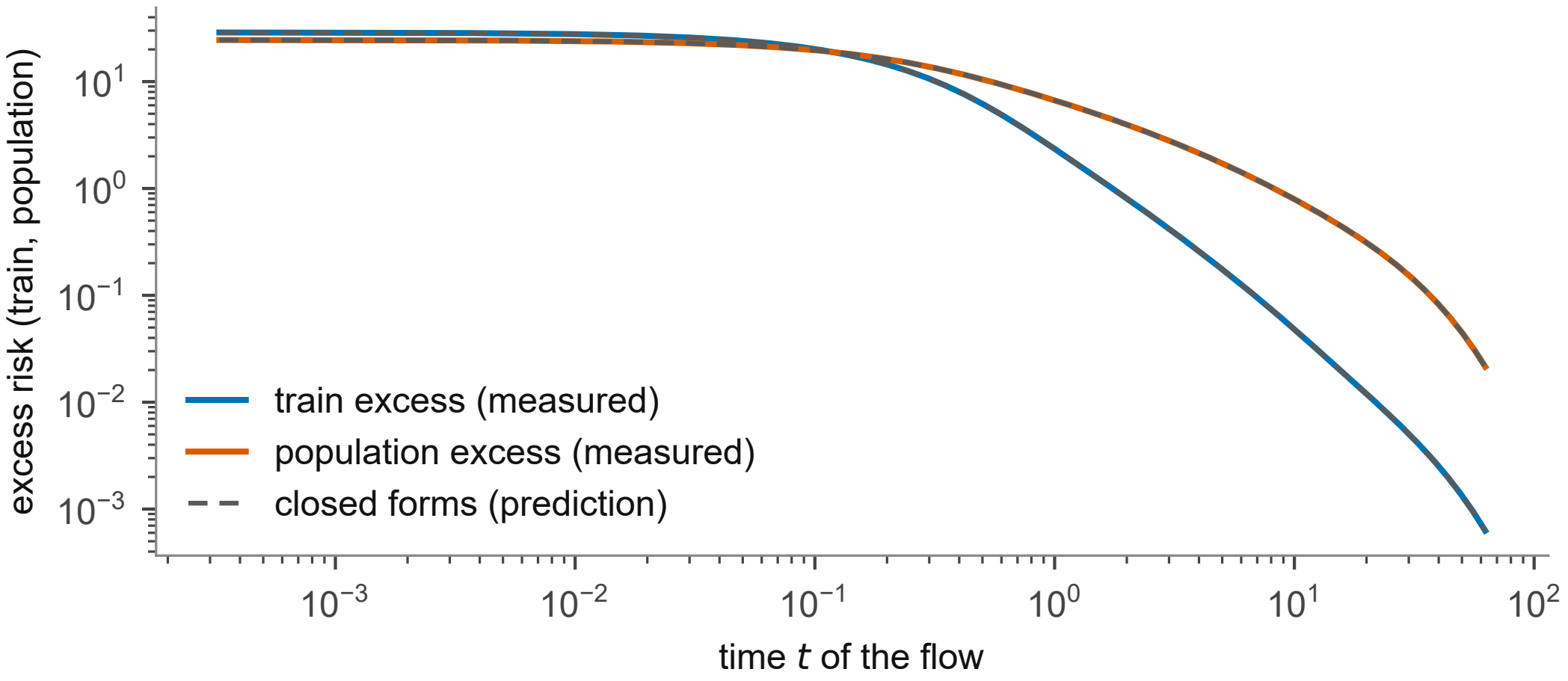
\centering
\sharedfigure{EG1_ridge_\venuefrontmattername.pdf}
\caption{The train and population excess risks of the ridge estimator against the time $t$ of the flow, with their closed forms (\expref{EG1a}, seed 0). Both axes are logarithmic. The train excess risk (blue) and the population excess risk (vermillion) are the measured curves. The dashed gray curves are the closed forms of the solvable model, drawn over the measured curves, with which they coincide. The population curve lags the train curve by the gap of the two learning times.}\label{fig:EG1-ridge}
\end{figure}

\begin{figure}[tbp]
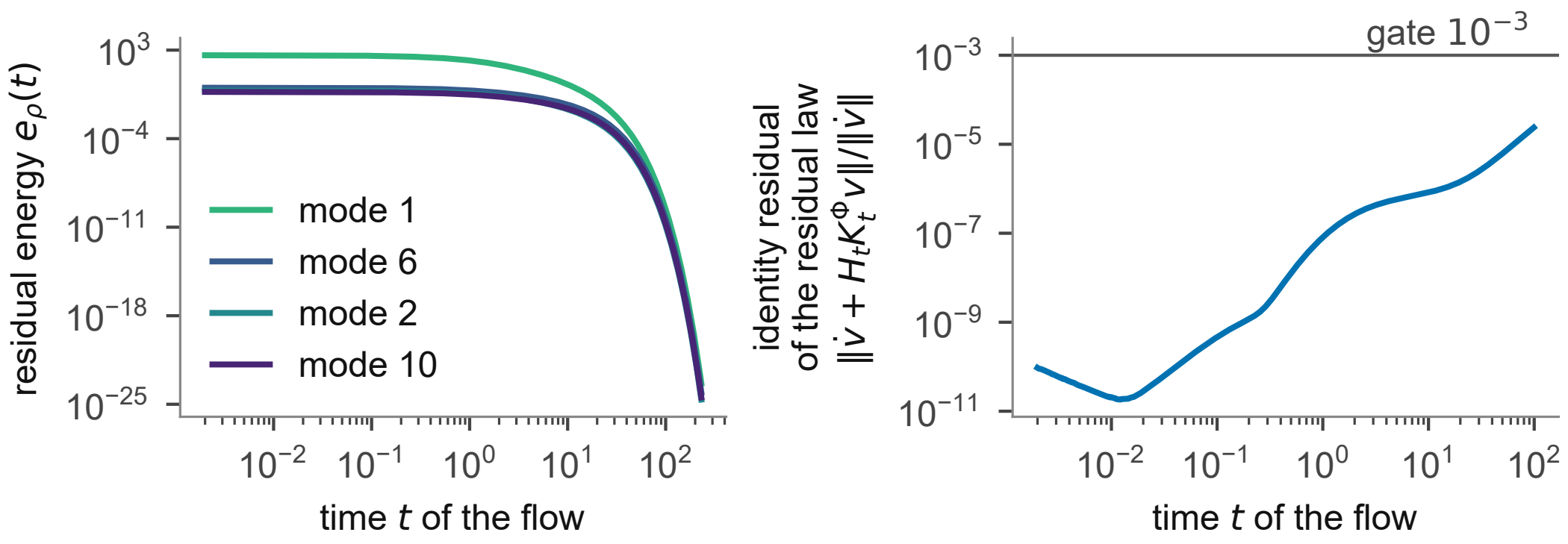
\centering
\sharedfigure{EG1_logistic_\venuefrontmattername.pdf}
\caption{The residual energies of the four modes of largest initial energy of logistic regression (left) and the identity residual of the residual law (right) against the time $t$ of the flow (\expref{EG1b}, seed 0). Every axis is logarithmic, and the panels share the time of the flow, from the first grid time, on their horizontal axes. Left: the residual energy $e_\rho(t)$ of these modes, one color per mode. The curves of modes 2 and 10 print as one. Right: the identity residual $\|\dot v+H_tK^{\Phi}_tv\|/\|\dot v\|$ of the residual law, drawn while the total residual energy exceeds $10^{-12}$ of its initial value, against the gate $10^{-3}$ of the experiment's criterion, the gray line.}\label{fig:EG1-logistic}
\end{figure}

\begin{figure}[tbp]
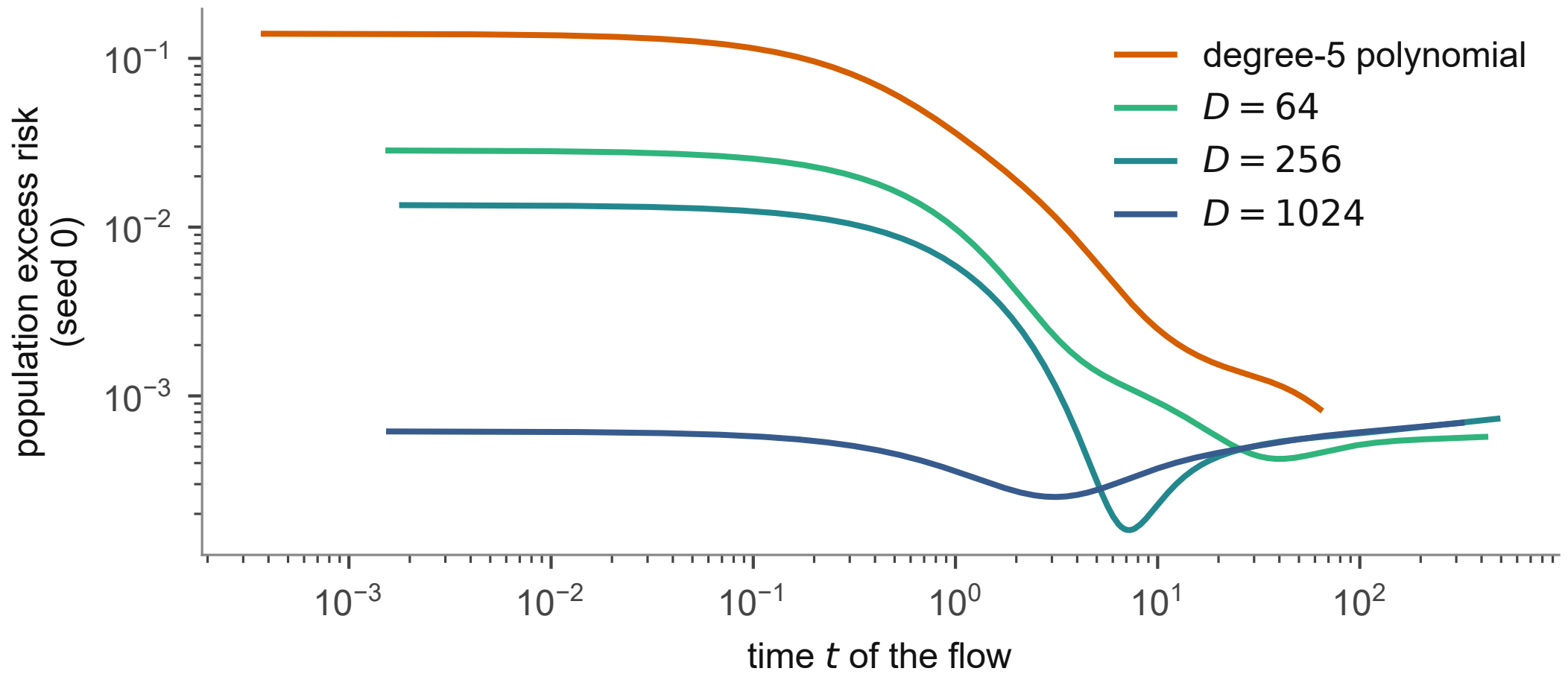
\centering
\sharedfigure{EG1_random_features_\venuefrontmattername.pdf}
\caption{The population excess risk of random-features regression at three widths and of the degree-5 polynomial cell against the time $t$ of the flow (\expref{EG1c}, seed 0). Both axes are logarithmic: the population excess risk of the noisy run on the vertical axis against the time of the flow on the horizontal axis, from the first grid time. The three widths $D=64$, $256$ and $1024$ are drawn from light to dark, the wider the darker, and the degree-5 polynomial cell in vermillion.}\label{fig:EG1-random_features}
\end{figure}

\medskip\noindent Figures~\ref{fig:EV2-sharpness_kappa}--\ref{fig:EG1-random_features} show, in this order, \expref{EV2}, \expref{EV4}, \expref{EV9}, \expref{EV10}, \expref{EV11}, \expref{ET6} and \expref{EG1}.\par

\par\medskip\noindent The records carry the environment of the experiments: an AMD x86-64 processor (family 25, model 8) and an NVIDIA GeForce RTX 4090 with CUDA 13.2 and cuDNN 9.24.0, under Windows 11 (build 26300) with Python 3.14.3, PyTorch 2.14.0 and NumPy 2.5.2. Of the 20 experiments, 16 ran on the CPU in float64. The other 4 trained networks on the GPU in float32. One part, \exppart{ET6c}, ran in float64. The analyses used 16 threads and the training runs 2. Every record states that deterministic algorithms were enabled and not downgraded. The master seed was 0 for every experiment, and each record lists its seeds and the draw seeds derived from them. A second run repeated the 16 experiments that store no training run. For the other 4 it trained 27 of the 160 training runs again, those of 15 cells, and reused the rest. The two runs agree on the outcome and on the value of each of the 301 checks.

\clearpage
\label{refs:start}
\phantomsection

\end{document}